\documentclass[10pt,twocolumn,letterpaper]{article}
\usepackage{paperstyle}
\usepackage{amsmath,amssymb,booktabs,graphicx,multirow}
\usepackage{microtype}
\usepackage{xspace}
\usepackage{placeins}
\usepackage{enumitem}
\usepackage{tikz}
\usetikzlibrary{positioning,arrows.meta,calc,fit,backgrounds,shapes.misc,decorations.pathreplacing}
\usepackage{pgfplots}
\pgfplotsset{compat=1.18}
\usepgfplotslibrary{groupplots}
\newcommand{\num}[1]{\csname n@#1\endcsname}
\DeclareRobustCommand{\xm}[1]{\ifcsname xm@#1\endcsname\csname xm@#1\endcsname\else??\fi}
\DeclareRobustCommand{\xs}[1]{\ifcsname xs@#1\endcsname\csname xs@#1\endcsname\else??\fi}
\newcommand{\nm}{\ifmmode-\else$-$\fi}
\newcommand{\method}{LookTwice\xspace}

\DeclareMathOperator{\clip}{clip}

\definecolor{cNative}{RGB}{65,76,89}
\definecolor{cPixel}{RGB}{166,124,82}
\definecolor{cMemory}{RGB}{25,123,131}
\definecolor{cLook}{RGB}{161,55,93}
\definecolor{cInk}{RGB}{32,43,53}
\definecolor{cMute}{RGB}{110,122,134}
\definecolor{cFrame}{RGB}{204,160,0}
\definecolor{cHypo}{RGB}{40,150,60}
\tikzset{
  blk/.style={draw=#1,fill=#1!8,rounded corners=2pt,line width=.6pt,align=center,font=\scriptsize,inner sep=3pt,text=cInk},
  blk/.default=cNative,
  tag/.style={font=\scriptsize\itshape,text=cMute},
  flow/.style={-{Stealth[length=4pt,width=3.5pt]},line width=.6pt,draw=#1},
  flow/.default=cMute,
  lossnode/.style={draw=cLook,fill=white,circle,inner sep=1pt,font=\tiny,line width=.5pt,text=cLook},
  sgnode/.style={font=\tiny,text=cMute,fill=white,inner sep=1pt},
}
\expandafter\def\csname n@NativeAP\endcsname{30.99}
\expandafter\def\csname n@NativeAP50\endcsname{45.96}
\expandafter\def\csname n@NativeAP75\endcsname{33.32}
\expandafter\def\csname n@NativeAP_small\endcsname{13.07}
\expandafter\def\csname n@NativeAP_medium\endcsname{33.97}
\expandafter\def\csname n@NativeAP_large\endcsname{48.56}
\expandafter\def\csname n@KAP\endcsname{32.84}
\expandafter\def\csname n@KAP50\endcsname{47.78}
\expandafter\def\csname n@KAP75\endcsname{35.63}
\expandafter\def\csname n@KAP_small\endcsname{17.63}
\expandafter\def\csname n@KAP_medium\endcsname{35.64}
\expandafter\def\csname n@KAP_large\endcsname{48.01}
\expandafter\def\csname n@PixelTilesAP\endcsname{33.70}
\expandafter\def\csname n@PixelTilesAP50\endcsname{48.63}
\expandafter\def\csname n@PixelTilesAP75\endcsname{36.62}
\expandafter\def\csname n@PixelTilesAP_small\endcsname{18.41}
\expandafter\def\csname n@PixelTilesAP_medium\endcsname{36.69}
\expandafter\def\csname n@PixelTilesAP_large\endcsname{48.73}
\expandafter\def\csname n@PixelCompositeAP\endcsname{34.10}
\expandafter\def\csname n@PixelCompositeAP50\endcsname{48.97}
\expandafter\def\csname n@PixelCompositeAP75\endcsname{37.11}
\expandafter\def\csname n@PixelCompositeAP_small\endcsname{19.14}
\expandafter\def\csname n@PixelCompositeAP_medium\endcsname{37.42}
\expandafter\def\csname n@PixelCompositeAP_large\endcsname{48.69}
\expandafter\def\csname n@SharedAP\endcsname{33.89}
\expandafter\def\csname n@SharedAP50\endcsname{48.95}
\expandafter\def\csname n@SharedAP75\endcsname{36.88}
\expandafter\def\csname n@SharedAP_small\endcsname{18.77}
\expandafter\def\csname n@SharedAP_medium\endcsname{37.22}
\expandafter\def\csname n@SharedAP_large\endcsname{48.61}
\expandafter\def\csname n@SharedRepAP\endcsname{33.90}
\expandafter\def\csname n@SharedRepAP50\endcsname{48.99}
\expandafter\def\csname n@SharedRepAP75\endcsname{36.63}
\expandafter\def\csname n@SharedRepAP_small\endcsname{18.79}
\expandafter\def\csname n@SharedRepAP_medium\endcsname{37.19}
\expandafter\def\csname n@SharedRepAP_large\endcsname{48.67}
\expandafter\def\csname n@SelfAP\endcsname{34.13}
\expandafter\def\csname n@SelfAP50\endcsname{49.70}
\expandafter\def\csname n@SelfAP75\endcsname{36.51}
\expandafter\def\csname n@SelfAP_small\endcsname{18.70}
\expandafter\def\csname n@SelfAP_medium\endcsname{37.39}
\expandafter\def\csname n@SelfAP_large\endcsname{49.02}
\expandafter\def\csname n@SelfTimedAP\endcsname{34.06}
\expandafter\def\csname n@SelfTimedAP50\endcsname{49.56}
\expandafter\def\csname n@SelfTimedAP75\endcsname{36.44}
\expandafter\def\csname n@SelfTimedAP_small\endcsname{18.72}
\expandafter\def\csname n@SelfTimedAP_medium\endcsname{37.28}
\expandafter\def\csname n@SelfTimedAP_large\endcsname{48.95}
\expandafter\def\csname n@SharedShortAP\endcsname{33.67}
\expandafter\def\csname n@SharedShortAP50\endcsname{48.72}
\expandafter\def\csname n@SharedShortAP75\endcsname{36.54}
\expandafter\def\csname n@SharedShortAP_small\endcsname{18.39}
\expandafter\def\csname n@SharedShortAP_medium\endcsname{36.82}
\expandafter\def\csname n@SharedShortAP_large\endcsname{48.82}
\expandafter\def\csname n@SharedShortRepAP\endcsname{33.61}
\expandafter\def\csname n@SharedShortRepAP50\endcsname{48.71}
\expandafter\def\csname n@SharedShortRepAP75\endcsname{36.34}
\expandafter\def\csname n@SharedShortRepAP_small\endcsname{18.41}
\expandafter\def\csname n@SharedShortRepAP_medium\endcsname{36.78}
\expandafter\def\csname n@SharedShortRepAP_large\endcsname{48.70}
\expandafter\def\csname n@SelfShortAP\endcsname{33.88}
\expandafter\def\csname n@SelfShortAP50\endcsname{49.39}
\expandafter\def\csname n@SelfShortAP75\endcsname{36.37}
\expandafter\def\csname n@SelfShortAP_small\endcsname{18.46}
\expandafter\def\csname n@SelfShortAP_medium\endcsname{37.07}
\expandafter\def\csname n@SelfShortAP_large\endcsname{48.58}
\expandafter\def\csname n@SelfShortRepAP\endcsname{33.91}
\expandafter\def\csname n@SelfShortRepAP50\endcsname{49.52}
\expandafter\def\csname n@SelfShortRepAP75\endcsname{36.49}
\expandafter\def\csname n@SelfShortRepAP_small\endcsname{18.42}
\expandafter\def\csname n@SelfShortRepAP_medium\endcsname{37.02}
\expandafter\def\csname n@SelfShortRepAP_large\endcsname{48.45}
\expandafter\def\csname n@SelfLongRepAP\endcsname{34.03}
\expandafter\def\csname n@SelfLongRepAP50\endcsname{49.57}
\expandafter\def\csname n@SelfLongRepAP75\endcsname{36.40}
\expandafter\def\csname n@SelfLongRepAP_small\endcsname{18.64}
\expandafter\def\csname n@SelfLongRepAP_medium\endcsname{37.11}
\expandafter\def\csname n@SelfLongRepAP_large\endcsname{49.19}
\expandafter\def\csname n@SharedLongAP\endcsname{33.83}
\expandafter\def\csname n@SharedLongAP50\endcsname{48.93}
\expandafter\def\csname n@SharedLongAP75\endcsname{36.76}
\expandafter\def\csname n@SharedLongAP_small\endcsname{18.62}
\expandafter\def\csname n@SharedLongAP_medium\endcsname{37.07}
\expandafter\def\csname n@SharedLongAP_large\endcsname{48.89}
\expandafter\def\csname n@SharedLongRepAP\endcsname{33.80}
\expandafter\def\csname n@SharedLongRepAP50\endcsname{48.91}
\expandafter\def\csname n@SharedLongRepAP75\endcsname{36.63}
\expandafter\def\csname n@SharedLongRepAP_small\endcsname{18.67}
\expandafter\def\csname n@SharedLongRepAP_medium\endcsname{37.10}
\expandafter\def\csname n@SharedLongRepAP_large\endcsname{48.53}
\expandafter\def\csname n@PixelCompositeRepAP\endcsname{34.14}
\expandafter\def\csname n@PixelCompositeRepAP50\endcsname{49.02}
\expandafter\def\csname n@PixelCompositeRepAP75\endcsname{37.20}
\expandafter\def\csname n@PixelCompositeRepAP_small\endcsname{19.19}
\expandafter\def\csname n@PixelCompositeRepAP_medium\endcsname{37.50}
\expandafter\def\csname n@PixelCompositeRepAP_large\endcsname{48.49}
\expandafter\def\csname n@SelfVsNativeAP\endcsname{+3.14}
\expandafter\def\csname n@SelfVsNativeAP50\endcsname{+3.74}
\expandafter\def\csname n@SelfVsNativeAP75\endcsname{+3.19}
\expandafter\def\csname n@SelfVsNativeAP_small\endcsname{+5.64}
\expandafter\def\csname n@SelfVsNativeAP_medium\endcsname{+3.42}
\expandafter\def\csname n@SelfVsNativeAP_large\endcsname{+0.45}
\expandafter\def\csname n@SelfVsKAP\endcsname{+1.29}
\expandafter\def\csname n@SelfVsKAP50\endcsname{+1.92}
\expandafter\def\csname n@SelfVsKAP75\endcsname{+0.89}
\expandafter\def\csname n@SelfVsKAP_small\endcsname{+1.08}
\expandafter\def\csname n@SelfVsKAP_medium\endcsname{+1.75}
\expandafter\def\csname n@SelfVsKAP_large\endcsname{+1.00}
\expandafter\def\csname n@SelfVsSharedAP\endcsname{+0.24}
\expandafter\def\csname n@SelfVsSharedAP50\endcsname{+0.75}
\expandafter\def\csname n@SelfVsSharedAP75\endcsname{\nm 0.37}
\expandafter\def\csname n@SelfVsSharedAP_small\endcsname{\nm 0.07}
\expandafter\def\csname n@SelfVsSharedAP_medium\endcsname{+0.17}
\expandafter\def\csname n@SelfVsSharedAP_large\endcsname{+0.40}
\expandafter\def\csname n@SelfVsPixelCompositeAP\endcsname{+0.04}
\expandafter\def\csname n@SelfVsPixelCompositeAP50\endcsname{+0.73}
\expandafter\def\csname n@SelfVsPixelCompositeAP75\endcsname{\nm 0.60}
\expandafter\def\csname n@SelfVsPixelCompositeAP_small\endcsname{\nm 0.44}
\expandafter\def\csname n@SelfVsPixelCompositeAP_medium\endcsname{\nm 0.03}
\expandafter\def\csname n@SelfVsPixelCompositeAP_large\endcsname{+0.33}
\expandafter\def\csname n@SelfVsPixelTilesAP\endcsname{+0.43}
\expandafter\def\csname n@SelfVsPixelTilesAP50\endcsname{+1.08}
\expandafter\def\csname n@SelfVsPixelTilesAP75\endcsname{\nm 0.10}
\expandafter\def\csname n@SelfVsPixelTilesAP_small\endcsname{+0.30}
\expandafter\def\csname n@SelfVsPixelTilesAP_medium\endcsname{+0.70}
\expandafter\def\csname n@SelfVsPixelTilesAP_large\endcsname{+0.29}
\expandafter\def\csname n@SelfVsPixelCompositeRepAP\endcsname{\nm 0.01}
\expandafter\def\csname n@SelfVsPixelCompositeRepAP50\endcsname{+0.68}
\expandafter\def\csname n@SelfVsPixelCompositeRepAP75\endcsname{\nm 0.69}
\expandafter\def\csname n@SelfVsPixelCompositeRepAP_small\endcsname{\nm 0.48}
\expandafter\def\csname n@SelfVsPixelCompositeRepAP_medium\endcsname{\nm 0.11}
\expandafter\def\csname n@SelfVsPixelCompositeRepAP_large\endcsname{+0.53}
\expandafter\def\csname n@SharedVsNativeAP\endcsname{+2.90}
\expandafter\def\csname n@SharedVsNativeAP50\endcsname{+2.99}
\expandafter\def\csname n@SharedVsNativeAP75\endcsname{+3.56}
\expandafter\def\csname n@SharedVsNativeAP_small\endcsname{+5.71}
\expandafter\def\csname n@SharedVsNativeAP_medium\endcsname{+3.25}
\expandafter\def\csname n@SharedVsNativeAP_large\endcsname{+0.05}
\expandafter\def\csname n@SharedVsKAP\endcsname{+1.05}
\expandafter\def\csname n@SharedVsKAP50\endcsname{+1.17}
\expandafter\def\csname n@SharedVsKAP75\endcsname{+1.25}
\expandafter\def\csname n@SharedVsKAP_small\endcsname{+1.15}
\expandafter\def\csname n@SharedVsKAP_medium\endcsname{+1.59}
\expandafter\def\csname n@SharedVsKAP_large\endcsname{+0.60}
\expandafter\def\csname n@SharedVsPixelCompositeAP\endcsname{\nm 0.21}
\expandafter\def\csname n@SharedVsPixelCompositeAP50\endcsname{\nm 0.02}
\expandafter\def\csname n@SharedVsPixelCompositeAP75\endcsname{\nm 0.23}
\expandafter\def\csname n@SharedVsPixelCompositeAP_small\endcsname{\nm 0.37}
\expandafter\def\csname n@SharedVsPixelCompositeAP_medium\endcsname{\nm 0.20}
\expandafter\def\csname n@SharedVsPixelCompositeAP_large\endcsname{\nm 0.08}
\expandafter\def\csname n@SharedVsPixelTilesAP\endcsname{+0.19}
\expandafter\def\csname n@SharedVsPixelTilesAP50\endcsname{+0.33}
\expandafter\def\csname n@SharedVsPixelTilesAP75\endcsname{+0.26}
\expandafter\def\csname n@SharedVsPixelTilesAP_small\endcsname{+0.36}
\expandafter\def\csname n@SharedVsPixelTilesAP_medium\endcsname{+0.53}
\expandafter\def\csname n@SharedVsPixelTilesAP_large\endcsname{\nm 0.12}
\expandafter\def\csname n@SharedVsPixelCompositeRepAP\endcsname{\nm 0.25}
\expandafter\def\csname n@SharedVsPixelCompositeRepAP50\endcsname{\nm 0.07}
\expandafter\def\csname n@SharedVsPixelCompositeRepAP75\endcsname{\nm 0.32}
\expandafter\def\csname n@SharedVsPixelCompositeRepAP_small\endcsname{\nm 0.41}
\expandafter\def\csname n@SharedVsPixelCompositeRepAP_medium\endcsname{\nm 0.28}
\expandafter\def\csname n@SharedVsPixelCompositeRepAP_large\endcsname{+0.12}
\expandafter\def\csname n@KVsNativeAP\endcsname{+1.85}
\expandafter\def\csname n@KVsNativeAP50\endcsname{+1.82}
\expandafter\def\csname n@KVsNativeAP75\endcsname{+2.31}
\expandafter\def\csname n@KVsNativeAP_small\endcsname{+4.56}
\expandafter\def\csname n@KVsNativeAP_medium\endcsname{+1.66}
\expandafter\def\csname n@KVsNativeAP_large\endcsname{\nm 0.55}
\expandafter\def\csname n@KVsSharedAP\endcsname{\nm 1.05}
\expandafter\def\csname n@KVsSharedAP50\endcsname{\nm 1.17}
\expandafter\def\csname n@KVsSharedAP75\endcsname{\nm 1.25}
\expandafter\def\csname n@KVsSharedAP_small\endcsname{\nm 1.15}
\expandafter\def\csname n@KVsSharedAP_medium\endcsname{\nm 1.59}
\expandafter\def\csname n@KVsSharedAP_large\endcsname{\nm 0.60}
\expandafter\def\csname n@KVsPixelCompositeAP\endcsname{\nm 1.26}
\expandafter\def\csname n@KVsPixelCompositeAP50\endcsname{\nm 1.19}
\expandafter\def\csname n@KVsPixelCompositeAP75\endcsname{\nm 1.48}
\expandafter\def\csname n@KVsPixelCompositeAP_small\endcsname{\nm 1.51}
\expandafter\def\csname n@KVsPixelCompositeAP_medium\endcsname{\nm 1.78}
\expandafter\def\csname n@KVsPixelCompositeAP_large\endcsname{\nm 0.68}
\expandafter\def\csname n@KVsPixelTilesAP\endcsname{\nm 0.86}
\expandafter\def\csname n@KVsPixelTilesAP50\endcsname{\nm 0.85}
\expandafter\def\csname n@KVsPixelTilesAP75\endcsname{\nm 0.99}
\expandafter\def\csname n@KVsPixelTilesAP_small\endcsname{\nm 0.78}
\expandafter\def\csname n@KVsPixelTilesAP_medium\endcsname{\nm 1.06}
\expandafter\def\csname n@KVsPixelTilesAP_large\endcsname{\nm 0.72}
\expandafter\def\csname n@KVsPixelCompositeRepAP\endcsname{\nm 1.30}
\expandafter\def\csname n@KVsPixelCompositeRepAP50\endcsname{\nm 1.24}
\expandafter\def\csname n@KVsPixelCompositeRepAP75\endcsname{\nm 1.57}
\expandafter\def\csname n@KVsPixelCompositeRepAP_small\endcsname{\nm 1.56}
\expandafter\def\csname n@KVsPixelCompositeRepAP_medium\endcsname{\nm 1.86}
\expandafter\def\csname n@KVsPixelCompositeRepAP_large\endcsname{\nm 0.48}
\expandafter\def\csname n@PixelTilesVsNativeAP\endcsname{+2.71}
\expandafter\def\csname n@PixelTilesVsNativeAP50\endcsname{+2.66}
\expandafter\def\csname n@PixelTilesVsNativeAP75\endcsname{+3.30}
\expandafter\def\csname n@PixelTilesVsNativeAP_small\endcsname{+5.34}
\expandafter\def\csname n@PixelTilesVsNativeAP_medium\endcsname{+2.72}
\expandafter\def\csname n@PixelTilesVsNativeAP_large\endcsname{+0.17}
\expandafter\def\csname n@PixelTilesVsKAP\endcsname{+0.86}
\expandafter\def\csname n@PixelTilesVsKAP50\endcsname{+0.85}
\expandafter\def\csname n@PixelTilesVsKAP75\endcsname{+0.99}
\expandafter\def\csname n@PixelTilesVsKAP_small\endcsname{+0.78}
\expandafter\def\csname n@PixelTilesVsKAP_medium\endcsname{+1.06}
\expandafter\def\csname n@PixelTilesVsKAP_large\endcsname{+0.72}
\expandafter\def\csname n@PixelTilesVsSharedAP\endcsname{\nm 0.19}
\expandafter\def\csname n@PixelTilesVsSharedAP50\endcsname{\nm 0.33}
\expandafter\def\csname n@PixelTilesVsSharedAP75\endcsname{\nm 0.26}
\expandafter\def\csname n@PixelTilesVsSharedAP_small\endcsname{\nm 0.36}
\expandafter\def\csname n@PixelTilesVsSharedAP_medium\endcsname{\nm 0.53}
\expandafter\def\csname n@PixelTilesVsSharedAP_large\endcsname{+0.12}
\expandafter\def\csname n@PixelTilesVsPixelCompositeAP\endcsname{\nm 0.39}
\expandafter\def\csname n@PixelTilesVsPixelCompositeAP50\endcsname{\nm 0.35}
\expandafter\def\csname n@PixelTilesVsPixelCompositeAP75\endcsname{\nm 0.49}
\expandafter\def\csname n@PixelTilesVsPixelCompositeAP_small\endcsname{\nm 0.73}
\expandafter\def\csname n@PixelTilesVsPixelCompositeAP_medium\endcsname{\nm 0.73}
\expandafter\def\csname n@PixelTilesVsPixelCompositeAP_large\endcsname{+0.04}
\expandafter\def\csname n@PixelTilesVsPixelCompositeRepAP\endcsname{\nm 0.44}
\expandafter\def\csname n@PixelTilesVsPixelCompositeRepAP50\endcsname{\nm 0.39}
\expandafter\def\csname n@PixelTilesVsPixelCompositeRepAP75\endcsname{\nm 0.58}
\expandafter\def\csname n@PixelTilesVsPixelCompositeRepAP_small\endcsname{\nm 0.78}
\expandafter\def\csname n@PixelTilesVsPixelCompositeRepAP_medium\endcsname{\nm 0.81}
\expandafter\def\csname n@PixelTilesVsPixelCompositeRepAP_large\endcsname{+0.24}
\expandafter\def\csname n@PixelCompositeVsNativeAP\endcsname{+3.11}
\expandafter\def\csname n@PixelCompositeVsNativeAP50\endcsname{+3.01}
\expandafter\def\csname n@PixelCompositeVsNativeAP75\endcsname{+3.79}
\expandafter\def\csname n@PixelCompositeVsNativeAP_small\endcsname{+6.07}
\expandafter\def\csname n@PixelCompositeVsNativeAP_medium\endcsname{+3.45}
\expandafter\def\csname n@PixelCompositeVsNativeAP_large\endcsname{+0.13}
\expandafter\def\csname n@PixelCompositeVsKAP\endcsname{+1.26}
\expandafter\def\csname n@PixelCompositeVsKAP50\endcsname{+1.19}
\expandafter\def\csname n@PixelCompositeVsKAP75\endcsname{+1.48}
\expandafter\def\csname n@PixelCompositeVsKAP_small\endcsname{+1.51}
\expandafter\def\csname n@PixelCompositeVsKAP_medium\endcsname{+1.78}
\expandafter\def\csname n@PixelCompositeVsKAP_large\endcsname{+0.68}
\expandafter\def\csname n@PixelCompositeVsSharedAP\endcsname{+0.21}
\expandafter\def\csname n@PixelCompositeVsSharedAP50\endcsname{+0.02}
\expandafter\def\csname n@PixelCompositeVsSharedAP75\endcsname{+0.23}
\expandafter\def\csname n@PixelCompositeVsSharedAP_small\endcsname{+0.37}
\expandafter\def\csname n@PixelCompositeVsSharedAP_medium\endcsname{+0.20}
\expandafter\def\csname n@PixelCompositeVsSharedAP_large\endcsname{+0.08}
\expandafter\def\csname n@PixelCompositeVsPixelTilesAP\endcsname{+0.39}
\expandafter\def\csname n@PixelCompositeVsPixelTilesAP50\endcsname{+0.35}
\expandafter\def\csname n@PixelCompositeVsPixelTilesAP75\endcsname{+0.49}
\expandafter\def\csname n@PixelCompositeVsPixelTilesAP_small\endcsname{+0.73}
\expandafter\def\csname n@PixelCompositeVsPixelTilesAP_medium\endcsname{+0.73}
\expandafter\def\csname n@PixelCompositeVsPixelTilesAP_large\endcsname{\nm 0.04}
\expandafter\def\csname n@PixelCompositeVsPixelCompositeRepAP\endcsname{\nm 0.05}
\expandafter\def\csname n@PixelCompositeVsPixelCompositeRepAP50\endcsname{\nm 0.05}
\expandafter\def\csname n@PixelCompositeVsPixelCompositeRepAP75\endcsname{\nm 0.09}
\expandafter\def\csname n@PixelCompositeVsPixelCompositeRepAP_small\endcsname{\nm 0.04}
\expandafter\def\csname n@PixelCompositeVsPixelCompositeRepAP_medium\endcsname{\nm 0.08}
\expandafter\def\csname n@PixelCompositeVsPixelCompositeRepAP_large\endcsname{+0.20}
\expandafter\def\csname n@SelfTimedVsNativeAP\endcsname{+3.07}
\expandafter\def\csname n@SelfTimedVsNativeAP50\endcsname{+3.60}
\expandafter\def\csname n@SelfTimedVsNativeAP75\endcsname{+3.11}
\expandafter\def\csname n@SelfTimedVsNativeAP_small\endcsname{+5.65}
\expandafter\def\csname n@SelfTimedVsNativeAP_medium\endcsname{+3.31}
\expandafter\def\csname n@SelfTimedVsNativeAP_large\endcsname{+0.38}
\expandafter\def\csname n@SelfTimedVsKAP\endcsname{+1.22}
\expandafter\def\csname n@SelfTimedVsKAP50\endcsname{+1.78}
\expandafter\def\csname n@SelfTimedVsKAP75\endcsname{+0.81}
\expandafter\def\csname n@SelfTimedVsKAP_small\endcsname{+1.09}
\expandafter\def\csname n@SelfTimedVsKAP_medium\endcsname{+1.64}
\expandafter\def\csname n@SelfTimedVsKAP_large\endcsname{+0.94}
\expandafter\def\csname n@SelfTimedVsSharedAP\endcsname{+0.16}
\expandafter\def\csname n@SelfTimedVsSharedAP50\endcsname{+0.61}
\expandafter\def\csname n@SelfTimedVsSharedAP75\endcsname{\nm 0.45}
\expandafter\def\csname n@SelfTimedVsSharedAP_small\endcsname{\nm 0.05}
\expandafter\def\csname n@SelfTimedVsSharedAP_medium\endcsname{+0.06}
\expandafter\def\csname n@SelfTimedVsSharedAP_large\endcsname{+0.33}
\expandafter\def\csname n@SelfTimedVsPixelCompositeAP\endcsname{\nm 0.04}
\expandafter\def\csname n@SelfTimedVsPixelCompositeAP50\endcsname{+0.59}
\expandafter\def\csname n@SelfTimedVsPixelCompositeAP75\endcsname{\nm 0.67}
\expandafter\def\csname n@SelfTimedVsPixelCompositeAP_small\endcsname{\nm 0.42}
\expandafter\def\csname n@SelfTimedVsPixelCompositeAP_medium\endcsname{\nm 0.14}
\expandafter\def\csname n@SelfTimedVsPixelCompositeAP_large\endcsname{+0.26}
\expandafter\def\csname n@SelfTimedVsPixelTilesAP\endcsname{+0.35}
\expandafter\def\csname n@SelfTimedVsPixelTilesAP50\endcsname{+0.94}
\expandafter\def\csname n@SelfTimedVsPixelTilesAP75\endcsname{\nm 0.18}
\expandafter\def\csname n@SelfTimedVsPixelTilesAP_small\endcsname{+0.31}
\expandafter\def\csname n@SelfTimedVsPixelTilesAP_medium\endcsname{+0.59}
\expandafter\def\csname n@SelfTimedVsPixelTilesAP_large\endcsname{+0.22}
\expandafter\def\csname n@SelfTimedVsPixelCompositeRepAP\endcsname{\nm 0.09}
\expandafter\def\csname n@SelfTimedVsPixelCompositeRepAP50\endcsname{+0.54}
\expandafter\def\csname n@SelfTimedVsPixelCompositeRepAP75\endcsname{\nm 0.76}
\expandafter\def\csname n@SelfTimedVsPixelCompositeRepAP_small\endcsname{\nm 0.47}
\expandafter\def\csname n@SelfTimedVsPixelCompositeRepAP_medium\endcsname{\nm 0.22}
\expandafter\def\csname n@SelfTimedVsPixelCompositeRepAP_large\endcsname{+0.46}
\expandafter\def\csname n@SharedLongVsNativeAP\endcsname{+2.84}
\expandafter\def\csname n@SharedLongVsNativeAP50\endcsname{+2.97}
\expandafter\def\csname n@SharedLongVsNativeAP75\endcsname{+3.44}
\expandafter\def\csname n@SharedLongVsNativeAP_small\endcsname{+5.55}
\expandafter\def\csname n@SharedLongVsNativeAP_medium\endcsname{+3.10}
\expandafter\def\csname n@SharedLongVsNativeAP_large\endcsname{+0.32}
\expandafter\def\csname n@SharedLongVsKAP\endcsname{+0.99}
\expandafter\def\csname n@SharedLongVsKAP50\endcsname{+1.15}
\expandafter\def\csname n@SharedLongVsKAP75\endcsname{+1.13}
\expandafter\def\csname n@SharedLongVsKAP_small\endcsname{+0.99}
\expandafter\def\csname n@SharedLongVsKAP_medium\endcsname{+1.43}
\expandafter\def\csname n@SharedLongVsKAP_large\endcsname{+0.87}
\expandafter\def\csname n@SharedLongVsSharedAP\endcsname{\nm 0.06}
\expandafter\def\csname n@SharedLongVsSharedAP50\endcsname{\nm 0.02}
\expandafter\def\csname n@SharedLongVsSharedAP75\endcsname{\nm 0.12}
\expandafter\def\csname n@SharedLongVsSharedAP_small\endcsname{\nm 0.15}
\expandafter\def\csname n@SharedLongVsSharedAP_medium\endcsname{\nm 0.16}
\expandafter\def\csname n@SharedLongVsSharedAP_large\endcsname{+0.27}
\expandafter\def\csname n@SharedLongVsPixelCompositeAP\endcsname{\nm 0.26}
\expandafter\def\csname n@SharedLongVsPixelCompositeAP50\endcsname{\nm 0.04}
\expandafter\def\csname n@SharedLongVsPixelCompositeAP75\endcsname{\nm 0.35}
\expandafter\def\csname n@SharedLongVsPixelCompositeAP_small\endcsname{\nm 0.52}
\expandafter\def\csname n@SharedLongVsPixelCompositeAP_medium\endcsname{\nm 0.35}
\expandafter\def\csname n@SharedLongVsPixelCompositeAP_large\endcsname{+0.20}
\expandafter\def\csname n@SharedLongVsPixelTilesAP\endcsname{+0.13}
\expandafter\def\csname n@SharedLongVsPixelTilesAP50\endcsname{+0.30}
\expandafter\def\csname n@SharedLongVsPixelTilesAP75\endcsname{+0.14}
\expandafter\def\csname n@SharedLongVsPixelTilesAP_small\endcsname{+0.21}
\expandafter\def\csname n@SharedLongVsPixelTilesAP_medium\endcsname{+0.38}
\expandafter\def\csname n@SharedLongVsPixelTilesAP_large\endcsname{+0.16}
\expandafter\def\csname n@SharedLongVsPixelCompositeRepAP\endcsname{\nm 0.31}
\expandafter\def\csname n@SharedLongVsPixelCompositeRepAP50\endcsname{\nm 0.09}
\expandafter\def\csname n@SharedLongVsPixelCompositeRepAP75\endcsname{\nm 0.44}
\expandafter\def\csname n@SharedLongVsPixelCompositeRepAP_small\endcsname{\nm 0.56}
\expandafter\def\csname n@SharedLongVsPixelCompositeRepAP_medium\endcsname{\nm 0.43}
\expandafter\def\csname n@SharedLongVsPixelCompositeRepAP_large\endcsname{+0.40}
\expandafter\def\csname n@PixelCompositeRepVsNativeAP\endcsname{+3.15}
\expandafter\def\csname n@PixelCompositeRepVsNativeAP50\endcsname{+3.06}
\expandafter\def\csname n@PixelCompositeRepVsNativeAP75\endcsname{+3.88}
\expandafter\def\csname n@PixelCompositeRepVsNativeAP_small\endcsname{+6.12}
\expandafter\def\csname n@PixelCompositeRepVsNativeAP_medium\endcsname{+3.53}
\expandafter\def\csname n@PixelCompositeRepVsNativeAP_large\endcsname{\nm 0.07}
\expandafter\def\csname n@PixelCompositeRepVsKAP\endcsname{+1.30}
\expandafter\def\csname n@PixelCompositeRepVsKAP50\endcsname{+1.24}
\expandafter\def\csname n@PixelCompositeRepVsKAP75\endcsname{+1.57}
\expandafter\def\csname n@PixelCompositeRepVsKAP_small\endcsname{+1.56}
\expandafter\def\csname n@PixelCompositeRepVsKAP_medium\endcsname{+1.86}
\expandafter\def\csname n@PixelCompositeRepVsKAP_large\endcsname{+0.48}
\expandafter\def\csname n@PixelCompositeRepVsSharedAP\endcsname{+0.25}
\expandafter\def\csname n@PixelCompositeRepVsSharedAP50\endcsname{+0.07}
\expandafter\def\csname n@PixelCompositeRepVsSharedAP75\endcsname{+0.32}
\expandafter\def\csname n@PixelCompositeRepVsSharedAP_small\endcsname{+0.41}
\expandafter\def\csname n@PixelCompositeRepVsSharedAP_medium\endcsname{+0.28}
\expandafter\def\csname n@PixelCompositeRepVsSharedAP_large\endcsname{\nm 0.12}
\expandafter\def\csname n@PixelCompositeRepVsPixelCompositeAP\endcsname{+0.05}
\expandafter\def\csname n@PixelCompositeRepVsPixelCompositeAP50\endcsname{+0.05}
\expandafter\def\csname n@PixelCompositeRepVsPixelCompositeAP75\endcsname{+0.09}
\expandafter\def\csname n@PixelCompositeRepVsPixelCompositeAP_small\endcsname{+0.04}
\expandafter\def\csname n@PixelCompositeRepVsPixelCompositeAP_medium\endcsname{+0.08}
\expandafter\def\csname n@PixelCompositeRepVsPixelCompositeAP_large\endcsname{\nm 0.20}
\expandafter\def\csname n@PixelCompositeRepVsPixelTilesAP\endcsname{+0.44}
\expandafter\def\csname n@PixelCompositeRepVsPixelTilesAP50\endcsname{+0.39}
\expandafter\def\csname n@PixelCompositeRepVsPixelTilesAP75\endcsname{+0.58}
\expandafter\def\csname n@PixelCompositeRepVsPixelTilesAP_small\endcsname{+0.78}
\expandafter\def\csname n@PixelCompositeRepVsPixelTilesAP_medium\endcsname{+0.81}
\expandafter\def\csname n@PixelCompositeRepVsPixelTilesAP_large\endcsname{\nm 0.24}
\expandafter\def\csname n@Params\endcsname{1\,025\,852}
\expandafter\def\csname n@ParamsM\endcsname{1.03M}
\expandafter\def\csname n@AddedParams\endcsname{41\,907}
\expandafter\def\csname n@NativeParams\endcsname{983\,945}
\expandafter\def\csname n@NativeParamsM\endcsname{0.98M}
\expandafter\def\csname n@TrainableParams\endcsname{439\,666}
\expandafter\def\csname n@NativeSize\endcsname{416}
\expandafter\def\csname n@Scale\endcsname{2}
\expandafter\def\csname n@Queries\endcsname{150}
\expandafter\def\csname n@TopDetections\endcsname{300}
\expandafter\def\csname n@ValImages\endcsname{5\,000}
\expandafter\def\csname n@Batch\endcsname{64}
\expandafter\def\csname n@Steps\endcsname{12k}
\expandafter\def\csname n@Warmup\endcsname{500}
\expandafter\def\csname n@LR\endcsname{2.5\!\times\!10^{-5}}
\expandafter\def\csname n@LRMult\endcsname{100}
\expandafter\def\csname n@EMA\endcsname{0.999}
\expandafter\def\csname n@Clip\endcsname{1}
\expandafter\def\csname n@TrainSeedA\endcsname{20261008}
\expandafter\def\csname n@Hypotheses\endcsname{8}
\expandafter\def\csname n@DecoderPasses\endcsname{3}
\expandafter\def\csname n@EncoderPasses\endcsname{2}
\expandafter\def\csname n@AreaEquivalents\endcsname{5}
\expandafter\def\csname n@HiresSize\endcsname{832}
\expandafter\def\csname n@SelfThreshold\endcsname{0.05}
\expandafter\def\csname n@SelfNMS\endcsname{0.6}
\expandafter\def\csname n@TriggerLow\endcsname{0.1}
\expandafter\def\csname n@TriggerHigh\endcsname{0.3}
\expandafter\def\csname n@KTrainSteps\endcsname{6k}
\expandafter\def\csname n@KTrainBatch\endcsname{32}
\expandafter\def\csname n@PixelTilesTrainSteps\endcsname{6k}
\expandafter\def\csname n@PixelTilesTrainBatch\endcsname{32}
\expandafter\def\csname n@PixelCompositeTrainSteps\endcsname{12k}
\expandafter\def\csname n@PixelCompositeTrainBatch\endcsname{32}
\expandafter\def\csname n@PixelCompositeRepTrainSteps\endcsname{12k}
\expandafter\def\csname n@PixelCompositeRepTrainBatch\endcsname{32}
\expandafter\def\csname n@SelfTimedTrainSteps\endcsname{12k}
\expandafter\def\csname n@SelfTimedTrainBatch\endcsname{32}
\expandafter\def\csname n@SelfTrainSteps\endcsname{12k}
\expandafter\def\csname n@SelfTrainBatch\endcsname{64}
\expandafter\def\csname n@SharedTrainSteps\endcsname{12k}
\expandafter\def\csname n@SharedTrainBatch\endcsname{64}
\expandafter\def\csname n@StrideA\endcsname{16}
\expandafter\def\csname n@StrideB\endcsname{32}
\expandafter\def\csname n@HiddenDim\endcsname{96}
\expandafter\def\csname n@DecoderLayers\endcsname{3}
\expandafter\def\csname n@PointsA\endcsname{4}
\expandafter\def\csname n@PointsB\endcsname{2}
\expandafter\def\csname n@FFNDim\endcsname{256}
\expandafter\def\csname n@RegMax\endcsname{32}
\expandafter\def\csname n@DenoisingQueries\endcsname{100}
\expandafter\def\csname n@NumClasses\endcsname{80}
\expandafter\def\csname n@BackboneOutChannels\endcsname{512}
\expandafter\def\csname n@BackboneParams\endcsname{389\,832}
\expandafter\def\csname n@EncoderParams\endcsname{196\,352}
\expandafter\def\csname n@DecoderParams\endcsname{439\,668}
\expandafter\def\csname n@Heads\endcsname{8}
\expandafter\def\csname n@CoordsPerPoint\endcsname{2}
\expandafter\def\csname n@NativeLevelA\endcsname{26}
\expandafter\def\csname n@NativeLevelB\endcsname{13}
\expandafter\def\csname n@HiresLevelA\endcsname{52}
\expandafter\def\csname n@HiresLevelB\endcsname{26}
\expandafter\def\csname n@PointsPerHead\endcsname{6}
\expandafter\def\csname n@FovealLogitOut\endcsname{48}
\expandafter\def\csname n@FovealOffsetOut\endcsname{96}
\expandafter\def\csname n@AddedParamsPerLayer\endcsname{13\,969}
\expandafter\def\csname n@SecondDecoderMs\endcsname{18.7}
\expandafter\def\csname n@SelfSelectionMs\endcsname{0.97}
\expandafter\def\csname n@SelfTransportMs\endcsname{3.47}
\expandafter\def\csname n@SelectionPlusTransportMs\endcsname{4.4}
\expandafter\def\csname n@SizeFloor\endcsname{0.5}
\expandafter\def\csname n@SizeDropFloor\endcsname{0.3}
\expandafter\def\csname n@KTrainCrops\endcsname{4}
\expandafter\def\csname n@TimingImages\endcsname{500}
\expandafter\def\csname n@TimingWarmup\endcsname{5}
\expandafter\def\csname n@TimingRepeats\endcsname{1}
\expandafter\def\csname n@TimingThreads\endcsname{4}
\expandafter\def\csname n@BootstrapReplicates\endcsname{200}
\expandafter\def\csname n@BootstrapSeedA\endcsname{20261009}
\expandafter\def\csname n@BootstrapSeedB\endcsname{20261010}
\expandafter\def\csname n@Confidence\endcsname{95}
\expandafter\def\csname n@Attoparameters\endcsname{508\,985}
\expandafter\def\csname n@Attobatch1_ms_per_image\endcsname{26.1}
\expandafter\def\csname n@Attobatch32_ms_per_image\endcsname{10.8}
\expandafter\def\csname n@Attobatch1_partial_GFLOPs\endcsname{0.76}
\expandafter\def\csname n@Attobatch32_partial_GFLOPs\endcsname{0.76}
\expandafter\def\csname n@AttoAP\endcsname{23.78}
\expandafter\def\csname n@AttoParamsM\endcsname{0.51M}
\expandafter\def\csname n@Femtoparameters\endcsname{983\,945}
\expandafter\def\csname n@Femtobatch1_ms_per_image\endcsname{26.1}
\expandafter\def\csname n@Femtobatch32_ms_per_image\endcsname{12.3}
\expandafter\def\csname n@Femtobatch1_partial_GFLOPs\endcsname{1.68}
\expandafter\def\csname n@Femtobatch32_partial_GFLOPs\endcsname{1.68}
\expandafter\def\csname n@FemtoAP\endcsname{30.99}
\expandafter\def\csname n@FemtoParamsM\endcsname{0.98M}
\expandafter\def\csname n@Picoparameters\endcsname{1\,539\,539}
\expandafter\def\csname n@Picobatch1_ms_per_image\endcsname{36.5}
\expandafter\def\csname n@Picobatch32_ms_per_image\endcsname{15.0}
\expandafter\def\csname n@Picobatch1_partial_GFLOPs\endcsname{5.16}
\expandafter\def\csname n@Picobatch32_partial_GFLOPs\endcsname{5.16}
\expandafter\def\csname n@PicoAP\endcsname{38.45}
\expandafter\def\csname n@PicoParamsM\endcsname{1.54M}
\expandafter\def\csname n@Largeparameters\endcsname{9\,779\,838}
\expandafter\def\csname n@Largebatch1_ms_per_image\endcsname{48.1}
\expandafter\def\csname n@Largebatch32_ms_per_image\endcsname{17.4}
\expandafter\def\csname n@Largebatch1_partial_GFLOPs\endcsname{49.66}
\expandafter\def\csname n@Largebatch32_partial_GFLOPs\endcsname{49.66}
\expandafter\def\csname n@LargeAP\endcsname{50.86}
\expandafter\def\csname n@LargeParamsM\endcsname{9.78M}
\expandafter\def\csname n@KCostparameters\endcsname{1\,025\,852}
\expandafter\def\csname n@KCostbatch1_ms_per_image\endcsname{72.4}
\expandafter\def\csname n@KCostbatch32_ms_per_image\endcsname{37.3}
\expandafter\def\csname n@KCostbatch1_partial_GFLOPs\endcsname{12.69}
\expandafter\def\csname n@KCostbatch32_partial_GFLOPs\endcsname{12.70}
\expandafter\def\csname n@KCostAP\endcsname{32.84}
\expandafter\def\csname n@KCostParamsM\endcsname{1.03M}
\expandafter\def\csname n@SharedCostparameters\endcsname{1\,025\,852}
\expandafter\def\csname n@SharedCostbatch1_ms_per_image\endcsname{82.0}
\expandafter\def\csname n@SharedCostbatch32_ms_per_image\endcsname{30.6}
\expandafter\def\csname n@SharedCostbatch1_partial_GFLOPs\endcsname{7.95}
\expandafter\def\csname n@SharedCostbatch32_partial_GFLOPs\endcsname{7.95}
\expandafter\def\csname n@SharedCostAP\endcsname{33.89}
\expandafter\def\csname n@SharedCostParamsM\endcsname{1.03M}
\expandafter\def\csname n@SelfCostparameters\endcsname{1\,025\,852}
\expandafter\def\csname n@SelfCostbatch1_ms_per_image\endcsname{106.2}
\expandafter\def\csname n@SelfCostbatch32_ms_per_image\endcsname{36.4}
\expandafter\def\csname n@SelfCostbatch1_partial_GFLOPs\endcsname{8.17}
\expandafter\def\csname n@SelfCostbatch32_partial_GFLOPs\endcsname{8.17}
\expandafter\def\csname n@SelfCostAP\endcsname{34.06}
\expandafter\def\csname n@SelfCostParamsM\endcsname{1.03M}
\expandafter\def\csname n@ParameterIncrease\endcsname{4}
\expandafter\def\csname n@SmallRelativeGain\endcsname{43}
\expandafter\def\csname n@SharedSmallRelativeGain\endcsname{44}
\expandafter\def\csname n@MemorySavedFLOPs\endcsname{4.75}
\expandafter\def\csname n@MemoryComputeReduction\endcsname{37}
\expandafter\def\csname n@MemoryLatencyRatio\endcsname{3.1}
\expandafter\def\csname n@MemoryFLOPsRatio\endcsname{4.7}
\expandafter\def\csname n@ReplaySavedFLOPs\endcsname{4.52}
\expandafter\def\csname n@ReplayComputeReduction\endcsname{36}
\expandafter\def\csname n@ReplayLatencyRatio\endcsname{4.1}
\expandafter\def\csname n@ReplayFLOPsRatio\endcsname{4.9}
\expandafter\def\csname n@SecondLookLatencyMs\endcsname{24.2}
\expandafter\def\csname n@SecondLookGFLOPs\endcsname{0.22}
\expandafter\def\csname n@SecondLookLatencyPct\endcsname{30}
\expandafter\def\csname n@SecondLookGFLOPsPct\endcsname{3}
\expandafter\def\csname n@PicoFLOPsRatio\endcsname{3.1}
\expandafter\def\csname n@LargeFLOPsRatio\endcsname{29.6}
\expandafter\def\csname n@LargeParamsRatio\endcsname{9.9}
\expandafter\def\csname n@PlainOwnHeadAP\endcsname{34.22}
\expandafter\def\csname n@PlainOwnHeadAP50\endcsname{49.32}
\expandafter\def\csname n@PlainOwnHeadAP75\endcsname{36.90}
\expandafter\def\csname n@PlainOwnHeadAP_small\endcsname{18.83}
\expandafter\def\csname n@PlainOwnHeadAP_medium\endcsname{37.62}
\expandafter\def\csname n@PlainOwnHeadAP_large\endcsname{48.87}
\expandafter\def\csname n@PlainOwnHeadVsNativeAP\endcsname{+3.23}
\expandafter\def\csname n@PlainOwnHeadSteps\endcsname{12k}
\expandafter\def\csname n@PlainOwnHeadBatch\endcsname{64}
\expandafter\def\csname n@PlainOwnHeadParamsM\endcsname{1.03M}
\expandafter\def\csname n@PlainOwnHeadParams\endcsname{1\,025\,852}
\expandafter\def\csname n@PlainOwnHeadBAP\endcsname{34.23}
\expandafter\def\csname n@PlainOwnHeadBAP50\endcsname{49.32}
\expandafter\def\csname n@PlainOwnHeadBAP75\endcsname{37.00}
\expandafter\def\csname n@PlainOwnHeadBAP_small\endcsname{18.77}
\expandafter\def\csname n@PlainOwnHeadBAP_medium\endcsname{37.56}
\expandafter\def\csname n@PlainOwnHeadBAP_large\endcsname{48.93}
\expandafter\def\csname n@PlainOwnHeadBVsNativeAP\endcsname{+3.24}
\expandafter\def\csname n@PlainOwnHeadCAP\endcsname{34.23}
\expandafter\def\csname n@PlainOwnHeadCAP50\endcsname{49.35}
\expandafter\def\csname n@PlainOwnHeadCAP75\endcsname{36.98}
\expandafter\def\csname n@PlainOwnHeadCAP_small\endcsname{18.79}
\expandafter\def\csname n@PlainOwnHeadCAP_medium\endcsname{37.65}
\expandafter\def\csname n@PlainOwnHeadCAP_large\endcsname{48.80}
\expandafter\def\csname n@PlainOwnHeadCVsNativeAP\endcsname{+3.24}
\expandafter\def\csname n@PlainOwnHeadDAP\endcsname{34.25}
\expandafter\def\csname n@SharedSeedDAP\endcsname{33.85}
\expandafter\def\csname n@PlainOwnHeadDAP50\endcsname{49.31}
\expandafter\def\csname n@SharedSeedDAP50\endcsname{48.90}
\expandafter\def\csname n@PlainOwnHeadDAP75\endcsname{36.97}
\expandafter\def\csname n@SharedSeedDAP75\endcsname{36.63}
\expandafter\def\csname n@PlainOwnHeadDAP_small\endcsname{18.65}
\expandafter\def\csname n@SharedSeedDAP_small\endcsname{18.27}
\expandafter\def\csname n@PlainOwnHeadDAP_medium\endcsname{37.56}
\expandafter\def\csname n@SharedSeedDAP_medium\endcsname{37.07}
\expandafter\def\csname n@PlainOwnHeadDAP_large\endcsname{49.20}
\expandafter\def\csname n@SharedSeedDAP_large\endcsname{48.65}
\expandafter\def\csname n@PlainOwnHeadDVsNativeAP\endcsname{+3.26}
\expandafter\def\csname n@SharedSeedDVsNativeAP\endcsname{+2.86}
\expandafter\def\csname n@HeadlineSeedCount\endcsname{4}
\expandafter\def\csname n@PlainOwnHeadSumAP\endcsname{136.92}
\expandafter\def\csname n@PlainOwnHeadMeanAP\endcsname{34.23}
\expandafter\def\csname n@PlainOwnHeadSumAP50\endcsname{197.30}
\expandafter\def\csname n@PlainOwnHeadMeanAP50\endcsname{49.32}
\expandafter\def\csname n@PlainOwnHeadSumAP75\endcsname{147.85}
\expandafter\def\csname n@PlainOwnHeadMeanAP75\endcsname{36.96}
\expandafter\def\csname n@PlainOwnHeadSumAP_small\endcsname{75.05}
\expandafter\def\csname n@PlainOwnHeadMeanAP_small\endcsname{18.76}
\expandafter\def\csname n@PlainOwnHeadSumAP_medium\endcsname{150.39}
\expandafter\def\csname n@PlainOwnHeadMeanAP_medium\endcsname{37.60}
\expandafter\def\csname n@PlainOwnHeadSumAP_large\endcsname{195.80}
\expandafter\def\csname n@PlainOwnHeadMeanAP_large\endcsname{48.95}
\expandafter\def\csname n@PlainOwnHeadMeanVsNativeAP\endcsname{+3.24}
\expandafter\def\csname n@PlainOwnHeadSpread\endcsname{0.02}
\expandafter\def\csname n@PlainSmallRelativeGain\endcsname{44}
\expandafter\def\csname n@PlainPassGainS\endcsname{+0.02}
\expandafter\def\csname n@PlainPassGainM\endcsname{+0.49}
\expandafter\def\csname n@PlainPassGainL\endcsname{+0.21}
\expandafter\def\csname n@PixelHeadAP\endcsname{33.12}
\expandafter\def\csname n@PixelHeadAP50\endcsname{48.02}
\expandafter\def\csname n@PixelHeadAP75\endcsname{35.99}
\expandafter\def\csname n@PixelHeadAP_small\endcsname{18.23}
\expandafter\def\csname n@PixelHeadAP_medium\endcsname{35.93}
\expandafter\def\csname n@PixelHeadAP_large\endcsname{48.26}
\expandafter\def\csname n@PixelHeadVsNativeAP\endcsname{+2.13}
\expandafter\def\csname n@PixelHeadSteps\endcsname{12k}
\expandafter\def\csname n@PixelHeadBatch\endcsname{64}
\expandafter\def\csname n@HpTimingImages\endcsname{500}
\expandafter\def\csname n@HpTimingWarmup\endcsname{5}
\expandafter\def\csname n@HpTimingRepeats\endcsname{1}
\expandafter\def\csname n@HpTimingThreads\endcsname{4}
\expandafter\def\csname n@Cost0Params\endcsname{508\,985}
\expandafter\def\csname n@Cost0AP\endcsname{23.78}
\expandafter\def\csname n@HpAttob1ms\endcsname{17.2}
\expandafter\def\csname n@HpAttob32ms\endcsname{9.4}
\expandafter\def\csname n@HpAttoGFLOPs\endcsname{0.76}
\expandafter\def\csname n@HpAttoPasses\endcsname{1}
\expandafter\def\csname n@Cost1Params\endcsname{983\,945}
\expandafter\def\csname n@Cost1AP\endcsname{30.99}
\expandafter\def\csname n@HpFemtob1ms\endcsname{17.8}
\expandafter\def\csname n@HpFemtob32ms\endcsname{10.7}
\expandafter\def\csname n@HpFemtoGFLOPs\endcsname{1.68}
\expandafter\def\csname n@HpFemtoPasses\endcsname{1}
\expandafter\def\csname n@Cost2Params\endcsname{1\,539\,539}
\expandafter\def\csname n@Cost2AP\endcsname{38.45}
\expandafter\def\csname n@HpPicob1ms\endcsname{17.1}
\expandafter\def\csname n@HpPicob32ms\endcsname{13.7}
\expandafter\def\csname n@HpPicoGFLOPs\endcsname{5.16}
\expandafter\def\csname n@HpPicoPasses\endcsname{1}
\expandafter\def\csname n@Cost3Params\endcsname{9\,779\,838}
\expandafter\def\csname n@Cost3AP\endcsname{50.86}
\expandafter\def\csname n@HpLargeb1ms\endcsname{25.5}
\expandafter\def\csname n@HpLargeb32ms\endcsname{12.6}
\expandafter\def\csname n@HpLargeGFLOPs\endcsname{49.66}
\expandafter\def\csname n@HpLargePasses\endcsname{1}
\expandafter\def\csname n@Cost4Params\endcsname{1\,025\,852}
\expandafter\def\csname n@Cost4AP\endcsname{32.84}
\expandafter\def\csname n@HpKb1ms\endcsname{49.4}
\expandafter\def\csname n@HpKb32ms\endcsname{28.7}
\expandafter\def\csname n@HpKGFLOPs\endcsname{12.69}
\expandafter\def\csname n@HpKPasses\endcsname{2}
\expandafter\def\csname n@Cost5Params\endcsname{1\,025\,852}
\expandafter\def\csname n@Cost5AP\endcsname{33.89}
\expandafter\def\csname n@HpSharedb1ms\endcsname{43.2}
\expandafter\def\csname n@HpSharedb32ms\endcsname{25.3}
\expandafter\def\csname n@HpSharedGFLOPs\endcsname{7.95}
\expandafter\def\csname n@HpSharedPasses\endcsname{2}
\expandafter\def\csname n@Cost6Params\endcsname{1\,025\,852}
\expandafter\def\csname n@Cost6AP\endcsname{34.06}
\expandafter\def\csname n@HpSelfTimedb1ms\endcsname{56.5}
\expandafter\def\csname n@HpSelfTimedb32ms\endcsname{26.2}
\expandafter\def\csname n@HpSelfTimedGFLOPs\endcsname{8.17}
\expandafter\def\csname n@HpSelfTimedPasses\endcsname{3}
\expandafter\def\csname n@Cost7Params\endcsname{1\,025\,852}
\expandafter\def\csname n@Cost7AP\endcsname{34.13}
\expandafter\def\csname n@HpSelfb1ms\endcsname{56.5}
\expandafter\def\csname n@HpSelfb32ms\endcsname{27.2}
\expandafter\def\csname n@HpSelfGFLOPs\endcsname{8.17}
\expandafter\def\csname n@HpSelfPasses\endcsname{3}
\expandafter\def\csname n@HpAttoLatencyRatio\endcsname{1.0}
\expandafter\def\csname n@HpAttoBatchedRatio\endcsname{0.9}
\expandafter\def\csname n@HpFemtoLatencyRatio\endcsname{1.0}
\expandafter\def\csname n@HpFemtoBatchedRatio\endcsname{1.0}
\expandafter\def\csname n@HpPicoLatencyRatio\endcsname{1.0}
\expandafter\def\csname n@HpPicoBatchedRatio\endcsname{1.3}
\expandafter\def\csname n@HpLargeLatencyRatio\endcsname{1.4}
\expandafter\def\csname n@HpLargeBatchedRatio\endcsname{1.2}
\expandafter\def\csname n@HpKLatencyRatio\endcsname{2.8}
\expandafter\def\csname n@HpKBatchedRatio\endcsname{2.7}
\expandafter\def\csname n@HpSharedLatencyRatio\endcsname{2.4}
\expandafter\def\csname n@HpSharedBatchedRatio\endcsname{2.4}
\expandafter\def\csname n@HpSelfTimedLatencyRatio\endcsname{3.2}
\expandafter\def\csname n@HpSelfTimedBatchedRatio\endcsname{2.5}
\expandafter\def\csname n@HpSelfLatencyRatio\endcsname{3.2}
\expandafter\def\csname n@HpSelfBatchedRatio\endcsname{2.6}
\expandafter\def\csname n@HpSecondLookB1Ms\endcsname{13.3}
\expandafter\def\csname n@HpSecondLookB32Ms\endcsname{1.9}
\expandafter\def\csname n@HpSelfSavedGFLOPs\endcsname{4.52}
\expandafter\def\csname n@HpSelfComputeReduction\endcsname{36}
\expandafter\def\csname n@HpSelfMinusKB1Ms\endcsname{7.1}
\expandafter\def\csname n@HpKMinusSelfB32Ms\endcsname{1.5}
\expandafter\def\csname n@Cost0batch1_ms_per_image\endcsname{26.1}
\expandafter\def\csname n@Cost0batch32_ms_per_image\endcsname{10.8}
\expandafter\def\csname n@Cost0batch1_partial_GFLOPs\endcsname{0.76}
\expandafter\def\csname n@Cost1batch1_ms_per_image\endcsname{26.1}
\expandafter\def\csname n@Cost1batch32_ms_per_image\endcsname{12.3}
\expandafter\def\csname n@Cost1batch1_partial_GFLOPs\endcsname{1.68}
\expandafter\def\csname n@Cost2batch1_ms_per_image\endcsname{36.5}
\expandafter\def\csname n@Cost2batch32_ms_per_image\endcsname{15.0}
\expandafter\def\csname n@Cost2batch1_partial_GFLOPs\endcsname{5.16}
\expandafter\def\csname n@Cost3batch1_ms_per_image\endcsname{48.1}
\expandafter\def\csname n@Cost3batch32_ms_per_image\endcsname{17.4}
\expandafter\def\csname n@Cost3batch1_partial_GFLOPs\endcsname{49.66}
\expandafter\def\csname n@Cost4batch1_ms_per_image\endcsname{72.4}
\expandafter\def\csname n@Cost4batch32_ms_per_image\endcsname{37.3}
\expandafter\def\csname n@Cost4batch1_partial_GFLOPs\endcsname{12.69}
\expandafter\def\csname n@Cost5batch1_ms_per_image\endcsname{82.0}
\expandafter\def\csname n@Cost5batch32_ms_per_image\endcsname{30.6}
\expandafter\def\csname n@Cost5batch1_partial_GFLOPs\endcsname{7.95}
\expandafter\def\csname n@Cost6batch1_ms_per_image\endcsname{106.2}
\expandafter\def\csname n@Cost6batch32_ms_per_image\endcsname{36.4}
\expandafter\def\csname n@Cost6batch1_partial_GFLOPs\endcsname{8.17}
\expandafter\def\csname n@TimingBatch\endcsname{32}
\expandafter\def\csname n@TimingSessionImages\endcsname{500}
\expandafter\def\csname n@TimingSessionWarmup\endcsname{5}
\expandafter\def\csname n@TimingSessionRepeats\endcsname{1}
\expandafter\def\csname n@TimingSessionThreads\endcsname{4}
\expandafter\def\csname n@LatAttoB1\endcsname{15.9}
\expandafter\def\csname n@LatAttoB32\endcsname{9.6}
\expandafter\def\csname n@GflAtto\endcsname{0.76}
\expandafter\def\csname n@BbAtto\endcsname{1.0}
\expandafter\def\csname n@DecAtto\endcsname{1}
\expandafter\def\csname n@LatFemtoB1\endcsname{17.7}
\expandafter\def\csname n@LatFemtoB32\endcsname{10.8}
\expandafter\def\csname n@GflFemto\endcsname{1.68}
\expandafter\def\csname n@BbFemto\endcsname{1.0}
\expandafter\def\csname n@DecFemto\endcsname{1}
\expandafter\def\csname n@LatPicoB1\endcsname{23.8}
\expandafter\def\csname n@LatPicoB32\endcsname{11.8}
\expandafter\def\csname n@GflPico\endcsname{5.16}
\expandafter\def\csname n@BbPico\endcsname{1.0}
\expandafter\def\csname n@DecPico\endcsname{1}
\expandafter\def\csname n@LatLargeB1\endcsname{29.6}
\expandafter\def\csname n@LatLargeB32\endcsname{15.0}
\expandafter\def\csname n@GflLarge\endcsname{49.66}
\expandafter\def\csname n@BbLarge\endcsname{1.0}
\expandafter\def\csname n@DecLarge\endcsname{1}
\expandafter\def\csname n@LatCropsB1\endcsname{50.0}
\expandafter\def\csname n@LatCropsB32\endcsname{28.0}
\expandafter\def\csname n@GflCrops\endcsname{12.76}
\expandafter\def\csname n@BbCrops\endcsname{8.2}
\expandafter\def\csname n@DecCrops\endcsname{2}
\expandafter\def\csname n@LatMemoryB1\endcsname{48.3}
\expandafter\def\csname n@LatMemoryB32\endcsname{21.8}
\expandafter\def\csname n@GflMemory\endcsname{7.95}
\expandafter\def\csname n@BbMemory\endcsname{2.0}
\expandafter\def\csname n@DecMemory\endcsname{2}
\expandafter\def\csname n@LatSelectedB1\endcsname{62.7}
\expandafter\def\csname n@LatSelectedB32\endcsname{26.6}
\expandafter\def\csname n@GflSelected\endcsname{8.17}
\expandafter\def\csname n@BbSelected\endcsname{2.0}
\expandafter\def\csname n@DecSelected\endcsname{3}
\expandafter\def\csname n@LatPlainB1\endcsname{59.2}
\expandafter\def\csname n@LatPlainB32\endcsname{22.1}
\expandafter\def\csname n@GflPlain\endcsname{8.17}
\expandafter\def\csname n@BbPlain\endcsname{2.0}
\expandafter\def\csname n@DecPlain\endcsname{3}
\expandafter\def\csname n@LatPlainKzeroB1\endcsname{52.9}
\expandafter\def\csname n@LatPlainKzeroB32\endcsname{24.9}
\expandafter\def\csname n@GflPlainKzero\endcsname{8.13}
\expandafter\def\csname n@BbPlainKzero\endcsname{2.0}
\expandafter\def\csname n@DecPlainKzero\endcsname{3}
\expandafter\def\csname n@LatPlainKfourB1\endcsname{57.1}
\expandafter\def\csname n@LatPlainKfourB32\endcsname{25.4}
\expandafter\def\csname n@GflPlainKfour\endcsname{8.15}
\expandafter\def\csname n@BbPlainKfour\endcsname{2.0}
\expandafter\def\csname n@DecPlainKfour\endcsname{3}
\expandafter\def\csname n@LatLazyTwoB1\endcsname{43.6}
\expandafter\def\csname n@LatLazyTwoB32\endcsname{19.3}
\expandafter\def\csname n@GflLazyTwo\endcsname{3.02}
\expandafter\def\csname n@BbLazyTwo\endcsname{3.0}
\expandafter\def\csname n@DecLazyTwo\endcsname{2}
\expandafter\def\csname n@LatLazyFourB1\endcsname{45.1}
\expandafter\def\csname n@LatLazyFourB32\endcsname{20.5}
\expandafter\def\csname n@GflLazyFour\endcsname{4.17}
\expandafter\def\csname n@BbLazyFour\endcsname{5.0}
\expandafter\def\csname n@DecLazyFour\endcsname{2}
\expandafter\def\csname n@LatLazyEightB1\endcsname{40.5}
\expandafter\def\csname n@LatLazyEightB32\endcsname{20.4}
\expandafter\def\csname n@GflLazyEight\endcsname{4.74}
\expandafter\def\csname n@BbLazyEight\endcsname{6.0}
\expandafter\def\csname n@DecLazyEight\endcsname{2}
\expandafter\def\csname n@VdNativeATest\endcsname{2.79}
\expandafter\def\csname n@VdNativeAVal\endcsname{3.71}
\expandafter\def\csname n@VdMemoryATest\endcsname{5.28}
\expandafter\def\csname n@VdMemoryAVal\endcsname{6.39}
\expandafter\def\csname n@VdMemoryAVsNative\endcsname{+2.49}
\expandafter\def\csname n@VdMemoryAVsNativeALow\endcsname{+2.37}
\expandafter\def\csname n@VdMemoryAVsNativeAHigh\endcsname{+2.63}
\expandafter\def\csname n@VdMemoryAVsNativeBLow\endcsname{+2.37}
\expandafter\def\csname n@VdMemoryAVsNativeBHigh\endcsname{+2.63}
\expandafter\def\csname n@VdPlainATest\endcsname{5.91}
\expandafter\def\csname n@VdPlainAVal\endcsname{7.17}
\expandafter\def\csname n@VdPlainAVsNative\endcsname{+3.12}
\expandafter\def\csname n@VdPlainAVsNativeALow\endcsname{+2.99}
\expandafter\def\csname n@VdPlainAVsNativeAHigh\endcsname{+3.29}
\expandafter\def\csname n@VdPlainAVsNativeBLow\endcsname{+2.99}
\expandafter\def\csname n@VdPlainAVsNativeBHigh\endcsname{+3.30}
\expandafter\def\csname n@VdPlainAVsMemoryA\endcsname{+0.64}
\expandafter\def\csname n@VdPlainAVsMemoryAAbs\endcsname{0.64}
\expandafter\def\csname n@VdPlainAVsMemoryAALow\endcsname{+0.58}
\expandafter\def\csname n@VdPlainAVsMemoryAAHigh\endcsname{+0.70}
\expandafter\def\csname n@VdPlainAVsMemoryAValALow\endcsname{+0.68}
\expandafter\def\csname n@VdPlainAVsMemoryAValAHigh\endcsname{+0.86}
\expandafter\def\csname n@VdPlainAVsMemoryABLow\endcsname{+0.57}
\expandafter\def\csname n@VdPlainAVsMemoryABHigh\endcsname{+0.70}
\expandafter\def\csname n@VdPlainAVsMemoryAValBLow\endcsname{+0.69}
\expandafter\def\csname n@VdPlainAVsMemoryAValBHigh\endcsname{+0.87}
\expandafter\def\csname n@VdNativeBTest\endcsname{2.77}
\expandafter\def\csname n@VdNativeBVal\endcsname{3.74}
\expandafter\def\csname n@VdMemoryBTest\endcsname{4.65}
\expandafter\def\csname n@VdMemoryBVal\endcsname{5.73}
\expandafter\def\csname n@VdMemoryBVsNative\endcsname{+1.88}
\expandafter\def\csname n@VdMemoryBVsNativeALow\endcsname{+1.80}
\expandafter\def\csname n@VdMemoryBVsNativeAHigh\endcsname{+1.97}
\expandafter\def\csname n@VdMemoryBVsNativeBLow\endcsname{+1.79}
\expandafter\def\csname n@VdMemoryBVsNativeBHigh\endcsname{+1.98}
\expandafter\def\csname n@VdPlainBTest\endcsname{3.23}
\expandafter\def\csname n@VdPlainBVal\endcsname{4.25}
\expandafter\def\csname n@VdPlainBVsNative\endcsname{+0.45}
\expandafter\def\csname n@VdPlainBVsNativeALow\endcsname{+0.40}
\expandafter\def\csname n@VdPlainBVsNativeAHigh\endcsname{+0.50}
\expandafter\def\csname n@VdPlainBVsNativeBLow\endcsname{+0.41}
\expandafter\def\csname n@VdPlainBVsNativeBHigh\endcsname{+0.50}
\expandafter\def\csname n@VdPlainBVsMemoryB\endcsname{\nm 1.42}
\expandafter\def\csname n@VdPlainBVsMemoryBAbs\endcsname{1.42}
\expandafter\def\csname n@VdPlainBVsMemoryBALow\endcsname{\nm 1.51}
\expandafter\def\csname n@VdPlainBVsMemoryBAHigh\endcsname{\nm 1.35}
\expandafter\def\csname n@VdPlainBVsMemoryBValALow\endcsname{\nm 1.61}
\expandafter\def\csname n@VdPlainBVsMemoryBValAHigh\endcsname{\nm 1.39}
\expandafter\def\csname n@VdPlainBVsMemoryBBLow\endcsname{\nm 1.51}
\expandafter\def\csname n@VdPlainBVsMemoryBBHigh\endcsname{\nm 1.34}
\expandafter\def\csname n@VdPlainBVsMemoryBValBLow\endcsname{\nm 1.59}
\expandafter\def\csname n@VdPlainBVsMemoryBValBHigh\endcsname{\nm 1.39}
\expandafter\def\csname n@VdTestImages\endcsname{1\,610}
\expandafter\def\csname n@VdValImages\endcsname{548}
\expandafter\def\csname n@RfDatasets\endcsname{11}
\expandafter\def\csname n@RfPreregistered\endcsname{20}
\expandafter\def\csname n@RfRemaining\endcsname{9}
\expandafter\def\csname n@RfMinTestImages\endcsname{34}
\expandafter\def\csname n@RfMaxTestImages\endcsname{146}
\expandafter\def\csname n@RfAerialAirportTestImages\endcsname{34}
\expandafter\def\csname n@RfAerialAirportTestNative\endcsname{7.08}
\expandafter\def\csname n@RfAerialAirportTestMemory\endcsname{14.13}
\expandafter\def\csname n@RfAerialAirportTestPlain\endcsname{14.68}
\expandafter\def\csname n@RfAerialAirportMemoryVsNative\endcsname{+7.06}
\expandafter\def\csname n@RfAerialAirportMemoryVsNativeLow\endcsname{+5.01}
\expandafter\def\csname n@RfAerialAirportMemoryVsNativeHigh\endcsname{+9.56}
\expandafter\def\csname n@RfAerialAirportPlainVsMemory\endcsname{+0.54}
\expandafter\def\csname n@RfAerialAirportPlainVsMemoryLow\endcsname{\nm 0.06}
\expandafter\def\csname n@RfAerialAirportPlainVsMemoryHigh\endcsname{+1.32}
\expandafter\def\csname n@RfAerialAirportValNative\endcsname{3.87}
\expandafter\def\csname n@RfAerialAirportValMemory\endcsname{7.49}
\expandafter\def\csname n@RfAerialAirportValPlain\endcsname{8.01}
\expandafter\def\csname n@RfAllElementsTestImages\endcsname{70}
\expandafter\def\csname n@RfAllElementsTestNative\endcsname{14.45}
\expandafter\def\csname n@RfAllElementsTestMemory\endcsname{17.17}
\expandafter\def\csname n@RfAllElementsTestPlain\endcsname{19.08}
\expandafter\def\csname n@RfAllElementsMemoryVsNative\endcsname{+2.72}
\expandafter\def\csname n@RfAllElementsMemoryVsNativeLow\endcsname{+0.85}
\expandafter\def\csname n@RfAllElementsMemoryVsNativeHigh\endcsname{+4.68}
\expandafter\def\csname n@RfAllElementsPlainVsMemory\endcsname{+1.91}
\expandafter\def\csname n@RfAllElementsPlainVsMemoryLow\endcsname{+0.27}
\expandafter\def\csname n@RfAllElementsPlainVsMemoryHigh\endcsname{+4.05}
\expandafter\def\csname n@RfAllElementsValNative\endcsname{17.97}
\expandafter\def\csname n@RfAllElementsValMemory\endcsname{20.60}
\expandafter\def\csname n@RfAllElementsValPlain\endcsname{22.10}
\expandafter\def\csname n@RfAquariumCombinedTestImages\endcsname{65}
\expandafter\def\csname n@RfAquariumCombinedTestNative\endcsname{21.30}
\expandafter\def\csname n@RfAquariumCombinedTestMemory\endcsname{22.07}
\expandafter\def\csname n@RfAquariumCombinedTestPlain\endcsname{21.60}
\expandafter\def\csname n@RfAquariumCombinedMemoryVsNative\endcsname{+0.77}
\expandafter\def\csname n@RfAquariumCombinedMemoryVsNativeLow\endcsname{\nm 0.56}
\expandafter\def\csname n@RfAquariumCombinedMemoryVsNativeHigh\endcsname{+1.76}
\expandafter\def\csname n@RfAquariumCombinedPlainVsMemory\endcsname{\nm 0.46}
\expandafter\def\csname n@RfAquariumCombinedPlainVsMemoryLow\endcsname{\nm 2.14}
\expandafter\def\csname n@RfAquariumCombinedPlainVsMemoryHigh\endcsname{+0.99}
\expandafter\def\csname n@RfAquariumCombinedValNative\endcsname{18.01}
\expandafter\def\csname n@RfAquariumCombinedValMemory\endcsname{18.41}
\expandafter\def\csname n@RfAquariumCombinedValPlain\endcsname{19.26}
\expandafter\def\csname n@RfDentalaiTestImages\endcsname{128}
\expandafter\def\csname n@RfDentalaiTestNative\endcsname{7.78}
\expandafter\def\csname n@RfDentalaiTestMemory\endcsname{11.00}
\expandafter\def\csname n@RfDentalaiTestPlain\endcsname{11.59}
\expandafter\def\csname n@RfDentalaiMemoryVsNative\endcsname{+3.22}
\expandafter\def\csname n@RfDentalaiMemoryVsNativeLow\endcsname{+1.58}
\expandafter\def\csname n@RfDentalaiMemoryVsNativeHigh\endcsname{+4.79}
\expandafter\def\csname n@RfDentalaiPlainVsMemory\endcsname{+0.59}
\expandafter\def\csname n@RfDentalaiPlainVsMemoryLow\endcsname{\nm 0.57}
\expandafter\def\csname n@RfDentalaiPlainVsMemoryHigh\endcsname{+1.99}
\expandafter\def\csname n@RfDentalaiValNative\endcsname{8.06}
\expandafter\def\csname n@RfDentalaiValMemory\endcsname{11.60}
\expandafter\def\csname n@RfDentalaiValPlain\endcsname{12.86}
\expandafter\def\csname n@RfLacrosseObjectDetectionTestImages\endcsname{50}
\expandafter\def\csname n@RfLacrosseObjectDetectionTestNative\endcsname{22.92}
\expandafter\def\csname n@RfLacrosseObjectDetectionTestMemory\endcsname{24.54}
\expandafter\def\csname n@RfLacrosseObjectDetectionTestPlain\endcsname{25.93}
\expandafter\def\csname n@RfLacrosseObjectDetectionMemoryVsNative\endcsname{+1.62}
\expandafter\def\csname n@RfLacrosseObjectDetectionMemoryVsNativeLow\endcsname{+0.20}
\expandafter\def\csname n@RfLacrosseObjectDetectionMemoryVsNativeHigh\endcsname{+3.62}
\expandafter\def\csname n@RfLacrosseObjectDetectionPlainVsMemory\endcsname{+1.39}
\expandafter\def\csname n@RfLacrosseObjectDetectionPlainVsMemoryLow\endcsname{\nm 0.01}
\expandafter\def\csname n@RfLacrosseObjectDetectionPlainVsMemoryHigh\endcsname{+2.55}
\expandafter\def\csname n@RfLacrosseObjectDetectionValNative\endcsname{21.98}
\expandafter\def\csname n@RfLacrosseObjectDetectionValMemory\endcsname{24.35}
\expandafter\def\csname n@RfLacrosseObjectDetectionValPlain\endcsname{26.13}
\expandafter\def\csname n@RfNewDefectsInWoodTestImages\endcsname{128}
\expandafter\def\csname n@RfNewDefectsInWoodTestNative\endcsname{15.33}
\expandafter\def\csname n@RfNewDefectsInWoodTestMemory\endcsname{15.76}
\expandafter\def\csname n@RfNewDefectsInWoodTestPlain\endcsname{17.67}
\expandafter\def\csname n@RfNewDefectsInWoodMemoryVsNative\endcsname{+0.43}
\expandafter\def\csname n@RfNewDefectsInWoodMemoryVsNativeLow\endcsname{\nm 0.62}
\expandafter\def\csname n@RfNewDefectsInWoodMemoryVsNativeHigh\endcsname{+1.24}
\expandafter\def\csname n@RfNewDefectsInWoodPlainVsMemory\endcsname{+1.92}
\expandafter\def\csname n@RfNewDefectsInWoodPlainVsMemoryLow\endcsname{+0.75}
\expandafter\def\csname n@RfNewDefectsInWoodPlainVsMemoryHigh\endcsname{+3.37}
\expandafter\def\csname n@RfNewDefectsInWoodValNative\endcsname{16.35}
\expandafter\def\csname n@RfNewDefectsInWoodValMemory\endcsname{16.69}
\expandafter\def\csname n@RfNewDefectsInWoodValPlain\endcsname{18.91}
\expandafter\def\csname n@RfOrionproductsTestImages\endcsname{59}
\expandafter\def\csname n@RfOrionproductsTestNative\endcsname{8.02}
\expandafter\def\csname n@RfOrionproductsTestMemory\endcsname{12.92}
\expandafter\def\csname n@RfOrionproductsTestPlain\endcsname{14.22}
\expandafter\def\csname n@RfOrionproductsMemoryVsNative\endcsname{+4.90}
\expandafter\def\csname n@RfOrionproductsMemoryVsNativeLow\endcsname{+3.06}
\expandafter\def\csname n@RfOrionproductsMemoryVsNativeHigh\endcsname{+6.95}
\expandafter\def\csname n@RfOrionproductsPlainVsMemory\endcsname{+1.30}
\expandafter\def\csname n@RfOrionproductsPlainVsMemoryLow\endcsname{+0.18}
\expandafter\def\csname n@RfOrionproductsPlainVsMemoryHigh\endcsname{+2.51}
\expandafter\def\csname n@RfOrionproductsValNative\endcsname{6.19}
\expandafter\def\csname n@RfOrionproductsValMemory\endcsname{10.17}
\expandafter\def\csname n@RfOrionproductsValPlain\endcsname{11.51}
\expandafter\def\csname n@RfTheDreidelProjectTestImages\endcsname{54}
\expandafter\def\csname n@RfTheDreidelProjectTestNative\endcsname{28.40}
\expandafter\def\csname n@RfTheDreidelProjectTestMemory\endcsname{29.44}
\expandafter\def\csname n@RfTheDreidelProjectTestPlain\endcsname{30.72}
\expandafter\def\csname n@RfTheDreidelProjectMemoryVsNative\endcsname{+1.05}
\expandafter\def\csname n@RfTheDreidelProjectMemoryVsNativeLow\endcsname{\nm 1.12}
\expandafter\def\csname n@RfTheDreidelProjectMemoryVsNativeHigh\endcsname{+3.62}
\expandafter\def\csname n@RfTheDreidelProjectPlainVsMemory\endcsname{+1.27}
\expandafter\def\csname n@RfTheDreidelProjectPlainVsMemoryLow\endcsname{\nm 0.58}
\expandafter\def\csname n@RfTheDreidelProjectPlainVsMemoryHigh\endcsname{+3.18}
\expandafter\def\csname n@RfTheDreidelProjectValNative\endcsname{32.44}
\expandafter\def\csname n@RfTheDreidelProjectValMemory\endcsname{35.29}
\expandafter\def\csname n@RfTheDreidelProjectValPlain\endcsname{36.58}
\expandafter\def\csname n@RfWaterMeterTestImages\endcsname{70}
\expandafter\def\csname n@RfWaterMeterTestNative\endcsname{36.00}
\expandafter\def\csname n@RfWaterMeterTestMemory\endcsname{42.26}
\expandafter\def\csname n@RfWaterMeterTestPlain\endcsname{43.31}
\expandafter\def\csname n@RfWaterMeterMemoryVsNative\endcsname{+6.26}
\expandafter\def\csname n@RfWaterMeterMemoryVsNativeLow\endcsname{+4.61}
\expandafter\def\csname n@RfWaterMeterMemoryVsNativeHigh\endcsname{+8.01}
\expandafter\def\csname n@RfWaterMeterPlainVsMemory\endcsname{+1.05}
\expandafter\def\csname n@RfWaterMeterPlainVsMemoryLow\endcsname{\nm 0.18}
\expandafter\def\csname n@RfWaterMeterPlainVsMemoryHigh\endcsname{+2.27}
\expandafter\def\csname n@RfWaterMeterValNative\endcsname{33.02}
\expandafter\def\csname n@RfWaterMeterValMemory\endcsname{40.06}
\expandafter\def\csname n@RfWaterMeterValPlain\endcsname{40.68}
\expandafter\def\csname n@RfWbProvaTestImages\endcsname{146}
\expandafter\def\csname n@RfWbProvaTestNative\endcsname{55.04}
\expandafter\def\csname n@RfWbProvaTestMemory\endcsname{56.72}
\expandafter\def\csname n@RfWbProvaTestPlain\endcsname{56.96}
\expandafter\def\csname n@RfWbProvaMemoryVsNative\endcsname{+1.68}
\expandafter\def\csname n@RfWbProvaMemoryVsNativeLow\endcsname{\nm 0.85}
\expandafter\def\csname n@RfWbProvaMemoryVsNativeHigh\endcsname{+4.49}
\expandafter\def\csname n@RfWbProvaPlainVsMemory\endcsname{+0.24}
\expandafter\def\csname n@RfWbProvaPlainVsMemoryLow\endcsname{\nm 1.48}
\expandafter\def\csname n@RfWbProvaPlainVsMemoryHigh\endcsname{+2.45}
\expandafter\def\csname n@RfWbProvaValNative\endcsname{53.00}
\expandafter\def\csname n@RfWbProvaValMemory\endcsname{54.64}
\expandafter\def\csname n@RfWbProvaValPlain\endcsname{54.30}
\expandafter\def\csname n@RfWildfireSmokeTestImages\endcsname{75}
\expandafter\def\csname n@RfWildfireSmokeTestNative\endcsname{17.05}
\expandafter\def\csname n@RfWildfireSmokeTestMemory\endcsname{19.88}
\expandafter\def\csname n@RfWildfireSmokeTestPlain\endcsname{22.83}
\expandafter\def\csname n@RfWildfireSmokeMemoryVsNative\endcsname{+2.83}
\expandafter\def\csname n@RfWildfireSmokeMemoryVsNativeLow\endcsname{\nm 0.06}
\expandafter\def\csname n@RfWildfireSmokeMemoryVsNativeHigh\endcsname{+6.14}
\expandafter\def\csname n@RfWildfireSmokePlainVsMemory\endcsname{+2.95}
\expandafter\def\csname n@RfWildfireSmokePlainVsMemoryLow\endcsname{\nm 0.25}
\expandafter\def\csname n@RfWildfireSmokePlainVsMemoryHigh\endcsname{+6.51}
\expandafter\def\csname n@RfWildfireSmokeValNative\endcsname{14.33}
\expandafter\def\csname n@RfWildfireSmokeValMemory\endcsname{18.88}
\expandafter\def\csname n@RfWildfireSmokeValPlain\endcsname{23.00}
\expandafter\def\csname n@RfMeanTestNative\endcsname{21.22}
\expandafter\def\csname n@RfMeanTestMemory\endcsname{24.17}
\expandafter\def\csname n@RfMeanTestPlain\endcsname{25.33}
\expandafter\def\csname n@RfMeanTestMemoryGain\endcsname{+2.96}
\expandafter\def\csname n@RfMeanTestPlainGain\endcsname{+1.15}
\expandafter\def\csname n@RfMeanValNative\endcsname{20.47}
\expandafter\def\csname n@RfMeanValMemory\endcsname{23.47}
\expandafter\def\csname n@RfMeanValPlain\endcsname{24.85}
\expandafter\def\csname n@RfMeanValMemoryGain\endcsname{+3.00}
\expandafter\def\csname n@RfMeanValPlainGain\endcsname{+1.38}
\expandafter\def\csname n@RfMemoryAbove\endcsname{6}
\expandafter\def\csname n@RfPlainAbove\endcsname{3}
\expandafter\def\csname n@RfPlainBelow\endcsname{0}
\expandafter\def\csname n@RfPlainPoint\endcsname{10}
\expandafter\def\csname n@DomeRelAP\endcsname{27.10}
\expandafter\def\csname n@DomeRelVt\endcsname{5.40}
\expandafter\def\csname n@DomeRelT\endcsname{12.61}
\expandafter\def\csname n@DomeRelSm\endcsname{22.78}
\expandafter\def\csname n@DomeRelMd\endcsname{38.75}
\expandafter\def\csname n@DomeImages\endcsname{1\,610}
\expandafter\def\csname n@DomeReplicates\endcsname{200}
\expandafter\def\csname n@DomeBatch\endcsname{4}
\expandafter\def\csname n@DomeSteps\endcsname{12k}
\expandafter\def\csname n@DomeNativeAAP\endcsname{26.95}
\expandafter\def\csname n@DomeNativeAVt\endcsname{5.28}
\expandafter\def\csname n@DomeNativeAT\endcsname{12.39}
\expandafter\def\csname n@DomeNativeASm\endcsname{22.71}
\expandafter\def\csname n@DomeNativeAMd\endcsname{38.57}
\expandafter\def\csname n@DomeNativeAVsReleased\endcsname{\nm 0.15}
\expandafter\def\csname n@DomeNativeAVsReleasedAbs\endcsname{0.15}
\expandafter\def\csname n@DomeNativeAVsReleasedALow\endcsname{\nm 0.23}
\expandafter\def\csname n@DomeNativeAVsReleasedAHigh\endcsname{\nm 0.06}
\expandafter\def\csname n@DomeNativeAVsReleasedBLow\endcsname{\nm 0.21}
\expandafter\def\csname n@DomeNativeAVsReleasedBHigh\endcsname{\nm 0.06}
\expandafter\def\csname n@DomeNativeAVsReleasedVt\endcsname{\nm 0.12}
\expandafter\def\csname n@DomeNativeAVsReleasedVtALow\endcsname{\nm 0.62}
\expandafter\def\csname n@DomeNativeAVsReleasedVtAHigh\endcsname{+0.34}
\expandafter\def\csname n@DomeNativeAVsReleasedVtBLow\endcsname{\nm 0.73}
\expandafter\def\csname n@DomeNativeAVsReleasedVtBHigh\endcsname{+0.39}
\expandafter\def\csname n@DomeNativeAVsReleasedT\endcsname{\nm 0.23}
\expandafter\def\csname n@DomeNativeAVsReleasedTALow\endcsname{\nm 0.41}
\expandafter\def\csname n@DomeNativeAVsReleasedTAHigh\endcsname{+0.03}
\expandafter\def\csname n@DomeNativeAVsReleasedTBLow\endcsname{\nm 0.42}
\expandafter\def\csname n@DomeNativeAVsReleasedTBHigh\endcsname{\nm 0.02}
\expandafter\def\csname n@DomeNativeAVsReleasedSm\endcsname{\nm 0.07}
\expandafter\def\csname n@DomeNativeAVsReleasedSmALow\endcsname{\nm 0.21}
\expandafter\def\csname n@DomeNativeAVsReleasedSmAHigh\endcsname{+0.08}
\expandafter\def\csname n@DomeNativeAVsReleasedSmBLow\endcsname{\nm 0.20}
\expandafter\def\csname n@DomeNativeAVsReleasedSmBHigh\endcsname{+0.07}
\expandafter\def\csname n@DomeNativeAVsReleasedMd\endcsname{\nm 0.18}
\expandafter\def\csname n@DomeNativeAVsReleasedMdALow\endcsname{\nm 0.31}
\expandafter\def\csname n@DomeNativeAVsReleasedMdAHigh\endcsname{\nm 0.00}
\expandafter\def\csname n@DomeNativeAVsReleasedMdBLow\endcsname{\nm 0.34}
\expandafter\def\csname n@DomeNativeAVsReleasedMdBHigh\endcsname{+0.01}
\expandafter\def\csname n@DomeMemoryAAP\endcsname{28.91}
\expandafter\def\csname n@DomeMemoryAVt\endcsname{8.08}
\expandafter\def\csname n@DomeMemoryAT\endcsname{15.27}
\expandafter\def\csname n@DomeMemoryASm\endcsname{25.42}
\expandafter\def\csname n@DomeMemoryAMd\endcsname{39.75}
\expandafter\def\csname n@DomeMemoryAVsControl\endcsname{+1.96}
\expandafter\def\csname n@DomeMemoryAVsControlAbs\endcsname{1.96}
\expandafter\def\csname n@DomeMemoryAVsControlALow\endcsname{+1.83}
\expandafter\def\csname n@DomeMemoryAVsControlAHigh\endcsname{+2.10}
\expandafter\def\csname n@DomeMemoryAVsControlBLow\endcsname{+1.80}
\expandafter\def\csname n@DomeMemoryAVsControlBHigh\endcsname{+2.10}
\expandafter\def\csname n@DomeMemoryAVsControlVt\endcsname{+2.80}
\expandafter\def\csname n@DomeMemoryAVsControlVtALow\endcsname{+1.52}
\expandafter\def\csname n@DomeMemoryAVsControlVtAHigh\endcsname{+5.01}
\expandafter\def\csname n@DomeMemoryAVsControlVtBLow\endcsname{+1.92}
\expandafter\def\csname n@DomeMemoryAVsControlVtBHigh\endcsname{+4.92}
\expandafter\def\csname n@DomeMemoryAVsControlT\endcsname{+2.89}
\expandafter\def\csname n@DomeMemoryAVsControlTALow\endcsname{+2.35}
\expandafter\def\csname n@DomeMemoryAVsControlTAHigh\endcsname{+3.49}
\expandafter\def\csname n@DomeMemoryAVsControlTBLow\endcsname{+2.41}
\expandafter\def\csname n@DomeMemoryAVsControlTBHigh\endcsname{+3.42}
\expandafter\def\csname n@DomeMemoryAVsControlSm\endcsname{+2.71}
\expandafter\def\csname n@DomeMemoryAVsControlSmALow\endcsname{+2.42}
\expandafter\def\csname n@DomeMemoryAVsControlSmAHigh\endcsname{+3.08}
\expandafter\def\csname n@DomeMemoryAVsControlSmBLow\endcsname{+2.39}
\expandafter\def\csname n@DomeMemoryAVsControlSmBHigh\endcsname{+3.04}
\expandafter\def\csname n@DomeMemoryAVsControlMd\endcsname{+1.18}
\expandafter\def\csname n@DomeMemoryAVsControlMdALow\endcsname{+0.97}
\expandafter\def\csname n@DomeMemoryAVsControlMdAHigh\endcsname{+1.39}
\expandafter\def\csname n@DomeMemoryAVsControlMdBLow\endcsname{+0.91}
\expandafter\def\csname n@DomeMemoryAVsControlMdBHigh\endcsname{+1.39}
\expandafter\def\csname n@DomeMemoryAVsReleased\endcsname{+1.81}
\expandafter\def\csname n@DomeMemoryAVsReleasedAbs\endcsname{1.81}
\expandafter\def\csname n@DomeMemoryAVsReleasedALow\endcsname{+1.65}
\expandafter\def\csname n@DomeMemoryAVsReleasedAHigh\endcsname{+1.98}
\expandafter\def\csname n@DomeMemoryAVsReleasedBLow\endcsname{+1.64}
\expandafter\def\csname n@DomeMemoryAVsReleasedBHigh\endcsname{+1.96}
\expandafter\def\csname n@DomeMemoryAVsReleasedVt\endcsname{+2.68}
\expandafter\def\csname n@DomeMemoryAVsReleasedVtALow\endcsname{+1.46}
\expandafter\def\csname n@DomeMemoryAVsReleasedVtAHigh\endcsname{+4.58}
\expandafter\def\csname n@DomeMemoryAVsReleasedVtBLow\endcsname{+1.78}
\expandafter\def\csname n@DomeMemoryAVsReleasedVtBHigh\endcsname{+4.45}
\expandafter\def\csname n@DomeMemoryAVsReleasedT\endcsname{+2.66}
\expandafter\def\csname n@DomeMemoryAVsReleasedTALow\endcsname{+2.17}
\expandafter\def\csname n@DomeMemoryAVsReleasedTAHigh\endcsname{+3.26}
\expandafter\def\csname n@DomeMemoryAVsReleasedTBLow\endcsname{+2.14}
\expandafter\def\csname n@DomeMemoryAVsReleasedTBHigh\endcsname{+3.17}
\expandafter\def\csname n@DomeMemoryAVsReleasedSm\endcsname{+2.64}
\expandafter\def\csname n@DomeMemoryAVsReleasedSmALow\endcsname{+2.32}
\expandafter\def\csname n@DomeMemoryAVsReleasedSmAHigh\endcsname{+3.01}
\expandafter\def\csname n@DomeMemoryAVsReleasedSmBLow\endcsname{+2.33}
\expandafter\def\csname n@DomeMemoryAVsReleasedSmBHigh\endcsname{+2.96}
\expandafter\def\csname n@DomeMemoryAVsReleasedMd\endcsname{+1.01}
\expandafter\def\csname n@DomeMemoryAVsReleasedMdALow\endcsname{+0.75}
\expandafter\def\csname n@DomeMemoryAVsReleasedMdAHigh\endcsname{+1.23}
\expandafter\def\csname n@DomeMemoryAVsReleasedMdBLow\endcsname{+0.71}
\expandafter\def\csname n@DomeMemoryAVsReleasedMdBHigh\endcsname{+1.25}
\expandafter\def\csname n@DomeNativeBAP\endcsname{26.96}
\expandafter\def\csname n@DomeNativeBVt\endcsname{5.34}
\expandafter\def\csname n@DomeNativeBT\endcsname{12.41}
\expandafter\def\csname n@DomeNativeBSm\endcsname{22.68}
\expandafter\def\csname n@DomeNativeBMd\endcsname{38.62}
\expandafter\def\csname n@DomeNativeBVsReleased\endcsname{\nm 0.14}
\expandafter\def\csname n@DomeNativeBVsReleasedAbs\endcsname{0.14}
\expandafter\def\csname n@DomeNativeBVsReleasedALow\endcsname{\nm 0.23}
\expandafter\def\csname n@DomeNativeBVsReleasedAHigh\endcsname{\nm 0.05}
\expandafter\def\csname n@DomeNativeBVsReleasedBLow\endcsname{\nm 0.22}
\expandafter\def\csname n@DomeNativeBVsReleasedBHigh\endcsname{\nm 0.06}
\expandafter\def\csname n@DomeNativeBVsReleasedVt\endcsname{\nm 0.07}
\expandafter\def\csname n@DomeNativeBVsReleasedVtALow\endcsname{\nm 0.55}
\expandafter\def\csname n@DomeNativeBVsReleasedVtAHigh\endcsname{+0.42}
\expandafter\def\csname n@DomeNativeBVsReleasedVtBLow\endcsname{\nm 0.66}
\expandafter\def\csname n@DomeNativeBVsReleasedVtBHigh\endcsname{+0.43}
\expandafter\def\csname n@DomeNativeBVsReleasedT\endcsname{\nm 0.21}
\expandafter\def\csname n@DomeNativeBVsReleasedTALow\endcsname{\nm 0.46}
\expandafter\def\csname n@DomeNativeBVsReleasedTAHigh\endcsname{+0.06}
\expandafter\def\csname n@DomeNativeBVsReleasedTBLow\endcsname{\nm 0.42}
\expandafter\def\csname n@DomeNativeBVsReleasedTBHigh\endcsname{\nm 0.01}
\expandafter\def\csname n@DomeNativeBVsReleasedSm\endcsname{\nm 0.10}
\expandafter\def\csname n@DomeNativeBVsReleasedSmALow\endcsname{\nm 0.24}
\expandafter\def\csname n@DomeNativeBVsReleasedSmAHigh\endcsname{+0.02}
\expandafter\def\csname n@DomeNativeBVsReleasedSmBLow\endcsname{\nm 0.23}
\expandafter\def\csname n@DomeNativeBVsReleasedSmBHigh\endcsname{+0.03}
\expandafter\def\csname n@DomeNativeBVsReleasedMd\endcsname{\nm 0.13}
\expandafter\def\csname n@DomeNativeBVsReleasedMdALow\endcsname{\nm 0.28}
\expandafter\def\csname n@DomeNativeBVsReleasedMdAHigh\endcsname{+0.05}
\expandafter\def\csname n@DomeNativeBVsReleasedMdBLow\endcsname{\nm 0.30}
\expandafter\def\csname n@DomeNativeBVsReleasedMdBHigh\endcsname{+0.05}
\expandafter\def\csname n@DomeMemoryBAP\endcsname{28.99}
\expandafter\def\csname n@DomeMemoryBVt\endcsname{8.33}
\expandafter\def\csname n@DomeMemoryBT\endcsname{15.43}
\expandafter\def\csname n@DomeMemoryBSm\endcsname{25.31}
\expandafter\def\csname n@DomeMemoryBMd\endcsname{39.89}
\expandafter\def\csname n@DomeMemoryBVsControl\endcsname{+2.03}
\expandafter\def\csname n@DomeMemoryBVsControlAbs\endcsname{2.03}
\expandafter\def\csname n@DomeMemoryBVsControlALow\endcsname{+1.86}
\expandafter\def\csname n@DomeMemoryBVsControlAHigh\endcsname{+2.15}
\expandafter\def\csname n@DomeMemoryBVsControlBLow\endcsname{+1.84}
\expandafter\def\csname n@DomeMemoryBVsControlBHigh\endcsname{+2.17}
\expandafter\def\csname n@DomeMemoryBVsControlVt\endcsname{+3.00}
\expandafter\def\csname n@DomeMemoryBVsControlVtALow\endcsname{+1.80}
\expandafter\def\csname n@DomeMemoryBVsControlVtAHigh\endcsname{+5.23}
\expandafter\def\csname n@DomeMemoryBVsControlVtBLow\endcsname{+1.85}
\expandafter\def\csname n@DomeMemoryBVsControlVtBHigh\endcsname{+4.83}
\expandafter\def\csname n@DomeMemoryBVsControlT\endcsname{+3.02}
\expandafter\def\csname n@DomeMemoryBVsControlTALow\endcsname{+2.51}
\expandafter\def\csname n@DomeMemoryBVsControlTAHigh\endcsname{+3.55}
\expandafter\def\csname n@DomeMemoryBVsControlTBLow\endcsname{+2.52}
\expandafter\def\csname n@DomeMemoryBVsControlTBHigh\endcsname{+3.53}
\expandafter\def\csname n@DomeMemoryBVsControlSm\endcsname{+2.63}
\expandafter\def\csname n@DomeMemoryBVsControlSmALow\endcsname{+2.32}
\expandafter\def\csname n@DomeMemoryBVsControlSmAHigh\endcsname{+2.94}
\expandafter\def\csname n@DomeMemoryBVsControlSmBLow\endcsname{+2.34}
\expandafter\def\csname n@DomeMemoryBVsControlSmBHigh\endcsname{+2.93}
\expandafter\def\csname n@DomeMemoryBVsControlMd\endcsname{+1.28}
\expandafter\def\csname n@DomeMemoryBVsControlMdALow\endcsname{+1.05}
\expandafter\def\csname n@DomeMemoryBVsControlMdAHigh\endcsname{+1.44}
\expandafter\def\csname n@DomeMemoryBVsControlMdBLow\endcsname{+0.99}
\expandafter\def\csname n@DomeMemoryBVsControlMdBHigh\endcsname{+1.50}
\expandafter\def\csname n@DomeMemoryBVsReleased\endcsname{+1.89}
\expandafter\def\csname n@DomeMemoryBVsReleasedAbs\endcsname{1.89}
\expandafter\def\csname n@DomeMemoryBVsReleasedALow\endcsname{+1.74}
\expandafter\def\csname n@DomeMemoryBVsReleasedAHigh\endcsname{+2.03}
\expandafter\def\csname n@DomeMemoryBVsReleasedBLow\endcsname{+1.68}
\expandafter\def\csname n@DomeMemoryBVsReleasedBHigh\endcsname{+2.02}
\expandafter\def\csname n@DomeMemoryBVsReleasedVt\endcsname{+2.93}
\expandafter\def\csname n@DomeMemoryBVsReleasedVtALow\endcsname{+1.78}
\expandafter\def\csname n@DomeMemoryBVsReleasedVtAHigh\endcsname{+4.87}
\expandafter\def\csname n@DomeMemoryBVsReleasedVtBLow\endcsname{+1.76}
\expandafter\def\csname n@DomeMemoryBVsReleasedVtBHigh\endcsname{+4.54}
\expandafter\def\csname n@DomeMemoryBVsReleasedT\endcsname{+2.81}
\expandafter\def\csname n@DomeMemoryBVsReleasedTALow\endcsname{+2.31}
\expandafter\def\csname n@DomeMemoryBVsReleasedTAHigh\endcsname{+3.26}
\expandafter\def\csname n@DomeMemoryBVsReleasedTBLow\endcsname{+2.30}
\expandafter\def\csname n@DomeMemoryBVsReleasedTBHigh\endcsname{+3.30}
\expandafter\def\csname n@DomeMemoryBVsReleasedSm\endcsname{+2.53}
\expandafter\def\csname n@DomeMemoryBVsReleasedSmALow\endcsname{+2.21}
\expandafter\def\csname n@DomeMemoryBVsReleasedSmAHigh\endcsname{+2.82}
\expandafter\def\csname n@DomeMemoryBVsReleasedSmBLow\endcsname{+2.25}
\expandafter\def\csname n@DomeMemoryBVsReleasedSmBHigh\endcsname{+2.82}
\expandafter\def\csname n@DomeMemoryBVsReleasedMd\endcsname{+1.15}
\expandafter\def\csname n@DomeMemoryBVsReleasedMdALow\endcsname{+0.88}
\expandafter\def\csname n@DomeMemoryBVsReleasedMdAHigh\endcsname{+1.36}
\expandafter\def\csname n@DomeMemoryBVsReleasedMdBLow\endcsname{+0.83}
\expandafter\def\csname n@DomeMemoryBVsReleasedMdBHigh\endcsname{+1.40}
\expandafter\def\csname n@DomeNativeGmac\endcsname{75.3}
\expandafter\def\csname n@DomeMemoryGmac\endcsname{365.7}
\expandafter\def\csname n@DomeMemoryPlainGmac\endcsname{371.5}
\expandafter\def\csname n@DomeLargeGmac\endcsname{189.8}
\expandafter\def\csname n@DomeLargeMemoryGmac\endcsname{923.5}
\expandafter\def\csname n@DomeCostRatio\endcsname{4.9}
\expandafter\def\csname n@DomeVsLargeRatio\endcsname{1.9}
\expandafter\def\csname n@DomePassExtraGmac\endcsname{5.8}
\expandafter\def\csname n@DomePassExtraPct\endcsname{1.6}
\expandafter\def\csname n@DomeValRelAP\endcsname{35.83}
\expandafter\def\csname n@DomeValRelVt\endcsname{13.00}
\expandafter\def\csname n@DomeValRelT\endcsname{21.45}
\expandafter\def\csname n@DomeValRelSm\endcsname{33.85}
\expandafter\def\csname n@DomeValRelMd\endcsname{47.24}
\expandafter\def\csname n@DomeValNativeAAP\endcsname{35.69}
\expandafter\def\csname n@DomeValNativeAVt\endcsname{12.70}
\expandafter\def\csname n@DomeValNativeAT\endcsname{21.62}
\expandafter\def\csname n@DomeValNativeASm\endcsname{33.74}
\expandafter\def\csname n@DomeValNativeAMd\endcsname{47.04}
\expandafter\def\csname n@DomeValMemoryAAP\endcsname{37.77}
\expandafter\def\csname n@DomeValMemoryAVt\endcsname{16.75}
\expandafter\def\csname n@DomeValMemoryAT\endcsname{25.17}
\expandafter\def\csname n@DomeValMemoryASm\endcsname{36.04}
\expandafter\def\csname n@DomeValMemoryAMd\endcsname{47.98}
\expandafter\def\csname n@DomeValMemoryAVsControl\endcsname{+2.08}
\expandafter\def\csname n@DomeValMemoryAVsControlAbs\endcsname{2.08}
\expandafter\def\csname n@DomeValMemoryAVsControlALow\endcsname{+1.87}
\expandafter\def\csname n@DomeValMemoryAVsControlAHigh\endcsname{+2.29}
\expandafter\def\csname n@DomeValMemoryAVsControlBLow\endcsname{+1.88}
\expandafter\def\csname n@DomeValMemoryAVsControlBHigh\endcsname{+2.29}
\expandafter\def\csname n@DomeValMemoryAVsControlVt\endcsname{+4.05}
\expandafter\def\csname n@DomeValMemoryAVsControlVtALow\endcsname{+3.01}
\expandafter\def\csname n@DomeValMemoryAVsControlVtAHigh\endcsname{+5.33}
\expandafter\def\csname n@DomeValMemoryAVsControlVtBLow\endcsname{+3.03}
\expandafter\def\csname n@DomeValMemoryAVsControlVtBHigh\endcsname{+5.22}
\expandafter\def\csname n@DomeValMemoryAVsControlT\endcsname{+3.55}
\expandafter\def\csname n@DomeValMemoryAVsControlTALow\endcsname{+2.90}
\expandafter\def\csname n@DomeValMemoryAVsControlTAHigh\endcsname{+4.29}
\expandafter\def\csname n@DomeValMemoryAVsControlTBLow\endcsname{+2.96}
\expandafter\def\csname n@DomeValMemoryAVsControlTBHigh\endcsname{+4.23}
\expandafter\def\csname n@DomeValMemoryAVsControlSm\endcsname{+2.30}
\expandafter\def\csname n@DomeValMemoryAVsControlSmALow\endcsname{+1.93}
\expandafter\def\csname n@DomeValMemoryAVsControlSmAHigh\endcsname{+2.73}
\expandafter\def\csname n@DomeValMemoryAVsControlSmBLow\endcsname{+1.86}
\expandafter\def\csname n@DomeValMemoryAVsControlSmBHigh\endcsname{+2.74}
\expandafter\def\csname n@DomeValMemoryAVsControlMd\endcsname{+0.94}
\expandafter\def\csname n@DomeValMemoryAVsControlMdALow\endcsname{+0.69}
\expandafter\def\csname n@DomeValMemoryAVsControlMdAHigh\endcsname{+1.20}
\expandafter\def\csname n@DomeValMemoryAVsControlMdBLow\endcsname{+0.66}
\expandafter\def\csname n@DomeValMemoryAVsControlMdBHigh\endcsname{+1.22}
\expandafter\def\csname n@DomeValPlainAAP\endcsname{38.06}
\expandafter\def\csname n@DomeValPlainAVt\endcsname{16.47}
\expandafter\def\csname n@DomeValPlainAT\endcsname{25.94}
\expandafter\def\csname n@DomeValPlainASm\endcsname{36.30}
\expandafter\def\csname n@DomeValPlainAMd\endcsname{48.23}
\expandafter\def\csname n@DomeValPlainAVsControl\endcsname{+2.37}
\expandafter\def\csname n@DomeValPlainAVsControlAbs\endcsname{2.37}
\expandafter\def\csname n@DomeValPlainAVsControlALow\endcsname{+2.14}
\expandafter\def\csname n@DomeValPlainAVsControlAHigh\endcsname{+2.61}
\expandafter\def\csname n@DomeValPlainAVsControlBLow\endcsname{+2.13}
\expandafter\def\csname n@DomeValPlainAVsControlBHigh\endcsname{+2.63}
\expandafter\def\csname n@DomeValPlainAVsControlVt\endcsname{+3.77}
\expandafter\def\csname n@DomeValPlainAVsControlVtALow\endcsname{+2.38}
\expandafter\def\csname n@DomeValPlainAVsControlVtAHigh\endcsname{+5.36}
\expandafter\def\csname n@DomeValPlainAVsControlVtBLow\endcsname{+2.52}
\expandafter\def\csname n@DomeValPlainAVsControlVtBHigh\endcsname{+5.12}
\expandafter\def\csname n@DomeValPlainAVsControlT\endcsname{+4.32}
\expandafter\def\csname n@DomeValPlainAVsControlTALow\endcsname{+3.62}
\expandafter\def\csname n@DomeValPlainAVsControlTAHigh\endcsname{+5.20}
\expandafter\def\csname n@DomeValPlainAVsControlTBLow\endcsname{+3.58}
\expandafter\def\csname n@DomeValPlainAVsControlTBHigh\endcsname{+5.06}
\expandafter\def\csname n@DomeValPlainAVsControlSm\endcsname{+2.56}
\expandafter\def\csname n@DomeValPlainAVsControlSmALow\endcsname{+2.22}
\expandafter\def\csname n@DomeValPlainAVsControlSmAHigh\endcsname{+2.98}
\expandafter\def\csname n@DomeValPlainAVsControlSmBLow\endcsname{+2.09}
\expandafter\def\csname n@DomeValPlainAVsControlSmBHigh\endcsname{+2.99}
\expandafter\def\csname n@DomeValPlainAVsControlMd\endcsname{+1.19}
\expandafter\def\csname n@DomeValPlainAVsControlMdALow\endcsname{+0.86}
\expandafter\def\csname n@DomeValPlainAVsControlMdAHigh\endcsname{+1.51}
\expandafter\def\csname n@DomeValPlainAVsControlMdBLow\endcsname{+0.87}
\expandafter\def\csname n@DomeValPlainAVsControlMdBHigh\endcsname{+1.54}
\expandafter\def\csname n@DomeValPlainAVsMemory\endcsname{+0.29}
\expandafter\def\csname n@DomeValPlainAVsMemoryAbs\endcsname{0.29}
\expandafter\def\csname n@DomeValPlainAVsMemoryALow\endcsname{+0.15}
\expandafter\def\csname n@DomeValPlainAVsMemoryAHigh\endcsname{+0.45}
\expandafter\def\csname n@DomeValPlainAVsMemoryBLow\endcsname{+0.14}
\expandafter\def\csname n@DomeValPlainAVsMemoryBHigh\endcsname{+0.45}
\expandafter\def\csname n@DomeValPlainAVsMemoryVt\endcsname{\nm 0.28}
\expandafter\def\csname n@DomeValPlainAVsMemoryVtALow\endcsname{\nm 1.15}
\expandafter\def\csname n@DomeValPlainAVsMemoryVtAHigh\endcsname{+0.34}
\expandafter\def\csname n@DomeValPlainAVsMemoryVtBLow\endcsname{\nm 1.17}
\expandafter\def\csname n@DomeValPlainAVsMemoryVtBHigh\endcsname{+0.40}
\expandafter\def\csname n@DomeValPlainAVsMemoryT\endcsname{+0.76}
\expandafter\def\csname n@DomeValPlainAVsMemoryTALow\endcsname{+0.34}
\expandafter\def\csname n@DomeValPlainAVsMemoryTAHigh\endcsname{+1.14}
\expandafter\def\csname n@DomeValPlainAVsMemoryTBLow\endcsname{+0.38}
\expandafter\def\csname n@DomeValPlainAVsMemoryTBHigh\endcsname{+1.23}
\expandafter\def\csname n@DomeValPlainAVsMemorySm\endcsname{+0.26}
\expandafter\def\csname n@DomeValPlainAVsMemorySmALow\endcsname{\nm 0.11}
\expandafter\def\csname n@DomeValPlainAVsMemorySmAHigh\endcsname{+0.59}
\expandafter\def\csname n@DomeValPlainAVsMemorySmBLow\endcsname{+0.00}
\expandafter\def\csname n@DomeValPlainAVsMemorySmBHigh\endcsname{+0.61}
\expandafter\def\csname n@DomeValPlainAVsMemoryMd\endcsname{+0.25}
\expandafter\def\csname n@DomeValPlainAVsMemoryMdALow\endcsname{\nm 0.04}
\expandafter\def\csname n@DomeValPlainAVsMemoryMdAHigh\endcsname{+0.50}
\expandafter\def\csname n@DomeValPlainAVsMemoryMdBLow\endcsname{\nm 0.02}
\expandafter\def\csname n@DomeValPlainAVsMemoryMdBHigh\endcsname{+0.53}
\expandafter\def\csname n@DomeValPlainAVsReleased\endcsname{+2.23}
\expandafter\def\csname n@DomeValPlainAVsReleasedAbs\endcsname{2.23}
\expandafter\def\csname n@DomeValPlainAVsReleasedALow\endcsname{+2.01}
\expandafter\def\csname n@DomeValPlainAVsReleasedAHigh\endcsname{+2.47}
\expandafter\def\csname n@DomeValPlainAVsReleasedBLow\endcsname{+2.01}
\expandafter\def\csname n@DomeValPlainAVsReleasedBHigh\endcsname{+2.49}
\expandafter\def\csname n@DomeValPlainAVsReleasedVt\endcsname{+3.47}
\expandafter\def\csname n@DomeValPlainAVsReleasedVtALow\endcsname{+1.94}
\expandafter\def\csname n@DomeValPlainAVsReleasedVtAHigh\endcsname{+5.01}
\expandafter\def\csname n@DomeValPlainAVsReleasedVtBLow\endcsname{+1.91}
\expandafter\def\csname n@DomeValPlainAVsReleasedVtBHigh\endcsname{+4.78}
\expandafter\def\csname n@DomeValPlainAVsReleasedT\endcsname{+4.49}
\expandafter\def\csname n@DomeValPlainAVsReleasedTALow\endcsname{+3.64}
\expandafter\def\csname n@DomeValPlainAVsReleasedTAHigh\endcsname{+5.41}
\expandafter\def\csname n@DomeValPlainAVsReleasedTBLow\endcsname{+3.61}
\expandafter\def\csname n@DomeValPlainAVsReleasedTBHigh\endcsname{+5.31}
\expandafter\def\csname n@DomeValPlainAVsReleasedSm\endcsname{+2.45}
\expandafter\def\csname n@DomeValPlainAVsReleasedSmALow\endcsname{+2.04}
\expandafter\def\csname n@DomeValPlainAVsReleasedSmAHigh\endcsname{+2.88}
\expandafter\def\csname n@DomeValPlainAVsReleasedSmBLow\endcsname{+2.03}
\expandafter\def\csname n@DomeValPlainAVsReleasedSmBHigh\endcsname{+2.90}
\expandafter\def\csname n@DomeValPlainAVsReleasedMd\endcsname{+0.98}
\expandafter\def\csname n@DomeValPlainAVsReleasedMdALow\endcsname{+0.67}
\expandafter\def\csname n@DomeValPlainAVsReleasedMdAHigh\endcsname{+1.32}
\expandafter\def\csname n@DomeValPlainAVsReleasedMdBLow\endcsname{+0.64}
\expandafter\def\csname n@DomeValPlainAVsReleasedMdBHigh\endcsname{+1.40}
\expandafter\def\csname n@DomeValPassShareA\endcsname{14}
\expandafter\def\csname n@DomeValNativeBAP\endcsname{35.70}
\expandafter\def\csname n@DomeValNativeBVt\endcsname{12.74}
\expandafter\def\csname n@DomeValNativeBT\endcsname{21.64}
\expandafter\def\csname n@DomeValNativeBSm\endcsname{33.71}
\expandafter\def\csname n@DomeValNativeBMd\endcsname{47.14}
\expandafter\def\csname n@DomeValMemoryBAP\endcsname{37.90}
\expandafter\def\csname n@DomeValMemoryBVt\endcsname{16.68}
\expandafter\def\csname n@DomeValMemoryBT\endcsname{25.26}
\expandafter\def\csname n@DomeValMemoryBSm\endcsname{36.29}
\expandafter\def\csname n@DomeValMemoryBMd\endcsname{48.06}
\expandafter\def\csname n@DomeValMemoryBVsControl\endcsname{+2.20}
\expandafter\def\csname n@DomeValMemoryBVsControlAbs\endcsname{2.20}
\expandafter\def\csname n@DomeValMemoryBVsControlALow\endcsname{+1.98}
\expandafter\def\csname n@DomeValMemoryBVsControlAHigh\endcsname{+2.37}
\expandafter\def\csname n@DomeValMemoryBVsControlBLow\endcsname{+1.98}
\expandafter\def\csname n@DomeValMemoryBVsControlBHigh\endcsname{+2.42}
\expandafter\def\csname n@DomeValMemoryBVsControlVt\endcsname{+3.94}
\expandafter\def\csname n@DomeValMemoryBVsControlVtALow\endcsname{+2.95}
\expandafter\def\csname n@DomeValMemoryBVsControlVtAHigh\endcsname{+5.24}
\expandafter\def\csname n@DomeValMemoryBVsControlVtBLow\endcsname{+2.95}
\expandafter\def\csname n@DomeValMemoryBVsControlVtBHigh\endcsname{+5.19}
\expandafter\def\csname n@DomeValMemoryBVsControlT\endcsname{+3.62}
\expandafter\def\csname n@DomeValMemoryBVsControlTALow\endcsname{+3.07}
\expandafter\def\csname n@DomeValMemoryBVsControlTAHigh\endcsname{+4.36}
\expandafter\def\csname n@DomeValMemoryBVsControlTBLow\endcsname{+3.03}
\expandafter\def\csname n@DomeValMemoryBVsControlTBHigh\endcsname{+4.47}
\expandafter\def\csname n@DomeValMemoryBVsControlSm\endcsname{+2.59}
\expandafter\def\csname n@DomeValMemoryBVsControlSmALow\endcsname{+2.31}
\expandafter\def\csname n@DomeValMemoryBVsControlSmAHigh\endcsname{+3.02}
\expandafter\def\csname n@DomeValMemoryBVsControlSmBLow\endcsname{+2.23}
\expandafter\def\csname n@DomeValMemoryBVsControlSmBHigh\endcsname{+2.98}
\expandafter\def\csname n@DomeValMemoryBVsControlMd\endcsname{+0.93}
\expandafter\def\csname n@DomeValMemoryBVsControlMdALow\endcsname{+0.68}
\expandafter\def\csname n@DomeValMemoryBVsControlMdAHigh\endcsname{+1.15}
\expandafter\def\csname n@DomeValMemoryBVsControlMdBLow\endcsname{+0.68}
\expandafter\def\csname n@DomeValMemoryBVsControlMdBHigh\endcsname{+1.16}
\expandafter\def\csname n@DomeValPlainBAP\endcsname{38.08}
\expandafter\def\csname n@DomeValPlainBVt\endcsname{16.15}
\expandafter\def\csname n@DomeValPlainBT\endcsname{25.60}
\expandafter\def\csname n@DomeValPlainBSm\endcsname{36.36}
\expandafter\def\csname n@DomeValPlainBMd\endcsname{48.33}
\expandafter\def\csname n@DomeValPlainBVsControl\endcsname{+2.38}
\expandafter\def\csname n@DomeValPlainBVsControlAbs\endcsname{2.38}
\expandafter\def\csname n@DomeValPlainBVsControlALow\endcsname{+2.14}
\expandafter\def\csname n@DomeValPlainBVsControlAHigh\endcsname{+2.61}
\expandafter\def\csname n@DomeValPlainBVsControlBLow\endcsname{+2.14}
\expandafter\def\csname n@DomeValPlainBVsControlBHigh\endcsname{+2.65}
\expandafter\def\csname n@DomeValPlainBVsControlVt\endcsname{+3.41}
\expandafter\def\csname n@DomeValPlainBVsControlVtALow\endcsname{+2.02}
\expandafter\def\csname n@DomeValPlainBVsControlVtAHigh\endcsname{+5.00}
\expandafter\def\csname n@DomeValPlainBVsControlVtBLow\endcsname{+2.19}
\expandafter\def\csname n@DomeValPlainBVsControlVtBHigh\endcsname{+4.90}
\expandafter\def\csname n@DomeValPlainBVsControlT\endcsname{+3.96}
\expandafter\def\csname n@DomeValPlainBVsControlTALow\endcsname{+3.32}
\expandafter\def\csname n@DomeValPlainBVsControlTAHigh\endcsname{+4.74}
\expandafter\def\csname n@DomeValPlainBVsControlTBLow\endcsname{+3.25}
\expandafter\def\csname n@DomeValPlainBVsControlTBHigh\endcsname{+4.62}
\expandafter\def\csname n@DomeValPlainBVsControlSm\endcsname{+2.65}
\expandafter\def\csname n@DomeValPlainBVsControlSmALow\endcsname{+2.23}
\expandafter\def\csname n@DomeValPlainBVsControlSmAHigh\endcsname{+3.13}
\expandafter\def\csname n@DomeValPlainBVsControlSmBLow\endcsname{+2.20}
\expandafter\def\csname n@DomeValPlainBVsControlSmBHigh\endcsname{+3.18}
\expandafter\def\csname n@DomeValPlainBVsControlMd\endcsname{+1.20}
\expandafter\def\csname n@DomeValPlainBVsControlMdALow\endcsname{+0.88}
\expandafter\def\csname n@DomeValPlainBVsControlMdAHigh\endcsname{+1.51}
\expandafter\def\csname n@DomeValPlainBVsControlMdBLow\endcsname{+0.92}
\expandafter\def\csname n@DomeValPlainBVsControlMdBHigh\endcsname{+1.55}
\expandafter\def\csname n@DomeValPlainBVsMemory\endcsname{+0.18}
\expandafter\def\csname n@DomeValPlainBVsMemoryAbs\endcsname{0.18}
\expandafter\def\csname n@DomeValPlainBVsMemoryALow\endcsname{+0.07}
\expandafter\def\csname n@DomeValPlainBVsMemoryAHigh\endcsname{+0.34}
\expandafter\def\csname n@DomeValPlainBVsMemoryBLow\endcsname{+0.06}
\expandafter\def\csname n@DomeValPlainBVsMemoryBHigh\endcsname{+0.36}
\expandafter\def\csname n@DomeValPlainBVsMemoryVt\endcsname{\nm 0.53}
\expandafter\def\csname n@DomeValPlainBVsMemoryVtALow\endcsname{\nm 1.31}
\expandafter\def\csname n@DomeValPlainBVsMemoryVtAHigh\endcsname{+0.51}
\expandafter\def\csname n@DomeValPlainBVsMemoryVtBLow\endcsname{\nm 1.29}
\expandafter\def\csname n@DomeValPlainBVsMemoryVtBHigh\endcsname{+0.34}
\expandafter\def\csname n@DomeValPlainBVsMemoryT\endcsname{+0.34}
\expandafter\def\csname n@DomeValPlainBVsMemoryTALow\endcsname{\nm 0.14}
\expandafter\def\csname n@DomeValPlainBVsMemoryTAHigh\endcsname{+0.82}
\expandafter\def\csname n@DomeValPlainBVsMemoryTBLow\endcsname{\nm 0.10}
\expandafter\def\csname n@DomeValPlainBVsMemoryTBHigh\endcsname{+0.82}
\expandafter\def\csname n@DomeValPlainBVsMemorySm\endcsname{+0.07}
\expandafter\def\csname n@DomeValPlainBVsMemorySmALow\endcsname{\nm 0.27}
\expandafter\def\csname n@DomeValPlainBVsMemorySmAHigh\endcsname{+0.39}
\expandafter\def\csname n@DomeValPlainBVsMemorySmBLow\endcsname{\nm 0.24}
\expandafter\def\csname n@DomeValPlainBVsMemorySmBHigh\endcsname{+0.37}
\expandafter\def\csname n@DomeValPlainBVsMemoryMd\endcsname{+0.27}
\expandafter\def\csname n@DomeValPlainBVsMemoryMdALow\endcsname{+0.07}
\expandafter\def\csname n@DomeValPlainBVsMemoryMdAHigh\endcsname{+0.51}
\expandafter\def\csname n@DomeValPlainBVsMemoryMdBLow\endcsname{+0.06}
\expandafter\def\csname n@DomeValPlainBVsMemoryMdBHigh\endcsname{+0.55}
\expandafter\def\csname n@DomeValPlainBVsReleased\endcsname{+2.25}
\expandafter\def\csname n@DomeValPlainBVsReleasedAbs\endcsname{2.25}
\expandafter\def\csname n@DomeValPlainBVsReleasedALow\endcsname{+2.02}
\expandafter\def\csname n@DomeValPlainBVsReleasedAHigh\endcsname{+2.47}
\expandafter\def\csname n@DomeValPlainBVsReleasedBLow\endcsname{+2.03}
\expandafter\def\csname n@DomeValPlainBVsReleasedBHigh\endcsname{+2.53}
\expandafter\def\csname n@DomeValPlainBVsReleasedVt\endcsname{+3.15}
\expandafter\def\csname n@DomeValPlainBVsReleasedVtALow\endcsname{+1.78}
\expandafter\def\csname n@DomeValPlainBVsReleasedVtAHigh\endcsname{+4.84}
\expandafter\def\csname n@DomeValPlainBVsReleasedVtBLow\endcsname{+1.91}
\expandafter\def\csname n@DomeValPlainBVsReleasedVtBHigh\endcsname{+4.62}
\expandafter\def\csname n@DomeValPlainBVsReleasedT\endcsname{+4.15}
\expandafter\def\csname n@DomeValPlainBVsReleasedTALow\endcsname{+3.31}
\expandafter\def\csname n@DomeValPlainBVsReleasedTAHigh\endcsname{+5.13}
\expandafter\def\csname n@DomeValPlainBVsReleasedTBLow\endcsname{+3.29}
\expandafter\def\csname n@DomeValPlainBVsReleasedTBHigh\endcsname{+4.91}
\expandafter\def\csname n@DomeValPlainBVsReleasedSm\endcsname{+2.51}
\expandafter\def\csname n@DomeValPlainBVsReleasedSmALow\endcsname{+2.05}
\expandafter\def\csname n@DomeValPlainBVsReleasedSmAHigh\endcsname{+2.96}
\expandafter\def\csname n@DomeValPlainBVsReleasedSmBLow\endcsname{+2.02}
\expandafter\def\csname n@DomeValPlainBVsReleasedSmBHigh\endcsname{+2.98}
\expandafter\def\csname n@DomeValPlainBVsReleasedMd\endcsname{+1.09}
\expandafter\def\csname n@DomeValPlainBVsReleasedMdALow\endcsname{+0.80}
\expandafter\def\csname n@DomeValPlainBVsReleasedMdAHigh\endcsname{+1.44}
\expandafter\def\csname n@DomeValPlainBVsReleasedMdBLow\endcsname{+0.76}
\expandafter\def\csname n@DomeValPlainBVsReleasedMdBHigh\endcsname{+1.52}
\expandafter\def\csname n@DomeValPassShareB\endcsname{8}
\expandafter\def\csname n@DomeTdRelAP\endcsname{27.10}
\expandafter\def\csname n@DomeTdRelVt\endcsname{5.40}
\expandafter\def\csname n@DomeTdRelT\endcsname{12.61}
\expandafter\def\csname n@DomeTdRelSm\endcsname{22.78}
\expandafter\def\csname n@DomeTdRelMd\endcsname{38.75}
\expandafter\def\csname n@DomeTdNativeAAP\endcsname{26.95}
\expandafter\def\csname n@DomeTdNativeAVt\endcsname{5.28}
\expandafter\def\csname n@DomeTdNativeAT\endcsname{12.39}
\expandafter\def\csname n@DomeTdNativeASm\endcsname{22.71}
\expandafter\def\csname n@DomeTdNativeAMd\endcsname{38.57}
\expandafter\def\csname n@DomeTdMemoryAAP\endcsname{28.91}
\expandafter\def\csname n@DomeTdMemoryAVt\endcsname{8.08}
\expandafter\def\csname n@DomeTdMemoryAT\endcsname{15.27}
\expandafter\def\csname n@DomeTdMemoryASm\endcsname{25.42}
\expandafter\def\csname n@DomeTdMemoryAMd\endcsname{39.75}
\expandafter\def\csname n@DomeTdMemoryAVsControl\endcsname{+1.96}
\expandafter\def\csname n@DomeTdMemoryAVsControlAbs\endcsname{1.96}
\expandafter\def\csname n@DomeTdMemoryAVsControlALow\endcsname{+1.83}
\expandafter\def\csname n@DomeTdMemoryAVsControlAHigh\endcsname{+2.10}
\expandafter\def\csname n@DomeTdMemoryAVsControlBLow\endcsname{+1.80}
\expandafter\def\csname n@DomeTdMemoryAVsControlBHigh\endcsname{+2.10}
\expandafter\def\csname n@DomeTdMemoryAVsControlVt\endcsname{+2.80}
\expandafter\def\csname n@DomeTdMemoryAVsControlVtALow\endcsname{+1.52}
\expandafter\def\csname n@DomeTdMemoryAVsControlVtAHigh\endcsname{+5.01}
\expandafter\def\csname n@DomeTdMemoryAVsControlVtBLow\endcsname{+1.92}
\expandafter\def\csname n@DomeTdMemoryAVsControlVtBHigh\endcsname{+4.92}
\expandafter\def\csname n@DomeTdMemoryAVsControlT\endcsname{+2.89}
\expandafter\def\csname n@DomeTdMemoryAVsControlTALow\endcsname{+2.35}
\expandafter\def\csname n@DomeTdMemoryAVsControlTAHigh\endcsname{+3.49}
\expandafter\def\csname n@DomeTdMemoryAVsControlTBLow\endcsname{+2.41}
\expandafter\def\csname n@DomeTdMemoryAVsControlTBHigh\endcsname{+3.42}
\expandafter\def\csname n@DomeTdMemoryAVsControlSm\endcsname{+2.71}
\expandafter\def\csname n@DomeTdMemoryAVsControlSmALow\endcsname{+2.42}
\expandafter\def\csname n@DomeTdMemoryAVsControlSmAHigh\endcsname{+3.08}
\expandafter\def\csname n@DomeTdMemoryAVsControlSmBLow\endcsname{+2.39}
\expandafter\def\csname n@DomeTdMemoryAVsControlSmBHigh\endcsname{+3.04}
\expandafter\def\csname n@DomeTdMemoryAVsControlMd\endcsname{+1.18}
\expandafter\def\csname n@DomeTdMemoryAVsControlMdALow\endcsname{+0.97}
\expandafter\def\csname n@DomeTdMemoryAVsControlMdAHigh\endcsname{+1.39}
\expandafter\def\csname n@DomeTdMemoryAVsControlMdBLow\endcsname{+0.91}
\expandafter\def\csname n@DomeTdMemoryAVsControlMdBHigh\endcsname{+1.39}
\expandafter\def\csname n@DomeTdPlainAAP\endcsname{29.17}
\expandafter\def\csname n@DomeTdPlainAVt\endcsname{8.40}
\expandafter\def\csname n@DomeTdPlainAT\endcsname{15.39}
\expandafter\def\csname n@DomeTdPlainASm\endcsname{25.64}
\expandafter\def\csname n@DomeTdPlainAMd\endcsname{40.05}
\expandafter\def\csname n@DomeTdPlainAVsControl\endcsname{+2.22}
\expandafter\def\csname n@DomeTdPlainAVsControlAbs\endcsname{2.22}
\expandafter\def\csname n@DomeTdPlainAVsControlALow\endcsname{+2.02}
\expandafter\def\csname n@DomeTdPlainAVsControlAHigh\endcsname{+2.37}
\expandafter\def\csname n@DomeTdPlainAVsControlBLow\endcsname{+2.02}
\expandafter\def\csname n@DomeTdPlainAVsControlBHigh\endcsname{+2.36}
\expandafter\def\csname n@DomeTdPlainAVsControlVt\endcsname{+3.12}
\expandafter\def\csname n@DomeTdPlainAVsControlVtALow\endcsname{+1.71}
\expandafter\def\csname n@DomeTdPlainAVsControlVtAHigh\endcsname{+5.45}
\expandafter\def\csname n@DomeTdPlainAVsControlVtBLow\endcsname{+1.85}
\expandafter\def\csname n@DomeTdPlainAVsControlVtBHigh\endcsname{+5.24}
\expandafter\def\csname n@DomeTdPlainAVsControlT\endcsname{+3.00}
\expandafter\def\csname n@DomeTdPlainAVsControlTALow\endcsname{+2.48}
\expandafter\def\csname n@DomeTdPlainAVsControlTAHigh\endcsname{+3.54}
\expandafter\def\csname n@DomeTdPlainAVsControlTBLow\endcsname{+2.37}
\expandafter\def\csname n@DomeTdPlainAVsControlTBHigh\endcsname{+3.63}
\expandafter\def\csname n@DomeTdPlainAVsControlSm\endcsname{+2.92}
\expandafter\def\csname n@DomeTdPlainAVsControlSmALow\endcsname{+2.59}
\expandafter\def\csname n@DomeTdPlainAVsControlSmAHigh\endcsname{+3.29}
\expandafter\def\csname n@DomeTdPlainAVsControlSmBLow\endcsname{+2.59}
\expandafter\def\csname n@DomeTdPlainAVsControlSmBHigh\endcsname{+3.29}
\expandafter\def\csname n@DomeTdPlainAVsControlMd\endcsname{+1.48}
\expandafter\def\csname n@DomeTdPlainAVsControlMdALow\endcsname{+1.20}
\expandafter\def\csname n@DomeTdPlainAVsControlMdAHigh\endcsname{+1.71}
\expandafter\def\csname n@DomeTdPlainAVsControlMdBLow\endcsname{+1.17}
\expandafter\def\csname n@DomeTdPlainAVsControlMdBHigh\endcsname{+1.72}
\expandafter\def\csname n@DomeTdPlainAVsMemory\endcsname{+0.26}
\expandafter\def\csname n@DomeTdPlainAVsMemoryAbs\endcsname{0.26}
\expandafter\def\csname n@DomeTdPlainAVsMemoryALow\endcsname{+0.15}
\expandafter\def\csname n@DomeTdPlainAVsMemoryAHigh\endcsname{+0.35}
\expandafter\def\csname n@DomeTdPlainAVsMemoryBLow\endcsname{+0.15}
\expandafter\def\csname n@DomeTdPlainAVsMemoryBHigh\endcsname{+0.35}
\expandafter\def\csname n@DomeTdPlainAVsMemoryVt\endcsname{+0.31}
\expandafter\def\csname n@DomeTdPlainAVsMemoryVtALow\endcsname{\nm 0.69}
\expandafter\def\csname n@DomeTdPlainAVsMemoryVtAHigh\endcsname{+1.23}
\expandafter\def\csname n@DomeTdPlainAVsMemoryVtBLow\endcsname{\nm 0.77}
\expandafter\def\csname n@DomeTdPlainAVsMemoryVtBHigh\endcsname{+1.02}
\expandafter\def\csname n@DomeTdPlainAVsMemoryT\endcsname{+0.12}
\expandafter\def\csname n@DomeTdPlainAVsMemoryTALow\endcsname{\nm 0.21}
\expandafter\def\csname n@DomeTdPlainAVsMemoryTAHigh\endcsname{+0.41}
\expandafter\def\csname n@DomeTdPlainAVsMemoryTBLow\endcsname{\nm 0.20}
\expandafter\def\csname n@DomeTdPlainAVsMemoryTBHigh\endcsname{+0.49}
\expandafter\def\csname n@DomeTdPlainAVsMemorySm\endcsname{+0.21}
\expandafter\def\csname n@DomeTdPlainAVsMemorySmALow\endcsname{+0.02}
\expandafter\def\csname n@DomeTdPlainAVsMemorySmAHigh\endcsname{+0.40}
\expandafter\def\csname n@DomeTdPlainAVsMemorySmBLow\endcsname{+0.06}
\expandafter\def\csname n@DomeTdPlainAVsMemorySmBHigh\endcsname{+0.40}
\expandafter\def\csname n@DomeTdPlainAVsMemoryMd\endcsname{+0.30}
\expandafter\def\csname n@DomeTdPlainAVsMemoryMdALow\endcsname{+0.12}
\expandafter\def\csname n@DomeTdPlainAVsMemoryMdAHigh\endcsname{+0.51}
\expandafter\def\csname n@DomeTdPlainAVsMemoryMdBLow\endcsname{+0.12}
\expandafter\def\csname n@DomeTdPlainAVsMemoryMdBHigh\endcsname{+0.53}
\expandafter\def\csname n@DomeTdPlainAVsReleased\endcsname{+2.07}
\expandafter\def\csname n@DomeTdPlainAVsReleasedAbs\endcsname{2.07}
\expandafter\def\csname n@DomeTdPlainAVsReleasedALow\endcsname{+1.91}
\expandafter\def\csname n@DomeTdPlainAVsReleasedAHigh\endcsname{+2.25}
\expandafter\def\csname n@DomeTdPlainAVsReleasedBLow\endcsname{+1.88}
\expandafter\def\csname n@DomeTdPlainAVsReleasedBHigh\endcsname{+2.22}
\expandafter\def\csname n@DomeTdPlainAVsReleasedVt\endcsname{+3.00}
\expandafter\def\csname n@DomeTdPlainAVsReleasedVtALow\endcsname{+1.58}
\expandafter\def\csname n@DomeTdPlainAVsReleasedVtAHigh\endcsname{+5.07}
\expandafter\def\csname n@DomeTdPlainAVsReleasedVtBLow\endcsname{+1.68}
\expandafter\def\csname n@DomeTdPlainAVsReleasedVtBHigh\endcsname{+4.99}
\expandafter\def\csname n@DomeTdPlainAVsReleasedT\endcsname{+2.78}
\expandafter\def\csname n@DomeTdPlainAVsReleasedTALow\endcsname{+2.29}
\expandafter\def\csname n@DomeTdPlainAVsReleasedTAHigh\endcsname{+3.33}
\expandafter\def\csname n@DomeTdPlainAVsReleasedTBLow\endcsname{+2.12}
\expandafter\def\csname n@DomeTdPlainAVsReleasedTBHigh\endcsname{+3.50}
\expandafter\def\csname n@DomeTdPlainAVsReleasedSm\endcsname{+2.85}
\expandafter\def\csname n@DomeTdPlainAVsReleasedSmALow\endcsname{+2.50}
\expandafter\def\csname n@DomeTdPlainAVsReleasedSmAHigh\endcsname{+3.19}
\expandafter\def\csname n@DomeTdPlainAVsReleasedSmBLow\endcsname{+2.58}
\expandafter\def\csname n@DomeTdPlainAVsReleasedSmBHigh\endcsname{+3.18}
\expandafter\def\csname n@DomeTdPlainAVsReleasedMd\endcsname{+1.31}
\expandafter\def\csname n@DomeTdPlainAVsReleasedMdALow\endcsname{+1.06}
\expandafter\def\csname n@DomeTdPlainAVsReleasedMdAHigh\endcsname{+1.57}
\expandafter\def\csname n@DomeTdPlainAVsReleasedMdBLow\endcsname{+1.02}
\expandafter\def\csname n@DomeTdPlainAVsReleasedMdBHigh\endcsname{+1.59}
\expandafter\def\csname n@DomeTdPassShareA\endcsname{13}
\expandafter\def\csname n@DomeTdNativeBAP\endcsname{26.96}
\expandafter\def\csname n@DomeTdNativeBVt\endcsname{5.34}
\expandafter\def\csname n@DomeTdNativeBT\endcsname{12.41}
\expandafter\def\csname n@DomeTdNativeBSm\endcsname{22.68}
\expandafter\def\csname n@DomeTdNativeBMd\endcsname{38.62}
\expandafter\def\csname n@DomeTdMemoryBAP\endcsname{28.99}
\expandafter\def\csname n@DomeTdMemoryBVt\endcsname{8.33}
\expandafter\def\csname n@DomeTdMemoryBT\endcsname{15.43}
\expandafter\def\csname n@DomeTdMemoryBSm\endcsname{25.31}
\expandafter\def\csname n@DomeTdMemoryBMd\endcsname{39.89}
\expandafter\def\csname n@DomeTdMemoryBVsControl\endcsname{+2.03}
\expandafter\def\csname n@DomeTdMemoryBVsControlAbs\endcsname{2.03}
\expandafter\def\csname n@DomeTdMemoryBVsControlALow\endcsname{+1.86}
\expandafter\def\csname n@DomeTdMemoryBVsControlAHigh\endcsname{+2.15}
\expandafter\def\csname n@DomeTdMemoryBVsControlBLow\endcsname{+1.84}
\expandafter\def\csname n@DomeTdMemoryBVsControlBHigh\endcsname{+2.17}
\expandafter\def\csname n@DomeTdMemoryBVsControlVt\endcsname{+3.00}
\expandafter\def\csname n@DomeTdMemoryBVsControlVtALow\endcsname{+1.80}
\expandafter\def\csname n@DomeTdMemoryBVsControlVtAHigh\endcsname{+5.23}
\expandafter\def\csname n@DomeTdMemoryBVsControlVtBLow\endcsname{+1.85}
\expandafter\def\csname n@DomeTdMemoryBVsControlVtBHigh\endcsname{+4.83}
\expandafter\def\csname n@DomeTdMemoryBVsControlT\endcsname{+3.02}
\expandafter\def\csname n@DomeTdMemoryBVsControlTALow\endcsname{+2.51}
\expandafter\def\csname n@DomeTdMemoryBVsControlTAHigh\endcsname{+3.55}
\expandafter\def\csname n@DomeTdMemoryBVsControlTBLow\endcsname{+2.52}
\expandafter\def\csname n@DomeTdMemoryBVsControlTBHigh\endcsname{+3.53}
\expandafter\def\csname n@DomeTdMemoryBVsControlSm\endcsname{+2.63}
\expandafter\def\csname n@DomeTdMemoryBVsControlSmALow\endcsname{+2.32}
\expandafter\def\csname n@DomeTdMemoryBVsControlSmAHigh\endcsname{+2.94}
\expandafter\def\csname n@DomeTdMemoryBVsControlSmBLow\endcsname{+2.34}
\expandafter\def\csname n@DomeTdMemoryBVsControlSmBHigh\endcsname{+2.93}
\expandafter\def\csname n@DomeTdMemoryBVsControlMd\endcsname{+1.28}
\expandafter\def\csname n@DomeTdMemoryBVsControlMdALow\endcsname{+1.05}
\expandafter\def\csname n@DomeTdMemoryBVsControlMdAHigh\endcsname{+1.44}
\expandafter\def\csname n@DomeTdMemoryBVsControlMdBLow\endcsname{+0.99}
\expandafter\def\csname n@DomeTdMemoryBVsControlMdBHigh\endcsname{+1.50}
\expandafter\def\csname n@DomeTdPlainBAP\endcsname{29.17}
\expandafter\def\csname n@DomeTdPlainBVt\endcsname{8.53}
\expandafter\def\csname n@DomeTdPlainBT\endcsname{15.42}
\expandafter\def\csname n@DomeTdPlainBSm\endcsname{25.56}
\expandafter\def\csname n@DomeTdPlainBMd\endcsname{40.05}
\expandafter\def\csname n@DomeTdPlainBVsControl\endcsname{+2.21}
\expandafter\def\csname n@DomeTdPlainBVsControlAbs\endcsname{2.21}
\expandafter\def\csname n@DomeTdPlainBVsControlALow\endcsname{+2.01}
\expandafter\def\csname n@DomeTdPlainBVsControlAHigh\endcsname{+2.38}
\expandafter\def\csname n@DomeTdPlainBVsControlBLow\endcsname{+2.05}
\expandafter\def\csname n@DomeTdPlainBVsControlBHigh\endcsname{+2.38}
\expandafter\def\csname n@DomeTdPlainBVsControlVt\endcsname{+3.19}
\expandafter\def\csname n@DomeTdPlainBVsControlVtALow\endcsname{+1.65}
\expandafter\def\csname n@DomeTdPlainBVsControlVtAHigh\endcsname{+5.72}
\expandafter\def\csname n@DomeTdPlainBVsControlVtBLow\endcsname{+1.93}
\expandafter\def\csname n@DomeTdPlainBVsControlVtBHigh\endcsname{+5.44}
\expandafter\def\csname n@DomeTdPlainBVsControlT\endcsname{+3.02}
\expandafter\def\csname n@DomeTdPlainBVsControlTALow\endcsname{+2.43}
\expandafter\def\csname n@DomeTdPlainBVsControlTAHigh\endcsname{+3.65}
\expandafter\def\csname n@DomeTdPlainBVsControlTBLow\endcsname{+2.41}
\expandafter\def\csname n@DomeTdPlainBVsControlTBHigh\endcsname{+3.74}
\expandafter\def\csname n@DomeTdPlainBVsControlSm\endcsname{+2.88}
\expandafter\def\csname n@DomeTdPlainBVsControlSmALow\endcsname{+2.56}
\expandafter\def\csname n@DomeTdPlainBVsControlSmAHigh\endcsname{+3.18}
\expandafter\def\csname n@DomeTdPlainBVsControlSmBLow\endcsname{+2.56}
\expandafter\def\csname n@DomeTdPlainBVsControlSmBHigh\endcsname{+3.24}
\expandafter\def\csname n@DomeTdPlainBVsControlMd\endcsname{+1.44}
\expandafter\def\csname n@DomeTdPlainBVsControlMdALow\endcsname{+1.16}
\expandafter\def\csname n@DomeTdPlainBVsControlMdAHigh\endcsname{+1.67}
\expandafter\def\csname n@DomeTdPlainBVsControlMdBLow\endcsname{+1.10}
\expandafter\def\csname n@DomeTdPlainBVsControlMdBHigh\endcsname{+1.65}
\expandafter\def\csname n@DomeTdPlainBVsMemory\endcsname{+0.18}
\expandafter\def\csname n@DomeTdPlainBVsMemoryAbs\endcsname{0.18}
\expandafter\def\csname n@DomeTdPlainBVsMemoryALow\endcsname{+0.08}
\expandafter\def\csname n@DomeTdPlainBVsMemoryAHigh\endcsname{+0.29}
\expandafter\def\csname n@DomeTdPlainBVsMemoryBLow\endcsname{+0.09}
\expandafter\def\csname n@DomeTdPlainBVsMemoryBHigh\endcsname{+0.30}
\expandafter\def\csname n@DomeTdPlainBVsMemoryVt\endcsname{+0.20}
\expandafter\def\csname n@DomeTdPlainBVsMemoryVtALow\endcsname{\nm 0.48}
\expandafter\def\csname n@DomeTdPlainBVsMemoryVtAHigh\endcsname{+0.98}
\expandafter\def\csname n@DomeTdPlainBVsMemoryVtBLow\endcsname{\nm 0.64}
\expandafter\def\csname n@DomeTdPlainBVsMemoryVtBHigh\endcsname{+1.01}
\expandafter\def\csname n@DomeTdPlainBVsMemoryT\endcsname{\nm 0.00}
\expandafter\def\csname n@DomeTdPlainBVsMemoryTALow\endcsname{\nm 0.37}
\expandafter\def\csname n@DomeTdPlainBVsMemoryTAHigh\endcsname{+0.37}
\expandafter\def\csname n@DomeTdPlainBVsMemoryTBLow\endcsname{\nm 0.30}
\expandafter\def\csname n@DomeTdPlainBVsMemoryTBHigh\endcsname{+0.41}
\expandafter\def\csname n@DomeTdPlainBVsMemorySm\endcsname{+0.25}
\expandafter\def\csname n@DomeTdPlainBVsMemorySmALow\endcsname{+0.10}
\expandafter\def\csname n@DomeTdPlainBVsMemorySmAHigh\endcsname{+0.42}
\expandafter\def\csname n@DomeTdPlainBVsMemorySmBLow\endcsname{+0.09}
\expandafter\def\csname n@DomeTdPlainBVsMemorySmBHigh\endcsname{+0.44}
\expandafter\def\csname n@DomeTdPlainBVsMemoryMd\endcsname{+0.16}
\expandafter\def\csname n@DomeTdPlainBVsMemoryMdALow\endcsname{\nm 0.05}
\expandafter\def\csname n@DomeTdPlainBVsMemoryMdAHigh\endcsname{+0.39}
\expandafter\def\csname n@DomeTdPlainBVsMemoryMdBLow\endcsname{\nm 0.02}
\expandafter\def\csname n@DomeTdPlainBVsMemoryMdBHigh\endcsname{+0.38}
\expandafter\def\csname n@DomeTdPlainBVsReleased\endcsname{+2.07}
\expandafter\def\csname n@DomeTdPlainBVsReleasedAbs\endcsname{2.07}
\expandafter\def\csname n@DomeTdPlainBVsReleasedALow\endcsname{+1.91}
\expandafter\def\csname n@DomeTdPlainBVsReleasedAHigh\endcsname{+2.25}
\expandafter\def\csname n@DomeTdPlainBVsReleasedBLow\endcsname{+1.89}
\expandafter\def\csname n@DomeTdPlainBVsReleasedBHigh\endcsname{+2.24}
\expandafter\def\csname n@DomeTdPlainBVsReleasedVt\endcsname{+3.13}
\expandafter\def\csname n@DomeTdPlainBVsReleasedVtALow\endcsname{+1.68}
\expandafter\def\csname n@DomeTdPlainBVsReleasedVtAHigh\endcsname{+5.43}
\expandafter\def\csname n@DomeTdPlainBVsReleasedVtBLow\endcsname{+1.90}
\expandafter\def\csname n@DomeTdPlainBVsReleasedVtBHigh\endcsname{+5.22}
\expandafter\def\csname n@DomeTdPlainBVsReleasedT\endcsname{+2.81}
\expandafter\def\csname n@DomeTdPlainBVsReleasedTALow\endcsname{+2.26}
\expandafter\def\csname n@DomeTdPlainBVsReleasedTAHigh\endcsname{+3.44}
\expandafter\def\csname n@DomeTdPlainBVsReleasedTBLow\endcsname{+2.18}
\expandafter\def\csname n@DomeTdPlainBVsReleasedTBHigh\endcsname{+3.54}
\expandafter\def\csname n@DomeTdPlainBVsReleasedSm\endcsname{+2.78}
\expandafter\def\csname n@DomeTdPlainBVsReleasedSmALow\endcsname{+2.44}
\expandafter\def\csname n@DomeTdPlainBVsReleasedSmAHigh\endcsname{+3.05}
\expandafter\def\csname n@DomeTdPlainBVsReleasedSmBLow\endcsname{+2.49}
\expandafter\def\csname n@DomeTdPlainBVsReleasedSmBHigh\endcsname{+3.12}
\expandafter\def\csname n@DomeTdPlainBVsReleasedMd\endcsname{+1.31}
\expandafter\def\csname n@DomeTdPlainBVsReleasedMdALow\endcsname{+1.01}
\expandafter\def\csname n@DomeTdPlainBVsReleasedMdAHigh\endcsname{+1.56}
\expandafter\def\csname n@DomeTdPlainBVsReleasedMdBLow\endcsname{+0.96}
\expandafter\def\csname n@DomeTdPlainBVsReleasedMdBHigh\endcsname{+1.56}
\expandafter\def\csname n@DomeTdPassShareB\endcsname{9}
\expandafter\def\csname n@DomeMemoryAVsControlEnvLow\endcsname{+1.80}
\expandafter\def\csname n@DomeMemoryAVsControlEnvHigh\endcsname{+2.10}
\expandafter\def\csname n@DomeMemoryAVsControlVtEnvLow\endcsname{+1.52}
\expandafter\def\csname n@DomeMemoryAVsControlVtEnvHigh\endcsname{+5.01}
\expandafter\def\csname n@DomeMemoryAVsControlTEnvLow\endcsname{+2.35}
\expandafter\def\csname n@DomeMemoryAVsControlTEnvHigh\endcsname{+3.49}
\expandafter\def\csname n@DomeMemoryAVsControlSmEnvLow\endcsname{+2.39}
\expandafter\def\csname n@DomeMemoryAVsControlSmEnvHigh\endcsname{+3.08}
\expandafter\def\csname n@DomeMemoryAVsControlMdEnvLow\endcsname{+0.91}
\expandafter\def\csname n@DomeMemoryAVsControlMdEnvHigh\endcsname{+1.39}
\expandafter\def\csname n@DomeMemoryAVsReleasedEnvLow\endcsname{+1.64}
\expandafter\def\csname n@DomeMemoryAVsReleasedEnvHigh\endcsname{+1.98}
\expandafter\def\csname n@DomeMemoryAVsReleasedVtEnvLow\endcsname{+1.46}
\expandafter\def\csname n@DomeMemoryAVsReleasedVtEnvHigh\endcsname{+4.58}
\expandafter\def\csname n@DomeMemoryAVsReleasedTEnvLow\endcsname{+2.14}
\expandafter\def\csname n@DomeMemoryAVsReleasedTEnvHigh\endcsname{+3.26}
\expandafter\def\csname n@DomeMemoryAVsReleasedSmEnvLow\endcsname{+2.32}
\expandafter\def\csname n@DomeMemoryAVsReleasedSmEnvHigh\endcsname{+3.01}
\expandafter\def\csname n@DomeMemoryAVsReleasedMdEnvLow\endcsname{+0.71}
\expandafter\def\csname n@DomeMemoryAVsReleasedMdEnvHigh\endcsname{+1.25}
\expandafter\def\csname n@DomeTdPlainAVsControlEnvLow\endcsname{+2.02}
\expandafter\def\csname n@DomeTdPlainAVsControlEnvHigh\endcsname{+2.37}
\expandafter\def\csname n@DomeTdPlainAVsControlVtEnvLow\endcsname{+1.71}
\expandafter\def\csname n@DomeTdPlainAVsControlVtEnvHigh\endcsname{+5.45}
\expandafter\def\csname n@DomeTdPlainAVsControlTEnvLow\endcsname{+2.37}
\expandafter\def\csname n@DomeTdPlainAVsControlTEnvHigh\endcsname{+3.63}
\expandafter\def\csname n@DomeTdPlainAVsControlSmEnvLow\endcsname{+2.59}
\expandafter\def\csname n@DomeTdPlainAVsControlSmEnvHigh\endcsname{+3.29}
\expandafter\def\csname n@DomeTdPlainAVsControlMdEnvLow\endcsname{+1.17}
\expandafter\def\csname n@DomeTdPlainAVsControlMdEnvHigh\endcsname{+1.72}
\expandafter\def\csname n@DomeTdPlainAVsReleasedEnvLow\endcsname{+1.88}
\expandafter\def\csname n@DomeTdPlainAVsReleasedEnvHigh\endcsname{+2.25}
\expandafter\def\csname n@DomeTdPlainAVsReleasedVtEnvLow\endcsname{+1.58}
\expandafter\def\csname n@DomeTdPlainAVsReleasedVtEnvHigh\endcsname{+5.07}
\expandafter\def\csname n@DomeTdPlainAVsReleasedTEnvLow\endcsname{+2.12}
\expandafter\def\csname n@DomeTdPlainAVsReleasedTEnvHigh\endcsname{+3.50}
\expandafter\def\csname n@DomeTdPlainAVsReleasedSmEnvLow\endcsname{+2.50}
\expandafter\def\csname n@DomeTdPlainAVsReleasedSmEnvHigh\endcsname{+3.19}
\expandafter\def\csname n@DomeTdPlainAVsReleasedMdEnvLow\endcsname{+1.02}
\expandafter\def\csname n@DomeTdPlainAVsReleasedMdEnvHigh\endcsname{+1.59}
\expandafter\def\csname n@DomeTdPlainAVsMemoryEnvLow\endcsname{+0.15}
\expandafter\def\csname n@DomeTdPlainAVsMemoryEnvHigh\endcsname{+0.35}
\expandafter\def\csname n@DomeTdPlainAVsMemoryVtEnvLow\endcsname{\nm 0.77}
\expandafter\def\csname n@DomeTdPlainAVsMemoryVtEnvHigh\endcsname{+1.23}
\expandafter\def\csname n@DomeTdPlainAVsMemoryTEnvLow\endcsname{\nm 0.21}
\expandafter\def\csname n@DomeTdPlainAVsMemoryTEnvHigh\endcsname{+0.49}
\expandafter\def\csname n@DomeTdPlainAVsMemorySmEnvLow\endcsname{+0.02}
\expandafter\def\csname n@DomeTdPlainAVsMemorySmEnvHigh\endcsname{+0.40}
\expandafter\def\csname n@DomeTdPlainAVsMemoryMdEnvLow\endcsname{+0.12}
\expandafter\def\csname n@DomeTdPlainAVsMemoryMdEnvHigh\endcsname{+0.53}
\expandafter\def\csname n@DomeMemoryBVsControlEnvLow\endcsname{+1.84}
\expandafter\def\csname n@DomeMemoryBVsControlEnvHigh\endcsname{+2.17}
\expandafter\def\csname n@DomeMemoryBVsControlVtEnvLow\endcsname{+1.80}
\expandafter\def\csname n@DomeMemoryBVsControlVtEnvHigh\endcsname{+5.23}
\expandafter\def\csname n@DomeMemoryBVsControlTEnvLow\endcsname{+2.51}
\expandafter\def\csname n@DomeMemoryBVsControlTEnvHigh\endcsname{+3.55}
\expandafter\def\csname n@DomeMemoryBVsControlSmEnvLow\endcsname{+2.32}
\expandafter\def\csname n@DomeMemoryBVsControlSmEnvHigh\endcsname{+2.94}
\expandafter\def\csname n@DomeMemoryBVsControlMdEnvLow\endcsname{+0.99}
\expandafter\def\csname n@DomeMemoryBVsControlMdEnvHigh\endcsname{+1.50}
\expandafter\def\csname n@DomeMemoryBVsReleasedEnvLow\endcsname{+1.68}
\expandafter\def\csname n@DomeMemoryBVsReleasedEnvHigh\endcsname{+2.03}
\expandafter\def\csname n@DomeMemoryBVsReleasedVtEnvLow\endcsname{+1.76}
\expandafter\def\csname n@DomeMemoryBVsReleasedVtEnvHigh\endcsname{+4.87}
\expandafter\def\csname n@DomeMemoryBVsReleasedTEnvLow\endcsname{+2.30}
\expandafter\def\csname n@DomeMemoryBVsReleasedTEnvHigh\endcsname{+3.30}
\expandafter\def\csname n@DomeMemoryBVsReleasedSmEnvLow\endcsname{+2.21}
\expandafter\def\csname n@DomeMemoryBVsReleasedSmEnvHigh\endcsname{+2.82}
\expandafter\def\csname n@DomeMemoryBVsReleasedMdEnvLow\endcsname{+0.83}
\expandafter\def\csname n@DomeMemoryBVsReleasedMdEnvHigh\endcsname{+1.40}
\expandafter\def\csname n@DomeTdPlainBVsControlEnvLow\endcsname{+2.01}
\expandafter\def\csname n@DomeTdPlainBVsControlEnvHigh\endcsname{+2.38}
\expandafter\def\csname n@DomeTdPlainBVsControlVtEnvLow\endcsname{+1.65}
\expandafter\def\csname n@DomeTdPlainBVsControlVtEnvHigh\endcsname{+5.72}
\expandafter\def\csname n@DomeTdPlainBVsControlTEnvLow\endcsname{+2.41}
\expandafter\def\csname n@DomeTdPlainBVsControlTEnvHigh\endcsname{+3.74}
\expandafter\def\csname n@DomeTdPlainBVsControlSmEnvLow\endcsname{+2.56}
\expandafter\def\csname n@DomeTdPlainBVsControlSmEnvHigh\endcsname{+3.24}
\expandafter\def\csname n@DomeTdPlainBVsControlMdEnvLow\endcsname{+1.10}
\expandafter\def\csname n@DomeTdPlainBVsControlMdEnvHigh\endcsname{+1.67}
\expandafter\def\csname n@DomeTdPlainBVsReleasedEnvLow\endcsname{+1.89}
\expandafter\def\csname n@DomeTdPlainBVsReleasedEnvHigh\endcsname{+2.25}
\expandafter\def\csname n@DomeTdPlainBVsReleasedVtEnvLow\endcsname{+1.68}
\expandafter\def\csname n@DomeTdPlainBVsReleasedVtEnvHigh\endcsname{+5.43}
\expandafter\def\csname n@DomeTdPlainBVsReleasedTEnvLow\endcsname{+2.18}
\expandafter\def\csname n@DomeTdPlainBVsReleasedTEnvHigh\endcsname{+3.54}
\expandafter\def\csname n@DomeTdPlainBVsReleasedSmEnvLow\endcsname{+2.44}
\expandafter\def\csname n@DomeTdPlainBVsReleasedSmEnvHigh\endcsname{+3.12}
\expandafter\def\csname n@DomeTdPlainBVsReleasedMdEnvLow\endcsname{+0.96}
\expandafter\def\csname n@DomeTdPlainBVsReleasedMdEnvHigh\endcsname{+1.56}
\expandafter\def\csname n@DomeTdPlainBVsMemoryEnvLow\endcsname{+0.08}
\expandafter\def\csname n@DomeTdPlainBVsMemoryEnvHigh\endcsname{+0.30}
\expandafter\def\csname n@DomeTdPlainBVsMemoryVtEnvLow\endcsname{\nm 0.64}
\expandafter\def\csname n@DomeTdPlainBVsMemoryVtEnvHigh\endcsname{+1.01}
\expandafter\def\csname n@DomeTdPlainBVsMemoryTEnvLow\endcsname{\nm 0.37}
\expandafter\def\csname n@DomeTdPlainBVsMemoryTEnvHigh\endcsname{+0.41}
\expandafter\def\csname n@DomeTdPlainBVsMemorySmEnvLow\endcsname{+0.09}
\expandafter\def\csname n@DomeTdPlainBVsMemorySmEnvHigh\endcsname{+0.44}
\expandafter\def\csname n@DomeTdPlainBVsMemoryMdEnvLow\endcsname{\nm 0.05}
\expandafter\def\csname n@DomeTdPlainBVsMemoryMdEnvHigh\endcsname{+0.39}
\expandafter\def\csname n@LatPlainMinusMemoryB1\endcsname{10.8}
\expandafter\def\csname n@LatPlainMinusMemoryB32\endcsname{0.4}
\expandafter\def\csname n@LatSelectedMinusPlainB1\endcsname{3.5}
\expandafter\def\csname n@LatSelectedMinusPlainB32\endcsname{4.5}
\expandafter\def\csname n@LatMemoryB1Ratio\endcsname{2.7}
\expandafter\def\csname n@LatMemoryB32Ratio\endcsname{2.0}
\expandafter\def\csname n@LatPlainB1Ratio\endcsname{3.3}
\expandafter\def\csname n@LatPlainB32Ratio\endcsname{2.0}
\expandafter\def\csname n@LatSelectedB1Ratio\endcsname{3.5}
\expandafter\def\csname n@LatSelectedB32Ratio\endcsname{2.5}
\expandafter\def\csname n@LatLazyFourB1Ratio\endcsname{2.5}
\expandafter\def\csname n@LatLazyFourB32Ratio\endcsname{1.9}
\expandafter\def\csname n@LatPlainMinusCropsB1\endcsname{9.1}
\expandafter\def\csname n@LatCropsMinusPlainB32\endcsname{5.8}
\expandafter\def\csname n@LatCropsMinusMemoryB1\endcsname{1.7}
\expandafter\def\csname n@LatCropsMinusMemoryB32\endcsname{6.2}
\expandafter\def\csname n@GflCropsSaved\endcsname{4.59}
\expandafter\def\csname n@GflCropsSavedPct\endcsname{36}
\expandafter\def\csname n@GflLazyFourSaved\endcsname{3.78}
\expandafter\def\csname n@GflLazyFourSavedPct\endcsname{48}
\expandafter\def\csname n@LatLazyFourSavedB1\endcsname{3.2}
\expandafter\def\csname n@LatLazyFourSavedB1Pct\endcsname{7}
\expandafter\def\csname n@LatLazyFourSavedB32\endcsname{1.2}
\expandafter\def\csname n@LatLazyFourSavedB32Pct\endcsname{6}
\expandafter\def\csname n@Uniform640Size\endcsname{640}
\expandafter\def\csname n@Uniform832Size\endcsname{832}
\expandafter\def\csname n@SharedShortSeedCAP50\endcsname{48.70}
\expandafter\def\csname n@SharedShortSeedCAP75\endcsname{36.37}
\expandafter\def\csname n@SharedShortSeedCAP_small\endcsname{18.43}
\expandafter\def\csname n@SharedShortSeedCAP_medium\endcsname{36.76}
\expandafter\def\csname n@SharedShortSeedCAP_large\endcsname{48.49}
\expandafter\def\csname n@SelfShortSeedCAP50\endcsname{49.42}
\expandafter\def\csname n@SelfShortSeedCAP75\endcsname{36.26}
\expandafter\def\csname n@SelfShortSeedCAP_small\endcsname{18.50}
\expandafter\def\csname n@SelfShortSeedCAP_medium\endcsname{37.04}
\expandafter\def\csname n@SelfShortSeedCAP_large\endcsname{48.78}
\expandafter\def\csname n@Uniform640AP\endcsname{31.79}
\expandafter\def\csname n@Uniform640APS\endcsname{16.57}
\expandafter\def\csname n@Uniform640APM\endcsname{35.51}
\expandafter\def\csname n@Uniform640APL\endcsname{43.11}
\expandafter\def\csname n@Uniform832AP\endcsname{30.02}
\expandafter\def\csname n@Uniform832APS\endcsname{20.38}
\expandafter\def\csname n@Uniform832APM\endcsname{34.72}
\expandafter\def\csname n@Uniform832APL\endcsname{36.71}
\expandafter\def\csname n@Uniform640BAP\endcsname{31.78}
\expandafter\def\csname n@Uniform640BAPS\endcsname{16.63}
\expandafter\def\csname n@Uniform640BAPM\endcsname{35.54}
\expandafter\def\csname n@Uniform640BAPL\endcsname{43.01}
\expandafter\def\csname n@Uniform832BAP\endcsname{29.98}
\expandafter\def\csname n@Uniform832BAPS\endcsname{20.35}
\expandafter\def\csname n@Uniform832BAPM\endcsname{34.66}
\expandafter\def\csname n@Uniform832BAPL\endcsname{36.60}
\expandafter\def\csname n@Uniform640CAP\endcsname{31.76}
\expandafter\def\csname n@Uniform640CAPS\endcsname{16.63}
\expandafter\def\csname n@Uniform640CAPM\endcsname{35.48}
\expandafter\def\csname n@Uniform640CAPL\endcsname{42.96}
\expandafter\def\csname n@Uniform832CAP\endcsname{30.02}
\expandafter\def\csname n@Uniform832CAPS\endcsname{20.40}
\expandafter\def\csname n@Uniform832CAPM\endcsname{34.72}
\expandafter\def\csname n@Uniform832CAPL\endcsname{36.81}
\expandafter\def\csname n@Uniform640LAP\endcsname{31.88}
\expandafter\def\csname n@Uniform640LAPS\endcsname{16.62}
\expandafter\def\csname n@Uniform640LAPM\endcsname{35.64}
\expandafter\def\csname n@Uniform640LAPL\endcsname{43.23}
\expandafter\def\csname n@Uniform832LAP\endcsname{30.32}
\expandafter\def\csname n@Uniform832LAPS\endcsname{20.36}
\expandafter\def\csname n@Uniform832LAPM\endcsname{34.84}
\expandafter\def\csname n@Uniform832LAPL\endcsname{37.39}
\expandafter\def\csname n@Uniform640HAP\endcsname{31.90}
\expandafter\def\csname n@Uniform640HAPS\endcsname{16.65}
\expandafter\def\csname n@Uniform640HAPM\endcsname{35.68}
\expandafter\def\csname n@Uniform640HAPL\endcsname{43.49}
\expandafter\def\csname n@Uniform832HAP\endcsname{30.48}
\expandafter\def\csname n@Uniform832HAPS\endcsname{20.36}
\expandafter\def\csname n@Uniform832HAPM\endcsname{34.97}
\expandafter\def\csname n@Uniform832HAPL\endcsname{37.56}
\expandafter\def\csname n@Uniform640HBAP\endcsname{31.90}
\expandafter\def\csname n@Uniform640HBAPS\endcsname{16.66}
\expandafter\def\csname n@Uniform640HBAPM\endcsname{35.67}
\expandafter\def\csname n@Uniform640HBAPL\endcsname{43.37}
\expandafter\def\csname n@Uniform832HBAP\endcsname{30.48}
\expandafter\def\csname n@Uniform832HBAPS\endcsname{20.38}
\expandafter\def\csname n@Uniform832HBAPM\endcsname{34.96}
\expandafter\def\csname n@Uniform832HBAPL\endcsname{37.63}
\expandafter\def\csname n@Uniform640HCAP\endcsname{31.89}
\expandafter\def\csname n@Uniform640HCAPS\endcsname{16.72}
\expandafter\def\csname n@Uniform640HCAPM\endcsname{35.63}
\expandafter\def\csname n@Uniform640HCAPL\endcsname{43.35}
\expandafter\def\csname n@Uniform832HCAP\endcsname{30.43}
\expandafter\def\csname n@Uniform832HCAPS\endcsname{20.36}
\expandafter\def\csname n@Uniform832HCAPM\endcsname{34.92}
\expandafter\def\csname n@Uniform832HCAPL\endcsname{37.29}
\expandafter\def\csname n@Uniform640SeedGap\endcsname{0.01}
\expandafter\def\csname n@Uniform832SeedGap\endcsname{0.03}
\expandafter\def\csname n@Uniform640VsNative\endcsname{+0.80}
\expandafter\def\csname n@Uniform640VsNativeAbs\endcsname{0.80}
\expandafter\def\csname n@Uniform640VsNativeALow\endcsname{+0.37}
\expandafter\def\csname n@Uniform640VsNativeAHigh\endcsname{+1.24}
\expandafter\def\csname n@Uniform640VsNativeBLow\endcsname{+0.28}
\expandafter\def\csname n@Uniform640VsNativeBHigh\endcsname{+1.24}
\expandafter\def\csname n@Uniform640VsNativeS\endcsname{+3.50}
\expandafter\def\csname n@Uniform640VsNativeM\endcsname{+1.53}
\expandafter\def\csname n@Uniform640VsNativeL\endcsname{\nm 5.45}
\expandafter\def\csname n@Uniform640VsNativeLAbs\endcsname{5.45}
\expandafter\def\csname n@Uniform640VsShared\endcsname{\nm 1.88}
\expandafter\def\csname n@Uniform640VsSharedAbs\endcsname{1.88}
\expandafter\def\csname n@Uniform640VsSharedALow\endcsname{\nm 2.28}
\expandafter\def\csname n@Uniform640VsSharedAHigh\endcsname{\nm 1.47}
\expandafter\def\csname n@Uniform640VsSharedBLow\endcsname{\nm 2.38}
\expandafter\def\csname n@Uniform640VsSharedBHigh\endcsname{\nm 1.51}
\expandafter\def\csname n@Uniform640VsSharedS\endcsname{\nm 1.82}
\expandafter\def\csname n@Uniform640VsSharedM\endcsname{\nm 1.32}
\expandafter\def\csname n@Uniform640VsSharedL\endcsname{\nm 5.71}
\expandafter\def\csname n@Uniform640VsSharedLAbs\endcsname{5.71}
\expandafter\def\csname n@Uniform640VsSelf\endcsname{\nm 2.10}
\expandafter\def\csname n@Uniform640VsSelfAbs\endcsname{2.10}
\expandafter\def\csname n@Uniform640VsSelfALow\endcsname{\nm 2.47}
\expandafter\def\csname n@Uniform640VsSelfAHigh\endcsname{\nm 1.74}
\expandafter\def\csname n@Uniform640VsSelfBLow\endcsname{\nm 2.61}
\expandafter\def\csname n@Uniform640VsSelfBHigh\endcsname{\nm 1.76}
\expandafter\def\csname n@Uniform640VsSelfS\endcsname{\nm 1.89}
\expandafter\def\csname n@Uniform640VsSelfM\endcsname{\nm 1.57}
\expandafter\def\csname n@Uniform640VsSelfL\endcsname{\nm 5.47}
\expandafter\def\csname n@Uniform640VsSelfLAbs\endcsname{5.47}
\expandafter\def\csname n@Uniform832VsNative\endcsname{\nm 0.97}
\expandafter\def\csname n@Uniform832VsNativeAbs\endcsname{0.97}
\expandafter\def\csname n@Uniform832VsNativeALow\endcsname{\nm 1.44}
\expandafter\def\csname n@Uniform832VsNativeAHigh\endcsname{\nm 0.46}
\expandafter\def\csname n@Uniform832VsNativeBLow\endcsname{\nm 1.54}
\expandafter\def\csname n@Uniform832VsNativeBHigh\endcsname{\nm 0.49}
\expandafter\def\csname n@Uniform832VsNativeS\endcsname{+7.31}
\expandafter\def\csname n@Uniform832VsNativeM\endcsname{+0.75}
\expandafter\def\csname n@Uniform832VsNativeL\endcsname{\nm 11.85}
\expandafter\def\csname n@Uniform832VsNativeLAbs\endcsname{11.85}
\expandafter\def\csname n@Uniform832VsShared\endcsname{\nm 3.65}
\expandafter\def\csname n@Uniform832VsSharedAbs\endcsname{3.65}
\expandafter\def\csname n@Uniform832VsSharedALow\endcsname{\nm 4.10}
\expandafter\def\csname n@Uniform832VsSharedAHigh\endcsname{\nm 3.14}
\expandafter\def\csname n@Uniform832VsSharedBLow\endcsname{\nm 4.24}
\expandafter\def\csname n@Uniform832VsSharedBHigh\endcsname{\nm 3.16}
\expandafter\def\csname n@Uniform832VsSharedS\endcsname{+1.99}
\expandafter\def\csname n@Uniform832VsSharedM\endcsname{\nm 2.10}
\expandafter\def\csname n@Uniform832VsSharedL\endcsname{\nm 12.11}
\expandafter\def\csname n@Uniform832VsSharedLAbs\endcsname{12.11}
\expandafter\def\csname n@Uniform832VsSelf\endcsname{\nm 3.87}
\expandafter\def\csname n@Uniform832VsSelfAbs\endcsname{3.87}
\expandafter\def\csname n@Uniform832VsSelfALow\endcsname{\nm 4.32}
\expandafter\def\csname n@Uniform832VsSelfAHigh\endcsname{\nm 3.37}
\expandafter\def\csname n@Uniform832VsSelfBLow\endcsname{\nm 4.43}
\expandafter\def\csname n@Uniform832VsSelfBHigh\endcsname{\nm 3.39}
\expandafter\def\csname n@Uniform832VsSelfS\endcsname{+1.92}
\expandafter\def\csname n@Uniform832VsSelfM\endcsname{\nm 2.35}
\expandafter\def\csname n@Uniform832VsSelfL\endcsname{\nm 11.87}
\expandafter\def\csname n@Uniform832VsSelfLAbs\endcsname{11.87}
\expandafter\def\csname n@Uniform640BVsNative\endcsname{+0.79}
\expandafter\def\csname n@Uniform640BVsNativeAbs\endcsname{0.79}
\expandafter\def\csname n@Uniform640BVsNativeALow\endcsname{+0.39}
\expandafter\def\csname n@Uniform640BVsNativeAHigh\endcsname{+1.23}
\expandafter\def\csname n@Uniform640BVsNativeBLow\endcsname{+0.27}
\expandafter\def\csname n@Uniform640BVsNativeBHigh\endcsname{+1.22}
\expandafter\def\csname n@Uniform640BVsNativeS\endcsname{+3.56}
\expandafter\def\csname n@Uniform640BVsNativeM\endcsname{+1.57}
\expandafter\def\csname n@Uniform640BVsNativeL\endcsname{\nm 5.55}
\expandafter\def\csname n@Uniform640BVsNativeLAbs\endcsname{5.55}
\expandafter\def\csname n@Uniform640BVsShared\endcsname{\nm 1.83}
\expandafter\def\csname n@Uniform640BVsSharedAbs\endcsname{1.83}
\expandafter\def\csname n@Uniform640BVsSharedALow\endcsname{\nm 2.26}
\expandafter\def\csname n@Uniform640BVsSharedAHigh\endcsname{\nm 1.41}
\expandafter\def\csname n@Uniform640BVsSharedBLow\endcsname{\nm 2.33}
\expandafter\def\csname n@Uniform640BVsSharedBHigh\endcsname{\nm 1.45}
\expandafter\def\csname n@Uniform640BVsSharedS\endcsname{\nm 1.78}
\expandafter\def\csname n@Uniform640BVsSharedM\endcsname{\nm 1.24}
\expandafter\def\csname n@Uniform640BVsSharedL\endcsname{\nm 5.68}
\expandafter\def\csname n@Uniform640BVsSharedLAbs\endcsname{5.68}
\expandafter\def\csname n@Uniform640BVsSelf\endcsname{\nm 2.13}
\expandafter\def\csname n@Uniform640BVsSelfAbs\endcsname{2.13}
\expandafter\def\csname n@Uniform640BVsSelfALow\endcsname{\nm 2.49}
\expandafter\def\csname n@Uniform640BVsSelfAHigh\endcsname{\nm 1.73}
\expandafter\def\csname n@Uniform640BVsSelfBLow\endcsname{\nm 2.67}
\expandafter\def\csname n@Uniform640BVsSelfBHigh\endcsname{\nm 1.74}
\expandafter\def\csname n@Uniform640BVsSelfS\endcsname{\nm 1.79}
\expandafter\def\csname n@Uniform640BVsSelfM\endcsname{\nm 1.48}
\expandafter\def\csname n@Uniform640BVsSelfL\endcsname{\nm 5.44}
\expandafter\def\csname n@Uniform640BVsSelfLAbs\endcsname{5.44}
\expandafter\def\csname n@Uniform832BVsNative\endcsname{\nm 1.01}
\expandafter\def\csname n@Uniform832BVsNativeAbs\endcsname{1.01}
\expandafter\def\csname n@Uniform832BVsNativeALow\endcsname{\nm 1.48}
\expandafter\def\csname n@Uniform832BVsNativeAHigh\endcsname{\nm 0.50}
\expandafter\def\csname n@Uniform832BVsNativeBLow\endcsname{\nm 1.59}
\expandafter\def\csname n@Uniform832BVsNativeBHigh\endcsname{\nm 0.49}
\expandafter\def\csname n@Uniform832BVsNativeS\endcsname{+7.29}
\expandafter\def\csname n@Uniform832BVsNativeM\endcsname{+0.69}
\expandafter\def\csname n@Uniform832BVsNativeL\endcsname{\nm 11.96}
\expandafter\def\csname n@Uniform832BVsNativeLAbs\endcsname{11.96}
\expandafter\def\csname n@Uniform832BVsShared\endcsname{\nm 3.63}
\expandafter\def\csname n@Uniform832BVsSharedAbs\endcsname{3.63}
\expandafter\def\csname n@Uniform832BVsSharedALow\endcsname{\nm 4.06}
\expandafter\def\csname n@Uniform832BVsSharedAHigh\endcsname{\nm 3.15}
\expandafter\def\csname n@Uniform832BVsSharedBLow\endcsname{\nm 4.23}
\expandafter\def\csname n@Uniform832BVsSharedBHigh\endcsname{\nm 3.17}
\expandafter\def\csname n@Uniform832BVsSharedS\endcsname{+1.95}
\expandafter\def\csname n@Uniform832BVsSharedM\endcsname{\nm 2.11}
\expandafter\def\csname n@Uniform832BVsSharedL\endcsname{\nm 12.09}
\expandafter\def\csname n@Uniform832BVsSharedLAbs\endcsname{12.09}
\expandafter\def\csname n@Uniform832BVsSelf\endcsname{\nm 3.93}
\expandafter\def\csname n@Uniform832BVsSelfAbs\endcsname{3.93}
\expandafter\def\csname n@Uniform832BVsSelfALow\endcsname{\nm 4.38}
\expandafter\def\csname n@Uniform832BVsSelfAHigh\endcsname{\nm 3.41}
\expandafter\def\csname n@Uniform832BVsSelfBLow\endcsname{\nm 4.52}
\expandafter\def\csname n@Uniform832BVsSelfBHigh\endcsname{\nm 3.45}
\expandafter\def\csname n@Uniform832BVsSelfS\endcsname{+1.94}
\expandafter\def\csname n@Uniform832BVsSelfM\endcsname{\nm 2.36}
\expandafter\def\csname n@Uniform832BVsSelfL\endcsname{\nm 11.85}
\expandafter\def\csname n@Uniform832BVsSelfLAbs\endcsname{11.85}
\expandafter\def\csname n@Uniform640CVsNative\endcsname{+0.77}
\expandafter\def\csname n@Uniform640CVsNativeAbs\endcsname{0.77}
\expandafter\def\csname n@Uniform640CVsNativeALow\endcsname{+0.37}
\expandafter\def\csname n@Uniform640CVsNativeAHigh\endcsname{+1.19}
\expandafter\def\csname n@Uniform640CVsNativeBLow\endcsname{+0.27}
\expandafter\def\csname n@Uniform640CVsNativeBHigh\endcsname{+1.19}
\expandafter\def\csname n@Uniform640CVsNativeS\endcsname{+3.56}
\expandafter\def\csname n@Uniform640CVsNativeM\endcsname{+1.51}
\expandafter\def\csname n@Uniform640CVsNativeL\endcsname{\nm 5.60}
\expandafter\def\csname n@Uniform640CVsNativeLAbs\endcsname{5.60}
\expandafter\def\csname n@Uniform640CVsShared\endcsname{\nm 1.91}
\expandafter\def\csname n@Uniform640CVsSharedAbs\endcsname{1.91}
\expandafter\def\csname n@Uniform640CVsSharedALow\endcsname{\nm 2.30}
\expandafter\def\csname n@Uniform640CVsSharedAHigh\endcsname{\nm 1.51}
\expandafter\def\csname n@Uniform640CVsSharedBLow\endcsname{\nm 2.39}
\expandafter\def\csname n@Uniform640CVsSharedBHigh\endcsname{\nm 1.53}
\expandafter\def\csname n@Uniform640CVsSharedS\endcsname{\nm 1.76}
\expandafter\def\csname n@Uniform640CVsSharedM\endcsname{\nm 1.34}
\expandafter\def\csname n@Uniform640CVsSharedL\endcsname{\nm 5.85}
\expandafter\def\csname n@Uniform640CVsSharedLAbs\endcsname{5.85}
\expandafter\def\csname n@Uniform640CVsSelf\endcsname{\nm 2.13}
\expandafter\def\csname n@Uniform640CVsSelfAbs\endcsname{2.13}
\expandafter\def\csname n@Uniform640CVsSelfALow\endcsname{\nm 2.51}
\expandafter\def\csname n@Uniform640CVsSelfAHigh\endcsname{\nm 1.75}
\expandafter\def\csname n@Uniform640CVsSelfBLow\endcsname{\nm 2.63}
\expandafter\def\csname n@Uniform640CVsSelfBHigh\endcsname{\nm 1.76}
\expandafter\def\csname n@Uniform640CVsSelfS\endcsname{\nm 1.83}
\expandafter\def\csname n@Uniform640CVsSelfM\endcsname{\nm 1.59}
\expandafter\def\csname n@Uniform640CVsSelfL\endcsname{\nm 5.62}
\expandafter\def\csname n@Uniform640CVsSelfLAbs\endcsname{5.62}
\expandafter\def\csname n@Uniform832CVsNative\endcsname{\nm 0.97}
\expandafter\def\csname n@Uniform832CVsNativeAbs\endcsname{0.97}
\expandafter\def\csname n@Uniform832CVsNativeALow\endcsname{\nm 1.45}
\expandafter\def\csname n@Uniform832CVsNativeAHigh\endcsname{\nm 0.44}
\expandafter\def\csname n@Uniform832CVsNativeBLow\endcsname{\nm 1.57}
\expandafter\def\csname n@Uniform832CVsNativeBHigh\endcsname{\nm 0.35}
\expandafter\def\csname n@Uniform832CVsNativeS\endcsname{+7.34}
\expandafter\def\csname n@Uniform832CVsNativeM\endcsname{+0.75}
\expandafter\def\csname n@Uniform832CVsNativeL\endcsname{\nm 11.75}
\expandafter\def\csname n@Uniform832CVsNativeLAbs\endcsname{11.75}
\expandafter\def\csname n@Uniform832CVsShared\endcsname{\nm 3.64}
\expandafter\def\csname n@Uniform832CVsSharedAbs\endcsname{3.64}
\expandafter\def\csname n@Uniform832CVsSharedALow\endcsname{\nm 4.04}
\expandafter\def\csname n@Uniform832CVsSharedAHigh\endcsname{\nm 3.13}
\expandafter\def\csname n@Uniform832CVsSharedBLow\endcsname{\nm 4.25}
\expandafter\def\csname n@Uniform832CVsSharedBHigh\endcsname{\nm 3.11}
\expandafter\def\csname n@Uniform832CVsSharedS\endcsname{+2.02}
\expandafter\def\csname n@Uniform832CVsSharedM\endcsname{\nm 2.10}
\expandafter\def\csname n@Uniform832CVsSharedL\endcsname{\nm 12.00}
\expandafter\def\csname n@Uniform832CVsSharedLAbs\endcsname{12.00}
\expandafter\def\csname n@Uniform832CVsSelf\endcsname{\nm 3.86}
\expandafter\def\csname n@Uniform832CVsSelfAbs\endcsname{3.86}
\expandafter\def\csname n@Uniform832CVsSelfALow\endcsname{\nm 4.28}
\expandafter\def\csname n@Uniform832CVsSelfAHigh\endcsname{\nm 3.38}
\expandafter\def\csname n@Uniform832CVsSelfBLow\endcsname{\nm 4.44}
\expandafter\def\csname n@Uniform832CVsSelfBHigh\endcsname{\nm 3.35}
\expandafter\def\csname n@Uniform832CVsSelfS\endcsname{+1.94}
\expandafter\def\csname n@Uniform832CVsSelfM\endcsname{\nm 2.35}
\expandafter\def\csname n@Uniform832CVsSelfL\endcsname{\nm 11.77}
\expandafter\def\csname n@Uniform832CVsSelfLAbs\endcsname{11.77}
\expandafter\def\csname n@Uniform640LVsNative\endcsname{+0.89}
\expandafter\def\csname n@Uniform640LVsNativeAbs\endcsname{0.89}
\expandafter\def\csname n@Uniform640LVsNativeALow\endcsname{+0.47}
\expandafter\def\csname n@Uniform640LVsNativeAHigh\endcsname{+1.38}
\expandafter\def\csname n@Uniform640LVsNativeBLow\endcsname{+0.35}
\expandafter\def\csname n@Uniform640LVsNativeBHigh\endcsname{+1.33}
\expandafter\def\csname n@Uniform640LVsNativeS\endcsname{+3.55}
\expandafter\def\csname n@Uniform640LVsNativeM\endcsname{+1.67}
\expandafter\def\csname n@Uniform640LVsNativeL\endcsname{\nm 5.33}
\expandafter\def\csname n@Uniform640LVsNativeLAbs\endcsname{5.33}
\expandafter\def\csname n@Uniform640LVsShared\endcsname{\nm 1.96}
\expandafter\def\csname n@Uniform640LVsSharedAbs\endcsname{1.96}
\expandafter\def\csname n@Uniform640LVsSharedALow\endcsname{\nm 2.35}
\expandafter\def\csname n@Uniform640LVsSharedAHigh\endcsname{\nm 1.56}
\expandafter\def\csname n@Uniform640LVsSharedBLow\endcsname{\nm 2.46}
\expandafter\def\csname n@Uniform640LVsSharedBHigh\endcsname{\nm 1.59}
\expandafter\def\csname n@Uniform640LVsSharedS\endcsname{\nm 2.00}
\expandafter\def\csname n@Uniform640LVsSharedM\endcsname{\nm 1.43}
\expandafter\def\csname n@Uniform640LVsSharedL\endcsname{\nm 5.65}
\expandafter\def\csname n@Uniform640LVsSharedLAbs\endcsname{5.65}
\expandafter\def\csname n@Uniform640LVsSelf\endcsname{\nm 2.18}
\expandafter\def\csname n@Uniform640LVsSelfAbs\endcsname{2.18}
\expandafter\def\csname n@Uniform640LVsSelfALow\endcsname{\nm 2.55}
\expandafter\def\csname n@Uniform640LVsSelfAHigh\endcsname{\nm 1.74}
\expandafter\def\csname n@Uniform640LVsSelfBLow\endcsname{\nm 2.66}
\expandafter\def\csname n@Uniform640LVsSelfBHigh\endcsname{\nm 1.75}
\expandafter\def\csname n@Uniform640LVsSelfS\endcsname{\nm 2.10}
\expandafter\def\csname n@Uniform640LVsSelfM\endcsname{\nm 1.64}
\expandafter\def\csname n@Uniform640LVsSelfL\endcsname{\nm 5.71}
\expandafter\def\csname n@Uniform640LVsSelfLAbs\endcsname{5.71}
\expandafter\def\csname n@Uniform832LVsNative\endcsname{\nm 0.67}
\expandafter\def\csname n@Uniform832LVsNativeAbs\endcsname{0.67}
\expandafter\def\csname n@Uniform832LVsNativeALow\endcsname{\nm 1.13}
\expandafter\def\csname n@Uniform832LVsNativeAHigh\endcsname{\nm 0.13}
\expandafter\def\csname n@Uniform832LVsNativeBLow\endcsname{\nm 1.29}
\expandafter\def\csname n@Uniform832LVsNativeBHigh\endcsname{\nm 0.00}
\expandafter\def\csname n@Uniform832LVsNativeS\endcsname{+7.29}
\expandafter\def\csname n@Uniform832LVsNativeM\endcsname{+0.86}
\expandafter\def\csname n@Uniform832LVsNativeL\endcsname{\nm 11.18}
\expandafter\def\csname n@Uniform832LVsNativeLAbs\endcsname{11.18}
\expandafter\def\csname n@Uniform832LVsShared\endcsname{\nm 3.52}
\expandafter\def\csname n@Uniform832LVsSharedAbs\endcsname{3.52}
\expandafter\def\csname n@Uniform832LVsSharedALow\endcsname{\nm 3.94}
\expandafter\def\csname n@Uniform832LVsSharedAHigh\endcsname{\nm 2.97}
\expandafter\def\csname n@Uniform832LVsSharedBLow\endcsname{\nm 4.15}
\expandafter\def\csname n@Uniform832LVsSharedBHigh\endcsname{\nm 3.04}
\expandafter\def\csname n@Uniform832LVsSharedS\endcsname{+1.74}
\expandafter\def\csname n@Uniform832LVsSharedM\endcsname{\nm 2.23}
\expandafter\def\csname n@Uniform832LVsSharedL\endcsname{\nm 11.50}
\expandafter\def\csname n@Uniform832LVsSharedLAbs\endcsname{11.50}
\expandafter\def\csname n@Uniform832LVsSelf\endcsname{\nm 3.74}
\expandafter\def\csname n@Uniform832LVsSelfAbs\endcsname{3.74}
\expandafter\def\csname n@Uniform832LVsSelfALow\endcsname{\nm 4.14}
\expandafter\def\csname n@Uniform832LVsSelfAHigh\endcsname{\nm 3.24}
\expandafter\def\csname n@Uniform832LVsSelfBLow\endcsname{\nm 4.37}
\expandafter\def\csname n@Uniform832LVsSelfBHigh\endcsname{\nm 3.24}
\expandafter\def\csname n@Uniform832LVsSelfS\endcsname{+1.64}
\expandafter\def\csname n@Uniform832LVsSelfM\endcsname{\nm 2.44}
\expandafter\def\csname n@Uniform832LVsSelfL\endcsname{\nm 11.56}
\expandafter\def\csname n@Uniform832LVsSelfLAbs\endcsname{11.56}
\expandafter\def\csname n@Uniform640HVsNative\endcsname{+0.91}
\expandafter\def\csname n@Uniform640HVsNativeAbs\endcsname{0.91}
\expandafter\def\csname n@Uniform640HVsNativeALow\endcsname{+0.51}
\expandafter\def\csname n@Uniform640HVsNativeAHigh\endcsname{+1.41}
\expandafter\def\csname n@Uniform640HVsNativeBLow\endcsname{+0.40}
\expandafter\def\csname n@Uniform640HVsNativeBHigh\endcsname{+1.33}
\expandafter\def\csname n@Uniform640HVsNativeS\endcsname{+3.58}
\expandafter\def\csname n@Uniform640HVsNativeM\endcsname{+1.71}
\expandafter\def\csname n@Uniform640HVsNativeL\endcsname{\nm 5.07}
\expandafter\def\csname n@Uniform640HVsNativeLAbs\endcsname{5.07}
\expandafter\def\csname n@Uniform640HVsShared\endcsname{\nm 1.99}
\expandafter\def\csname n@Uniform640HVsSharedAbs\endcsname{1.99}
\expandafter\def\csname n@Uniform640HVsSharedALow\endcsname{\nm 2.38}
\expandafter\def\csname n@Uniform640HVsSharedAHigh\endcsname{\nm 1.65}
\expandafter\def\csname n@Uniform640HVsSharedBLow\endcsname{\nm 2.40}
\expandafter\def\csname n@Uniform640HVsSharedBHigh\endcsname{\nm 1.61}
\expandafter\def\csname n@Uniform640HVsSharedS\endcsname{\nm 2.13}
\expandafter\def\csname n@Uniform640HVsSharedM\endcsname{\nm 1.55}
\expandafter\def\csname n@Uniform640HVsSharedL\endcsname{\nm 5.12}
\expandafter\def\csname n@Uniform640HVsSharedLAbs\endcsname{5.12}
\expandafter\def\csname n@Uniform640HVsSelf\endcsname{\nm 2.23}
\expandafter\def\csname n@Uniform640HVsSelfAbs\endcsname{2.23}
\expandafter\def\csname n@Uniform640HVsSelfALow\endcsname{\nm 2.63}
\expandafter\def\csname n@Uniform640HVsSelfAHigh\endcsname{\nm 1.77}
\expandafter\def\csname n@Uniform640HVsSelfBLow\endcsname{\nm 2.68}
\expandafter\def\csname n@Uniform640HVsSelfBHigh\endcsname{\nm 1.79}
\expandafter\def\csname n@Uniform640HVsSelfS\endcsname{\nm 2.06}
\expandafter\def\csname n@Uniform640HVsSelfM\endcsname{\nm 1.71}
\expandafter\def\csname n@Uniform640HVsSelfL\endcsname{\nm 5.52}
\expandafter\def\csname n@Uniform640HVsSelfLAbs\endcsname{5.52}
\expandafter\def\csname n@Uniform832HVsNative\endcsname{\nm 0.51}
\expandafter\def\csname n@Uniform832HVsNativeAbs\endcsname{0.51}
\expandafter\def\csname n@Uniform832HVsNativeALow\endcsname{\nm 1.01}
\expandafter\def\csname n@Uniform832HVsNativeAHigh\endcsname{+0.02}
\expandafter\def\csname n@Uniform832HVsNativeBLow\endcsname{\nm 1.15}
\expandafter\def\csname n@Uniform832HVsNativeBHigh\endcsname{+0.18}
\expandafter\def\csname n@Uniform832HVsNativeS\endcsname{+7.29}
\expandafter\def\csname n@Uniform832HVsNativeM\endcsname{+1.00}
\expandafter\def\csname n@Uniform832HVsNativeL\endcsname{\nm 11.00}
\expandafter\def\csname n@Uniform832HVsNativeLAbs\endcsname{11.00}
\expandafter\def\csname n@Uniform832HVsShared\endcsname{\nm 3.41}
\expandafter\def\csname n@Uniform832HVsSharedAbs\endcsname{3.41}
\expandafter\def\csname n@Uniform832HVsSharedALow\endcsname{\nm 3.84}
\expandafter\def\csname n@Uniform832HVsSharedAHigh\endcsname{\nm 2.95}
\expandafter\def\csname n@Uniform832HVsSharedBLow\endcsname{\nm 3.95}
\expandafter\def\csname n@Uniform832HVsSharedBHigh\endcsname{\nm 2.93}
\expandafter\def\csname n@Uniform832HVsSharedS\endcsname{+1.59}
\expandafter\def\csname n@Uniform832HVsSharedM\endcsname{\nm 2.25}
\expandafter\def\csname n@Uniform832HVsSharedL\endcsname{\nm 11.05}
\expandafter\def\csname n@Uniform832HVsSharedLAbs\endcsname{11.05}
\expandafter\def\csname n@Uniform832HVsSelf\endcsname{\nm 3.66}
\expandafter\def\csname n@Uniform832HVsSelfAbs\endcsname{3.66}
\expandafter\def\csname n@Uniform832HVsSelfALow\endcsname{\nm 4.08}
\expandafter\def\csname n@Uniform832HVsSelfAHigh\endcsname{\nm 3.17}
\expandafter\def\csname n@Uniform832HVsSelfBLow\endcsname{\nm 4.24}
\expandafter\def\csname n@Uniform832HVsSelfBHigh\endcsname{\nm 3.14}
\expandafter\def\csname n@Uniform832HVsSelfS\endcsname{+1.65}
\expandafter\def\csname n@Uniform832HVsSelfM\endcsname{\nm 2.42}
\expandafter\def\csname n@Uniform832HVsSelfL\endcsname{\nm 11.46}
\expandafter\def\csname n@Uniform832HVsSelfLAbs\endcsname{11.46}
\expandafter\def\csname n@Uniform640HBVsNative\endcsname{+0.91}
\expandafter\def\csname n@Uniform640HBVsNativeAbs\endcsname{0.91}
\expandafter\def\csname n@Uniform640HBVsNativeALow\endcsname{+0.52}
\expandafter\def\csname n@Uniform640HBVsNativeAHigh\endcsname{+1.44}
\expandafter\def\csname n@Uniform640HBVsNativeBLow\endcsname{+0.41}
\expandafter\def\csname n@Uniform640HBVsNativeBHigh\endcsname{+1.35}
\expandafter\def\csname n@Uniform640HBVsNativeS\endcsname{+3.60}
\expandafter\def\csname n@Uniform640HBVsNativeM\endcsname{+1.70}
\expandafter\def\csname n@Uniform640HBVsNativeL\endcsname{\nm 5.20}
\expandafter\def\csname n@Uniform640HBVsNativeLAbs\endcsname{5.20}
\expandafter\def\csname n@Uniform640HBVsShared\endcsname{\nm 2.00}
\expandafter\def\csname n@Uniform640HBVsSharedAbs\endcsname{2.00}
\expandafter\def\csname n@Uniform640HBVsSharedALow\endcsname{\nm 2.36}
\expandafter\def\csname n@Uniform640HBVsSharedAHigh\endcsname{\nm 1.59}
\expandafter\def\csname n@Uniform640HBVsSharedBLow\endcsname{\nm 2.43}
\expandafter\def\csname n@Uniform640HBVsSharedBHigh\endcsname{\nm 1.65}
\expandafter\def\csname n@Uniform640HBVsSharedS\endcsname{\nm 2.12}
\expandafter\def\csname n@Uniform640HBVsSharedM\endcsname{\nm 1.51}
\expandafter\def\csname n@Uniform640HBVsSharedL\endcsname{\nm 5.30}
\expandafter\def\csname n@Uniform640HBVsSharedLAbs\endcsname{5.30}
\expandafter\def\csname n@Uniform640HBVsSelf\endcsname{\nm 2.23}
\expandafter\def\csname n@Uniform640HBVsSelfAbs\endcsname{2.23}
\expandafter\def\csname n@Uniform640HBVsSelfALow\endcsname{\nm 2.63}
\expandafter\def\csname n@Uniform640HBVsSelfAHigh\endcsname{\nm 1.76}
\expandafter\def\csname n@Uniform640HBVsSelfBLow\endcsname{\nm 2.67}
\expandafter\def\csname n@Uniform640HBVsSelfBHigh\endcsname{\nm 1.76}
\expandafter\def\csname n@Uniform640HBVsSelfS\endcsname{\nm 2.04}
\expandafter\def\csname n@Uniform640HBVsSelfM\endcsname{\nm 1.72}
\expandafter\def\csname n@Uniform640HBVsSelfL\endcsname{\nm 5.65}
\expandafter\def\csname n@Uniform640HBVsSelfLAbs\endcsname{5.65}
\expandafter\def\csname n@Uniform832HBVsNative\endcsname{\nm 0.51}
\expandafter\def\csname n@Uniform832HBVsNativeAbs\endcsname{0.51}
\expandafter\def\csname n@Uniform832HBVsNativeALow\endcsname{\nm 1.01}
\expandafter\def\csname n@Uniform832HBVsNativeAHigh\endcsname{+0.00}
\expandafter\def\csname n@Uniform832HBVsNativeBLow\endcsname{\nm 1.09}
\expandafter\def\csname n@Uniform832HBVsNativeBHigh\endcsname{+0.17}
\expandafter\def\csname n@Uniform832HBVsNativeS\endcsname{+7.31}
\expandafter\def\csname n@Uniform832HBVsNativeM\endcsname{+0.99}
\expandafter\def\csname n@Uniform832HBVsNativeL\endcsname{\nm 10.94}
\expandafter\def\csname n@Uniform832HBVsNativeLAbs\endcsname{10.94}
\expandafter\def\csname n@Uniform832HBVsShared\endcsname{\nm 3.41}
\expandafter\def\csname n@Uniform832HBVsSharedAbs\endcsname{3.41}
\expandafter\def\csname n@Uniform832HBVsSharedALow\endcsname{\nm 3.87}
\expandafter\def\csname n@Uniform832HBVsSharedAHigh\endcsname{\nm 2.92}
\expandafter\def\csname n@Uniform832HBVsSharedBLow\endcsname{\nm 3.98}
\expandafter\def\csname n@Uniform832HBVsSharedBHigh\endcsname{\nm 2.94}
\expandafter\def\csname n@Uniform832HBVsSharedS\endcsname{+1.59}
\expandafter\def\csname n@Uniform832HBVsSharedM\endcsname{\nm 2.22}
\expandafter\def\csname n@Uniform832HBVsSharedL\endcsname{\nm 11.04}
\expandafter\def\csname n@Uniform832HBVsSharedLAbs\endcsname{11.04}
\expandafter\def\csname n@Uniform832HBVsSelf\endcsname{\nm 3.65}
\expandafter\def\csname n@Uniform832HBVsSelfAbs\endcsname{3.65}
\expandafter\def\csname n@Uniform832HBVsSelfALow\endcsname{\nm 4.08}
\expandafter\def\csname n@Uniform832HBVsSelfAHigh\endcsname{\nm 3.17}
\expandafter\def\csname n@Uniform832HBVsSelfBLow\endcsname{\nm 4.26}
\expandafter\def\csname n@Uniform832HBVsSelfBHigh\endcsname{\nm 3.15}
\expandafter\def\csname n@Uniform832HBVsSelfS\endcsname{+1.67}
\expandafter\def\csname n@Uniform832HBVsSelfM\endcsname{\nm 2.43}
\expandafter\def\csname n@Uniform832HBVsSelfL\endcsname{\nm 11.39}
\expandafter\def\csname n@Uniform832HBVsSelfLAbs\endcsname{11.39}
\expandafter\def\csname n@Uniform640HCVsNative\endcsname{+0.90}
\expandafter\def\csname n@Uniform640HCVsNativeAbs\endcsname{0.90}
\expandafter\def\csname n@Uniform640HCVsNativeALow\endcsname{+0.49}
\expandafter\def\csname n@Uniform640HCVsNativeAHigh\endcsname{+1.38}
\expandafter\def\csname n@Uniform640HCVsNativeBLow\endcsname{+0.40}
\expandafter\def\csname n@Uniform640HCVsNativeBHigh\endcsname{+1.34}
\expandafter\def\csname n@Uniform640HCVsNativeS\endcsname{+3.65}
\expandafter\def\csname n@Uniform640HCVsNativeM\endcsname{+1.66}
\expandafter\def\csname n@Uniform640HCVsNativeL\endcsname{\nm 5.21}
\expandafter\def\csname n@Uniform640HCVsNativeLAbs\endcsname{5.21}
\expandafter\def\csname n@Uniform640HCVsShared\endcsname{\nm 2.00}
\expandafter\def\csname n@Uniform640HCVsSharedAbs\endcsname{2.00}
\expandafter\def\csname n@Uniform640HCVsSharedALow\endcsname{\nm 2.38}
\expandafter\def\csname n@Uniform640HCVsSharedAHigh\endcsname{\nm 1.61}
\expandafter\def\csname n@Uniform640HCVsSharedBLow\endcsname{\nm 2.42}
\expandafter\def\csname n@Uniform640HCVsSharedBHigh\endcsname{\nm 1.60}
\expandafter\def\csname n@Uniform640HCVsSharedS\endcsname{\nm 2.06}
\expandafter\def\csname n@Uniform640HCVsSharedM\endcsname{\nm 1.59}
\expandafter\def\csname n@Uniform640HCVsSharedL\endcsname{\nm 5.26}
\expandafter\def\csname n@Uniform640HCVsSharedLAbs\endcsname{5.26}
\expandafter\def\csname n@Uniform640HCVsSelf\endcsname{\nm 2.24}
\expandafter\def\csname n@Uniform640HCVsSelfAbs\endcsname{2.24}
\expandafter\def\csname n@Uniform640HCVsSelfALow\endcsname{\nm 2.63}
\expandafter\def\csname n@Uniform640HCVsSelfAHigh\endcsname{\nm 1.76}
\expandafter\def\csname n@Uniform640HCVsSelfBLow\endcsname{\nm 2.68}
\expandafter\def\csname n@Uniform640HCVsSelfBHigh\endcsname{\nm 1.78}
\expandafter\def\csname n@Uniform640HCVsSelfS\endcsname{\nm 1.99}
\expandafter\def\csname n@Uniform640HCVsSelfM\endcsname{\nm 1.76}
\expandafter\def\csname n@Uniform640HCVsSelfL\endcsname{\nm 5.67}
\expandafter\def\csname n@Uniform640HCVsSelfLAbs\endcsname{5.67}
\expandafter\def\csname n@Uniform832HCVsNative\endcsname{\nm 0.56}
\expandafter\def\csname n@Uniform832HCVsNativeAbs\endcsname{0.56}
\expandafter\def\csname n@Uniform832HCVsNativeALow\endcsname{\nm 1.07}
\expandafter\def\csname n@Uniform832HCVsNativeAHigh\endcsname{\nm 0.04}
\expandafter\def\csname n@Uniform832HCVsNativeBLow\endcsname{\nm 1.16}
\expandafter\def\csname n@Uniform832HCVsNativeBHigh\endcsname{+0.10}
\expandafter\def\csname n@Uniform832HCVsNativeS\endcsname{+7.30}
\expandafter\def\csname n@Uniform832HCVsNativeM\endcsname{+0.95}
\expandafter\def\csname n@Uniform832HCVsNativeL\endcsname{\nm 11.27}
\expandafter\def\csname n@Uniform832HCVsNativeLAbs\endcsname{11.27}
\expandafter\def\csname n@Uniform832HCVsShared\endcsname{\nm 3.46}
\expandafter\def\csname n@Uniform832HCVsSharedAbs\endcsname{3.46}
\expandafter\def\csname n@Uniform832HCVsSharedALow\endcsname{\nm 3.90}
\expandafter\def\csname n@Uniform832HCVsSharedAHigh\endcsname{\nm 3.02}
\expandafter\def\csname n@Uniform832HCVsSharedBLow\endcsname{\nm 3.98}
\expandafter\def\csname n@Uniform832HCVsSharedBHigh\endcsname{\nm 2.96}
\expandafter\def\csname n@Uniform832HCVsSharedS\endcsname{+1.59}
\expandafter\def\csname n@Uniform832HCVsSharedM\endcsname{\nm 2.31}
\expandafter\def\csname n@Uniform832HCVsSharedL\endcsname{\nm 11.32}
\expandafter\def\csname n@Uniform832HCVsSharedLAbs\endcsname{11.32}
\expandafter\def\csname n@Uniform832HCVsSelf\endcsname{\nm 3.70}
\expandafter\def\csname n@Uniform832HCVsSelfAbs\endcsname{3.70}
\expandafter\def\csname n@Uniform832HCVsSelfALow\endcsname{\nm 4.10}
\expandafter\def\csname n@Uniform832HCVsSelfAHigh\endcsname{\nm 3.23}
\expandafter\def\csname n@Uniform832HCVsSelfBLow\endcsname{\nm 4.23}
\expandafter\def\csname n@Uniform832HCVsSelfBHigh\endcsname{\nm 3.20}
\expandafter\def\csname n@Uniform832HCVsSelfS\endcsname{+1.66}
\expandafter\def\csname n@Uniform832HCVsSelfM\endcsname{\nm 2.47}
\expandafter\def\csname n@Uniform832HCVsSelfL\endcsname{\nm 11.72}
\expandafter\def\csname n@Uniform832HCVsSelfLAbs\endcsname{11.72}
\expandafter\def\csname n@AttoUniformSize\endcsname{640}
\expandafter\def\csname n@AttoUniformAP\endcsname{22.27}
\expandafter\def\csname n@AttoUniformAPS\endcsname{12.21}
\expandafter\def\csname n@AttoUniformAPM\endcsname{26.44}
\expandafter\def\csname n@AttoUniformAPL\endcsname{27.69}
\expandafter\def\csname n@AttoControlBatch\endcsname{64}
\expandafter\def\csname n@AttoControlSteps\endcsname{12k}
\expandafter\def\csname n@AttoUniformVsNative\endcsname{\nm 1.51}
\expandafter\def\csname n@AttoUniformVsNativeAbs\endcsname{1.51}
\expandafter\def\csname n@AttoUniformVsNativeALow\endcsname{\nm 2.01}
\expandafter\def\csname n@AttoUniformVsNativeAHigh\endcsname{\nm 1.04}
\expandafter\def\csname n@AttoUniformVsNativeBLow\endcsname{\nm 2.06}
\expandafter\def\csname n@AttoUniformVsNativeBHigh\endcsname{\nm 1.03}
\expandafter\def\csname n@AttoUniformVsNativeS\endcsname{+4.76}
\expandafter\def\csname n@AttoUniformVsNativeM\endcsname{+0.50}
\expandafter\def\csname n@AttoUniformVsNativeL\endcsname{\nm 11.83}
\expandafter\def\csname n@AttoUniformVsNativeLAbs\endcsname{11.83}
\expandafter\def\csname n@AttoUniformBSize\endcsname{640}
\expandafter\def\csname n@AttoUniformBAP\endcsname{22.23}
\expandafter\def\csname n@AttoUniformBAPS\endcsname{12.21}
\expandafter\def\csname n@AttoUniformBAPM\endcsname{26.41}
\expandafter\def\csname n@AttoUniformBAPL\endcsname{27.75}
\expandafter\def\csname n@AttoControlBBatch\endcsname{64}
\expandafter\def\csname n@AttoControlBSteps\endcsname{12k}
\expandafter\def\csname n@AttoUniformBVsNative\endcsname{\nm 1.55}
\expandafter\def\csname n@AttoUniformBVsNativeAbs\endcsname{1.55}
\expandafter\def\csname n@AttoUniformBVsNativeALow\endcsname{\nm 2.05}
\expandafter\def\csname n@AttoUniformBVsNativeAHigh\endcsname{\nm 1.07}
\expandafter\def\csname n@AttoUniformBVsNativeBLow\endcsname{\nm 2.16}
\expandafter\def\csname n@AttoUniformBVsNativeBHigh\endcsname{\nm 1.07}
\expandafter\def\csname n@AttoUniformBVsNativeS\endcsname{+4.76}
\expandafter\def\csname n@AttoUniformBVsNativeM\endcsname{+0.47}
\expandafter\def\csname n@AttoUniformBVsNativeL\endcsname{\nm 11.77}
\expandafter\def\csname n@AttoUniformBVsNativeLAbs\endcsname{11.77}
\expandafter\def\csname n@AttoUniformCSize\endcsname{640}
\expandafter\def\csname n@AttoUniformCAP\endcsname{22.26}
\expandafter\def\csname n@AttoUniformCAPS\endcsname{12.23}
\expandafter\def\csname n@AttoUniformCAPM\endcsname{26.45}
\expandafter\def\csname n@AttoUniformCAPL\endcsname{27.71}
\expandafter\def\csname n@AttoControlCBatch\endcsname{64}
\expandafter\def\csname n@AttoControlCSteps\endcsname{12k}
\expandafter\def\csname n@AttoUniformCVsNative\endcsname{\nm 1.52}
\expandafter\def\csname n@AttoUniformCVsNativeAbs\endcsname{1.52}
\expandafter\def\csname n@AttoUniformCVsNativeALow\endcsname{\nm 2.02}
\expandafter\def\csname n@AttoUniformCVsNativeAHigh\endcsname{\nm 1.06}
\expandafter\def\csname n@AttoUniformCVsNativeBLow\endcsname{\nm 2.07}
\expandafter\def\csname n@AttoUniformCVsNativeBHigh\endcsname{\nm 1.02}
\expandafter\def\csname n@AttoUniformCVsNativeS\endcsname{+4.78}
\expandafter\def\csname n@AttoUniformCVsNativeM\endcsname{+0.51}
\expandafter\def\csname n@AttoUniformCVsNativeL\endcsname{\nm 11.81}
\expandafter\def\csname n@AttoUniformCVsNativeLAbs\endcsname{11.81}
\expandafter\def\csname n@PicoUniformSize\endcsname{1\,280}
\expandafter\def\csname n@PicoUniformAP\endcsname{35.43}
\expandafter\def\csname n@PicoUniformAPS\endcsname{25.76}
\expandafter\def\csname n@PicoUniformAPM\endcsname{40.07}
\expandafter\def\csname n@PicoUniformAPL\endcsname{40.78}
\expandafter\def\csname n@PicoControlBatch\endcsname{32}
\expandafter\def\csname n@PicoControlSteps\endcsname{3k}
\expandafter\def\csname n@PicoUniformVsNative\endcsname{\nm 3.03}
\expandafter\def\csname n@PicoUniformVsNativeAbs\endcsname{3.03}
\expandafter\def\csname n@PicoUniformVsNativeALow\endcsname{\nm 3.49}
\expandafter\def\csname n@PicoUniformVsNativeAHigh\endcsname{\nm 2.46}
\expandafter\def\csname n@PicoUniformVsNativeBLow\endcsname{\nm 3.51}
\expandafter\def\csname n@PicoUniformVsNativeBHigh\endcsname{\nm 2.42}
\expandafter\def\csname n@PicoUniformVsNativeS\endcsname{+4.77}
\expandafter\def\csname n@PicoUniformVsNativeM\endcsname{\nm 2.32}
\expandafter\def\csname n@PicoUniformVsNativeL\endcsname{\nm 14.05}
\expandafter\def\csname n@PicoUniformVsNativeLAbs\endcsname{14.05}
\expandafter\def\csname n@PicoUniformBSize\endcsname{1\,280}
\expandafter\def\csname n@PicoUniformBAP\endcsname{35.37}
\expandafter\def\csname n@PicoUniformBAPS\endcsname{25.58}
\expandafter\def\csname n@PicoUniformBAPM\endcsname{40.02}
\expandafter\def\csname n@PicoUniformBAPL\endcsname{40.66}
\expandafter\def\csname n@PicoControlBBatch\endcsname{32}
\expandafter\def\csname n@PicoControlBSteps\endcsname{3k}
\expandafter\def\csname n@PicoUniformBVsNative\endcsname{\nm 3.08}
\expandafter\def\csname n@PicoUniformBVsNativeAbs\endcsname{3.08}
\expandafter\def\csname n@PicoUniformBVsNativeALow\endcsname{\nm 3.54}
\expandafter\def\csname n@PicoUniformBVsNativeAHigh\endcsname{\nm 2.51}
\expandafter\def\csname n@PicoUniformBVsNativeBLow\endcsname{\nm 3.64}
\expandafter\def\csname n@PicoUniformBVsNativeBHigh\endcsname{\nm 2.43}
\expandafter\def\csname n@PicoUniformBVsNativeS\endcsname{+4.59}
\expandafter\def\csname n@PicoUniformBVsNativeM\endcsname{\nm 2.36}
\expandafter\def\csname n@PicoUniformBVsNativeL\endcsname{\nm 14.17}
\expandafter\def\csname n@PicoUniformBVsNativeLAbs\endcsname{14.17}
\expandafter\def\csname n@PlainOwnBatch\endcsname{32}
\expandafter\def\csname n@PlainOwnSteps\endcsname{6k}
\expandafter\def\csname n@SharedShortSeedDAP50\endcsname{48.77}
\expandafter\def\csname n@SharedShortSeedDAP75\endcsname{36.59}
\expandafter\def\csname n@SharedShortSeedDAP_small\endcsname{18.44}
\expandafter\def\csname n@SharedShortSeedDAP_medium\endcsname{36.89}
\expandafter\def\csname n@SharedShortSeedDAP_large\endcsname{48.45}
\expandafter\def\csname n@SelfShortSeedDAP50\endcsname{49.49}
\expandafter\def\csname n@SelfShortSeedDAP75\endcsname{36.58}
\expandafter\def\csname n@SelfShortSeedDAP_small\endcsname{18.43}
\expandafter\def\csname n@SelfShortSeedDAP_medium\endcsname{37.09}
\expandafter\def\csname n@SelfShortSeedDAP_large\endcsname{48.64}
\expandafter\def\csname n@SharedShortSeedEAP50\endcsname{48.77}
\expandafter\def\csname n@SharedShortSeedEAP75\endcsname{36.59}
\expandafter\def\csname n@SharedShortSeedEAP_small\endcsname{18.46}
\expandafter\def\csname n@SharedShortSeedEAP_medium\endcsname{36.81}
\expandafter\def\csname n@SharedShortSeedEAP_large\endcsname{48.78}
\expandafter\def\csname n@SelfShortSeedEAP50\endcsname{49.47}
\expandafter\def\csname n@SelfShortSeedEAP75\endcsname{36.35}
\expandafter\def\csname n@SelfShortSeedEAP_small\endcsname{18.53}
\expandafter\def\csname n@SelfShortSeedEAP_medium\endcsname{37.12}
\expandafter\def\csname n@SelfShortSeedEAP_large\endcsname{48.79}
\expandafter\def\csname n@PlainOwnAP\endcsname{34.04}
\expandafter\def\csname n@PlainOwnAP50\endcsname{49.17}
\expandafter\def\csname n@PlainOwnAP75\endcsname{36.76}
\expandafter\def\csname n@PlainOwnAPS\endcsname{18.63}
\expandafter\def\csname n@PlainOwnAPM\endcsname{37.30}
\expandafter\def\csname n@PlainOwnAPL\endcsname{48.52}
\expandafter\def\csname n@PlainOwnBAP\endcsname{34.03}
\expandafter\def\csname n@PlainOwnBAP50\endcsname{49.22}
\expandafter\def\csname n@PlainOwnBAP75\endcsname{36.74}
\expandafter\def\csname n@PlainOwnBAPS\endcsname{18.54}
\expandafter\def\csname n@PlainOwnBAPM\endcsname{37.38}
\expandafter\def\csname n@PlainOwnBAPL\endcsname{48.88}
\expandafter\def\csname n@PlainOwnCAP\endcsname{34.00}
\expandafter\def\csname n@PlainOwnCAP50\endcsname{49.15}
\expandafter\def\csname n@PlainOwnCAP75\endcsname{36.68}
\expandafter\def\csname n@PlainOwnCAPS\endcsname{18.53}
\expandafter\def\csname n@PlainOwnCAPM\endcsname{37.25}
\expandafter\def\csname n@PlainOwnCAPL\endcsname{48.43}
\expandafter\def\csname n@PlainOwnDAP\endcsname{34.08}
\expandafter\def\csname n@PlainOwnDAP50\endcsname{49.18}
\expandafter\def\csname n@PlainOwnDAP75\endcsname{37.05}
\expandafter\def\csname n@PlainOwnDAPS\endcsname{18.59}
\expandafter\def\csname n@PlainOwnDAPM\endcsname{37.41}
\expandafter\def\csname n@PlainOwnDAPL\endcsname{48.74}
\expandafter\def\csname n@PlainOwnEAP\endcsname{34.03}
\expandafter\def\csname n@PlainOwnEAP50\endcsname{49.21}
\expandafter\def\csname n@PlainOwnEAP75\endcsname{36.76}
\expandafter\def\csname n@PlainOwnEAPS\endcsname{18.61}
\expandafter\def\csname n@PlainOwnEAPM\endcsname{37.37}
\expandafter\def\csname n@PlainOwnEAPL\endcsname{48.67}
\expandafter\def\csname n@PlainOwnLongBatch\endcsname{32}
\expandafter\def\csname n@PlainOwnLongSteps\endcsname{12k}
\expandafter\def\csname n@PlainOwnLongAP\endcsname{34.20}
\expandafter\def\csname n@PlainOwnLongAP50\endcsname{49.36}
\expandafter\def\csname n@PlainOwnLongAP75\endcsname{36.83}
\expandafter\def\csname n@PlainOwnLongAPS\endcsname{18.76}
\expandafter\def\csname n@PlainOwnLongAPM\endcsname{37.65}
\expandafter\def\csname n@PlainOwnLongAPL\endcsname{48.96}
\expandafter\def\csname n@PlainOwnLongBAP\endcsname{34.22}
\expandafter\def\csname n@PlainOwnLongBAP50\endcsname{49.33}
\expandafter\def\csname n@PlainOwnLongBAP75\endcsname{36.98}
\expandafter\def\csname n@PlainOwnLongBAPS\endcsname{18.74}
\expandafter\def\csname n@PlainOwnLongBAPM\endcsname{37.54}
\expandafter\def\csname n@PlainOwnLongBAPL\endcsname{48.90}
\expandafter\def\csname n@PlainOwnLongCAP\endcsname{34.19}
\expandafter\def\csname n@PlainOwnLongCAP50\endcsname{49.35}
\expandafter\def\csname n@PlainOwnLongCAP75\endcsname{37.02}
\expandafter\def\csname n@PlainOwnLongCAPS\endcsname{18.77}
\expandafter\def\csname n@PlainOwnLongCAPM\endcsname{37.57}
\expandafter\def\csname n@PlainOwnLongCAPL\endcsname{48.98}
\expandafter\def\csname n@SharedLongSeedCAP50\endcsname{48.96}
\expandafter\def\csname n@SharedLongSeedCAP75\endcsname{36.80}
\expandafter\def\csname n@SharedLongSeedCAP_small\endcsname{18.69}
\expandafter\def\csname n@SharedLongSeedCAP_medium\endcsname{37.06}
\expandafter\def\csname n@SharedLongSeedCAP_large\endcsname{49.05}
\expandafter\def\csname n@SelfLongSeedCAP50\endcsname{49.69}
\expandafter\def\csname n@SelfLongSeedCAP75\endcsname{36.45}
\expandafter\def\csname n@SelfLongSeedCAP_small\endcsname{18.65}
\expandafter\def\csname n@SelfLongSeedCAP_medium\endcsname{37.38}
\expandafter\def\csname n@SelfLongSeedCAP_large\endcsname{49.06}
\expandafter\def\csname n@SharedSeedCAP50\endcsname{48.97}
\expandafter\def\csname n@SharedSeedCAP75\endcsname{36.88}
\expandafter\def\csname n@SharedSeedCAP_small\endcsname{18.25}
\expandafter\def\csname n@SharedSeedCAP_medium\endcsname{37.18}
\expandafter\def\csname n@SharedSeedCAP_large\endcsname{48.64}
\expandafter\def\csname n@SelfHeadlineRepAP50\endcsname{49.74}
\expandafter\def\csname n@SelfHeadlineRepAP75\endcsname{36.52}
\expandafter\def\csname n@SelfHeadlineRepAP_small\endcsname{18.73}
\expandafter\def\csname n@SelfHeadlineRepAP_medium\endcsname{37.44}
\expandafter\def\csname n@SelfHeadlineRepAP_large\endcsname{49.05}
\expandafter\def\csname n@SelfHeadlineSeedCAP50\endcsname{49.63}
\expandafter\def\csname n@SelfHeadlineSeedCAP75\endcsname{36.43}
\expandafter\def\csname n@SelfHeadlineSeedCAP_small\endcsname{18.75}
\expandafter\def\csname n@SelfHeadlineSeedCAP_medium\endcsname{37.22}
\expandafter\def\csname n@SelfHeadlineSeedCAP_large\endcsname{49.14}
\expandafter\def\csname n@PlainOwnHeadBAPS\endcsname{18.77}
\expandafter\def\csname n@PlainOwnHeadBAPM\endcsname{37.56}
\expandafter\def\csname n@PlainOwnHeadBAPL\endcsname{48.93}
\expandafter\def\csname n@PlainOwnHeadCAPS\endcsname{18.79}
\expandafter\def\csname n@PlainOwnHeadCAPM\endcsname{37.65}
\expandafter\def\csname n@PlainOwnHeadCAPL\endcsname{48.80}
\expandafter\def\csname n@PlainOwnVsSelfShort\endcsname{+0.15}
\expandafter\def\csname n@PlainOwnVsSelfShortAbs\endcsname{0.15}
\expandafter\def\csname n@PlainOwnVsSelfShortALow\endcsname{+0.02}
\expandafter\def\csname n@PlainOwnVsSelfShortAHigh\endcsname{+0.27}
\expandafter\def\csname n@PlainOwnVsSelfShortBLow\endcsname{+0.05}
\expandafter\def\csname n@PlainOwnVsSelfShortBHigh\endcsname{+0.28}
\expandafter\def\csname n@PlainOwnVsSelfShortFifty\endcsname{\nm 0.22}
\expandafter\def\csname n@PlainOwnVsSelfShortSeventyFive\endcsname{+0.39}
\expandafter\def\csname n@PlainOwnVsSelfShortS\endcsname{+0.17}
\expandafter\def\csname n@PlainOwnVsSelfShortM\endcsname{+0.23}
\expandafter\def\csname n@PlainOwnVsSelfShortL\endcsname{\nm 0.07}
\expandafter\def\csname n@PlainOwnVsSelfShortLAbs\endcsname{0.07}
\expandafter\def\csname n@PlainOwnVsSelfShortRep\endcsname{+0.13}
\expandafter\def\csname n@PlainOwnVsSelfShortRepAbs\endcsname{0.13}
\expandafter\def\csname n@PlainOwnVsSelfShortRepALow\endcsname{+0.00}
\expandafter\def\csname n@PlainOwnVsSelfShortRepAHigh\endcsname{+0.28}
\expandafter\def\csname n@PlainOwnVsSelfShortRepBLow\endcsname{\nm 0.01}
\expandafter\def\csname n@PlainOwnVsSelfShortRepBHigh\endcsname{+0.27}
\expandafter\def\csname n@PlainOwnVsSelfShortRepFifty\endcsname{\nm 0.34}
\expandafter\def\csname n@PlainOwnVsSelfShortRepSeventyFive\endcsname{+0.27}
\expandafter\def\csname n@PlainOwnVsSelfShortRepS\endcsname{+0.21}
\expandafter\def\csname n@PlainOwnVsSelfShortRepM\endcsname{+0.29}
\expandafter\def\csname n@PlainOwnVsSelfShortRepL\endcsname{+0.07}
\expandafter\def\csname n@PlainOwnVsSelfShortRepLAbs\endcsname{0.07}
\expandafter\def\csname n@PlainOwnVsSelfShortSeedC\endcsname{+0.13}
\expandafter\def\csname n@PlainOwnVsSelfShortSeedCAbs\endcsname{0.13}
\expandafter\def\csname n@PlainOwnVsSelfShortSeedCALow\endcsname{\nm 0.01}
\expandafter\def\csname n@PlainOwnVsSelfShortSeedCAHigh\endcsname{+0.26}
\expandafter\def\csname n@PlainOwnVsSelfShortSeedCBLow\endcsname{\nm 0.01}
\expandafter\def\csname n@PlainOwnVsSelfShortSeedCBHigh\endcsname{+0.25}
\expandafter\def\csname n@PlainOwnVsSelfShortSeedCFifty\endcsname{\nm 0.25}
\expandafter\def\csname n@PlainOwnVsSelfShortSeedCSeventyFive\endcsname{+0.50}
\expandafter\def\csname n@PlainOwnVsSelfShortSeedCS\endcsname{+0.12}
\expandafter\def\csname n@PlainOwnVsSelfShortSeedCM\endcsname{+0.27}
\expandafter\def\csname n@PlainOwnVsSelfShortSeedCL\endcsname{\nm 0.26}
\expandafter\def\csname n@PlainOwnVsSelfShortSeedCLAbs\endcsname{0.26}
\expandafter\def\csname n@PlainOwnVsSharedShort\endcsname{+0.37}
\expandafter\def\csname n@PlainOwnVsSharedShortAbs\endcsname{0.37}
\expandafter\def\csname n@PlainOwnVsSharedShortALow\endcsname{+0.21}
\expandafter\def\csname n@PlainOwnVsSharedShortAHigh\endcsname{+0.51}
\expandafter\def\csname n@PlainOwnVsSharedShortBLow\endcsname{+0.21}
\expandafter\def\csname n@PlainOwnVsSharedShortBHigh\endcsname{+0.49}
\expandafter\def\csname n@PlainOwnVsSharedShortFifty\endcsname{+0.46}
\expandafter\def\csname n@PlainOwnVsSharedShortSeventyFive\endcsname{+0.23}
\expandafter\def\csname n@PlainOwnVsSharedShortS\endcsname{+0.24}
\expandafter\def\csname n@PlainOwnVsSharedShortM\endcsname{+0.48}
\expandafter\def\csname n@PlainOwnVsSharedShortL\endcsname{\nm 0.30}
\expandafter\def\csname n@PlainOwnVsSharedShortLAbs\endcsname{0.30}
\expandafter\def\csname n@PlainOwnVsSharedShortRep\endcsname{+0.42}
\expandafter\def\csname n@PlainOwnVsSharedShortRepAbs\endcsname{0.42}
\expandafter\def\csname n@PlainOwnVsSharedShortRepALow\endcsname{+0.27}
\expandafter\def\csname n@PlainOwnVsSharedShortRepAHigh\endcsname{+0.56}
\expandafter\def\csname n@PlainOwnVsSharedShortRepBLow\endcsname{+0.25}
\expandafter\def\csname n@PlainOwnVsSharedShortRepBHigh\endcsname{+0.54}
\expandafter\def\csname n@PlainOwnVsSharedShortRepFifty\endcsname{+0.46}
\expandafter\def\csname n@PlainOwnVsSharedShortRepSeventyFive\endcsname{+0.42}
\expandafter\def\csname n@PlainOwnVsSharedShortRepS\endcsname{+0.22}
\expandafter\def\csname n@PlainOwnVsSharedShortRepM\endcsname{+0.53}
\expandafter\def\csname n@PlainOwnVsSharedShortRepL\endcsname{\nm 0.18}
\expandafter\def\csname n@PlainOwnVsSharedShortRepLAbs\endcsname{0.18}
\expandafter\def\csname n@PlainOwnVsNative\endcsname{+3.05}
\expandafter\def\csname n@PlainOwnVsNativeAbs\endcsname{3.05}
\expandafter\def\csname n@PlainOwnVsNativeALow\endcsname{+2.78}
\expandafter\def\csname n@PlainOwnVsNativeAHigh\endcsname{+3.35}
\expandafter\def\csname n@PlainOwnVsNativeBLow\endcsname{+2.76}
\expandafter\def\csname n@PlainOwnVsNativeBHigh\endcsname{+3.31}
\expandafter\def\csname n@PlainOwnVsNativeFifty\endcsname{+3.21}
\expandafter\def\csname n@PlainOwnVsNativeSeventyFive\endcsname{+3.44}
\expandafter\def\csname n@PlainOwnVsNativeS\endcsname{+5.56}
\expandafter\def\csname n@PlainOwnVsNativeM\endcsname{+3.33}
\expandafter\def\csname n@PlainOwnVsNativeL\endcsname{\nm 0.05}
\expandafter\def\csname n@PlainOwnVsNativeLAbs\endcsname{0.05}
\expandafter\def\csname n@PlainOwnBVsSelfShortRep\endcsname{+0.12}
\expandafter\def\csname n@PlainOwnBVsSelfShortRepAbs\endcsname{0.12}
\expandafter\def\csname n@PlainOwnBVsSelfShortRepALow\endcsname{+0.03}
\expandafter\def\csname n@PlainOwnBVsSelfShortRepAHigh\endcsname{+0.27}
\expandafter\def\csname n@PlainOwnBVsSelfShortRepBLow\endcsname{+0.01}
\expandafter\def\csname n@PlainOwnBVsSelfShortRepBHigh\endcsname{+0.28}
\expandafter\def\csname n@PlainOwnBVsSelfShortRepFifty\endcsname{\nm 0.29}
\expandafter\def\csname n@PlainOwnBVsSelfShortRepSeventyFive\endcsname{+0.25}
\expandafter\def\csname n@PlainOwnBVsSelfShortRepS\endcsname{+0.12}
\expandafter\def\csname n@PlainOwnBVsSelfShortRepM\endcsname{+0.36}
\expandafter\def\csname n@PlainOwnBVsSelfShortRepL\endcsname{+0.43}
\expandafter\def\csname n@PlainOwnBVsSelfShortRepLAbs\endcsname{0.43}
\expandafter\def\csname n@PlainOwnBVsSelfShort\endcsname{+0.14}
\expandafter\def\csname n@PlainOwnBVsSelfShortAbs\endcsname{0.14}
\expandafter\def\csname n@PlainOwnBVsSelfShortALow\endcsname{+0.03}
\expandafter\def\csname n@PlainOwnBVsSelfShortAHigh\endcsname{+0.29}
\expandafter\def\csname n@PlainOwnBVsSelfShortBLow\endcsname{+0.05}
\expandafter\def\csname n@PlainOwnBVsSelfShortBHigh\endcsname{+0.28}
\expandafter\def\csname n@PlainOwnBVsSelfShortFifty\endcsname{\nm 0.17}
\expandafter\def\csname n@PlainOwnBVsSelfShortSeventyFive\endcsname{+0.37}
\expandafter\def\csname n@PlainOwnBVsSelfShortS\endcsname{+0.08}
\expandafter\def\csname n@PlainOwnBVsSelfShortM\endcsname{+0.31}
\expandafter\def\csname n@PlainOwnBVsSelfShortL\endcsname{+0.30}
\expandafter\def\csname n@PlainOwnBVsSelfShortLAbs\endcsname{0.30}
\expandafter\def\csname n@PlainOwnBVsSelfShortSeedC\endcsname{+0.12}
\expandafter\def\csname n@PlainOwnBVsSelfShortSeedCAbs\endcsname{0.12}
\expandafter\def\csname n@PlainOwnBVsSelfShortSeedCALow\endcsname{+0.01}
\expandafter\def\csname n@PlainOwnBVsSelfShortSeedCAHigh\endcsname{+0.26}
\expandafter\def\csname n@PlainOwnBVsSelfShortSeedCBLow\endcsname{+0.01}
\expandafter\def\csname n@PlainOwnBVsSelfShortSeedCBHigh\endcsname{+0.26}
\expandafter\def\csname n@PlainOwnBVsSelfShortSeedCFifty\endcsname{\nm 0.20}
\expandafter\def\csname n@PlainOwnBVsSelfShortSeedCSeventyFive\endcsname{+0.49}
\expandafter\def\csname n@PlainOwnBVsSelfShortSeedCS\endcsname{+0.04}
\expandafter\def\csname n@PlainOwnBVsSelfShortSeedCM\endcsname{+0.34}
\expandafter\def\csname n@PlainOwnBVsSelfShortSeedCL\endcsname{+0.11}
\expandafter\def\csname n@PlainOwnBVsSelfShortSeedCLAbs\endcsname{0.11}
\expandafter\def\csname n@PlainOwnBVsSharedShortRep\endcsname{+0.41}
\expandafter\def\csname n@PlainOwnBVsSharedShortRepAbs\endcsname{0.41}
\expandafter\def\csname n@PlainOwnBVsSharedShortRepALow\endcsname{+0.29}
\expandafter\def\csname n@PlainOwnBVsSharedShortRepAHigh\endcsname{+0.56}
\expandafter\def\csname n@PlainOwnBVsSharedShortRepBLow\endcsname{+0.28}
\expandafter\def\csname n@PlainOwnBVsSharedShortRepBHigh\endcsname{+0.55}
\expandafter\def\csname n@PlainOwnBVsSharedShortRepFifty\endcsname{+0.52}
\expandafter\def\csname n@PlainOwnBVsSharedShortRepSeventyFive\endcsname{+0.40}
\expandafter\def\csname n@PlainOwnBVsSharedShortRepS\endcsname{+0.13}
\expandafter\def\csname n@PlainOwnBVsSharedShortRepM\endcsname{+0.60}
\expandafter\def\csname n@PlainOwnBVsSharedShortRepL\endcsname{+0.19}
\expandafter\def\csname n@PlainOwnBVsSharedShortRepLAbs\endcsname{0.19}
\expandafter\def\csname n@PlainOwnBVsSharedShort\endcsname{+0.36}
\expandafter\def\csname n@PlainOwnBVsSharedShortAbs\endcsname{0.36}
\expandafter\def\csname n@PlainOwnBVsSharedShortALow\endcsname{+0.24}
\expandafter\def\csname n@PlainOwnBVsSharedShortAHigh\endcsname{+0.51}
\expandafter\def\csname n@PlainOwnBVsSharedShortBLow\endcsname{+0.22}
\expandafter\def\csname n@PlainOwnBVsSharedShortBHigh\endcsname{+0.50}
\expandafter\def\csname n@PlainOwnBVsSharedShortFifty\endcsname{+0.51}
\expandafter\def\csname n@PlainOwnBVsSharedShortSeventyFive\endcsname{+0.21}
\expandafter\def\csname n@PlainOwnBVsSharedShortS\endcsname{+0.15}
\expandafter\def\csname n@PlainOwnBVsSharedShortM\endcsname{+0.56}
\expandafter\def\csname n@PlainOwnBVsSharedShortL\endcsname{+0.07}
\expandafter\def\csname n@PlainOwnBVsSharedShortLAbs\endcsname{0.07}
\expandafter\def\csname n@PlainOwnBVsNative\endcsname{+3.04}
\expandafter\def\csname n@PlainOwnBVsNativeAbs\endcsname{3.04}
\expandafter\def\csname n@PlainOwnBVsNativeALow\endcsname{+2.74}
\expandafter\def\csname n@PlainOwnBVsNativeAHigh\endcsname{+3.34}
\expandafter\def\csname n@PlainOwnBVsNativeBLow\endcsname{+2.77}
\expandafter\def\csname n@PlainOwnBVsNativeBHigh\endcsname{+3.32}
\expandafter\def\csname n@PlainOwnBVsNativeFifty\endcsname{+3.26}
\expandafter\def\csname n@PlainOwnBVsNativeSeventyFive\endcsname{+3.42}
\expandafter\def\csname n@PlainOwnBVsNativeS\endcsname{+5.47}
\expandafter\def\csname n@PlainOwnBVsNativeM\endcsname{+3.41}
\expandafter\def\csname n@PlainOwnBVsNativeL\endcsname{+0.32}
\expandafter\def\csname n@PlainOwnBVsNativeLAbs\endcsname{0.32}
\expandafter\def\csname n@PlainOwnCVsSelfShortSeedC\endcsname{+0.09}
\expandafter\def\csname n@PlainOwnCVsSelfShortSeedCAbs\endcsname{0.09}
\expandafter\def\csname n@PlainOwnCVsSelfShortSeedCALow\endcsname{\nm 0.04}
\expandafter\def\csname n@PlainOwnCVsSelfShortSeedCAHigh\endcsname{+0.25}
\expandafter\def\csname n@PlainOwnCVsSelfShortSeedCBLow\endcsname{\nm 0.06}
\expandafter\def\csname n@PlainOwnCVsSelfShortSeedCBHigh\endcsname{+0.22}
\expandafter\def\csname n@PlainOwnCVsSelfShortSeedCFifty\endcsname{\nm 0.28}
\expandafter\def\csname n@PlainOwnCVsSelfShortSeedCSeventyFive\endcsname{+0.42}
\expandafter\def\csname n@PlainOwnCVsSelfShortSeedCS\endcsname{+0.03}
\expandafter\def\csname n@PlainOwnCVsSelfShortSeedCM\endcsname{+0.21}
\expandafter\def\csname n@PlainOwnCVsSelfShortSeedCL\endcsname{\nm 0.34}
\expandafter\def\csname n@PlainOwnCVsSelfShortSeedCLAbs\endcsname{0.34}
\expandafter\def\csname n@PlainOwnCVsSelfShort\endcsname{+0.11}
\expandafter\def\csname n@PlainOwnCVsSelfShortAbs\endcsname{0.11}
\expandafter\def\csname n@PlainOwnCVsSelfShortALow\endcsname{\nm 0.01}
\expandafter\def\csname n@PlainOwnCVsSelfShortAHigh\endcsname{+0.25}
\expandafter\def\csname n@PlainOwnCVsSelfShortBLow\endcsname{+0.01}
\expandafter\def\csname n@PlainOwnCVsSelfShortBHigh\endcsname{+0.24}
\expandafter\def\csname n@PlainOwnCVsSelfShortFifty\endcsname{\nm 0.24}
\expandafter\def\csname n@PlainOwnCVsSelfShortSeventyFive\endcsname{+0.31}
\expandafter\def\csname n@PlainOwnCVsSelfShortS\endcsname{+0.07}
\expandafter\def\csname n@PlainOwnCVsSelfShortM\endcsname{+0.17}
\expandafter\def\csname n@PlainOwnCVsSelfShortL\endcsname{\nm 0.15}
\expandafter\def\csname n@PlainOwnCVsSelfShortLAbs\endcsname{0.15}
\expandafter\def\csname n@PlainOwnCVsSelfShortRep\endcsname{+0.09}
\expandafter\def\csname n@PlainOwnCVsSelfShortRepAbs\endcsname{0.09}
\expandafter\def\csname n@PlainOwnCVsSelfShortRepALow\endcsname{\nm 0.03}
\expandafter\def\csname n@PlainOwnCVsSelfShortRepAHigh\endcsname{+0.25}
\expandafter\def\csname n@PlainOwnCVsSelfShortRepBLow\endcsname{\nm 0.06}
\expandafter\def\csname n@PlainOwnCVsSelfShortRepBHigh\endcsname{+0.25}
\expandafter\def\csname n@PlainOwnCVsSelfShortRepFifty\endcsname{\nm 0.37}
\expandafter\def\csname n@PlainOwnCVsSelfShortRepSeventyFive\endcsname{+0.19}
\expandafter\def\csname n@PlainOwnCVsSelfShortRepS\endcsname{+0.12}
\expandafter\def\csname n@PlainOwnCVsSelfShortRepM\endcsname{+0.23}
\expandafter\def\csname n@PlainOwnCVsSelfShortRepL\endcsname{\nm 0.02}
\expandafter\def\csname n@PlainOwnCVsSelfShortRepLAbs\endcsname{0.02}
\expandafter\def\csname n@PlainOwnCVsSharedShort\endcsname{+0.33}
\expandafter\def\csname n@PlainOwnCVsSharedShortAbs\endcsname{0.33}
\expandafter\def\csname n@PlainOwnCVsSharedShortALow\endcsname{+0.18}
\expandafter\def\csname n@PlainOwnCVsSharedShortAHigh\endcsname{+0.49}
\expandafter\def\csname n@PlainOwnCVsSharedShortBLow\endcsname{+0.16}
\expandafter\def\csname n@PlainOwnCVsSharedShortBHigh\endcsname{+0.47}
\expandafter\def\csname n@PlainOwnCVsSharedShortFifty\endcsname{+0.43}
\expandafter\def\csname n@PlainOwnCVsSharedShortSeventyFive\endcsname{+0.14}
\expandafter\def\csname n@PlainOwnCVsSharedShortS\endcsname{+0.14}
\expandafter\def\csname n@PlainOwnCVsSharedShortM\endcsname{+0.42}
\expandafter\def\csname n@PlainOwnCVsSharedShortL\endcsname{\nm 0.38}
\expandafter\def\csname n@PlainOwnCVsSharedShortLAbs\endcsname{0.38}
\expandafter\def\csname n@PlainOwnCVsSharedShortRep\endcsname{+0.39}
\expandafter\def\csname n@PlainOwnCVsSharedShortRepAbs\endcsname{0.39}
\expandafter\def\csname n@PlainOwnCVsSharedShortRepALow\endcsname{+0.23}
\expandafter\def\csname n@PlainOwnCVsSharedShortRepAHigh\endcsname{+0.53}
\expandafter\def\csname n@PlainOwnCVsSharedShortRepBLow\endcsname{+0.19}
\expandafter\def\csname n@PlainOwnCVsSharedShortRepBHigh\endcsname{+0.52}
\expandafter\def\csname n@PlainOwnCVsSharedShortRepFifty\endcsname{+0.44}
\expandafter\def\csname n@PlainOwnCVsSharedShortRepSeventyFive\endcsname{+0.34}
\expandafter\def\csname n@PlainOwnCVsSharedShortRepS\endcsname{+0.12}
\expandafter\def\csname n@PlainOwnCVsSharedShortRepM\endcsname{+0.47}
\expandafter\def\csname n@PlainOwnCVsSharedShortRepL\endcsname{\nm 0.26}
\expandafter\def\csname n@PlainOwnCVsSharedShortRepLAbs\endcsname{0.26}
\expandafter\def\csname n@PlainOwnCVsNative\endcsname{+3.01}
\expandafter\def\csname n@PlainOwnCVsNativeAbs\endcsname{3.01}
\expandafter\def\csname n@PlainOwnCVsNativeALow\endcsname{+2.73}
\expandafter\def\csname n@PlainOwnCVsNativeAHigh\endcsname{+3.31}
\expandafter\def\csname n@PlainOwnCVsNativeBLow\endcsname{+2.72}
\expandafter\def\csname n@PlainOwnCVsNativeBHigh\endcsname{+3.28}
\expandafter\def\csname n@PlainOwnCVsNativeFifty\endcsname{+3.19}
\expandafter\def\csname n@PlainOwnCVsNativeSeventyFive\endcsname{+3.35}
\expandafter\def\csname n@PlainOwnCVsNativeS\endcsname{+5.46}
\expandafter\def\csname n@PlainOwnCVsNativeM\endcsname{+3.27}
\expandafter\def\csname n@PlainOwnCVsNativeL\endcsname{\nm 0.13}
\expandafter\def\csname n@PlainOwnCVsNativeLAbs\endcsname{0.13}
\expandafter\def\csname n@PlainOwnDVsSelfShortSeedD\endcsname{+0.10}
\expandafter\def\csname n@PlainOwnDVsSelfShortSeedDAbs\endcsname{0.10}
\expandafter\def\csname n@PlainOwnDVsSelfShortSeedDALow\endcsname{\nm 0.01}
\expandafter\def\csname n@PlainOwnDVsSelfShortSeedDAHigh\endcsname{+0.25}
\expandafter\def\csname n@PlainOwnDVsSelfShortSeedDBLow\endcsname{\nm 0.04}
\expandafter\def\csname n@PlainOwnDVsSelfShortSeedDBHigh\endcsname{+0.25}
\expandafter\def\csname n@PlainOwnDVsSelfShortSeedDFifty\endcsname{\nm 0.30}
\expandafter\def\csname n@PlainOwnDVsSelfShortSeedDSeventyFive\endcsname{+0.47}
\expandafter\def\csname n@PlainOwnDVsSelfShortSeedDS\endcsname{+0.16}
\expandafter\def\csname n@PlainOwnDVsSelfShortSeedDM\endcsname{+0.33}
\expandafter\def\csname n@PlainOwnDVsSelfShortSeedDL\endcsname{+0.10}
\expandafter\def\csname n@PlainOwnDVsSelfShortSeedDLAbs\endcsname{0.10}
\expandafter\def\csname n@PlainOwnDVsSelfShortSeedE\endcsname{+0.14}
\expandafter\def\csname n@PlainOwnDVsSelfShortSeedEAbs\endcsname{0.14}
\expandafter\def\csname n@PlainOwnDVsSelfShortSeedEALow\endcsname{+0.02}
\expandafter\def\csname n@PlainOwnDVsSelfShortSeedEAHigh\endcsname{+0.28}
\expandafter\def\csname n@PlainOwnDVsSelfShortSeedEBLow\endcsname{\nm 0.01}
\expandafter\def\csname n@PlainOwnDVsSelfShortSeedEBHigh\endcsname{+0.30}
\expandafter\def\csname n@PlainOwnDVsSelfShortSeedEFifty\endcsname{\nm 0.29}
\expandafter\def\csname n@PlainOwnDVsSelfShortSeedESeventyFive\endcsname{+0.69}
\expandafter\def\csname n@PlainOwnDVsSelfShortSeedES\endcsname{+0.06}
\expandafter\def\csname n@PlainOwnDVsSelfShortSeedEM\endcsname{+0.29}
\expandafter\def\csname n@PlainOwnDVsSelfShortSeedEL\endcsname{\nm 0.04}
\expandafter\def\csname n@PlainOwnDVsSelfShortSeedELAbs\endcsname{0.04}
\expandafter\def\csname n@PlainOwnDVsSharedShortSeedD\endcsname{+0.38}
\expandafter\def\csname n@PlainOwnDVsSharedShortSeedDAbs\endcsname{0.38}
\expandafter\def\csname n@PlainOwnDVsSharedShortSeedDALow\endcsname{+0.21}
\expandafter\def\csname n@PlainOwnDVsSharedShortSeedDAHigh\endcsname{+0.55}
\expandafter\def\csname n@PlainOwnDVsSharedShortSeedDBLow\endcsname{+0.19}
\expandafter\def\csname n@PlainOwnDVsSharedShortSeedDBHigh\endcsname{+0.54}
\expandafter\def\csname n@PlainOwnDVsSharedShortSeedDFifty\endcsname{+0.41}
\expandafter\def\csname n@PlainOwnDVsSharedShortSeedDSeventyFive\endcsname{+0.46}
\expandafter\def\csname n@PlainOwnDVsSharedShortSeedDS\endcsname{+0.14}
\expandafter\def\csname n@PlainOwnDVsSharedShortSeedDM\endcsname{+0.52}
\expandafter\def\csname n@PlainOwnDVsSharedShortSeedDL\endcsname{+0.29}
\expandafter\def\csname n@PlainOwnDVsSharedShortSeedDLAbs\endcsname{0.29}
\expandafter\def\csname n@PlainOwnDVsSharedShortSeedE\endcsname{+0.35}
\expandafter\def\csname n@PlainOwnDVsSharedShortSeedEAbs\endcsname{0.35}
\expandafter\def\csname n@PlainOwnDVsSharedShortSeedEALow\endcsname{+0.19}
\expandafter\def\csname n@PlainOwnDVsSharedShortSeedEAHigh\endcsname{+0.51}
\expandafter\def\csname n@PlainOwnDVsSharedShortSeedEBLow\endcsname{+0.17}
\expandafter\def\csname n@PlainOwnDVsSharedShortSeedEBHigh\endcsname{+0.54}
\expandafter\def\csname n@PlainOwnDVsSharedShortSeedEFifty\endcsname{+0.41}
\expandafter\def\csname n@PlainOwnDVsSharedShortSeedESeventyFive\endcsname{+0.45}
\expandafter\def\csname n@PlainOwnDVsSharedShortSeedES\endcsname{+0.13}
\expandafter\def\csname n@PlainOwnDVsSharedShortSeedEM\endcsname{+0.60}
\expandafter\def\csname n@PlainOwnDVsSharedShortSeedEL\endcsname{\nm 0.03}
\expandafter\def\csname n@PlainOwnDVsSharedShortSeedELAbs\endcsname{0.03}
\expandafter\def\csname n@PlainOwnDVsPlainShort\endcsname{+0.04}
\expandafter\def\csname n@PlainOwnDVsPlainShortAbs\endcsname{0.04}
\expandafter\def\csname n@PlainOwnDVsPlainShortALow\endcsname{\nm 0.03}
\expandafter\def\csname n@PlainOwnDVsPlainShortAHigh\endcsname{+0.11}
\expandafter\def\csname n@PlainOwnDVsPlainShortBLow\endcsname{\nm 0.03}
\expandafter\def\csname n@PlainOwnDVsPlainShortBHigh\endcsname{+0.12}
\expandafter\def\csname n@PlainOwnDVsPlainShortFifty\endcsname{+0.01}
\expandafter\def\csname n@PlainOwnDVsPlainShortSeventyFive\endcsname{+0.28}
\expandafter\def\csname n@PlainOwnDVsPlainShortS\endcsname{\nm 0.04}
\expandafter\def\csname n@PlainOwnDVsPlainShortM\endcsname{+0.11}
\expandafter\def\csname n@PlainOwnDVsPlainShortL\endcsname{+0.23}
\expandafter\def\csname n@PlainOwnDVsPlainShortLAbs\endcsname{0.23}
\expandafter\def\csname n@PlainOwnDVsNative\endcsname{+3.09}
\expandafter\def\csname n@PlainOwnDVsNativeAbs\endcsname{3.09}
\expandafter\def\csname n@PlainOwnDVsNativeALow\endcsname{+2.76}
\expandafter\def\csname n@PlainOwnDVsNativeAHigh\endcsname{+3.36}
\expandafter\def\csname n@PlainOwnDVsNativeBLow\endcsname{+2.79}
\expandafter\def\csname n@PlainOwnDVsNativeBHigh\endcsname{+3.35}
\expandafter\def\csname n@PlainOwnDVsNativeFifty\endcsname{+3.22}
\expandafter\def\csname n@PlainOwnDVsNativeSeventyFive\endcsname{+3.72}
\expandafter\def\csname n@PlainOwnDVsNativeS\endcsname{+5.52}
\expandafter\def\csname n@PlainOwnDVsNativeM\endcsname{+3.44}
\expandafter\def\csname n@PlainOwnDVsNativeL\endcsname{+0.18}
\expandafter\def\csname n@PlainOwnDVsNativeLAbs\endcsname{0.18}
\expandafter\def\csname n@PlainOwnEVsSelfShortSeedE\endcsname{+0.09}
\expandafter\def\csname n@PlainOwnEVsSelfShortSeedEAbs\endcsname{0.09}
\expandafter\def\csname n@PlainOwnEVsSelfShortSeedEALow\endcsname{\nm 0.03}
\expandafter\def\csname n@PlainOwnEVsSelfShortSeedEAHigh\endcsname{+0.23}
\expandafter\def\csname n@PlainOwnEVsSelfShortSeedEBLow\endcsname{\nm 0.00}
\expandafter\def\csname n@PlainOwnEVsSelfShortSeedEBHigh\endcsname{+0.23}
\expandafter\def\csname n@PlainOwnEVsSelfShortSeedEFifty\endcsname{\nm 0.26}
\expandafter\def\csname n@PlainOwnEVsSelfShortSeedESeventyFive\endcsname{+0.41}
\expandafter\def\csname n@PlainOwnEVsSelfShortSeedES\endcsname{+0.08}
\expandafter\def\csname n@PlainOwnEVsSelfShortSeedEM\endcsname{+0.25}
\expandafter\def\csname n@PlainOwnEVsSelfShortSeedEL\endcsname{\nm 0.12}
\expandafter\def\csname n@PlainOwnEVsSelfShortSeedELAbs\endcsname{0.12}
\expandafter\def\csname n@PlainOwnEVsSelfShortSeedD\endcsname{+0.05}
\expandafter\def\csname n@PlainOwnEVsSelfShortSeedDAbs\endcsname{0.05}
\expandafter\def\csname n@PlainOwnEVsSelfShortSeedDALow\endcsname{\nm 0.06}
\expandafter\def\csname n@PlainOwnEVsSelfShortSeedDAHigh\endcsname{+0.22}
\expandafter\def\csname n@PlainOwnEVsSelfShortSeedDBLow\endcsname{\nm 0.05}
\expandafter\def\csname n@PlainOwnEVsSelfShortSeedDBHigh\endcsname{+0.20}
\expandafter\def\csname n@PlainOwnEVsSelfShortSeedDFifty\endcsname{\nm 0.27}
\expandafter\def\csname n@PlainOwnEVsSelfShortSeedDSeventyFive\endcsname{+0.19}
\expandafter\def\csname n@PlainOwnEVsSelfShortSeedDS\endcsname{+0.18}
\expandafter\def\csname n@PlainOwnEVsSelfShortSeedDM\endcsname{+0.28}
\expandafter\def\csname n@PlainOwnEVsSelfShortSeedDL\endcsname{+0.02}
\expandafter\def\csname n@PlainOwnEVsSelfShortSeedDLAbs\endcsname{0.02}
\expandafter\def\csname n@PlainOwnEVsSharedShortSeedE\endcsname{+0.30}
\expandafter\def\csname n@PlainOwnEVsSharedShortSeedEAbs\endcsname{0.30}
\expandafter\def\csname n@PlainOwnEVsSharedShortSeedEALow\endcsname{+0.13}
\expandafter\def\csname n@PlainOwnEVsSharedShortSeedEAHigh\endcsname{+0.48}
\expandafter\def\csname n@PlainOwnEVsSharedShortSeedEBLow\endcsname{+0.14}
\expandafter\def\csname n@PlainOwnEVsSharedShortSeedEBHigh\endcsname{+0.50}
\expandafter\def\csname n@PlainOwnEVsSharedShortSeedEFifty\endcsname{+0.44}
\expandafter\def\csname n@PlainOwnEVsSharedShortSeedESeventyFive\endcsname{+0.17}
\expandafter\def\csname n@PlainOwnEVsSharedShortSeedES\endcsname{+0.15}
\expandafter\def\csname n@PlainOwnEVsSharedShortSeedEM\endcsname{+0.56}
\expandafter\def\csname n@PlainOwnEVsSharedShortSeedEL\endcsname{\nm 0.11}
\expandafter\def\csname n@PlainOwnEVsSharedShortSeedELAbs\endcsname{0.11}
\expandafter\def\csname n@PlainOwnEVsSharedShortSeedD\endcsname{+0.33}
\expandafter\def\csname n@PlainOwnEVsSharedShortSeedDAbs\endcsname{0.33}
\expandafter\def\csname n@PlainOwnEVsSharedShortSeedDALow\endcsname{+0.15}
\expandafter\def\csname n@PlainOwnEVsSharedShortSeedDAHigh\endcsname{+0.52}
\expandafter\def\csname n@PlainOwnEVsSharedShortSeedDBLow\endcsname{+0.13}
\expandafter\def\csname n@PlainOwnEVsSharedShortSeedDBHigh\endcsname{+0.51}
\expandafter\def\csname n@PlainOwnEVsSharedShortSeedDFifty\endcsname{+0.44}
\expandafter\def\csname n@PlainOwnEVsSharedShortSeedDSeventyFive\endcsname{+0.18}
\expandafter\def\csname n@PlainOwnEVsSharedShortSeedDS\endcsname{+0.17}
\expandafter\def\csname n@PlainOwnEVsSharedShortSeedDM\endcsname{+0.48}
\expandafter\def\csname n@PlainOwnEVsSharedShortSeedDL\endcsname{+0.21}
\expandafter\def\csname n@PlainOwnEVsSharedShortSeedDLAbs\endcsname{0.21}
\expandafter\def\csname n@PlainOwnEVsPlainShort\endcsname{\nm 0.01}
\expandafter\def\csname n@PlainOwnEVsPlainShortAbs\endcsname{0.01}
\expandafter\def\csname n@PlainOwnEVsPlainShortALow\endcsname{\nm 0.07}
\expandafter\def\csname n@PlainOwnEVsPlainShortAHigh\endcsname{+0.06}
\expandafter\def\csname n@PlainOwnEVsPlainShortBLow\endcsname{\nm 0.07}
\expandafter\def\csname n@PlainOwnEVsPlainShortBHigh\endcsname{+0.07}
\expandafter\def\csname n@PlainOwnEVsPlainShortFifty\endcsname{+0.04}
\expandafter\def\csname n@PlainOwnEVsPlainShortSeventyFive\endcsname{+0.00}
\expandafter\def\csname n@PlainOwnEVsPlainShortS\endcsname{\nm 0.02}
\expandafter\def\csname n@PlainOwnEVsPlainShortM\endcsname{+0.07}
\expandafter\def\csname n@PlainOwnEVsPlainShortL\endcsname{+0.15}
\expandafter\def\csname n@PlainOwnEVsPlainShortLAbs\endcsname{0.15}
\expandafter\def\csname n@PlainOwnEVsNative\endcsname{+3.04}
\expandafter\def\csname n@PlainOwnEVsNativeAbs\endcsname{3.04}
\expandafter\def\csname n@PlainOwnEVsNativeALow\endcsname{+2.76}
\expandafter\def\csname n@PlainOwnEVsNativeAHigh\endcsname{+3.34}
\expandafter\def\csname n@PlainOwnEVsNativeBLow\endcsname{+2.76}
\expandafter\def\csname n@PlainOwnEVsNativeBHigh\endcsname{+3.32}
\expandafter\def\csname n@PlainOwnEVsNativeFifty\endcsname{+3.25}
\expandafter\def\csname n@PlainOwnEVsNativeSeventyFive\endcsname{+3.44}
\expandafter\def\csname n@PlainOwnEVsNativeS\endcsname{+5.54}
\expandafter\def\csname n@PlainOwnEVsNativeM\endcsname{+3.40}
\expandafter\def\csname n@PlainOwnEVsNativeL\endcsname{+0.10}
\expandafter\def\csname n@PlainOwnEVsNativeLAbs\endcsname{0.10}
\expandafter\def\csname n@PlainOwnLongVsSelfLong\endcsname{+0.15}
\expandafter\def\csname n@PlainOwnLongVsSelfLongAbs\endcsname{0.15}
\expandafter\def\csname n@PlainOwnLongVsSelfLongALow\endcsname{+0.05}
\expandafter\def\csname n@PlainOwnLongVsSelfLongAHigh\endcsname{+0.31}
\expandafter\def\csname n@PlainOwnLongVsSelfLongBLow\endcsname{\nm 0.02}
\expandafter\def\csname n@PlainOwnLongVsSelfLongBHigh\endcsname{+0.32}
\expandafter\def\csname n@PlainOwnLongVsSelfLongFifty\endcsname{\nm 0.20}
\expandafter\def\csname n@PlainOwnLongVsSelfLongSeventyFive\endcsname{+0.39}
\expandafter\def\csname n@PlainOwnLongVsSelfLongS\endcsname{+0.04}
\expandafter\def\csname n@PlainOwnLongVsSelfLongM\endcsname{+0.37}
\expandafter\def\csname n@PlainOwnLongVsSelfLongL\endcsname{+0.01}
\expandafter\def\csname n@PlainOwnLongVsSelfLongLAbs\endcsname{0.01}
\expandafter\def\csname n@PlainOwnLongVsSelfLongRep\endcsname{+0.18}
\expandafter\def\csname n@PlainOwnLongVsSelfLongRepAbs\endcsname{0.18}
\expandafter\def\csname n@PlainOwnLongVsSelfLongRepALow\endcsname{+0.05}
\expandafter\def\csname n@PlainOwnLongVsSelfLongRepAHigh\endcsname{+0.35}
\expandafter\def\csname n@PlainOwnLongVsSelfLongRepBLow\endcsname{+0.02}
\expandafter\def\csname n@PlainOwnLongVsSelfLongRepBHigh\endcsname{+0.35}
\expandafter\def\csname n@PlainOwnLongVsSelfLongRepFifty\endcsname{\nm 0.20}
\expandafter\def\csname n@PlainOwnLongVsSelfLongRepSeventyFive\endcsname{+0.43}
\expandafter\def\csname n@PlainOwnLongVsSelfLongRepS\endcsname{+0.12}
\expandafter\def\csname n@PlainOwnLongVsSelfLongRepM\endcsname{+0.55}
\expandafter\def\csname n@PlainOwnLongVsSelfLongRepL\endcsname{\nm 0.23}
\expandafter\def\csname n@PlainOwnLongVsSelfLongRepLAbs\endcsname{0.23}
\expandafter\def\csname n@PlainOwnLongVsSharedLong\endcsname{+0.37}
\expandafter\def\csname n@PlainOwnLongVsSharedLongAbs\endcsname{0.37}
\expandafter\def\csname n@PlainOwnLongVsSharedLongALow\endcsname{+0.19}
\expandafter\def\csname n@PlainOwnLongVsSharedLongAHigh\endcsname{+0.53}
\expandafter\def\csname n@PlainOwnLongVsSharedLongBLow\endcsname{+0.16}
\expandafter\def\csname n@PlainOwnLongVsSharedLongBHigh\endcsname{+0.55}
\expandafter\def\csname n@PlainOwnLongVsSharedLongFifty\endcsname{+0.44}
\expandafter\def\csname n@PlainOwnLongVsSharedLongSeventyFive\endcsname{+0.07}
\expandafter\def\csname n@PlainOwnLongVsSharedLongS\endcsname{+0.14}
\expandafter\def\csname n@PlainOwnLongVsSharedLongM\endcsname{+0.59}
\expandafter\def\csname n@PlainOwnLongVsSharedLongL\endcsname{+0.07}
\expandafter\def\csname n@PlainOwnLongVsSharedLongLAbs\endcsname{0.07}
\expandafter\def\csname n@PlainOwnLongVsSharedLongRep\endcsname{+0.41}
\expandafter\def\csname n@PlainOwnLongVsSharedLongRepAbs\endcsname{0.41}
\expandafter\def\csname n@PlainOwnLongVsSharedLongRepALow\endcsname{+0.28}
\expandafter\def\csname n@PlainOwnLongVsSharedLongRepAHigh\endcsname{+0.53}
\expandafter\def\csname n@PlainOwnLongVsSharedLongRepBLow\endcsname{+0.25}
\expandafter\def\csname n@PlainOwnLongVsSharedLongRepBHigh\endcsname{+0.55}
\expandafter\def\csname n@PlainOwnLongVsSharedLongRepFifty\endcsname{+0.45}
\expandafter\def\csname n@PlainOwnLongVsSharedLongRepSeventyFive\endcsname{+0.19}
\expandafter\def\csname n@PlainOwnLongVsSharedLongRepS\endcsname{+0.09}
\expandafter\def\csname n@PlainOwnLongVsSharedLongRepM\endcsname{+0.56}
\expandafter\def\csname n@PlainOwnLongVsSharedLongRepL\endcsname{+0.43}
\expandafter\def\csname n@PlainOwnLongVsSharedLongRepLAbs\endcsname{0.43}
\expandafter\def\csname n@PlainOwnLongVsNative\endcsname{+3.21}
\expandafter\def\csname n@PlainOwnLongVsNativeAbs\endcsname{3.21}
\expandafter\def\csname n@PlainOwnLongVsNativeALow\endcsname{+2.98}
\expandafter\def\csname n@PlainOwnLongVsNativeAHigh\endcsname{+3.49}
\expandafter\def\csname n@PlainOwnLongVsNativeBLow\endcsname{+2.91}
\expandafter\def\csname n@PlainOwnLongVsNativeBHigh\endcsname{+3.48}
\expandafter\def\csname n@PlainOwnLongVsNativeFifty\endcsname{+3.40}
\expandafter\def\csname n@PlainOwnLongVsNativeSeventyFive\endcsname{+3.51}
\expandafter\def\csname n@PlainOwnLongVsNativeS\endcsname{+5.69}
\expandafter\def\csname n@PlainOwnLongVsNativeM\endcsname{+3.68}
\expandafter\def\csname n@PlainOwnLongVsNativeL\endcsname{+0.39}
\expandafter\def\csname n@PlainOwnLongVsNativeLAbs\endcsname{0.39}
\expandafter\def\csname n@PlainOwnLongBVsSelfLong\endcsname{+0.16}
\expandafter\def\csname n@PlainOwnLongBVsSelfLongAbs\endcsname{0.16}
\expandafter\def\csname n@PlainOwnLongBVsSelfLongALow\endcsname{+0.05}
\expandafter\def\csname n@PlainOwnLongBVsSelfLongAHigh\endcsname{+0.31}
\expandafter\def\csname n@PlainOwnLongBVsSelfLongBLow\endcsname{+0.02}
\expandafter\def\csname n@PlainOwnLongBVsSelfLongBHigh\endcsname{+0.31}
\expandafter\def\csname n@PlainOwnLongBVsSelfLongFifty\endcsname{\nm 0.23}
\expandafter\def\csname n@PlainOwnLongBVsSelfLongSeventyFive\endcsname{+0.54}
\expandafter\def\csname n@PlainOwnLongBVsSelfLongS\endcsname{+0.02}
\expandafter\def\csname n@PlainOwnLongBVsSelfLongM\endcsname{+0.26}
\expandafter\def\csname n@PlainOwnLongBVsSelfLongL\endcsname{\nm 0.05}
\expandafter\def\csname n@PlainOwnLongBVsSelfLongLAbs\endcsname{0.05}
\expandafter\def\csname n@PlainOwnLongBVsSelfLongRep\endcsname{+0.19}
\expandafter\def\csname n@PlainOwnLongBVsSelfLongRepAbs\endcsname{0.19}
\expandafter\def\csname n@PlainOwnLongBVsSelfLongRepALow\endcsname{+0.06}
\expandafter\def\csname n@PlainOwnLongBVsSelfLongRepAHigh\endcsname{+0.36}
\expandafter\def\csname n@PlainOwnLongBVsSelfLongRepBLow\endcsname{+0.05}
\expandafter\def\csname n@PlainOwnLongBVsSelfLongRepBHigh\endcsname{+0.37}
\expandafter\def\csname n@PlainOwnLongBVsSelfLongRepFifty\endcsname{\nm 0.23}
\expandafter\def\csname n@PlainOwnLongBVsSelfLongRepSeventyFive\endcsname{+0.59}
\expandafter\def\csname n@PlainOwnLongBVsSelfLongRepS\endcsname{+0.10}
\expandafter\def\csname n@PlainOwnLongBVsSelfLongRepM\endcsname{+0.43}
\expandafter\def\csname n@PlainOwnLongBVsSelfLongRepL\endcsname{\nm 0.29}
\expandafter\def\csname n@PlainOwnLongBVsSelfLongRepLAbs\endcsname{0.29}
\expandafter\def\csname n@PlainOwnLongBVsSharedLong\endcsname{+0.39}
\expandafter\def\csname n@PlainOwnLongBVsSharedLongAbs\endcsname{0.39}
\expandafter\def\csname n@PlainOwnLongBVsSharedLongALow\endcsname{+0.20}
\expandafter\def\csname n@PlainOwnLongBVsSharedLongAHigh\endcsname{+0.56}
\expandafter\def\csname n@PlainOwnLongBVsSharedLongBLow\endcsname{+0.21}
\expandafter\def\csname n@PlainOwnLongBVsSharedLongBHigh\endcsname{+0.55}
\expandafter\def\csname n@PlainOwnLongBVsSharedLongFifty\endcsname{+0.40}
\expandafter\def\csname n@PlainOwnLongBVsSharedLongSeventyFive\endcsname{+0.22}
\expandafter\def\csname n@PlainOwnLongBVsSharedLongS\endcsname{+0.12}
\expandafter\def\csname n@PlainOwnLongBVsSharedLongM\endcsname{+0.47}
\expandafter\def\csname n@PlainOwnLongBVsSharedLongL\endcsname{+0.01}
\expandafter\def\csname n@PlainOwnLongBVsSharedLongLAbs\endcsname{0.01}
\expandafter\def\csname n@PlainOwnLongBVsSharedLongRep\endcsname{+0.42}
\expandafter\def\csname n@PlainOwnLongBVsSharedLongRepAbs\endcsname{0.42}
\expandafter\def\csname n@PlainOwnLongBVsSharedLongRepALow\endcsname{+0.28}
\expandafter\def\csname n@PlainOwnLongBVsSharedLongRepAHigh\endcsname{+0.55}
\expandafter\def\csname n@PlainOwnLongBVsSharedLongRepBLow\endcsname{+0.28}
\expandafter\def\csname n@PlainOwnLongBVsSharedLongRepBHigh\endcsname{+0.55}
\expandafter\def\csname n@PlainOwnLongBVsSharedLongRepFifty\endcsname{+0.42}
\expandafter\def\csname n@PlainOwnLongBVsSharedLongRepSeventyFive\endcsname{+0.35}
\expandafter\def\csname n@PlainOwnLongBVsSharedLongRepS\endcsname{+0.07}
\expandafter\def\csname n@PlainOwnLongBVsSharedLongRepM\endcsname{+0.44}
\expandafter\def\csname n@PlainOwnLongBVsSharedLongRepL\endcsname{+0.37}
\expandafter\def\csname n@PlainOwnLongBVsSharedLongRepLAbs\endcsname{0.37}
\expandafter\def\csname n@PlainOwnLongBVsNative\endcsname{+3.23}
\expandafter\def\csname n@PlainOwnLongBVsNativeAbs\endcsname{3.23}
\expandafter\def\csname n@PlainOwnLongBVsNativeALow\endcsname{+2.93}
\expandafter\def\csname n@PlainOwnLongBVsNativeAHigh\endcsname{+3.52}
\expandafter\def\csname n@PlainOwnLongBVsNativeBLow\endcsname{+2.90}
\expandafter\def\csname n@PlainOwnLongBVsNativeBHigh\endcsname{+3.52}
\expandafter\def\csname n@PlainOwnLongBVsNativeFifty\endcsname{+3.37}
\expandafter\def\csname n@PlainOwnLongBVsNativeSeventyFive\endcsname{+3.66}
\expandafter\def\csname n@PlainOwnLongBVsNativeS\endcsname{+5.67}
\expandafter\def\csname n@PlainOwnLongBVsNativeM\endcsname{+3.56}
\expandafter\def\csname n@PlainOwnLongBVsNativeL\endcsname{+0.33}
\expandafter\def\csname n@PlainOwnLongBVsNativeLAbs\endcsname{0.33}
\expandafter\def\csname n@PlainOwnLongCVsSelfLongSeedC\endcsname{+0.09}
\expandafter\def\csname n@PlainOwnLongCVsSelfLongSeedCAbs\endcsname{0.09}
\expandafter\def\csname n@PlainOwnLongCVsSelfLongSeedCALow\endcsname{\nm 0.03}
\expandafter\def\csname n@PlainOwnLongCVsSelfLongSeedCAHigh\endcsname{+0.24}
\expandafter\def\csname n@PlainOwnLongCVsSelfLongSeedCBLow\endcsname{\nm 0.03}
\expandafter\def\csname n@PlainOwnLongCVsSelfLongSeedCBHigh\endcsname{+0.24}
\expandafter\def\csname n@PlainOwnLongCVsSelfLongSeedCFifty\endcsname{\nm 0.34}
\expandafter\def\csname n@PlainOwnLongCVsSelfLongSeedCSeventyFive\endcsname{+0.57}
\expandafter\def\csname n@PlainOwnLongCVsSelfLongSeedCS\endcsname{+0.11}
\expandafter\def\csname n@PlainOwnLongCVsSelfLongSeedCM\endcsname{+0.19}
\expandafter\def\csname n@PlainOwnLongCVsSelfLongSeedCL\endcsname{\nm 0.08}
\expandafter\def\csname n@PlainOwnLongCVsSelfLongSeedCLAbs\endcsname{0.08}
\expandafter\def\csname n@PlainOwnLongCVsSharedLongSeedC\endcsname{+0.32}
\expandafter\def\csname n@PlainOwnLongCVsSharedLongSeedCAbs\endcsname{0.32}
\expandafter\def\csname n@PlainOwnLongCVsSharedLongSeedCALow\endcsname{+0.14}
\expandafter\def\csname n@PlainOwnLongCVsSharedLongSeedCAHigh\endcsname{+0.46}
\expandafter\def\csname n@PlainOwnLongCVsSharedLongSeedCBLow\endcsname{+0.12}
\expandafter\def\csname n@PlainOwnLongCVsSharedLongSeedCBHigh\endcsname{+0.46}
\expandafter\def\csname n@PlainOwnLongCVsSharedLongSeedCFifty\endcsname{+0.39}
\expandafter\def\csname n@PlainOwnLongCVsSharedLongSeedCSeventyFive\endcsname{+0.22}
\expandafter\def\csname n@PlainOwnLongCVsSharedLongSeedCS\endcsname{+0.08}
\expandafter\def\csname n@PlainOwnLongCVsSharedLongSeedCM\endcsname{+0.51}
\expandafter\def\csname n@PlainOwnLongCVsSharedLongSeedCL\endcsname{\nm 0.07}
\expandafter\def\csname n@PlainOwnLongCVsSharedLongSeedCLAbs\endcsname{0.07}
\expandafter\def\csname n@PlainOwnLongCVsPlainLong\endcsname{\nm 0.02}
\expandafter\def\csname n@PlainOwnLongCVsPlainLongAbs\endcsname{0.02}
\expandafter\def\csname n@PlainOwnLongCVsPlainLongALow\endcsname{\nm 0.11}
\expandafter\def\csname n@PlainOwnLongCVsPlainLongAHigh\endcsname{+0.06}
\expandafter\def\csname n@PlainOwnLongCVsPlainLongBLow\endcsname{\nm 0.09}
\expandafter\def\csname n@PlainOwnLongCVsPlainLongBHigh\endcsname{+0.05}
\expandafter\def\csname n@PlainOwnLongCVsPlainLongFifty\endcsname{\nm 0.02}
\expandafter\def\csname n@PlainOwnLongCVsPlainLongSeventyFive\endcsname{+0.19}
\expandafter\def\csname n@PlainOwnLongCVsPlainLongS\endcsname{+0.01}
\expandafter\def\csname n@PlainOwnLongCVsPlainLongM\endcsname{\nm 0.08}
\expandafter\def\csname n@PlainOwnLongCVsPlainLongL\endcsname{+0.02}
\expandafter\def\csname n@PlainOwnLongCVsPlainLongLAbs\endcsname{0.02}
\expandafter\def\csname n@PlainOwnLongCVsPlainLongB\endcsname{\nm 0.03}
\expandafter\def\csname n@PlainOwnLongCVsPlainLongBAbs\endcsname{0.03}
\expandafter\def\csname n@PlainOwnLongCVsPlainLongBALow\endcsname{\nm 0.11}
\expandafter\def\csname n@PlainOwnLongCVsPlainLongBAHigh\endcsname{+0.08}
\expandafter\def\csname n@PlainOwnLongCVsPlainLongBBLow\endcsname{\nm 0.13}
\expandafter\def\csname n@PlainOwnLongCVsPlainLongBBHigh\endcsname{+0.06}
\expandafter\def\csname n@PlainOwnLongCVsPlainLongBFifty\endcsname{+0.01}
\expandafter\def\csname n@PlainOwnLongCVsPlainLongBSeventyFive\endcsname{+0.04}
\expandafter\def\csname n@PlainOwnLongCVsPlainLongBS\endcsname{+0.03}
\expandafter\def\csname n@PlainOwnLongCVsPlainLongBM\endcsname{+0.04}
\expandafter\def\csname n@PlainOwnLongCVsPlainLongBL\endcsname{+0.08}
\expandafter\def\csname n@PlainOwnLongCVsPlainLongBLAbs\endcsname{0.08}
\expandafter\def\csname n@PlainOwnLongCVsNative\endcsname{+3.20}
\expandafter\def\csname n@PlainOwnLongCVsNativeAbs\endcsname{3.20}
\expandafter\def\csname n@PlainOwnLongCVsNativeALow\endcsname{+2.92}
\expandafter\def\csname n@PlainOwnLongCVsNativeAHigh\endcsname{+3.46}
\expandafter\def\csname n@PlainOwnLongCVsNativeBLow\endcsname{+2.89}
\expandafter\def\csname n@PlainOwnLongCVsNativeBHigh\endcsname{+3.47}
\expandafter\def\csname n@PlainOwnLongCVsNativeFifty\endcsname{+3.39}
\expandafter\def\csname n@PlainOwnLongCVsNativeSeventyFive\endcsname{+3.69}
\expandafter\def\csname n@PlainOwnLongCVsNativeS\endcsname{+5.70}
\expandafter\def\csname n@PlainOwnLongCVsNativeM\endcsname{+3.60}
\expandafter\def\csname n@PlainOwnLongCVsNativeL\endcsname{+0.42}
\expandafter\def\csname n@PlainOwnLongCVsNativeLAbs\endcsname{0.42}
\expandafter\def\csname n@PlainOwnHeadVsSelfHead\endcsname{+0.09}
\expandafter\def\csname n@PlainOwnHeadVsSelfHeadAbs\endcsname{0.09}
\expandafter\def\csname n@PlainOwnHeadVsSelfHeadALow\endcsname{\nm 0.06}
\expandafter\def\csname n@PlainOwnHeadVsSelfHeadAHigh\endcsname{+0.24}
\expandafter\def\csname n@PlainOwnHeadVsSelfHeadBLow\endcsname{\nm 0.05}
\expandafter\def\csname n@PlainOwnHeadVsSelfHeadBHigh\endcsname{+0.27}
\expandafter\def\csname n@PlainOwnHeadVsSelfHeadFifty\endcsname{\nm 0.39}
\expandafter\def\csname n@PlainOwnHeadVsSelfHeadSeventyFive\endcsname{+0.38}
\expandafter\def\csname n@PlainOwnHeadVsSelfHeadS\endcsname{+0.13}
\expandafter\def\csname n@PlainOwnHeadVsSelfHeadM\endcsname{+0.23}
\expandafter\def\csname n@PlainOwnHeadVsSelfHeadL\endcsname{\nm 0.14}
\expandafter\def\csname n@PlainOwnHeadVsSelfHeadLAbs\endcsname{0.14}
\expandafter\def\csname n@PlainOwnHeadVsSelfHeadRep\endcsname{+0.07}
\expandafter\def\csname n@PlainOwnHeadVsSelfHeadRepAbs\endcsname{0.07}
\expandafter\def\csname n@PlainOwnHeadVsSelfHeadRepALow\endcsname{\nm 0.09}
\expandafter\def\csname n@PlainOwnHeadVsSelfHeadRepAHigh\endcsname{+0.23}
\expandafter\def\csname n@PlainOwnHeadVsSelfHeadRepBLow\endcsname{\nm 0.07}
\expandafter\def\csname n@PlainOwnHeadVsSelfHeadRepBHigh\endcsname{+0.23}
\expandafter\def\csname n@PlainOwnHeadVsSelfHeadRepFifty\endcsname{\nm 0.42}
\expandafter\def\csname n@PlainOwnHeadVsSelfHeadRepSeventyFive\endcsname{+0.38}
\expandafter\def\csname n@PlainOwnHeadVsSelfHeadRepS\endcsname{+0.10}
\expandafter\def\csname n@PlainOwnHeadVsSelfHeadRepM\endcsname{+0.18}
\expandafter\def\csname n@PlainOwnHeadVsSelfHeadRepL\endcsname{\nm 0.18}
\expandafter\def\csname n@PlainOwnHeadVsSelfHeadRepLAbs\endcsname{0.18}
\expandafter\def\csname n@PlainOwnHeadVsSelfHeadSeedC\endcsname{+0.13}
\expandafter\def\csname n@PlainOwnHeadVsSelfHeadSeedCAbs\endcsname{0.13}
\expandafter\def\csname n@PlainOwnHeadVsSelfHeadSeedCALow\endcsname{\nm 0.01}
\expandafter\def\csname n@PlainOwnHeadVsSelfHeadSeedCAHigh\endcsname{+0.29}
\expandafter\def\csname n@PlainOwnHeadVsSelfHeadSeedCBLow\endcsname{\nm 0.00}
\expandafter\def\csname n@PlainOwnHeadVsSelfHeadSeedCBHigh\endcsname{+0.30}
\expandafter\def\csname n@PlainOwnHeadVsSelfHeadSeedCFifty\endcsname{\nm 0.32}
\expandafter\def\csname n@PlainOwnHeadVsSelfHeadSeedCSeventyFive\endcsname{+0.46}
\expandafter\def\csname n@PlainOwnHeadVsSelfHeadSeedCS\endcsname{+0.08}
\expandafter\def\csname n@PlainOwnHeadVsSelfHeadSeedCM\endcsname{+0.40}
\expandafter\def\csname n@PlainOwnHeadVsSelfHeadSeedCL\endcsname{\nm 0.27}
\expandafter\def\csname n@PlainOwnHeadVsSelfHeadSeedCLAbs\endcsname{0.27}
\expandafter\def\csname n@PlainOwnHeadVsSharedHead\endcsname{+0.33}
\expandafter\def\csname n@PlainOwnHeadVsSharedHeadAbs\endcsname{0.33}
\expandafter\def\csname n@PlainOwnHeadVsSharedHeadALow\endcsname{+0.15}
\expandafter\def\csname n@PlainOwnHeadVsSharedHeadAHigh\endcsname{+0.49}
\expandafter\def\csname n@PlainOwnHeadVsSharedHeadBLow\endcsname{+0.20}
\expandafter\def\csname n@PlainOwnHeadVsSharedHeadBHigh\endcsname{+0.49}
\expandafter\def\csname n@PlainOwnHeadVsSharedHeadFifty\endcsname{+0.36}
\expandafter\def\csname n@PlainOwnHeadVsSharedHeadSeventyFive\endcsname{+0.01}
\expandafter\def\csname n@PlainOwnHeadVsSharedHeadS\endcsname{+0.06}
\expandafter\def\csname n@PlainOwnHeadVsSharedHeadM\endcsname{+0.40}
\expandafter\def\csname n@PlainOwnHeadVsSharedHeadL\endcsname{+0.26}
\expandafter\def\csname n@PlainOwnHeadVsSharedHeadLAbs\endcsname{0.26}
\expandafter\def\csname n@PlainOwnHeadVsSharedHeadRep\endcsname{+0.32}
\expandafter\def\csname n@PlainOwnHeadVsSharedHeadRepAbs\endcsname{0.32}
\expandafter\def\csname n@PlainOwnHeadVsSharedHeadRepALow\endcsname{+0.07}
\expandafter\def\csname n@PlainOwnHeadVsSharedHeadRepAHigh\endcsname{+0.51}
\expandafter\def\csname n@PlainOwnHeadVsSharedHeadRepBLow\endcsname{+0.08}
\expandafter\def\csname n@PlainOwnHeadVsSharedHeadRepBHigh\endcsname{+0.50}
\expandafter\def\csname n@PlainOwnHeadVsSharedHeadRepFifty\endcsname{+0.33}
\expandafter\def\csname n@PlainOwnHeadVsSharedHeadRepSeventyFive\endcsname{+0.27}
\expandafter\def\csname n@PlainOwnHeadVsSharedHeadRepS\endcsname{+0.05}
\expandafter\def\csname n@PlainOwnHeadVsSharedHeadRepM\endcsname{+0.44}
\expandafter\def\csname n@PlainOwnHeadVsSharedHeadRepL\endcsname{+0.21}
\expandafter\def\csname n@PlainOwnHeadVsSharedHeadRepLAbs\endcsname{0.21}
\expandafter\def\csname n@PlainOwnHeadVsSharedHeadSeedC\endcsname{+0.33}
\expandafter\def\csname n@PlainOwnHeadVsSharedHeadSeedCAbs\endcsname{0.33}
\expandafter\def\csname n@PlainOwnHeadVsSharedHeadSeedCALow\endcsname{+0.11}
\expandafter\def\csname n@PlainOwnHeadVsSharedHeadSeedCAHigh\endcsname{+0.50}
\expandafter\def\csname n@PlainOwnHeadVsSharedHeadSeedCBLow\endcsname{+0.13}
\expandafter\def\csname n@PlainOwnHeadVsSharedHeadSeedCBHigh\endcsname{+0.51}
\expandafter\def\csname n@PlainOwnHeadVsSharedHeadSeedCFifty\endcsname{+0.34}
\expandafter\def\csname n@PlainOwnHeadVsSharedHeadSeedCSeventyFive\endcsname{+0.02}
\expandafter\def\csname n@PlainOwnHeadVsSharedHeadSeedCS\endcsname{+0.59}
\expandafter\def\csname n@PlainOwnHeadVsSharedHeadSeedCM\endcsname{+0.44}
\expandafter\def\csname n@PlainOwnHeadVsSharedHeadSeedCL\endcsname{+0.23}
\expandafter\def\csname n@PlainOwnHeadVsSharedHeadSeedCLAbs\endcsname{0.23}
\expandafter\def\csname n@PlainOwnHeadVsNative\endcsname{+3.23}
\expandafter\def\csname n@PlainOwnHeadVsNativeAbs\endcsname{3.23}
\expandafter\def\csname n@PlainOwnHeadVsNativeALow\endcsname{+2.92}
\expandafter\def\csname n@PlainOwnHeadVsNativeAHigh\endcsname{+3.54}
\expandafter\def\csname n@PlainOwnHeadVsNativeBLow\endcsname{+2.92}
\expandafter\def\csname n@PlainOwnHeadVsNativeBHigh\endcsname{+3.53}
\expandafter\def\csname n@PlainOwnHeadVsNativeFifty\endcsname{+3.35}
\expandafter\def\csname n@PlainOwnHeadVsNativeSeventyFive\endcsname{+3.57}
\expandafter\def\csname n@PlainOwnHeadVsNativeS\endcsname{+5.77}
\expandafter\def\csname n@PlainOwnHeadVsNativeM\endcsname{+3.65}
\expandafter\def\csname n@PlainOwnHeadVsNativeL\endcsname{+0.31}
\expandafter\def\csname n@PlainOwnHeadVsNativeLAbs\endcsname{0.31}
\expandafter\def\csname n@PlainOwnHeadBVsSelfHead\endcsname{+0.09}
\expandafter\def\csname n@PlainOwnHeadBVsSelfHeadAbs\endcsname{0.09}
\expandafter\def\csname n@PlainOwnHeadBVsSelfHeadALow\endcsname{\nm 0.06}
\expandafter\def\csname n@PlainOwnHeadBVsSelfHeadAHigh\endcsname{+0.26}
\expandafter\def\csname n@PlainOwnHeadBVsSelfHeadBLow\endcsname{\nm 0.02}
\expandafter\def\csname n@PlainOwnHeadBVsSelfHeadBHigh\endcsname{+0.29}
\expandafter\def\csname n@PlainOwnHeadBVsSelfHeadFifty\endcsname{\nm 0.39}
\expandafter\def\csname n@PlainOwnHeadBVsSelfHeadSeventyFive\endcsname{+0.48}
\expandafter\def\csname n@PlainOwnHeadBVsSelfHeadS\endcsname{+0.07}
\expandafter\def\csname n@PlainOwnHeadBVsSelfHeadM\endcsname{+0.17}
\expandafter\def\csname n@PlainOwnHeadBVsSelfHeadL\endcsname{\nm 0.09}
\expandafter\def\csname n@PlainOwnHeadBVsSelfHeadLAbs\endcsname{0.09}
\expandafter\def\csname n@PlainOwnHeadBVsSelfHeadRep\endcsname{+0.07}
\expandafter\def\csname n@PlainOwnHeadBVsSelfHeadRepAbs\endcsname{0.07}
\expandafter\def\csname n@PlainOwnHeadBVsSelfHeadRepALow\endcsname{\nm 0.06}
\expandafter\def\csname n@PlainOwnHeadBVsSelfHeadRepAHigh\endcsname{+0.24}
\expandafter\def\csname n@PlainOwnHeadBVsSelfHeadRepBLow\endcsname{\nm 0.04}
\expandafter\def\csname n@PlainOwnHeadBVsSelfHeadRepBHigh\endcsname{+0.26}
\expandafter\def\csname n@PlainOwnHeadBVsSelfHeadRepFifty\endcsname{\nm 0.42}
\expandafter\def\csname n@PlainOwnHeadBVsSelfHeadRepSeventyFive\endcsname{+0.48}
\expandafter\def\csname n@PlainOwnHeadBVsSelfHeadRepS\endcsname{+0.04}
\expandafter\def\csname n@PlainOwnHeadBVsSelfHeadRepM\endcsname{+0.12}
\expandafter\def\csname n@PlainOwnHeadBVsSelfHeadRepL\endcsname{\nm 0.12}
\expandafter\def\csname n@PlainOwnHeadBVsSelfHeadRepLAbs\endcsname{0.12}
\expandafter\def\csname n@PlainOwnHeadBVsSelfHeadSeedC\endcsname{+0.14}
\expandafter\def\csname n@PlainOwnHeadBVsSelfHeadSeedCAbs\endcsname{0.14}
\expandafter\def\csname n@PlainOwnHeadBVsSelfHeadSeedCALow\endcsname{+0.01}
\expandafter\def\csname n@PlainOwnHeadBVsSelfHeadSeedCAHigh\endcsname{+0.30}
\expandafter\def\csname n@PlainOwnHeadBVsSelfHeadSeedCBLow\endcsname{+0.03}
\expandafter\def\csname n@PlainOwnHeadBVsSelfHeadSeedCBHigh\endcsname{+0.30}
\expandafter\def\csname n@PlainOwnHeadBVsSelfHeadSeedCFifty\endcsname{\nm 0.32}
\expandafter\def\csname n@PlainOwnHeadBVsSelfHeadSeedCSeventyFive\endcsname{+0.57}
\expandafter\def\csname n@PlainOwnHeadBVsSelfHeadSeedCS\endcsname{+0.02}
\expandafter\def\csname n@PlainOwnHeadBVsSelfHeadSeedCM\endcsname{+0.34}
\expandafter\def\csname n@PlainOwnHeadBVsSelfHeadSeedCL\endcsname{\nm 0.21}
\expandafter\def\csname n@PlainOwnHeadBVsSelfHeadSeedCLAbs\endcsname{0.21}
\expandafter\def\csname n@PlainOwnHeadBVsSharedHead\endcsname{+0.33}
\expandafter\def\csname n@PlainOwnHeadBVsSharedHeadAbs\endcsname{0.33}
\expandafter\def\csname n@PlainOwnHeadBVsSharedHeadALow\endcsname{+0.18}
\expandafter\def\csname n@PlainOwnHeadBVsSharedHeadAHigh\endcsname{+0.49}
\expandafter\def\csname n@PlainOwnHeadBVsSharedHeadBLow\endcsname{+0.22}
\expandafter\def\csname n@PlainOwnHeadBVsSharedHeadBHigh\endcsname{+0.49}
\expandafter\def\csname n@PlainOwnHeadBVsSharedHeadFifty\endcsname{+0.36}
\expandafter\def\csname n@PlainOwnHeadBVsSharedHeadSeventyFive\endcsname{+0.11}
\expandafter\def\csname n@PlainOwnHeadBVsSharedHeadS\endcsname{\nm 0.00}
\expandafter\def\csname n@PlainOwnHeadBVsSharedHeadM\endcsname{+0.34}
\expandafter\def\csname n@PlainOwnHeadBVsSharedHeadL\endcsname{+0.31}
\expandafter\def\csname n@PlainOwnHeadBVsSharedHeadLAbs\endcsname{0.31}
\expandafter\def\csname n@PlainOwnHeadBVsSharedHeadRep\endcsname{+0.33}
\expandafter\def\csname n@PlainOwnHeadBVsSharedHeadRepAbs\endcsname{0.33}
\expandafter\def\csname n@PlainOwnHeadBVsSharedHeadRepALow\endcsname{+0.09}
\expandafter\def\csname n@PlainOwnHeadBVsSharedHeadRepAHigh\endcsname{+0.50}
\expandafter\def\csname n@PlainOwnHeadBVsSharedHeadRepBLow\endcsname{+0.11}
\expandafter\def\csname n@PlainOwnHeadBVsSharedHeadRepBHigh\endcsname{+0.50}
\expandafter\def\csname n@PlainOwnHeadBVsSharedHeadRepFifty\endcsname{+0.33}
\expandafter\def\csname n@PlainOwnHeadBVsSharedHeadRepSeventyFive\endcsname{+0.37}
\expandafter\def\csname n@PlainOwnHeadBVsSharedHeadRepS\endcsname{\nm 0.01}
\expandafter\def\csname n@PlainOwnHeadBVsSharedHeadRepM\endcsname{+0.38}
\expandafter\def\csname n@PlainOwnHeadBVsSharedHeadRepL\endcsname{+0.26}
\expandafter\def\csname n@PlainOwnHeadBVsSharedHeadRepLAbs\endcsname{0.26}
\expandafter\def\csname n@PlainOwnHeadBVsSharedHeadSeedC\endcsname{+0.33}
\expandafter\def\csname n@PlainOwnHeadBVsSharedHeadSeedCAbs\endcsname{0.33}
\expandafter\def\csname n@PlainOwnHeadBVsSharedHeadSeedCALow\endcsname{+0.13}
\expandafter\def\csname n@PlainOwnHeadBVsSharedHeadSeedCAHigh\endcsname{+0.50}
\expandafter\def\csname n@PlainOwnHeadBVsSharedHeadSeedCBLow\endcsname{+0.15}
\expandafter\def\csname n@PlainOwnHeadBVsSharedHeadSeedCBHigh\endcsname{+0.51}
\expandafter\def\csname n@PlainOwnHeadBVsSharedHeadSeedCFifty\endcsname{+0.34}
\expandafter\def\csname n@PlainOwnHeadBVsSharedHeadSeedCSeventyFive\endcsname{+0.12}
\expandafter\def\csname n@PlainOwnHeadBVsSharedHeadSeedCS\endcsname{+0.53}
\expandafter\def\csname n@PlainOwnHeadBVsSharedHeadSeedCM\endcsname{+0.38}
\expandafter\def\csname n@PlainOwnHeadBVsSharedHeadSeedCL\endcsname{+0.29}
\expandafter\def\csname n@PlainOwnHeadBVsSharedHeadSeedCLAbs\endcsname{0.29}
\expandafter\def\csname n@PlainOwnHeadBVsNative\endcsname{+3.24}
\expandafter\def\csname n@PlainOwnHeadBVsNativeAbs\endcsname{3.24}
\expandafter\def\csname n@PlainOwnHeadBVsNativeALow\endcsname{+2.92}
\expandafter\def\csname n@PlainOwnHeadBVsNativeAHigh\endcsname{+3.50}
\expandafter\def\csname n@PlainOwnHeadBVsNativeBLow\endcsname{+2.95}
\expandafter\def\csname n@PlainOwnHeadBVsNativeBHigh\endcsname{+3.52}
\expandafter\def\csname n@PlainOwnHeadBVsNativeFifty\endcsname{+3.36}
\expandafter\def\csname n@PlainOwnHeadBVsNativeSeventyFive\endcsname{+3.67}
\expandafter\def\csname n@PlainOwnHeadBVsNativeS\endcsname{+5.71}
\expandafter\def\csname n@PlainOwnHeadBVsNativeM\endcsname{+3.59}
\expandafter\def\csname n@PlainOwnHeadBVsNativeL\endcsname{+0.37}
\expandafter\def\csname n@PlainOwnHeadBVsNativeLAbs\endcsname{0.37}
\expandafter\def\csname n@PlainOwnHeadBVsPlainHead\endcsname{+0.00}
\expandafter\def\csname n@PlainOwnHeadBVsPlainHeadAbs\endcsname{0.00}
\expandafter\def\csname n@PlainOwnHeadBVsPlainHeadALow\endcsname{\nm 0.06}
\expandafter\def\csname n@PlainOwnHeadBVsPlainHeadAHigh\endcsname{+0.09}
\expandafter\def\csname n@PlainOwnHeadBVsPlainHeadBLow\endcsname{\nm 0.05}
\expandafter\def\csname n@PlainOwnHeadBVsPlainHeadBHigh\endcsname{+0.08}
\expandafter\def\csname n@PlainOwnHeadBVsPlainHeadFifty\endcsname{+0.00}
\expandafter\def\csname n@PlainOwnHeadBVsPlainHeadSeventyFive\endcsname{+0.10}
\expandafter\def\csname n@PlainOwnHeadBVsPlainHeadS\endcsname{\nm 0.06}
\expandafter\def\csname n@PlainOwnHeadBVsPlainHeadM\endcsname{\nm 0.06}
\expandafter\def\csname n@PlainOwnHeadBVsPlainHeadL\endcsname{+0.06}
\expandafter\def\csname n@PlainOwnHeadBVsPlainHeadLAbs\endcsname{0.06}
\expandafter\def\csname n@PlainOwnHeadCVsSelfHead\endcsname{+0.10}
\expandafter\def\csname n@PlainOwnHeadCVsSelfHeadAbs\endcsname{0.10}
\expandafter\def\csname n@PlainOwnHeadCVsSelfHeadALow\endcsname{\nm 0.03}
\expandafter\def\csname n@PlainOwnHeadCVsSelfHeadAHigh\endcsname{+0.25}
\expandafter\def\csname n@PlainOwnHeadCVsSelfHeadBLow\endcsname{\nm 0.05}
\expandafter\def\csname n@PlainOwnHeadCVsSelfHeadBHigh\endcsname{+0.25}
\expandafter\def\csname n@PlainOwnHeadCVsSelfHeadFifty\endcsname{\nm 0.35}
\expandafter\def\csname n@PlainOwnHeadCVsSelfHeadSeventyFive\endcsname{+0.47}
\expandafter\def\csname n@PlainOwnHeadCVsSelfHeadS\endcsname{+0.09}
\expandafter\def\csname n@PlainOwnHeadCVsSelfHeadM\endcsname{+0.26}
\expandafter\def\csname n@PlainOwnHeadCVsSelfHeadL\endcsname{\nm 0.21}
\expandafter\def\csname n@PlainOwnHeadCVsSelfHeadLAbs\endcsname{0.21}
\expandafter\def\csname n@PlainOwnHeadCVsSelfHeadRep\endcsname{+0.08}
\expandafter\def\csname n@PlainOwnHeadCVsSelfHeadRepAbs\endcsname{0.08}
\expandafter\def\csname n@PlainOwnHeadCVsSelfHeadRepALow\endcsname{\nm 0.04}
\expandafter\def\csname n@PlainOwnHeadCVsSelfHeadRepAHigh\endcsname{+0.23}
\expandafter\def\csname n@PlainOwnHeadCVsSelfHeadRepBLow\endcsname{\nm 0.06}
\expandafter\def\csname n@PlainOwnHeadCVsSelfHeadRepBHigh\endcsname{+0.22}
\expandafter\def\csname n@PlainOwnHeadCVsSelfHeadRepFifty\endcsname{\nm 0.39}
\expandafter\def\csname n@PlainOwnHeadCVsSelfHeadRepSeventyFive\endcsname{+0.46}
\expandafter\def\csname n@PlainOwnHeadCVsSelfHeadRepS\endcsname{+0.06}
\expandafter\def\csname n@PlainOwnHeadCVsSelfHeadRepM\endcsname{+0.20}
\expandafter\def\csname n@PlainOwnHeadCVsSelfHeadRepL\endcsname{\nm 0.25}
\expandafter\def\csname n@PlainOwnHeadCVsSelfHeadRepLAbs\endcsname{0.25}
\expandafter\def\csname n@PlainOwnHeadCVsSelfHeadSeedC\endcsname{+0.14}
\expandafter\def\csname n@PlainOwnHeadCVsSelfHeadSeedCAbs\endcsname{0.14}
\expandafter\def\csname n@PlainOwnHeadCVsSelfHeadSeedCALow\endcsname{+0.02}
\expandafter\def\csname n@PlainOwnHeadCVsSelfHeadSeedCAHigh\endcsname{+0.30}
\expandafter\def\csname n@PlainOwnHeadCVsSelfHeadSeedCBLow\endcsname{+0.01}
\expandafter\def\csname n@PlainOwnHeadCVsSelfHeadSeedCBHigh\endcsname{+0.32}
\expandafter\def\csname n@PlainOwnHeadCVsSelfHeadSeedCFifty\endcsname{\nm 0.28}
\expandafter\def\csname n@PlainOwnHeadCVsSelfHeadSeedCSeventyFive\endcsname{+0.55}
\expandafter\def\csname n@PlainOwnHeadCVsSelfHeadSeedCS\endcsname{+0.04}
\expandafter\def\csname n@PlainOwnHeadCVsSelfHeadSeedCM\endcsname{+0.42}
\expandafter\def\csname n@PlainOwnHeadCVsSelfHeadSeedCL\endcsname{\nm 0.34}
\expandafter\def\csname n@PlainOwnHeadCVsSelfHeadSeedCLAbs\endcsname{0.34}
\expandafter\def\csname n@PlainOwnHeadCVsSharedHead\endcsname{+0.34}
\expandafter\def\csname n@PlainOwnHeadCVsSharedHeadAbs\endcsname{0.34}
\expandafter\def\csname n@PlainOwnHeadCVsSharedHeadALow\endcsname{+0.17}
\expandafter\def\csname n@PlainOwnHeadCVsSharedHeadAHigh\endcsname{+0.48}
\expandafter\def\csname n@PlainOwnHeadCVsSharedHeadBLow\endcsname{+0.24}
\expandafter\def\csname n@PlainOwnHeadCVsSharedHeadBHigh\endcsname{+0.47}
\expandafter\def\csname n@PlainOwnHeadCVsSharedHeadFifty\endcsname{+0.40}
\expandafter\def\csname n@PlainOwnHeadCVsSharedHeadSeventyFive\endcsname{+0.10}
\expandafter\def\csname n@PlainOwnHeadCVsSharedHeadS\endcsname{+0.02}
\expandafter\def\csname n@PlainOwnHeadCVsSharedHeadM\endcsname{+0.42}
\expandafter\def\csname n@PlainOwnHeadCVsSharedHeadL\endcsname{+0.19}
\expandafter\def\csname n@PlainOwnHeadCVsSharedHeadLAbs\endcsname{0.19}
\expandafter\def\csname n@PlainOwnHeadCVsSharedHeadRep\endcsname{+0.33}
\expandafter\def\csname n@PlainOwnHeadCVsSharedHeadRepAbs\endcsname{0.33}
\expandafter\def\csname n@PlainOwnHeadCVsSharedHeadRepALow\endcsname{+0.11}
\expandafter\def\csname n@PlainOwnHeadCVsSharedHeadRepAHigh\endcsname{+0.49}
\expandafter\def\csname n@PlainOwnHeadCVsSharedHeadRepBLow\endcsname{+0.13}
\expandafter\def\csname n@PlainOwnHeadCVsSharedHeadRepBHigh\endcsname{+0.48}
\expandafter\def\csname n@PlainOwnHeadCVsSharedHeadRepFifty\endcsname{+0.36}
\expandafter\def\csname n@PlainOwnHeadCVsSharedHeadRepSeventyFive\endcsname{+0.35}
\expandafter\def\csname n@PlainOwnHeadCVsSharedHeadRepS\endcsname{+0.00}
\expandafter\def\csname n@PlainOwnHeadCVsSharedHeadRepM\endcsname{+0.46}
\expandafter\def\csname n@PlainOwnHeadCVsSharedHeadRepL\endcsname{+0.14}
\expandafter\def\csname n@PlainOwnHeadCVsSharedHeadRepLAbs\endcsname{0.14}
\expandafter\def\csname n@PlainOwnHeadCVsSharedHeadSeedC\endcsname{+0.34}
\expandafter\def\csname n@PlainOwnHeadCVsSharedHeadSeedCAbs\endcsname{0.34}
\expandafter\def\csname n@PlainOwnHeadCVsSharedHeadSeedCALow\endcsname{+0.14}
\expandafter\def\csname n@PlainOwnHeadCVsSharedHeadSeedCAHigh\endcsname{+0.50}
\expandafter\def\csname n@PlainOwnHeadCVsSharedHeadSeedCBLow\endcsname{+0.17}
\expandafter\def\csname n@PlainOwnHeadCVsSharedHeadSeedCBHigh\endcsname{+0.49}
\expandafter\def\csname n@PlainOwnHeadCVsSharedHeadSeedCFifty\endcsname{+0.38}
\expandafter\def\csname n@PlainOwnHeadCVsSharedHeadSeedCSeventyFive\endcsname{+0.11}
\expandafter\def\csname n@PlainOwnHeadCVsSharedHeadSeedCS\endcsname{+0.54}
\expandafter\def\csname n@PlainOwnHeadCVsSharedHeadSeedCM\endcsname{+0.46}
\expandafter\def\csname n@PlainOwnHeadCVsSharedHeadSeedCL\endcsname{+0.16}
\expandafter\def\csname n@PlainOwnHeadCVsSharedHeadSeedCLAbs\endcsname{0.16}
\expandafter\def\csname n@PlainOwnHeadCVsNative\endcsname{+3.24}
\expandafter\def\csname n@PlainOwnHeadCVsNativeAbs\endcsname{3.24}
\expandafter\def\csname n@PlainOwnHeadCVsNativeALow\endcsname{+2.97}
\expandafter\def\csname n@PlainOwnHeadCVsNativeAHigh\endcsname{+3.51}
\expandafter\def\csname n@PlainOwnHeadCVsNativeBLow\endcsname{+2.93}
\expandafter\def\csname n@PlainOwnHeadCVsNativeBHigh\endcsname{+3.51}
\expandafter\def\csname n@PlainOwnHeadCVsNativeFifty\endcsname{+3.39}
\expandafter\def\csname n@PlainOwnHeadCVsNativeSeventyFive\endcsname{+3.66}
\expandafter\def\csname n@PlainOwnHeadCVsNativeS\endcsname{+5.72}
\expandafter\def\csname n@PlainOwnHeadCVsNativeM\endcsname{+3.67}
\expandafter\def\csname n@PlainOwnHeadCVsNativeL\endcsname{+0.24}
\expandafter\def\csname n@PlainOwnHeadCVsNativeLAbs\endcsname{0.24}
\expandafter\def\csname n@PlainOwnHeadCVsPlainHead\endcsname{+0.01}
\expandafter\def\csname n@PlainOwnHeadCVsPlainHeadAbs\endcsname{0.01}
\expandafter\def\csname n@PlainOwnHeadCVsPlainHeadALow\endcsname{\nm 0.06}
\expandafter\def\csname n@PlainOwnHeadCVsPlainHeadAHigh\endcsname{+0.12}
\expandafter\def\csname n@PlainOwnHeadCVsPlainHeadBLow\endcsname{\nm 0.06}
\expandafter\def\csname n@PlainOwnHeadCVsPlainHeadBHigh\endcsname{+0.11}
\expandafter\def\csname n@PlainOwnHeadCVsPlainHeadFifty\endcsname{+0.03}
\expandafter\def\csname n@PlainOwnHeadCVsPlainHeadSeventyFive\endcsname{+0.09}
\expandafter\def\csname n@PlainOwnHeadCVsPlainHeadS\endcsname{\nm 0.04}
\expandafter\def\csname n@PlainOwnHeadCVsPlainHeadM\endcsname{+0.02}
\expandafter\def\csname n@PlainOwnHeadCVsPlainHeadL\endcsname{\nm 0.07}
\expandafter\def\csname n@PlainOwnHeadCVsPlainHeadLAbs\endcsname{0.07}
\expandafter\def\csname n@PlainOwnHeadCVsPlainHeadB\endcsname{+0.00}
\expandafter\def\csname n@PlainOwnHeadCVsPlainHeadBAbs\endcsname{0.00}
\expandafter\def\csname n@PlainOwnHeadCVsPlainHeadBALow\endcsname{\nm 0.08}
\expandafter\def\csname n@PlainOwnHeadCVsPlainHeadBAHigh\endcsname{+0.12}
\expandafter\def\csname n@PlainOwnHeadCVsPlainHeadBBLow\endcsname{\nm 0.08}
\expandafter\def\csname n@PlainOwnHeadCVsPlainHeadBBHigh\endcsname{+0.09}
\expandafter\def\csname n@PlainOwnHeadCVsPlainHeadBFifty\endcsname{+0.03}
\expandafter\def\csname n@PlainOwnHeadCVsPlainHeadBSeventyFive\endcsname{\nm 0.02}
\expandafter\def\csname n@PlainOwnHeadCVsPlainHeadBS\endcsname{+0.02}
\expandafter\def\csname n@PlainOwnHeadCVsPlainHeadBM\endcsname{+0.09}
\expandafter\def\csname n@PlainOwnHeadCVsPlainHeadBL\endcsname{\nm 0.13}
\expandafter\def\csname n@PlainOwnHeadCVsPlainHeadBLAbs\endcsname{0.13}
\expandafter\def\csname n@PlainOwnHeadDVsSelfHead\endcsname{+0.11}
\expandafter\def\csname n@PlainOwnHeadDVsSelfHeadAbs\endcsname{0.11}
\expandafter\def\csname n@PlainOwnHeadDVsSelfHeadALow\endcsname{\nm 0.01}
\expandafter\def\csname n@PlainOwnHeadDVsSelfHeadAHigh\endcsname{+0.25}
\expandafter\def\csname n@PlainOwnHeadDVsSelfHeadBLow\endcsname{\nm 0.01}
\expandafter\def\csname n@PlainOwnHeadDVsSelfHeadBHigh\endcsname{+0.26}
\expandafter\def\csname n@PlainOwnHeadDVsSelfHeadFifty\endcsname{\nm 0.39}
\expandafter\def\csname n@PlainOwnHeadDVsSelfHeadSeventyFive\endcsname{+0.46}
\expandafter\def\csname n@PlainOwnHeadDVsSelfHeadS\endcsname{\nm 0.06}
\expandafter\def\csname n@PlainOwnHeadDVsSelfHeadM\endcsname{+0.17}
\expandafter\def\csname n@PlainOwnHeadDVsSelfHeadL\endcsname{+0.18}
\expandafter\def\csname n@PlainOwnHeadDVsSelfHeadLAbs\endcsname{0.18}
\expandafter\def\csname n@PlainOwnHeadDVsSharedHead\endcsname{+0.35}
\expandafter\def\csname n@PlainOwnHeadDVsSharedHeadAbs\endcsname{0.35}
\expandafter\def\csname n@PlainOwnHeadDVsSharedHeadALow\endcsname{+0.19}
\expandafter\def\csname n@PlainOwnHeadDVsSharedHeadAHigh\endcsname{+0.51}
\expandafter\def\csname n@PlainOwnHeadDVsSharedHeadBLow\endcsname{+0.19}
\expandafter\def\csname n@PlainOwnHeadDVsSharedHeadBHigh\endcsname{+0.52}
\expandafter\def\csname n@PlainOwnHeadDVsSharedHeadFifty\endcsname{+0.36}
\expandafter\def\csname n@PlainOwnHeadDVsSharedHeadSeventyFive\endcsname{+0.09}
\expandafter\def\csname n@PlainOwnHeadDVsSharedHeadS\endcsname{\nm 0.13}
\expandafter\def\csname n@PlainOwnHeadDVsSharedHeadM\endcsname{+0.34}
\expandafter\def\csname n@PlainOwnHeadDVsSharedHeadL\endcsname{+0.58}
\expandafter\def\csname n@PlainOwnHeadDVsSharedHeadLAbs\endcsname{0.58}
\expandafter\def\csname n@PlainOwnHeadDVsSharedHeadSeedD\endcsname{+0.40}
\expandafter\def\csname n@PlainOwnHeadDVsSharedHeadSeedDAbs\endcsname{0.40}
\expandafter\def\csname n@PlainOwnHeadDVsSharedHeadSeedDALow\endcsname{+0.23}
\expandafter\def\csname n@PlainOwnHeadDVsSharedHeadSeedDAHigh\endcsname{+0.51}
\expandafter\def\csname n@PlainOwnHeadDVsSharedHeadSeedDBLow\endcsname{+0.23}
\expandafter\def\csname n@PlainOwnHeadDVsSharedHeadSeedDBHigh\endcsname{+0.53}
\expandafter\def\csname n@PlainOwnHeadDVsSharedHeadSeedDFifty\endcsname{+0.41}
\expandafter\def\csname n@PlainOwnHeadDVsSharedHeadSeedDSeventyFive\endcsname{+0.34}
\expandafter\def\csname n@PlainOwnHeadDVsSharedHeadSeedDS\endcsname{+0.38}
\expandafter\def\csname n@PlainOwnHeadDVsSharedHeadSeedDM\endcsname{+0.49}
\expandafter\def\csname n@PlainOwnHeadDVsSharedHeadSeedDL\endcsname{+0.55}
\expandafter\def\csname n@PlainOwnHeadDVsSharedHeadSeedDLAbs\endcsname{0.55}
\expandafter\def\csname n@PlainOwnHeadDVsPlainHead\endcsname{+0.02}
\expandafter\def\csname n@PlainOwnHeadDVsPlainHeadAbs\endcsname{0.02}
\expandafter\def\csname n@PlainOwnHeadDVsPlainHeadALow\endcsname{\nm 0.06}
\expandafter\def\csname n@PlainOwnHeadDVsPlainHeadAHigh\endcsname{+0.12}
\expandafter\def\csname n@PlainOwnHeadDVsPlainHeadBLow\endcsname{\nm 0.08}
\expandafter\def\csname n@PlainOwnHeadDVsPlainHeadBHigh\endcsname{+0.14}
\expandafter\def\csname n@PlainOwnHeadDVsPlainHeadFifty\endcsname{\nm 0.00}
\expandafter\def\csname n@PlainOwnHeadDVsPlainHeadSeventyFive\endcsname{+0.08}
\expandafter\def\csname n@PlainOwnHeadDVsPlainHeadS\endcsname{\nm 0.19}
\expandafter\def\csname n@PlainOwnHeadDVsPlainHeadM\endcsname{\nm 0.06}
\expandafter\def\csname n@PlainOwnHeadDVsPlainHeadL\endcsname{+0.32}
\expandafter\def\csname n@PlainOwnHeadDVsPlainHeadLAbs\endcsname{0.32}
\expandafter\def\csname n@PlainOwnHeadDVsNative\endcsname{+3.26}
\expandafter\def\csname n@PlainOwnHeadDVsNativeAbs\endcsname{3.26}
\expandafter\def\csname n@PlainOwnHeadDVsNativeALow\endcsname{+2.95}
\expandafter\def\csname n@PlainOwnHeadDVsNativeAHigh\endcsname{+3.52}
\expandafter\def\csname n@PlainOwnHeadDVsNativeBLow\endcsname{+2.95}
\expandafter\def\csname n@PlainOwnHeadDVsNativeBHigh\endcsname{+3.55}
\expandafter\def\csname n@PlainOwnHeadDVsNativeFifty\endcsname{+3.35}
\expandafter\def\csname n@PlainOwnHeadDVsNativeSeventyFive\endcsname{+3.65}
\expandafter\def\csname n@PlainOwnHeadDVsNativeS\endcsname{+5.58}
\expandafter\def\csname n@PlainOwnHeadDVsNativeM\endcsname{+3.59}
\expandafter\def\csname n@PlainOwnHeadDVsNativeL\endcsname{+0.63}
\expandafter\def\csname n@PlainOwnHeadDVsNativeLAbs\endcsname{0.63}
\expandafter\def\csname n@SharedSeedDVsSharedHead\endcsname{\nm 0.04}
\expandafter\def\csname n@SharedSeedDVsSharedHeadAbs\endcsname{0.04}
\expandafter\def\csname n@SharedSeedDVsSharedHeadALow\endcsname{\nm 0.16}
\expandafter\def\csname n@SharedSeedDVsSharedHeadAHigh\endcsname{+0.07}
\expandafter\def\csname n@SharedSeedDVsSharedHeadBLow\endcsname{\nm 0.12}
\expandafter\def\csname n@SharedSeedDVsSharedHeadBHigh\endcsname{+0.08}
\expandafter\def\csname n@SharedSeedDVsSharedHeadFifty\endcsname{\nm 0.05}
\expandafter\def\csname n@SharedSeedDVsSharedHeadSeventyFive\endcsname{\nm 0.25}
\expandafter\def\csname n@SharedSeedDVsSharedHeadS\endcsname{\nm 0.51}
\expandafter\def\csname n@SharedSeedDVsSharedHeadM\endcsname{\nm 0.15}
\expandafter\def\csname n@SharedSeedDVsSharedHeadL\endcsname{+0.03}
\expandafter\def\csname n@SharedSeedDVsSharedHeadLAbs\endcsname{0.03}
\expandafter\def\csname n@SharedSeedDVsSelfHead\endcsname{\nm 0.28}
\expandafter\def\csname n@SharedSeedDVsSelfHeadAbs\endcsname{0.28}
\expandafter\def\csname n@SharedSeedDVsSelfHeadALow\endcsname{\nm 0.41}
\expandafter\def\csname n@SharedSeedDVsSelfHeadAHigh\endcsname{\nm 0.10}
\expandafter\def\csname n@SharedSeedDVsSelfHeadBLow\endcsname{\nm 0.45}
\expandafter\def\csname n@SharedSeedDVsSelfHeadBHigh\endcsname{\nm 0.10}
\expandafter\def\csname n@SharedSeedDVsSelfHeadFifty\endcsname{\nm 0.80}
\expandafter\def\csname n@SharedSeedDVsSelfHeadSeventyFive\endcsname{+0.12}
\expandafter\def\csname n@SharedSeedDVsSelfHeadS\endcsname{\nm 0.44}
\expandafter\def\csname n@SharedSeedDVsSelfHeadM\endcsname{\nm 0.32}
\expandafter\def\csname n@SharedSeedDVsSelfHeadL\endcsname{\nm 0.37}
\expandafter\def\csname n@SharedSeedDVsSelfHeadLAbs\endcsname{0.37}
\expandafter\def\csname n@SharedSeedDVsPlainHead\endcsname{\nm 0.37}
\expandafter\def\csname n@SharedSeedDVsPlainHeadAbs\endcsname{0.37}
\expandafter\def\csname n@SharedSeedDVsPlainHeadALow\endcsname{\nm 0.51}
\expandafter\def\csname n@SharedSeedDVsPlainHeadAHigh\endcsname{\nm 0.18}
\expandafter\def\csname n@SharedSeedDVsPlainHeadBLow\endcsname{\nm 0.50}
\expandafter\def\csname n@SharedSeedDVsPlainHeadBHigh\endcsname{\nm 0.18}
\expandafter\def\csname n@SharedSeedDVsPlainHeadFifty\endcsname{\nm 0.41}
\expandafter\def\csname n@SharedSeedDVsPlainHeadSeventyFive\endcsname{\nm 0.26}
\expandafter\def\csname n@SharedSeedDVsPlainHeadS\endcsname{\nm 0.57}
\expandafter\def\csname n@SharedSeedDVsPlainHeadM\endcsname{\nm 0.55}
\expandafter\def\csname n@SharedSeedDVsPlainHeadL\endcsname{\nm 0.23}
\expandafter\def\csname n@SharedSeedDVsPlainHeadLAbs\endcsname{0.23}
\expandafter\def\csname n@SharedSeedDVsNative\endcsname{+2.86}
\expandafter\def\csname n@SharedSeedDVsNativeAbs\endcsname{2.86}
\expandafter\def\csname n@SharedSeedDVsNativeALow\endcsname{+2.62}
\expandafter\def\csname n@SharedSeedDVsNativeAHigh\endcsname{+3.13}
\expandafter\def\csname n@SharedSeedDVsNativeBLow\endcsname{+2.59}
\expandafter\def\csname n@SharedSeedDVsNativeBHigh\endcsname{+3.13}
\expandafter\def\csname n@SharedSeedDVsNativeFifty\endcsname{+2.94}
\expandafter\def\csname n@SharedSeedDVsNativeSeventyFive\endcsname{+3.31}
\expandafter\def\csname n@SharedSeedDVsNativeS\endcsname{+5.20}
\expandafter\def\csname n@SharedSeedDVsNativeM\endcsname{+3.10}
\expandafter\def\csname n@SharedSeedDVsNativeL\endcsname{+0.08}
\expandafter\def\csname n@SharedSeedDVsNativeLAbs\endcsname{0.08}
\expandafter\def\csname n@PicoOfficialSize\endcsname{640}
\expandafter\def\csname n@PicoOfficialAP\endcsname{38.45}
\expandafter\def\csname n@PicoOfficialAPS\endcsname{20.99}
\expandafter\def\csname n@PicoOfficialAPM\endcsname{42.39}
\expandafter\def\csname n@PicoOfficialAPL\endcsname{54.82}
\expandafter\def\csname n@PicoTransferBatch\endcsname{32}
\expandafter\def\csname n@PicoTransferSteps\endcsname{3k}
\expandafter\def\csname n@PicoFullBatch\endcsname{32}
\expandafter\def\csname n@PicoFullSteps\endcsname{6k}
\expandafter\def\csname n@PicoMemoryAP\endcsname{40.27}
\expandafter\def\csname n@PicoMemoryAPS\endcsname{25.03}
\expandafter\def\csname n@PicoMemoryAPM\endcsname{43.65}
\expandafter\def\csname n@PicoMemoryAPL\endcsname{54.24}
\expandafter\def\csname n@PicoSelfAP\endcsname{40.43}
\expandafter\def\csname n@PicoSelfAPS\endcsname{25.41}
\expandafter\def\csname n@PicoSelfAPM\endcsname{43.64}
\expandafter\def\csname n@PicoSelfAPL\endcsname{54.08}
\expandafter\def\csname n@PicoMemoryVsNative\endcsname{+1.82}
\expandafter\def\csname n@PicoMemoryVsNativeAbs\endcsname{1.82}
\expandafter\def\csname n@PicoMemoryVsNativeALow\endcsname{+1.63}
\expandafter\def\csname n@PicoMemoryVsNativeAHigh\endcsname{+1.98}
\expandafter\def\csname n@PicoMemoryVsNativeBLow\endcsname{+1.63}
\expandafter\def\csname n@PicoMemoryVsNativeBHigh\endcsname{+2.01}
\expandafter\def\csname n@PicoMemoryVsNativeS\endcsname{+4.03}
\expandafter\def\csname n@PicoMemoryVsNativeM\endcsname{+1.26}
\expandafter\def\csname n@PicoMemoryVsNativeL\endcsname{\nm 0.58}
\expandafter\def\csname n@PicoMemoryVsNativeLAbs\endcsname{0.58}
\expandafter\def\csname n@PicoSelfVsNative\endcsname{+1.98}
\expandafter\def\csname n@PicoSelfVsNativeAbs\endcsname{1.98}
\expandafter\def\csname n@PicoSelfVsNativeALow\endcsname{+1.74}
\expandafter\def\csname n@PicoSelfVsNativeAHigh\endcsname{+2.18}
\expandafter\def\csname n@PicoSelfVsNativeBLow\endcsname{+1.75}
\expandafter\def\csname n@PicoSelfVsNativeBHigh\endcsname{+2.17}
\expandafter\def\csname n@PicoSelfVsNativeS\endcsname{+4.42}
\expandafter\def\csname n@PicoSelfVsNativeM\endcsname{+1.25}
\expandafter\def\csname n@PicoSelfVsNativeL\endcsname{\nm 0.75}
\expandafter\def\csname n@PicoSelfVsNativeLAbs\endcsname{0.75}
\expandafter\def\csname n@PicoSelfVsMemory\endcsname{+0.16}
\expandafter\def\csname n@PicoSelfVsMemoryAbs\endcsname{0.16}
\expandafter\def\csname n@PicoSelfVsMemoryALow\endcsname{+0.03}
\expandafter\def\csname n@PicoSelfVsMemoryAHigh\endcsname{+0.29}
\expandafter\def\csname n@PicoSelfVsMemoryBLow\endcsname{+0.01}
\expandafter\def\csname n@PicoSelfVsMemoryBHigh\endcsname{+0.26}
\expandafter\def\csname n@PicoSelfVsMemoryS\endcsname{+0.38}
\expandafter\def\csname n@PicoSelfVsMemoryM\endcsname{\nm 0.01}
\expandafter\def\csname n@PicoSelfVsMemoryL\endcsname{\nm 0.17}
\expandafter\def\csname n@PicoSelfVsMemoryLAbs\endcsname{0.17}
\expandafter\def\csname n@PicoMemoryBAP\endcsname{40.25}
\expandafter\def\csname n@PicoMemoryBAPS\endcsname{24.99}
\expandafter\def\csname n@PicoMemoryBAPM\endcsname{43.60}
\expandafter\def\csname n@PicoMemoryBAPL\endcsname{54.31}
\expandafter\def\csname n@PicoSelfBAP\endcsname{40.43}
\expandafter\def\csname n@PicoSelfBAPS\endcsname{25.36}
\expandafter\def\csname n@PicoSelfBAPM\endcsname{43.68}
\expandafter\def\csname n@PicoSelfBAPL\endcsname{54.10}
\expandafter\def\csname n@PicoMemoryBVsNative\endcsname{+1.80}
\expandafter\def\csname n@PicoMemoryBVsNativeAbs\endcsname{1.80}
\expandafter\def\csname n@PicoMemoryBVsNativeALow\endcsname{+1.62}
\expandafter\def\csname n@PicoMemoryBVsNativeAHigh\endcsname{+1.99}
\expandafter\def\csname n@PicoMemoryBVsNativeBLow\endcsname{+1.61}
\expandafter\def\csname n@PicoMemoryBVsNativeBHigh\endcsname{+1.99}
\expandafter\def\csname n@PicoMemoryBVsNativeS\endcsname{+3.99}
\expandafter\def\csname n@PicoMemoryBVsNativeM\endcsname{+1.21}
\expandafter\def\csname n@PicoMemoryBVsNativeL\endcsname{\nm 0.51}
\expandafter\def\csname n@PicoMemoryBVsNativeLAbs\endcsname{0.51}
\expandafter\def\csname n@PicoSelfBVsNative\endcsname{+1.97}
\expandafter\def\csname n@PicoSelfBVsNativeAbs\endcsname{1.97}
\expandafter\def\csname n@PicoSelfBVsNativeALow\endcsname{+1.76}
\expandafter\def\csname n@PicoSelfBVsNativeAHigh\endcsname{+2.14}
\expandafter\def\csname n@PicoSelfBVsNativeBLow\endcsname{+1.76}
\expandafter\def\csname n@PicoSelfBVsNativeBHigh\endcsname{+2.16}
\expandafter\def\csname n@PicoSelfBVsNativeS\endcsname{+4.36}
\expandafter\def\csname n@PicoSelfBVsNativeM\endcsname{+1.30}
\expandafter\def\csname n@PicoSelfBVsNativeL\endcsname{\nm 0.73}
\expandafter\def\csname n@PicoSelfBVsNativeLAbs\endcsname{0.73}
\expandafter\def\csname n@PicoSelfBVsMemoryB\endcsname{+0.17}
\expandafter\def\csname n@PicoSelfBVsMemoryBAbs\endcsname{0.17}
\expandafter\def\csname n@PicoSelfBVsMemoryBALow\endcsname{+0.03}
\expandafter\def\csname n@PicoSelfBVsMemoryBAHigh\endcsname{+0.30}
\expandafter\def\csname n@PicoSelfBVsMemoryBBLow\endcsname{+0.04}
\expandafter\def\csname n@PicoSelfBVsMemoryBBHigh\endcsname{+0.28}
\expandafter\def\csname n@PicoSelfBVsMemoryBS\endcsname{+0.37}
\expandafter\def\csname n@PicoSelfBVsMemoryBM\endcsname{+0.08}
\expandafter\def\csname n@PicoSelfBVsMemoryBL\endcsname{\nm 0.21}
\expandafter\def\csname n@PicoSelfBVsMemoryBLAbs\endcsname{0.21}
\expandafter\def\csname n@PicoMemoryCAP\endcsname{40.18}
\expandafter\def\csname n@PicoMemoryCAPS\endcsname{24.72}
\expandafter\def\csname n@PicoMemoryCAPM\endcsname{43.55}
\expandafter\def\csname n@PicoMemoryCAPL\endcsname{54.12}
\expandafter\def\csname n@PicoSelfCAP\endcsname{40.47}
\expandafter\def\csname n@PicoSelfCAPS\endcsname{25.24}
\expandafter\def\csname n@PicoSelfCAPM\endcsname{43.71}
\expandafter\def\csname n@PicoSelfCAPL\endcsname{54.32}
\expandafter\def\csname n@PicoMemoryCVsNative\endcsname{+1.73}
\expandafter\def\csname n@PicoMemoryCVsNativeAbs\endcsname{1.73}
\expandafter\def\csname n@PicoMemoryCVsNativeALow\endcsname{+1.55}
\expandafter\def\csname n@PicoMemoryCVsNativeAHigh\endcsname{+1.91}
\expandafter\def\csname n@PicoMemoryCVsNativeBLow\endcsname{+1.50}
\expandafter\def\csname n@PicoMemoryCVsNativeBHigh\endcsname{+1.92}
\expandafter\def\csname n@PicoMemoryCVsNativeS\endcsname{+3.73}
\expandafter\def\csname n@PicoMemoryCVsNativeM\endcsname{+1.17}
\expandafter\def\csname n@PicoMemoryCVsNativeL\endcsname{\nm 0.70}
\expandafter\def\csname n@PicoMemoryCVsNativeLAbs\endcsname{0.70}
\expandafter\def\csname n@PicoSelfCVsNative\endcsname{+2.02}
\expandafter\def\csname n@PicoSelfCVsNativeAbs\endcsname{2.02}
\expandafter\def\csname n@PicoSelfCVsNativeALow\endcsname{+1.81}
\expandafter\def\csname n@PicoSelfCVsNativeAHigh\endcsname{+2.23}
\expandafter\def\csname n@PicoSelfCVsNativeBLow\endcsname{+1.79}
\expandafter\def\csname n@PicoSelfCVsNativeBHigh\endcsname{+2.21}
\expandafter\def\csname n@PicoSelfCVsNativeS\endcsname{+4.25}
\expandafter\def\csname n@PicoSelfCVsNativeM\endcsname{+1.33}
\expandafter\def\csname n@PicoSelfCVsNativeL\endcsname{\nm 0.51}
\expandafter\def\csname n@PicoSelfCVsNativeLAbs\endcsname{0.51}
\expandafter\def\csname n@PicoSelfCVsMemoryC\endcsname{+0.29}
\expandafter\def\csname n@PicoSelfCVsMemoryCAbs\endcsname{0.29}
\expandafter\def\csname n@PicoSelfCVsMemoryCALow\endcsname{+0.12}
\expandafter\def\csname n@PicoSelfCVsMemoryCAHigh\endcsname{+0.43}
\expandafter\def\csname n@PicoSelfCVsMemoryCBLow\endcsname{+0.12}
\expandafter\def\csname n@PicoSelfCVsMemoryCBHigh\endcsname{+0.45}
\expandafter\def\csname n@PicoSelfCVsMemoryCS\endcsname{+0.52}
\expandafter\def\csname n@PicoSelfCVsMemoryCM\endcsname{+0.16}
\expandafter\def\csname n@PicoSelfCVsMemoryCL\endcsname{+0.19}
\expandafter\def\csname n@PicoSelfCVsMemoryCLAbs\endcsname{0.19}
\expandafter\def\csname n@PicoFullMemoryAP\endcsname{40.71}
\expandafter\def\csname n@PicoFullMemoryAPS\endcsname{25.49}
\expandafter\def\csname n@PicoFullMemoryAPM\endcsname{44.07}
\expandafter\def\csname n@PicoFullMemoryAPL\endcsname{54.52}
\expandafter\def\csname n@PicoFullSelfAP\endcsname{40.87}
\expandafter\def\csname n@PicoFullSelfAPS\endcsname{26.00}
\expandafter\def\csname n@PicoFullSelfAPM\endcsname{44.17}
\expandafter\def\csname n@PicoFullSelfAPL\endcsname{54.44}
\expandafter\def\csname n@PicoFullMemoryVsNative\endcsname{+2.26}
\expandafter\def\csname n@PicoFullMemoryVsNativeAbs\endcsname{2.26}
\expandafter\def\csname n@PicoFullMemoryVsNativeALow\endcsname{+2.01}
\expandafter\def\csname n@PicoFullMemoryVsNativeAHigh\endcsname{+2.45}
\expandafter\def\csname n@PicoFullMemoryVsNativeBLow\endcsname{+2.00}
\expandafter\def\csname n@PicoFullMemoryVsNativeBHigh\endcsname{+2.47}
\expandafter\def\csname n@PicoFullMemoryVsNativeS\endcsname{+4.49}
\expandafter\def\csname n@PicoFullMemoryVsNativeM\endcsname{+1.68}
\expandafter\def\csname n@PicoFullMemoryVsNativeL\endcsname{\nm 0.31}
\expandafter\def\csname n@PicoFullMemoryVsNativeLAbs\endcsname{0.31}
\expandafter\def\csname n@PicoFullSelfVsNative\endcsname{+2.41}
\expandafter\def\csname n@PicoFullSelfVsNativeAbs\endcsname{2.41}
\expandafter\def\csname n@PicoFullSelfVsNativeALow\endcsname{+2.17}
\expandafter\def\csname n@PicoFullSelfVsNativeAHigh\endcsname{+2.60}
\expandafter\def\csname n@PicoFullSelfVsNativeBLow\endcsname{+2.15}
\expandafter\def\csname n@PicoFullSelfVsNativeBHigh\endcsname{+2.63}
\expandafter\def\csname n@PicoFullSelfVsNativeS\endcsname{+5.01}
\expandafter\def\csname n@PicoFullSelfVsNativeM\endcsname{+1.78}
\expandafter\def\csname n@PicoFullSelfVsNativeL\endcsname{\nm 0.39}
\expandafter\def\csname n@PicoFullSelfVsNativeLAbs\endcsname{0.39}
\expandafter\def\csname n@PicoFullSelfVsMemory\endcsname{+0.16}
\expandafter\def\csname n@PicoFullSelfVsMemoryAbs\endcsname{0.16}
\expandafter\def\csname n@PicoFullSelfVsMemoryALow\endcsname{+0.02}
\expandafter\def\csname n@PicoFullSelfVsMemoryAHigh\endcsname{+0.36}
\expandafter\def\csname n@PicoFullSelfVsMemoryBLow\endcsname{\nm 0.03}
\expandafter\def\csname n@PicoFullSelfVsMemoryBHigh\endcsname{+0.36}
\expandafter\def\csname n@PicoFullSelfVsMemoryS\endcsname{+0.51}
\expandafter\def\csname n@PicoFullSelfVsMemoryM\endcsname{+0.10}
\expandafter\def\csname n@PicoFullSelfVsMemoryL\endcsname{\nm 0.08}
\expandafter\def\csname n@PicoFullSelfVsMemoryLAbs\endcsname{0.08}
\expandafter\def\csname n@PicoLongBatch\endcsname{32}
\expandafter\def\csname n@PicoLongSteps\endcsname{12k}
\expandafter\def\csname n@PicoLongMemoryAP\endcsname{40.90}
\expandafter\def\csname n@PicoLongMemoryAPS\endcsname{26.05}
\expandafter\def\csname n@PicoLongMemoryAPM\endcsname{44.28}
\expandafter\def\csname n@PicoLongMemoryAPL\endcsname{54.69}
\expandafter\def\csname n@PicoLongPlainAP\endcsname{41.15}
\expandafter\def\csname n@PicoLongPlainAPS\endcsname{26.23}
\expandafter\def\csname n@PicoLongPlainAPM\endcsname{44.53}
\expandafter\def\csname n@PicoLongPlainAPL\endcsname{54.77}
\expandafter\def\csname n@PicoLongMemoryVsNative\endcsname{+2.44}
\expandafter\def\csname n@PicoLongMemoryVsNativeAbs\endcsname{2.44}
\expandafter\def\csname n@PicoLongMemoryVsNativeALow\endcsname{+2.22}
\expandafter\def\csname n@PicoLongMemoryVsNativeAHigh\endcsname{+2.64}
\expandafter\def\csname n@PicoLongMemoryVsNativeBLow\endcsname{+2.20}
\expandafter\def\csname n@PicoLongMemoryVsNativeBHigh\endcsname{+2.67}
\expandafter\def\csname n@PicoLongMemoryVsNativeS\endcsname{+5.06}
\expandafter\def\csname n@PicoLongMemoryVsNativeM\endcsname{+1.89}
\expandafter\def\csname n@PicoLongMemoryVsNativeL\endcsname{\nm 0.13}
\expandafter\def\csname n@PicoLongMemoryVsNativeLAbs\endcsname{0.13}
\expandafter\def\csname n@PicoLongPlainVsNative\endcsname{+2.70}
\expandafter\def\csname n@PicoLongPlainVsNativeAbs\endcsname{2.70}
\expandafter\def\csname n@PicoLongPlainVsNativeALow\endcsname{+2.42}
\expandafter\def\csname n@PicoLongPlainVsNativeAHigh\endcsname{+2.97}
\expandafter\def\csname n@PicoLongPlainVsNativeBLow\endcsname{+2.38}
\expandafter\def\csname n@PicoLongPlainVsNativeBHigh\endcsname{+2.98}
\expandafter\def\csname n@PicoLongPlainVsNativeS\endcsname{+5.23}
\expandafter\def\csname n@PicoLongPlainVsNativeM\endcsname{+2.14}
\expandafter\def\csname n@PicoLongPlainVsNativeL\endcsname{\nm 0.05}
\expandafter\def\csname n@PicoLongPlainVsNativeLAbs\endcsname{0.05}
\expandafter\def\csname n@PicoLongPlainVsMemory\endcsname{+0.25}
\expandafter\def\csname n@PicoLongPlainVsMemoryAbs\endcsname{0.25}
\expandafter\def\csname n@PicoLongPlainVsMemoryALow\endcsname{+0.09}
\expandafter\def\csname n@PicoLongPlainVsMemoryAHigh\endcsname{+0.43}
\expandafter\def\csname n@PicoLongPlainVsMemoryBLow\endcsname{+0.07}
\expandafter\def\csname n@PicoLongPlainVsMemoryBHigh\endcsname{+0.39}
\expandafter\def\csname n@PicoLongPlainVsMemoryS\endcsname{+0.18}
\expandafter\def\csname n@PicoLongPlainVsMemoryM\endcsname{+0.25}
\expandafter\def\csname n@PicoLongPlainVsMemoryL\endcsname{+0.08}
\expandafter\def\csname n@PicoLongPlainVsMemoryLAbs\endcsname{0.08}
\expandafter\def\csname n@PicoLongMemoryVsMemorySix\endcsname{+0.19}
\expandafter\def\csname n@PicoLongMemoryVsMemorySixAbs\endcsname{0.19}
\expandafter\def\csname n@PicoLongMemoryVsMemorySixALow\endcsname{+0.09}
\expandafter\def\csname n@PicoLongMemoryVsMemorySixAHigh\endcsname{+0.36}
\expandafter\def\csname n@PicoLongMemoryVsMemorySixBLow\endcsname{+0.10}
\expandafter\def\csname n@PicoLongMemoryVsMemorySixBHigh\endcsname{+0.32}
\expandafter\def\csname n@PicoLongMemoryVsMemorySixS\endcsname{+0.56}
\expandafter\def\csname n@PicoLongMemoryVsMemorySixM\endcsname{+0.21}
\expandafter\def\csname n@PicoLongMemoryVsMemorySixL\endcsname{+0.17}
\expandafter\def\csname n@PicoLongMemoryVsMemorySixLAbs\endcsname{0.17}
\expandafter\def\csname n@PicoLongPlainVsSelectedSix\endcsname{+0.28}
\expandafter\def\csname n@PicoLongPlainVsSelectedSixAbs\endcsname{0.28}
\expandafter\def\csname n@PicoLongPlainVsSelectedSixALow\endcsname{+0.10}
\expandafter\def\csname n@PicoLongPlainVsSelectedSixAHigh\endcsname{+0.46}
\expandafter\def\csname n@PicoLongPlainVsSelectedSixBLow\endcsname{+0.10}
\expandafter\def\csname n@PicoLongPlainVsSelectedSixBHigh\endcsname{+0.47}
\expandafter\def\csname n@PicoLongPlainVsSelectedSixS\endcsname{+0.23}
\expandafter\def\csname n@PicoLongPlainVsSelectedSixM\endcsname{+0.36}
\expandafter\def\csname n@PicoLongPlainVsSelectedSixL\endcsname{+0.33}
\expandafter\def\csname n@PicoLongPlainVsSelectedSixLAbs\endcsname{0.33}
\expandafter\def\csname n@PicoLongMemoryBAP\endcsname{40.83}
\expandafter\def\csname n@PicoLongMemoryBAPS\endcsname{26.04}
\expandafter\def\csname n@PicoLongMemoryBAPM\endcsname{44.13}
\expandafter\def\csname n@PicoLongMemoryBAPL\endcsname{54.68}
\expandafter\def\csname n@PicoLongPlainBAP\endcsname{41.14}
\expandafter\def\csname n@PicoLongPlainBAPS\endcsname{26.26}
\expandafter\def\csname n@PicoLongPlainBAPM\endcsname{44.49}
\expandafter\def\csname n@PicoLongPlainBAPL\endcsname{54.35}
\expandafter\def\csname n@PicoLongMemoryBVsNative\endcsname{+2.38}
\expandafter\def\csname n@PicoLongMemoryBVsNativeAbs\endcsname{2.38}
\expandafter\def\csname n@PicoLongMemoryBVsNativeALow\endcsname{+2.16}
\expandafter\def\csname n@PicoLongMemoryBVsNativeAHigh\endcsname{+2.58}
\expandafter\def\csname n@PicoLongMemoryBVsNativeBLow\endcsname{+2.14}
\expandafter\def\csname n@PicoLongMemoryBVsNativeBHigh\endcsname{+2.60}
\expandafter\def\csname n@PicoLongMemoryBVsNativeS\endcsname{+5.05}
\expandafter\def\csname n@PicoLongMemoryBVsNativeM\endcsname{+1.74}
\expandafter\def\csname n@PicoLongMemoryBVsNativeL\endcsname{\nm 0.14}
\expandafter\def\csname n@PicoLongMemoryBVsNativeLAbs\endcsname{0.14}
\expandafter\def\csname n@PicoLongPlainBVsNative\endcsname{+2.69}
\expandafter\def\csname n@PicoLongPlainBVsNativeAbs\endcsname{2.69}
\expandafter\def\csname n@PicoLongPlainBVsNativeALow\endcsname{+2.42}
\expandafter\def\csname n@PicoLongPlainBVsNativeAHigh\endcsname{+2.92}
\expandafter\def\csname n@PicoLongPlainBVsNativeBLow\endcsname{+2.40}
\expandafter\def\csname n@PicoLongPlainBVsNativeBHigh\endcsname{+2.96}
\expandafter\def\csname n@PicoLongPlainBVsNativeS\endcsname{+5.27}
\expandafter\def\csname n@PicoLongPlainBVsNativeM\endcsname{+2.10}
\expandafter\def\csname n@PicoLongPlainBVsNativeL\endcsname{\nm 0.47}
\expandafter\def\csname n@PicoLongPlainBVsNativeLAbs\endcsname{0.47}
\expandafter\def\csname n@PicoLongPlainBVsMemoryB\endcsname{+0.31}
\expandafter\def\csname n@PicoLongPlainBVsMemoryBAbs\endcsname{0.31}
\expandafter\def\csname n@PicoLongPlainBVsMemoryBALow\endcsname{+0.12}
\expandafter\def\csname n@PicoLongPlainBVsMemoryBAHigh\endcsname{+0.47}
\expandafter\def\csname n@PicoLongPlainBVsMemoryBBLow\endcsname{+0.08}
\expandafter\def\csname n@PicoLongPlainBVsMemoryBBHigh\endcsname{+0.47}
\expandafter\def\csname n@PicoLongPlainBVsMemoryBS\endcsname{+0.22}
\expandafter\def\csname n@PicoLongPlainBVsMemoryBM\endcsname{+0.36}
\expandafter\def\csname n@PicoLongPlainBVsMemoryBL\endcsname{\nm 0.33}
\expandafter\def\csname n@PicoLongPlainBVsMemoryBLAbs\endcsname{0.33}
\expandafter\def\csname n@PicoLongMemoryBVsMemorySix\endcsname{+0.12}
\expandafter\def\csname n@PicoLongMemoryBVsMemorySixAbs\endcsname{0.12}
\expandafter\def\csname n@PicoLongMemoryBVsMemorySixALow\endcsname{+0.01}
\expandafter\def\csname n@PicoLongMemoryBVsMemorySixAHigh\endcsname{+0.31}
\expandafter\def\csname n@PicoLongMemoryBVsMemorySixBLow\endcsname{+0.04}
\expandafter\def\csname n@PicoLongMemoryBVsMemorySixBHigh\endcsname{+0.30}
\expandafter\def\csname n@PicoLongMemoryBVsMemorySixS\endcsname{+0.55}
\expandafter\def\csname n@PicoLongMemoryBVsMemorySixM\endcsname{+0.06}
\expandafter\def\csname n@PicoLongMemoryBVsMemorySixL\endcsname{+0.17}
\expandafter\def\csname n@PicoLongMemoryBVsMemorySixLAbs\endcsname{0.17}
\expandafter\def\csname n@PicoLongPlainBVsSelectedSix\endcsname{+0.27}
\expandafter\def\csname n@PicoLongPlainBVsSelectedSixAbs\endcsname{0.27}
\expandafter\def\csname n@PicoLongPlainBVsSelectedSixALow\endcsname{+0.07}
\expandafter\def\csname n@PicoLongPlainBVsSelectedSixAHigh\endcsname{+0.47}
\expandafter\def\csname n@PicoLongPlainBVsSelectedSixBLow\endcsname{+0.07}
\expandafter\def\csname n@PicoLongPlainBVsSelectedSixBHigh\endcsname{+0.46}
\expandafter\def\csname n@PicoLongPlainBVsSelectedSixS\endcsname{+0.26}
\expandafter\def\csname n@PicoLongPlainBVsSelectedSixM\endcsname{+0.32}
\expandafter\def\csname n@PicoLongPlainBVsSelectedSixL\endcsname{\nm 0.08}
\expandafter\def\csname n@PicoLongPlainBVsSelectedSixLAbs\endcsname{0.08}
\expandafter\def\csname n@PicoLongMemoryCAP\endcsname{40.90}
\expandafter\def\csname n@PicoLongMemoryCAPS\endcsname{26.00}
\expandafter\def\csname n@PicoLongMemoryCAPM\endcsname{44.31}
\expandafter\def\csname n@PicoLongMemoryCAPL\endcsname{54.72}
\expandafter\def\csname n@PicoLongPlainCAP\endcsname{41.23}
\expandafter\def\csname n@PicoLongPlainCAPS\endcsname{26.37}
\expandafter\def\csname n@PicoLongPlainCAPM\endcsname{44.57}
\expandafter\def\csname n@PicoLongPlainCAPL\endcsname{54.76}
\expandafter\def\csname n@PicoLongMemoryCVsNative\endcsname{+2.44}
\expandafter\def\csname n@PicoLongMemoryCVsNativeAbs\endcsname{2.44}
\expandafter\def\csname n@PicoLongMemoryCVsNativeALow\endcsname{+2.19}
\expandafter\def\csname n@PicoLongMemoryCVsNativeAHigh\endcsname{+2.62}
\expandafter\def\csname n@PicoLongMemoryCVsNativeBLow\endcsname{+2.19}
\expandafter\def\csname n@PicoLongMemoryCVsNativeBHigh\endcsname{+2.67}
\expandafter\def\csname n@PicoLongMemoryCVsNativeS\endcsname{+5.01}
\expandafter\def\csname n@PicoLongMemoryCVsNativeM\endcsname{+1.93}
\expandafter\def\csname n@PicoLongMemoryCVsNativeL\endcsname{\nm 0.10}
\expandafter\def\csname n@PicoLongMemoryCVsNativeLAbs\endcsname{0.10}
\expandafter\def\csname n@PicoLongPlainCVsNative\endcsname{+2.77}
\expandafter\def\csname n@PicoLongPlainCVsNativeAbs\endcsname{2.77}
\expandafter\def\csname n@PicoLongPlainCVsNativeALow\endcsname{+2.51}
\expandafter\def\csname n@PicoLongPlainCVsNativeAHigh\endcsname{+3.03}
\expandafter\def\csname n@PicoLongPlainCVsNativeBLow\endcsname{+2.48}
\expandafter\def\csname n@PicoLongPlainCVsNativeBHigh\endcsname{+3.03}
\expandafter\def\csname n@PicoLongPlainCVsNativeS\endcsname{+5.38}
\expandafter\def\csname n@PicoLongPlainCVsNativeM\endcsname{+2.18}
\expandafter\def\csname n@PicoLongPlainCVsNativeL\endcsname{\nm 0.06}
\expandafter\def\csname n@PicoLongPlainCVsNativeLAbs\endcsname{0.06}
\expandafter\def\csname n@PicoLongPlainCVsMemoryC\endcsname{+0.33}
\expandafter\def\csname n@PicoLongPlainCVsMemoryCAbs\endcsname{0.33}
\expandafter\def\csname n@PicoLongPlainCVsMemoryCALow\endcsname{+0.16}
\expandafter\def\csname n@PicoLongPlainCVsMemoryCAHigh\endcsname{+0.48}
\expandafter\def\csname n@PicoLongPlainCVsMemoryCBLow\endcsname{+0.15}
\expandafter\def\csname n@PicoLongPlainCVsMemoryCBHigh\endcsname{+0.49}
\expandafter\def\csname n@PicoLongPlainCVsMemoryCS\endcsname{+0.37}
\expandafter\def\csname n@PicoLongPlainCVsMemoryCM\endcsname{+0.26}
\expandafter\def\csname n@PicoLongPlainCVsMemoryCL\endcsname{+0.04}
\expandafter\def\csname n@PicoLongPlainCVsMemoryCLAbs\endcsname{0.04}
\expandafter\def\csname n@PicoLongMemoryCVsMemorySix\endcsname{+0.19}
\expandafter\def\csname n@PicoLongMemoryCVsMemorySixAbs\endcsname{0.19}
\expandafter\def\csname n@PicoLongMemoryCVsMemorySixALow\endcsname{+0.06}
\expandafter\def\csname n@PicoLongMemoryCVsMemorySixAHigh\endcsname{+0.37}
\expandafter\def\csname n@PicoLongMemoryCVsMemorySixBLow\endcsname{+0.08}
\expandafter\def\csname n@PicoLongMemoryCVsMemorySixBHigh\endcsname{+0.35}
\expandafter\def\csname n@PicoLongMemoryCVsMemorySixS\endcsname{+0.52}
\expandafter\def\csname n@PicoLongMemoryCVsMemorySixM\endcsname{+0.25}
\expandafter\def\csname n@PicoLongMemoryCVsMemorySixL\endcsname{+0.21}
\expandafter\def\csname n@PicoLongMemoryCVsMemorySixLAbs\endcsname{0.21}
\expandafter\def\csname n@PicoLongPlainCVsSelectedSix\endcsname{+0.36}
\expandafter\def\csname n@PicoLongPlainCVsSelectedSixAbs\endcsname{0.36}
\expandafter\def\csname n@PicoLongPlainCVsSelectedSixALow\endcsname{+0.18}
\expandafter\def\csname n@PicoLongPlainCVsSelectedSixAHigh\endcsname{+0.54}
\expandafter\def\csname n@PicoLongPlainCVsSelectedSixBLow\endcsname{+0.19}
\expandafter\def\csname n@PicoLongPlainCVsSelectedSixBHigh\endcsname{+0.53}
\expandafter\def\csname n@PicoLongPlainCVsSelectedSixS\endcsname{+0.37}
\expandafter\def\csname n@PicoLongPlainCVsSelectedSixM\endcsname{+0.40}
\expandafter\def\csname n@PicoLongPlainCVsSelectedSixL\endcsname{+0.32}
\expandafter\def\csname n@PicoLongPlainCVsSelectedSixLAbs\endcsname{0.32}
\expandafter\def\csname n@PicoHeadBatch\endcsname{64}
\expandafter\def\csname n@PicoHeadSteps\endcsname{12k}
\expandafter\def\csname n@PicoHeadMemoryAP\endcsname{40.98}
\expandafter\def\csname n@PicoHeadMemoryAPS\endcsname{26.09}
\expandafter\def\csname n@PicoHeadMemoryAPM\endcsname{44.32}
\expandafter\def\csname n@PicoHeadMemoryAPL\endcsname{54.83}
\expandafter\def\csname n@PicoHeadPlainAP\endcsname{41.22}
\expandafter\def\csname n@PicoHeadPlainAPS\endcsname{26.31}
\expandafter\def\csname n@PicoHeadPlainAPM\endcsname{44.63}
\expandafter\def\csname n@PicoHeadPlainAPL\endcsname{54.71}
\expandafter\def\csname n@PicoHeadMemoryVsNative\endcsname{+2.52}
\expandafter\def\csname n@PicoHeadMemoryVsNativeAbs\endcsname{2.52}
\expandafter\def\csname n@PicoHeadMemoryVsNativeALow\endcsname{+2.29}
\expandafter\def\csname n@PicoHeadMemoryVsNativeAHigh\endcsname{+2.69}
\expandafter\def\csname n@PicoHeadMemoryVsNativeBLow\endcsname{+2.29}
\expandafter\def\csname n@PicoHeadMemoryVsNativeBHigh\endcsname{+2.74}
\expandafter\def\csname n@PicoHeadMemoryVsNativeS\endcsname{+5.10}
\expandafter\def\csname n@PicoHeadMemoryVsNativeM\endcsname{+1.93}
\expandafter\def\csname n@PicoHeadMemoryVsNativeL\endcsname{+0.00}
\expandafter\def\csname n@PicoHeadMemoryVsNativeLAbs\endcsname{0.00}
\expandafter\def\csname n@PicoHeadPlainVsNative\endcsname{+2.77}
\expandafter\def\csname n@PicoHeadPlainVsNativeAbs\endcsname{2.77}
\expandafter\def\csname n@PicoHeadPlainVsNativeALow\endcsname{+2.49}
\expandafter\def\csname n@PicoHeadPlainVsNativeAHigh\endcsname{+3.02}
\expandafter\def\csname n@PicoHeadPlainVsNativeBLow\endcsname{+2.49}
\expandafter\def\csname n@PicoHeadPlainVsNativeBHigh\endcsname{+3.06}
\expandafter\def\csname n@PicoHeadPlainVsNativeS\endcsname{+5.32}
\expandafter\def\csname n@PicoHeadPlainVsNativeM\endcsname{+2.25}
\expandafter\def\csname n@PicoHeadPlainVsNativeL\endcsname{\nm 0.11}
\expandafter\def\csname n@PicoHeadPlainVsNativeLAbs\endcsname{0.11}
\expandafter\def\csname n@PicoHeadPlainVsMemory\endcsname{+0.24}
\expandafter\def\csname n@PicoHeadPlainVsMemoryAbs\endcsname{0.24}
\expandafter\def\csname n@PicoHeadPlainVsMemoryALow\endcsname{+0.06}
\expandafter\def\csname n@PicoHeadPlainVsMemoryAHigh\endcsname{+0.43}
\expandafter\def\csname n@PicoHeadPlainVsMemoryBLow\endcsname{+0.06}
\expandafter\def\csname n@PicoHeadPlainVsMemoryBHigh\endcsname{+0.41}
\expandafter\def\csname n@PicoHeadPlainVsMemoryS\endcsname{+0.22}
\expandafter\def\csname n@PicoHeadPlainVsMemoryM\endcsname{+0.31}
\expandafter\def\csname n@PicoHeadPlainVsMemoryL\endcsname{\nm 0.11}
\expandafter\def\csname n@PicoHeadPlainVsMemoryLAbs\endcsname{0.11}
\expandafter\def\csname n@PicoHeadMemoryVsMemorySix\endcsname{+0.27}
\expandafter\def\csname n@PicoHeadMemoryVsMemorySixAbs\endcsname{0.27}
\expandafter\def\csname n@PicoHeadMemoryVsMemorySixALow\endcsname{+0.14}
\expandafter\def\csname n@PicoHeadMemoryVsMemorySixAHigh\endcsname{+0.47}
\expandafter\def\csname n@PicoHeadMemoryVsMemorySixBLow\endcsname{+0.17}
\expandafter\def\csname n@PicoHeadMemoryVsMemorySixBHigh\endcsname{+0.44}
\expandafter\def\csname n@PicoHeadMemoryVsMemorySixS\endcsname{+0.60}
\expandafter\def\csname n@PicoHeadMemoryVsMemorySixM\endcsname{+0.26}
\expandafter\def\csname n@PicoHeadMemoryVsMemorySixL\endcsname{+0.31}
\expandafter\def\csname n@PicoHeadMemoryVsMemorySixLAbs\endcsname{0.31}
\expandafter\def\csname n@PicoHeadPlainVsMemorySix\endcsname{+0.51}
\expandafter\def\csname n@PicoHeadPlainVsMemorySixAbs\endcsname{0.51}
\expandafter\def\csname n@PicoHeadPlainVsMemorySixALow\endcsname{+0.38}
\expandafter\def\csname n@PicoHeadPlainVsMemorySixAHigh\endcsname{+0.69}
\expandafter\def\csname n@PicoHeadPlainVsMemorySixBLow\endcsname{+0.39}
\expandafter\def\csname n@PicoHeadPlainVsMemorySixBHigh\endcsname{+0.68}
\expandafter\def\csname n@PicoHeadPlainVsMemorySixS\endcsname{+0.83}
\expandafter\def\csname n@PicoHeadPlainVsMemorySixM\endcsname{+0.57}
\expandafter\def\csname n@PicoHeadPlainVsMemorySixL\endcsname{+0.20}
\expandafter\def\csname n@PicoHeadPlainVsMemorySixLAbs\endcsname{0.20}
\expandafter\def\csname n@PicoHeadMemoryVsSelectedSix\endcsname{+0.11}
\expandafter\def\csname n@PicoHeadMemoryVsSelectedSixAbs\endcsname{0.11}
\expandafter\def\csname n@PicoHeadMemoryVsSelectedSixALow\endcsname{\nm 0.02}
\expandafter\def\csname n@PicoHeadMemoryVsSelectedSixAHigh\endcsname{+0.24}
\expandafter\def\csname n@PicoHeadMemoryVsSelectedSixBLow\endcsname{\nm 0.01}
\expandafter\def\csname n@PicoHeadMemoryVsSelectedSixBHigh\endcsname{+0.28}
\expandafter\def\csname n@PicoHeadMemoryVsSelectedSixS\endcsname{+0.09}
\expandafter\def\csname n@PicoHeadMemoryVsSelectedSixM\endcsname{+0.15}
\expandafter\def\csname n@PicoHeadMemoryVsSelectedSixL\endcsname{+0.39}
\expandafter\def\csname n@PicoHeadMemoryVsSelectedSixLAbs\endcsname{0.39}
\expandafter\def\csname n@PicoHeadPlainVsSelectedSix\endcsname{+0.36}
\expandafter\def\csname n@PicoHeadPlainVsSelectedSixAbs\endcsname{0.36}
\expandafter\def\csname n@PicoHeadPlainVsSelectedSixALow\endcsname{+0.16}
\expandafter\def\csname n@PicoHeadPlainVsSelectedSixAHigh\endcsname{+0.55}
\expandafter\def\csname n@PicoHeadPlainVsSelectedSixBLow\endcsname{+0.18}
\expandafter\def\csname n@PicoHeadPlainVsSelectedSixBHigh\endcsname{+0.52}
\expandafter\def\csname n@PicoHeadPlainVsSelectedSixS\endcsname{+0.31}
\expandafter\def\csname n@PicoHeadPlainVsSelectedSixM\endcsname{+0.47}
\expandafter\def\csname n@PicoHeadPlainVsSelectedSixL\endcsname{+0.28}
\expandafter\def\csname n@PicoHeadPlainVsSelectedSixLAbs\endcsname{0.28}
\expandafter\def\csname n@PicoHeadMemoryBAP\endcsname{40.98}
\expandafter\def\csname n@PicoHeadMemoryBAPS\endcsname{26.09}
\expandafter\def\csname n@PicoHeadMemoryBAPM\endcsname{44.27}
\expandafter\def\csname n@PicoHeadMemoryBAPL\endcsname{54.91}
\expandafter\def\csname n@PicoHeadPlainBAP\endcsname{41.15}
\expandafter\def\csname n@PicoHeadPlainBAPS\endcsname{26.24}
\expandafter\def\csname n@PicoHeadPlainBAPM\endcsname{44.56}
\expandafter\def\csname n@PicoHeadPlainBAPL\endcsname{54.74}
\expandafter\def\csname n@PicoHeadMemoryBVsNative\endcsname{+2.53}
\expandafter\def\csname n@PicoHeadMemoryBVsNativeAbs\endcsname{2.53}
\expandafter\def\csname n@PicoHeadMemoryBVsNativeALow\endcsname{+2.31}
\expandafter\def\csname n@PicoHeadMemoryBVsNativeAHigh\endcsname{+2.70}
\expandafter\def\csname n@PicoHeadMemoryBVsNativeBLow\endcsname{+2.31}
\expandafter\def\csname n@PicoHeadMemoryBVsNativeBHigh\endcsname{+2.75}
\expandafter\def\csname n@PicoHeadMemoryBVsNativeS\endcsname{+5.09}
\expandafter\def\csname n@PicoHeadMemoryBVsNativeM\endcsname{+1.88}
\expandafter\def\csname n@PicoHeadMemoryBVsNativeL\endcsname{+0.09}
\expandafter\def\csname n@PicoHeadMemoryBVsNativeLAbs\endcsname{0.09}
\expandafter\def\csname n@PicoHeadPlainBVsNative\endcsname{+2.69}
\expandafter\def\csname n@PicoHeadPlainBVsNativeAbs\endcsname{2.69}
\expandafter\def\csname n@PicoHeadPlainBVsNativeALow\endcsname{+2.45}
\expandafter\def\csname n@PicoHeadPlainBVsNativeAHigh\endcsname{+2.94}
\expandafter\def\csname n@PicoHeadPlainBVsNativeBLow\endcsname{+2.41}
\expandafter\def\csname n@PicoHeadPlainBVsNativeBHigh\endcsname{+2.98}
\expandafter\def\csname n@PicoHeadPlainBVsNativeS\endcsname{+5.25}
\expandafter\def\csname n@PicoHeadPlainBVsNativeM\endcsname{+2.17}
\expandafter\def\csname n@PicoHeadPlainBVsNativeL\endcsname{\nm 0.08}
\expandafter\def\csname n@PicoHeadPlainBVsNativeLAbs\endcsname{0.08}
\expandafter\def\csname n@PicoHeadPlainBVsMemory\endcsname{+0.16}
\expandafter\def\csname n@PicoHeadPlainBVsMemoryAbs\endcsname{0.16}
\expandafter\def\csname n@PicoHeadPlainBVsMemoryALow\endcsname{+0.01}
\expandafter\def\csname n@PicoHeadPlainBVsMemoryAHigh\endcsname{+0.35}
\expandafter\def\csname n@PicoHeadPlainBVsMemoryBLow\endcsname{\nm 0.02}
\expandafter\def\csname n@PicoHeadPlainBVsMemoryBHigh\endcsname{+0.34}
\expandafter\def\csname n@PicoHeadPlainBVsMemoryS\endcsname{+0.15}
\expandafter\def\csname n@PicoHeadPlainBVsMemoryM\endcsname{+0.29}
\expandafter\def\csname n@PicoHeadPlainBVsMemoryL\endcsname{\nm 0.17}
\expandafter\def\csname n@PicoHeadPlainBVsMemoryLAbs\endcsname{0.17}
\expandafter\def\csname n@PicoHeadMemoryBVsMemorySix\endcsname{+0.27}
\expandafter\def\csname n@PicoHeadMemoryBVsMemorySixAbs\endcsname{0.27}
\expandafter\def\csname n@PicoHeadMemoryBVsMemorySixALow\endcsname{+0.15}
\expandafter\def\csname n@PicoHeadMemoryBVsMemorySixAHigh\endcsname{+0.48}
\expandafter\def\csname n@PicoHeadMemoryBVsMemorySixBLow\endcsname{+0.17}
\expandafter\def\csname n@PicoHeadMemoryBVsMemorySixBHigh\endcsname{+0.44}
\expandafter\def\csname n@PicoHeadMemoryBVsMemorySixS\endcsname{+0.60}
\expandafter\def\csname n@PicoHeadMemoryBVsMemorySixM\endcsname{+0.20}
\expandafter\def\csname n@PicoHeadMemoryBVsMemorySixL\endcsname{+0.40}
\expandafter\def\csname n@PicoHeadMemoryBVsMemorySixLAbs\endcsname{0.40}
\expandafter\def\csname n@PicoHeadPlainBVsMemorySix\endcsname{+0.44}
\expandafter\def\csname n@PicoHeadPlainBVsMemorySixAbs\endcsname{0.44}
\expandafter\def\csname n@PicoHeadPlainBVsMemorySixALow\endcsname{+0.30}
\expandafter\def\csname n@PicoHeadPlainBVsMemorySixAHigh\endcsname{+0.64}
\expandafter\def\csname n@PicoHeadPlainBVsMemorySixBLow\endcsname{+0.30}
\expandafter\def\csname n@PicoHeadPlainBVsMemorySixBHigh\endcsname{+0.61}
\expandafter\def\csname n@PicoHeadPlainBVsMemorySixS\endcsname{+0.75}
\expandafter\def\csname n@PicoHeadPlainBVsMemorySixM\endcsname{+0.49}
\expandafter\def\csname n@PicoHeadPlainBVsMemorySixL\endcsname{+0.22}
\expandafter\def\csname n@PicoHeadPlainBVsMemorySixLAbs\endcsname{0.22}
\expandafter\def\csname n@PicoHeadMemoryBVsSelectedSix\endcsname{+0.12}
\expandafter\def\csname n@PicoHeadMemoryBVsSelectedSixAbs\endcsname{0.12}
\expandafter\def\csname n@PicoHeadMemoryBVsSelectedSixALow\endcsname{\nm 0.02}
\expandafter\def\csname n@PicoHeadMemoryBVsSelectedSixAHigh\endcsname{+0.25}
\expandafter\def\csname n@PicoHeadMemoryBVsSelectedSixBLow\endcsname{\nm 0.02}
\expandafter\def\csname n@PicoHeadMemoryBVsSelectedSixBHigh\endcsname{+0.26}
\expandafter\def\csname n@PicoHeadMemoryBVsSelectedSixS\endcsname{+0.09}
\expandafter\def\csname n@PicoHeadMemoryBVsSelectedSixM\endcsname{+0.10}
\expandafter\def\csname n@PicoHeadMemoryBVsSelectedSixL\endcsname{+0.48}
\expandafter\def\csname n@PicoHeadMemoryBVsSelectedSixLAbs\endcsname{0.48}
\expandafter\def\csname n@PicoHeadPlainBVsSelectedSix\endcsname{+0.28}
\expandafter\def\csname n@PicoHeadPlainBVsSelectedSixAbs\endcsname{0.28}
\expandafter\def\csname n@PicoHeadPlainBVsSelectedSixALow\endcsname{+0.11}
\expandafter\def\csname n@PicoHeadPlainBVsSelectedSixAHigh\endcsname{+0.47}
\expandafter\def\csname n@PicoHeadPlainBVsSelectedSixBLow\endcsname{+0.07}
\expandafter\def\csname n@PicoHeadPlainBVsSelectedSixBHigh\endcsname{+0.47}
\expandafter\def\csname n@PicoHeadPlainBVsSelectedSixS\endcsname{+0.24}
\expandafter\def\csname n@PicoHeadPlainBVsSelectedSixM\endcsname{+0.39}
\expandafter\def\csname n@PicoHeadPlainBVsSelectedSixL\endcsname{+0.30}
\expandafter\def\csname n@PicoHeadPlainBVsSelectedSixLAbs\endcsname{0.30}
\expandafter\def\csname n@PicoHeadMemoryCAP\endcsname{41.00}
\expandafter\def\csname n@PicoHeadMemoryCAPS\endcsname{26.04}
\expandafter\def\csname n@PicoHeadMemoryCAPM\endcsname{44.29}
\expandafter\def\csname n@PicoHeadMemoryCAPL\endcsname{54.96}
\expandafter\def\csname n@PicoHeadPlainCAP\endcsname{41.22}
\expandafter\def\csname n@PicoHeadPlainCAPS\endcsname{26.35}
\expandafter\def\csname n@PicoHeadPlainCAPM\endcsname{44.57}
\expandafter\def\csname n@PicoHeadPlainCAPL\endcsname{54.73}
\expandafter\def\csname n@PicoHeadMemoryCVsNative\endcsname{+2.55}
\expandafter\def\csname n@PicoHeadMemoryCVsNativeAbs\endcsname{2.55}
\expandafter\def\csname n@PicoHeadMemoryCVsNativeALow\endcsname{+2.28}
\expandafter\def\csname n@PicoHeadMemoryCVsNativeAHigh\endcsname{+2.72}
\expandafter\def\csname n@PicoHeadMemoryCVsNativeBLow\endcsname{+2.31}
\expandafter\def\csname n@PicoHeadMemoryCVsNativeBHigh\endcsname{+2.79}
\expandafter\def\csname n@PicoHeadMemoryCVsNativeS\endcsname{+5.05}
\expandafter\def\csname n@PicoHeadMemoryCVsNativeM\endcsname{+1.90}
\expandafter\def\csname n@PicoHeadMemoryCVsNativeL\endcsname{+0.14}
\expandafter\def\csname n@PicoHeadMemoryCVsNativeLAbs\endcsname{0.14}
\expandafter\def\csname n@PicoHeadPlainCVsNative\endcsname{+2.76}
\expandafter\def\csname n@PicoHeadPlainCVsNativeAbs\endcsname{2.76}
\expandafter\def\csname n@PicoHeadPlainCVsNativeALow\endcsname{+2.51}
\expandafter\def\csname n@PicoHeadPlainCVsNativeAHigh\endcsname{+3.01}
\expandafter\def\csname n@PicoHeadPlainCVsNativeBLow\endcsname{+2.49}
\expandafter\def\csname n@PicoHeadPlainCVsNativeBHigh\endcsname{+3.02}
\expandafter\def\csname n@PicoHeadPlainCVsNativeS\endcsname{+5.36}
\expandafter\def\csname n@PicoHeadPlainCVsNativeM\endcsname{+2.19}
\expandafter\def\csname n@PicoHeadPlainCVsNativeL\endcsname{\nm 0.09}
\expandafter\def\csname n@PicoHeadPlainCVsNativeLAbs\endcsname{0.09}
\expandafter\def\csname n@PicoHeadPlainCVsMemory\endcsname{+0.21}
\expandafter\def\csname n@PicoHeadPlainCVsMemoryAbs\endcsname{0.21}
\expandafter\def\csname n@PicoHeadPlainCVsMemoryALow\endcsname{\nm 0.02}
\expandafter\def\csname n@PicoHeadPlainCVsMemoryAHigh\endcsname{+0.42}
\expandafter\def\csname n@PicoHeadPlainCVsMemoryBLow\endcsname{+0.05}
\expandafter\def\csname n@PicoHeadPlainCVsMemoryBHigh\endcsname{+0.39}
\expandafter\def\csname n@PicoHeadPlainCVsMemoryS\endcsname{+0.31}
\expandafter\def\csname n@PicoHeadPlainCVsMemoryM\endcsname{+0.29}
\expandafter\def\csname n@PicoHeadPlainCVsMemoryL\endcsname{\nm 0.23}
\expandafter\def\csname n@PicoHeadPlainCVsMemoryLAbs\endcsname{0.23}
\expandafter\def\csname n@PicoHeadMemoryCVsMemorySix\endcsname{+0.29}
\expandafter\def\csname n@PicoHeadMemoryCVsMemorySixAbs\endcsname{0.29}
\expandafter\def\csname n@PicoHeadMemoryCVsMemorySixALow\endcsname{+0.16}
\expandafter\def\csname n@PicoHeadMemoryCVsMemorySixAHigh\endcsname{+0.46}
\expandafter\def\csname n@PicoHeadMemoryCVsMemorySixBLow\endcsname{+0.17}
\expandafter\def\csname n@PicoHeadMemoryCVsMemorySixBHigh\endcsname{+0.45}
\expandafter\def\csname n@PicoHeadMemoryCVsMemorySixS\endcsname{+0.55}
\expandafter\def\csname n@PicoHeadMemoryCVsMemorySixM\endcsname{+0.22}
\expandafter\def\csname n@PicoHeadMemoryCVsMemorySixL\endcsname{+0.45}
\expandafter\def\csname n@PicoHeadMemoryCVsMemorySixLAbs\endcsname{0.45}
\expandafter\def\csname n@PicoHeadPlainCVsMemorySix\endcsname{+0.51}
\expandafter\def\csname n@PicoHeadPlainCVsMemorySixAbs\endcsname{0.51}
\expandafter\def\csname n@PicoHeadPlainCVsMemorySixALow\endcsname{+0.33}
\expandafter\def\csname n@PicoHeadPlainCVsMemorySixAHigh\endcsname{+0.70}
\expandafter\def\csname n@PicoHeadPlainCVsMemorySixBLow\endcsname{+0.36}
\expandafter\def\csname n@PicoHeadPlainCVsMemorySixBHigh\endcsname{+0.70}
\expandafter\def\csname n@PicoHeadPlainCVsMemorySixS\endcsname{+0.87}
\expandafter\def\csname n@PicoHeadPlainCVsMemorySixM\endcsname{+0.51}
\expandafter\def\csname n@PicoHeadPlainCVsMemorySixL\endcsname{+0.22}
\expandafter\def\csname n@PicoHeadPlainCVsMemorySixLAbs\endcsname{0.22}
\expandafter\def\csname n@PicoHeadMemoryCVsSelectedSix\endcsname{+0.14}
\expandafter\def\csname n@PicoHeadMemoryCVsSelectedSixAbs\endcsname{0.14}
\expandafter\def\csname n@PicoHeadMemoryCVsSelectedSixALow\endcsname{\nm 0.02}
\expandafter\def\csname n@PicoHeadMemoryCVsSelectedSixAHigh\endcsname{+0.27}
\expandafter\def\csname n@PicoHeadMemoryCVsSelectedSixBLow\endcsname{+0.01}
\expandafter\def\csname n@PicoHeadMemoryCVsSelectedSixBHigh\endcsname{+0.30}
\expandafter\def\csname n@PicoHeadMemoryCVsSelectedSixS\endcsname{+0.04}
\expandafter\def\csname n@PicoHeadMemoryCVsSelectedSixM\endcsname{+0.12}
\expandafter\def\csname n@PicoHeadMemoryCVsSelectedSixL\endcsname{+0.53}
\expandafter\def\csname n@PicoHeadMemoryCVsSelectedSixLAbs\endcsname{0.53}
\expandafter\def\csname n@PicoHeadPlainCVsSelectedSix\endcsname{+0.35}
\expandafter\def\csname n@PicoHeadPlainCVsSelectedSixAbs\endcsname{0.35}
\expandafter\def\csname n@PicoHeadPlainCVsSelectedSixALow\endcsname{+0.12}
\expandafter\def\csname n@PicoHeadPlainCVsSelectedSixAHigh\endcsname{+0.53}
\expandafter\def\csname n@PicoHeadPlainCVsSelectedSixBLow\endcsname{+0.19}
\expandafter\def\csname n@PicoHeadPlainCVsSelectedSixBHigh\endcsname{+0.54}
\expandafter\def\csname n@PicoHeadPlainCVsSelectedSixS\endcsname{+0.35}
\expandafter\def\csname n@PicoHeadPlainCVsSelectedSixM\endcsname{+0.41}
\expandafter\def\csname n@PicoHeadPlainCVsSelectedSixL\endcsname{+0.30}
\expandafter\def\csname n@PicoHeadPlainCVsSelectedSixLAbs\endcsname{0.30}
\expandafter\def\csname n@AttoOfficialSize\endcsname{320}
\expandafter\def\csname n@AttoOfficialAP\endcsname{23.78}
\expandafter\def\csname n@AttoOfficialAPS\endcsname{7.45}
\expandafter\def\csname n@AttoOfficialAPM\endcsname{25.93}
\expandafter\def\csname n@AttoOfficialAPL\endcsname{39.52}
\expandafter\def\csname n@AttoTransferBatch\endcsname{64}
\expandafter\def\csname n@AttoTransferSteps\endcsname{12k}
\expandafter\def\csname n@AttoMemoryAP\endcsname{26.29}
\expandafter\def\csname n@AttoMemoryAPS\endcsname{10.78}
\expandafter\def\csname n@AttoMemoryAPM\endcsname{29.38}
\expandafter\def\csname n@AttoMemoryAPL\endcsname{39.97}
\expandafter\def\csname n@AttoMemoryVsNative\endcsname{+2.51}
\expandafter\def\csname n@AttoMemoryVsNativeAbs\endcsname{2.51}
\expandafter\def\csname n@AttoMemoryVsNativeALow\endcsname{+2.33}
\expandafter\def\csname n@AttoMemoryVsNativeAHigh\endcsname{+2.79}
\expandafter\def\csname n@AttoMemoryVsNativeBLow\endcsname{+2.29}
\expandafter\def\csname n@AttoMemoryVsNativeBHigh\endcsname{+2.75}
\expandafter\def\csname n@AttoMemoryVsNativeS\endcsname{+3.34}
\expandafter\def\csname n@AttoMemoryVsNativeM\endcsname{+3.45}
\expandafter\def\csname n@AttoMemoryVsNativeL\endcsname{+0.46}
\expandafter\def\csname n@AttoMemoryVsNativeLAbs\endcsname{0.46}
\expandafter\def\csname n@AttoSelfAP\endcsname{26.61}
\expandafter\def\csname n@AttoSelfAPS\endcsname{11.18}
\expandafter\def\csname n@AttoSelfAPM\endcsname{29.69}
\expandafter\def\csname n@AttoSelfAPL\endcsname{40.04}
\expandafter\def\csname n@AttoSelfVsNative\endcsname{+2.83}
\expandafter\def\csname n@AttoSelfVsNativeAbs\endcsname{2.83}
\expandafter\def\csname n@AttoSelfVsNativeALow\endcsname{+2.61}
\expandafter\def\csname n@AttoSelfVsNativeAHigh\endcsname{+3.13}
\expandafter\def\csname n@AttoSelfVsNativeBLow\endcsname{+2.56}
\expandafter\def\csname n@AttoSelfVsNativeBHigh\endcsname{+3.12}
\expandafter\def\csname n@AttoSelfVsNativeS\endcsname{+3.73}
\expandafter\def\csname n@AttoSelfVsNativeM\endcsname{+3.75}
\expandafter\def\csname n@AttoSelfVsNativeL\endcsname{+0.53}
\expandafter\def\csname n@AttoSelfVsNativeLAbs\endcsname{0.53}
\expandafter\def\csname n@AttoSelfVsMemory\endcsname{+0.32}
\expandafter\def\csname n@AttoSelfVsMemoryAbs\endcsname{0.32}
\expandafter\def\csname n@AttoSelfVsMemoryALow\endcsname{+0.18}
\expandafter\def\csname n@AttoSelfVsMemoryAHigh\endcsname{+0.47}
\expandafter\def\csname n@AttoSelfVsMemoryBLow\endcsname{+0.18}
\expandafter\def\csname n@AttoSelfVsMemoryBHigh\endcsname{+0.46}
\expandafter\def\csname n@AttoSelfVsMemoryS\endcsname{+0.40}
\expandafter\def\csname n@AttoSelfVsMemoryM\endcsname{+0.30}
\expandafter\def\csname n@AttoSelfVsMemoryL\endcsname{+0.07}
\expandafter\def\csname n@AttoSelfVsMemoryLAbs\endcsname{0.07}
\expandafter\def\csname n@AttoMemoryBAP\endcsname{26.35}
\expandafter\def\csname n@AttoMemoryBAPS\endcsname{10.86}
\expandafter\def\csname n@AttoMemoryBAPM\endcsname{29.35}
\expandafter\def\csname n@AttoMemoryBAPL\endcsname{39.98}
\expandafter\def\csname n@AttoMemoryBVsNative\endcsname{+2.58}
\expandafter\def\csname n@AttoMemoryBVsNativeAbs\endcsname{2.58}
\expandafter\def\csname n@AttoMemoryBVsNativeALow\endcsname{+2.38}
\expandafter\def\csname n@AttoMemoryBVsNativeAHigh\endcsname{+2.84}
\expandafter\def\csname n@AttoMemoryBVsNativeBLow\endcsname{+2.33}
\expandafter\def\csname n@AttoMemoryBVsNativeBHigh\endcsname{+2.81}
\expandafter\def\csname n@AttoMemoryBVsNativeS\endcsname{+3.41}
\expandafter\def\csname n@AttoMemoryBVsNativeM\endcsname{+3.42}
\expandafter\def\csname n@AttoMemoryBVsNativeL\endcsname{+0.47}
\expandafter\def\csname n@AttoMemoryBVsNativeLAbs\endcsname{0.47}
\expandafter\def\csname n@AttoSelfBAP\endcsname{26.63}
\expandafter\def\csname n@AttoSelfBAPS\endcsname{11.23}
\expandafter\def\csname n@AttoSelfBAPM\endcsname{29.72}
\expandafter\def\csname n@AttoSelfBAPL\endcsname{40.11}
\expandafter\def\csname n@AttoSelfBVsNative\endcsname{+2.85}
\expandafter\def\csname n@AttoSelfBVsNativeAbs\endcsname{2.85}
\expandafter\def\csname n@AttoSelfBVsNativeALow\endcsname{+2.63}
\expandafter\def\csname n@AttoSelfBVsNativeAHigh\endcsname{+3.16}
\expandafter\def\csname n@AttoSelfBVsNativeBLow\endcsname{+2.61}
\expandafter\def\csname n@AttoSelfBVsNativeBHigh\endcsname{+3.14}
\expandafter\def\csname n@AttoSelfBVsNativeS\endcsname{+3.78}
\expandafter\def\csname n@AttoSelfBVsNativeM\endcsname{+3.79}
\expandafter\def\csname n@AttoSelfBVsNativeL\endcsname{+0.59}
\expandafter\def\csname n@AttoSelfBVsNativeLAbs\endcsname{0.59}
\expandafter\def\csname n@AttoSelfBVsMemoryB\endcsname{+0.27}
\expandafter\def\csname n@AttoSelfBVsMemoryBAbs\endcsname{0.27}
\expandafter\def\csname n@AttoSelfBVsMemoryBALow\endcsname{+0.08}
\expandafter\def\csname n@AttoSelfBVsMemoryBAHigh\endcsname{+0.46}
\expandafter\def\csname n@AttoSelfBVsMemoryBBLow\endcsname{+0.13}
\expandafter\def\csname n@AttoSelfBVsMemoryBBHigh\endcsname{+0.44}
\expandafter\def\csname n@AttoSelfBVsMemoryBS\endcsname{+0.37}
\expandafter\def\csname n@AttoSelfBVsMemoryBM\endcsname{+0.37}
\expandafter\def\csname n@AttoSelfBVsMemoryBL\endcsname{+0.13}
\expandafter\def\csname n@AttoSelfBVsMemoryBLAbs\endcsname{0.13}
\expandafter\def\csname n@AttoMemoryCAP\endcsname{26.29}
\expandafter\def\csname n@AttoMemoryCAPS\endcsname{10.93}
\expandafter\def\csname n@AttoMemoryCAPM\endcsname{29.33}
\expandafter\def\csname n@AttoMemoryCAPL\endcsname{39.81}
\expandafter\def\csname n@AttoMemoryCVsNative\endcsname{+2.51}
\expandafter\def\csname n@AttoMemoryCVsNativeAbs\endcsname{2.51}
\expandafter\def\csname n@AttoMemoryCVsNativeALow\endcsname{+2.33}
\expandafter\def\csname n@AttoMemoryCVsNativeAHigh\endcsname{+2.78}
\expandafter\def\csname n@AttoMemoryCVsNativeBLow\endcsname{+2.28}
\expandafter\def\csname n@AttoMemoryCVsNativeBHigh\endcsname{+2.76}
\expandafter\def\csname n@AttoMemoryCVsNativeS\endcsname{+3.48}
\expandafter\def\csname n@AttoMemoryCVsNativeM\endcsname{+3.40}
\expandafter\def\csname n@AttoMemoryCVsNativeL\endcsname{+0.29}
\expandafter\def\csname n@AttoMemoryCVsNativeLAbs\endcsname{0.29}
\expandafter\def\csname n@AttoSelfCAP\endcsname{26.63}
\expandafter\def\csname n@AttoSelfCAPS\endcsname{11.22}
\expandafter\def\csname n@AttoSelfCAPM\endcsname{29.74}
\expandafter\def\csname n@AttoSelfCAPL\endcsname{40.06}
\expandafter\def\csname n@AttoSelfCVsNative\endcsname{+2.85}
\expandafter\def\csname n@AttoSelfCVsNativeAbs\endcsname{2.85}
\expandafter\def\csname n@AttoSelfCVsNativeALow\endcsname{+2.62}
\expandafter\def\csname n@AttoSelfCVsNativeAHigh\endcsname{+3.15}
\expandafter\def\csname n@AttoSelfCVsNativeBLow\endcsname{+2.65}
\expandafter\def\csname n@AttoSelfCVsNativeBHigh\endcsname{+3.16}
\expandafter\def\csname n@AttoSelfCVsNativeS\endcsname{+3.78}
\expandafter\def\csname n@AttoSelfCVsNativeM\endcsname{+3.81}
\expandafter\def\csname n@AttoSelfCVsNativeL\endcsname{+0.55}
\expandafter\def\csname n@AttoSelfCVsNativeLAbs\endcsname{0.55}
\expandafter\def\csname n@AttoSelfCVsMemoryC\endcsname{+0.34}
\expandafter\def\csname n@AttoSelfCVsMemoryCAbs\endcsname{0.34}
\expandafter\def\csname n@AttoSelfCVsMemoryCALow\endcsname{+0.21}
\expandafter\def\csname n@AttoSelfCVsMemoryCAHigh\endcsname{+0.48}
\expandafter\def\csname n@AttoSelfCVsMemoryCBLow\endcsname{+0.20}
\expandafter\def\csname n@AttoSelfCVsMemoryCBHigh\endcsname{+0.48}
\expandafter\def\csname n@AttoSelfCVsMemoryCS\endcsname{+0.30}
\expandafter\def\csname n@AttoSelfCVsMemoryCM\endcsname{+0.41}
\expandafter\def\csname n@AttoSelfCVsMemoryCL\endcsname{+0.26}
\expandafter\def\csname n@AttoSelfCVsMemoryCLAbs\endcsname{0.26}
\expandafter\def\csname n@AttoPlainAP\endcsname{26.80}
\expandafter\def\csname n@AttoPlainAPS\endcsname{11.45}
\expandafter\def\csname n@AttoPlainAPM\endcsname{29.92}
\expandafter\def\csname n@AttoPlainAPL\endcsname{40.36}
\expandafter\def\csname n@AttoPlainVsNative\endcsname{+3.03}
\expandafter\def\csname n@AttoPlainVsNativeAbs\endcsname{3.03}
\expandafter\def\csname n@AttoPlainVsNativeALow\endcsname{+2.80}
\expandafter\def\csname n@AttoPlainVsNativeAHigh\endcsname{+3.35}
\expandafter\def\csname n@AttoPlainVsNativeBLow\endcsname{+2.77}
\expandafter\def\csname n@AttoPlainVsNativeBHigh\endcsname{+3.32}
\expandafter\def\csname n@AttoPlainVsNativeS\endcsname{+4.00}
\expandafter\def\csname n@AttoPlainVsNativeM\endcsname{+3.99}
\expandafter\def\csname n@AttoPlainVsNativeL\endcsname{+0.85}
\expandafter\def\csname n@AttoPlainVsNativeLAbs\endcsname{0.85}
\expandafter\def\csname n@AttoPlainVsMemoryA\endcsname{+0.51}
\expandafter\def\csname n@AttoPlainVsMemoryAAbs\endcsname{0.51}
\expandafter\def\csname n@AttoPlainVsMemoryAALow\endcsname{+0.33}
\expandafter\def\csname n@AttoPlainVsMemoryAAHigh\endcsname{+0.61}
\expandafter\def\csname n@AttoPlainVsMemoryABLow\endcsname{+0.38}
\expandafter\def\csname n@AttoPlainVsMemoryABHigh\endcsname{+0.64}
\expandafter\def\csname n@AttoPlainVsMemoryAS\endcsname{+0.67}
\expandafter\def\csname n@AttoPlainVsMemoryAM\endcsname{+0.54}
\expandafter\def\csname n@AttoPlainVsMemoryAL\endcsname{+0.39}
\expandafter\def\csname n@AttoPlainVsMemoryALAbs\endcsname{0.39}
\expandafter\def\csname n@AttoPlainVsMemoryB\endcsname{+0.45}
\expandafter\def\csname n@AttoPlainVsMemoryBAbs\endcsname{0.45}
\expandafter\def\csname n@AttoPlainVsMemoryBALow\endcsname{+0.27}
\expandafter\def\csname n@AttoPlainVsMemoryBAHigh\endcsname{+0.61}
\expandafter\def\csname n@AttoPlainVsMemoryBBLow\endcsname{+0.30}
\expandafter\def\csname n@AttoPlainVsMemoryBBHigh\endcsname{+0.62}
\expandafter\def\csname n@AttoPlainVsMemoryBS\endcsname{+0.59}
\expandafter\def\csname n@AttoPlainVsMemoryBM\endcsname{+0.57}
\expandafter\def\csname n@AttoPlainVsMemoryBL\endcsname{+0.38}
\expandafter\def\csname n@AttoPlainVsMemoryBLAbs\endcsname{0.38}
\expandafter\def\csname n@AttoPlainVsMemoryC\endcsname{+0.52}
\expandafter\def\csname n@AttoPlainVsMemoryCAbs\endcsname{0.52}
\expandafter\def\csname n@AttoPlainVsMemoryCALow\endcsname{+0.36}
\expandafter\def\csname n@AttoPlainVsMemoryCAHigh\endcsname{+0.62}
\expandafter\def\csname n@AttoPlainVsMemoryCBLow\endcsname{+0.39}
\expandafter\def\csname n@AttoPlainVsMemoryCBHigh\endcsname{+0.65}
\expandafter\def\csname n@AttoPlainVsMemoryCS\endcsname{+0.52}
\expandafter\def\csname n@AttoPlainVsMemoryCM\endcsname{+0.59}
\expandafter\def\csname n@AttoPlainVsMemoryCL\endcsname{+0.56}
\expandafter\def\csname n@AttoPlainVsMemoryCLAbs\endcsname{0.56}
\expandafter\def\csname n@AttoPlainVsSelectedA\endcsname{+0.20}
\expandafter\def\csname n@AttoPlainVsSelectedAAbs\endcsname{0.20}
\expandafter\def\csname n@AttoPlainVsSelectedAALow\endcsname{+0.07}
\expandafter\def\csname n@AttoPlainVsSelectedAAHigh\endcsname{+0.29}
\expandafter\def\csname n@AttoPlainVsSelectedABLow\endcsname{+0.09}
\expandafter\def\csname n@AttoPlainVsSelectedABHigh\endcsname{+0.29}
\expandafter\def\csname n@AttoPlainVsSelectedAS\endcsname{+0.27}
\expandafter\def\csname n@AttoPlainVsSelectedAM\endcsname{+0.24}
\expandafter\def\csname n@AttoPlainVsSelectedAL\endcsname{+0.32}
\expandafter\def\csname n@AttoPlainVsSelectedALAbs\endcsname{0.32}
\expandafter\def\csname n@AttoPlainVsSelectedB\endcsname{+0.18}
\expandafter\def\csname n@AttoPlainVsSelectedBAbs\endcsname{0.18}
\expandafter\def\csname n@AttoPlainVsSelectedBALow\endcsname{+0.06}
\expandafter\def\csname n@AttoPlainVsSelectedBAHigh\endcsname{+0.28}
\expandafter\def\csname n@AttoPlainVsSelectedBBLow\endcsname{+0.06}
\expandafter\def\csname n@AttoPlainVsSelectedBBHigh\endcsname{+0.28}
\expandafter\def\csname n@AttoPlainVsSelectedBS\endcsname{+0.22}
\expandafter\def\csname n@AttoPlainVsSelectedBM\endcsname{+0.20}
\expandafter\def\csname n@AttoPlainVsSelectedBL\endcsname{+0.25}
\expandafter\def\csname n@AttoPlainVsSelectedBLAbs\endcsname{0.25}
\expandafter\def\csname n@AttoPlainVsSelectedC\endcsname{+0.18}
\expandafter\def\csname n@AttoPlainVsSelectedCAbs\endcsname{0.18}
\expandafter\def\csname n@AttoPlainVsSelectedCALow\endcsname{+0.06}
\expandafter\def\csname n@AttoPlainVsSelectedCAHigh\endcsname{+0.28}
\expandafter\def\csname n@AttoPlainVsSelectedCBLow\endcsname{+0.03}
\expandafter\def\csname n@AttoPlainVsSelectedCBHigh\endcsname{+0.29}
\expandafter\def\csname n@AttoPlainVsSelectedCS\endcsname{+0.22}
\expandafter\def\csname n@AttoPlainVsSelectedCM\endcsname{+0.18}
\expandafter\def\csname n@AttoPlainVsSelectedCL\endcsname{+0.30}
\expandafter\def\csname n@AttoPlainVsSelectedCLAbs\endcsname{0.30}
\expandafter\def\csname n@AttoPlainBAP\endcsname{26.79}
\expandafter\def\csname n@AttoPlainBAPS\endcsname{11.51}
\expandafter\def\csname n@AttoPlainBAPM\endcsname{29.98}
\expandafter\def\csname n@AttoPlainBAPL\endcsname{40.24}
\expandafter\def\csname n@AttoPlainBVsNative\endcsname{+3.01}
\expandafter\def\csname n@AttoPlainBVsNativeAbs\endcsname{3.01}
\expandafter\def\csname n@AttoPlainBVsNativeALow\endcsname{+2.79}
\expandafter\def\csname n@AttoPlainBVsNativeAHigh\endcsname{+3.31}
\expandafter\def\csname n@AttoPlainBVsNativeBLow\endcsname{+2.74}
\expandafter\def\csname n@AttoPlainBVsNativeBHigh\endcsname{+3.29}
\expandafter\def\csname n@AttoPlainBVsNativeS\endcsname{+4.07}
\expandafter\def\csname n@AttoPlainBVsNativeM\endcsname{+4.05}
\expandafter\def\csname n@AttoPlainBVsNativeL\endcsname{+0.72}
\expandafter\def\csname n@AttoPlainBVsNativeLAbs\endcsname{0.72}
\expandafter\def\csname n@AttoPlainBVsMemoryA\endcsname{+0.50}
\expandafter\def\csname n@AttoPlainBVsMemoryAAbs\endcsname{0.50}
\expandafter\def\csname n@AttoPlainBVsMemoryAALow\endcsname{+0.34}
\expandafter\def\csname n@AttoPlainBVsMemoryAAHigh\endcsname{+0.63}
\expandafter\def\csname n@AttoPlainBVsMemoryABLow\endcsname{+0.36}
\expandafter\def\csname n@AttoPlainBVsMemoryABHigh\endcsname{+0.62}
\expandafter\def\csname n@AttoPlainBVsMemoryAS\endcsname{+0.73}
\expandafter\def\csname n@AttoPlainBVsMemoryAM\endcsname{+0.60}
\expandafter\def\csname n@AttoPlainBVsMemoryAL\endcsname{+0.27}
\expandafter\def\csname n@AttoPlainBVsMemoryALAbs\endcsname{0.27}
\expandafter\def\csname n@AttoPlainBVsMemoryB\endcsname{+0.44}
\expandafter\def\csname n@AttoPlainBVsMemoryBAbs\endcsname{0.44}
\expandafter\def\csname n@AttoPlainBVsMemoryBALow\endcsname{+0.25}
\expandafter\def\csname n@AttoPlainBVsMemoryBAHigh\endcsname{+0.60}
\expandafter\def\csname n@AttoPlainBVsMemoryBBLow\endcsname{+0.28}
\expandafter\def\csname n@AttoPlainBVsMemoryBBHigh\endcsname{+0.59}
\expandafter\def\csname n@AttoPlainBVsMemoryBS\endcsname{+0.66}
\expandafter\def\csname n@AttoPlainBVsMemoryBM\endcsname{+0.63}
\expandafter\def\csname n@AttoPlainBVsMemoryBL\endcsname{+0.26}
\expandafter\def\csname n@AttoPlainBVsMemoryBLAbs\endcsname{0.26}
\expandafter\def\csname n@AttoPlainBVsMemoryC\endcsname{+0.51}
\expandafter\def\csname n@AttoPlainBVsMemoryCAbs\endcsname{0.51}
\expandafter\def\csname n@AttoPlainBVsMemoryCALow\endcsname{+0.35}
\expandafter\def\csname n@AttoPlainBVsMemoryCAHigh\endcsname{+0.63}
\expandafter\def\csname n@AttoPlainBVsMemoryCBLow\endcsname{+0.36}
\expandafter\def\csname n@AttoPlainBVsMemoryCBHigh\endcsname{+0.63}
\expandafter\def\csname n@AttoPlainBVsMemoryCS\endcsname{+0.58}
\expandafter\def\csname n@AttoPlainBVsMemoryCM\endcsname{+0.65}
\expandafter\def\csname n@AttoPlainBVsMemoryCL\endcsname{+0.43}
\expandafter\def\csname n@AttoPlainBVsMemoryCLAbs\endcsname{0.43}
\expandafter\def\csname n@AttoPlainBVsSelectedA\endcsname{+0.19}
\expandafter\def\csname n@AttoPlainBVsSelectedAAbs\endcsname{0.19}
\expandafter\def\csname n@AttoPlainBVsSelectedAALow\endcsname{+0.07}
\expandafter\def\csname n@AttoPlainBVsSelectedAAHigh\endcsname{+0.28}
\expandafter\def\csname n@AttoPlainBVsSelectedABLow\endcsname{+0.07}
\expandafter\def\csname n@AttoPlainBVsSelectedABHigh\endcsname{+0.28}
\expandafter\def\csname n@AttoPlainBVsSelectedAS\endcsname{+0.33}
\expandafter\def\csname n@AttoPlainBVsSelectedAM\endcsname{+0.30}
\expandafter\def\csname n@AttoPlainBVsSelectedAL\endcsname{+0.20}
\expandafter\def\csname n@AttoPlainBVsSelectedALAbs\endcsname{0.20}
\expandafter\def\csname n@AttoPlainBVsSelectedB\endcsname{+0.17}
\expandafter\def\csname n@AttoPlainBVsSelectedBAbs\endcsname{0.17}
\expandafter\def\csname n@AttoPlainBVsSelectedBALow\endcsname{+0.05}
\expandafter\def\csname n@AttoPlainBVsSelectedBAHigh\endcsname{+0.29}
\expandafter\def\csname n@AttoPlainBVsSelectedBBLow\endcsname{+0.04}
\expandafter\def\csname n@AttoPlainBVsSelectedBBHigh\endcsname{+0.26}
\expandafter\def\csname n@AttoPlainBVsSelectedBS\endcsname{+0.29}
\expandafter\def\csname n@AttoPlainBVsSelectedBM\endcsname{+0.26}
\expandafter\def\csname n@AttoPlainBVsSelectedBL\endcsname{+0.13}
\expandafter\def\csname n@AttoPlainBVsSelectedBLAbs\endcsname{0.13}
\expandafter\def\csname n@AttoPlainBVsSelectedC\endcsname{+0.17}
\expandafter\def\csname n@AttoPlainBVsSelectedCAbs\endcsname{0.17}
\expandafter\def\csname n@AttoPlainBVsSelectedCALow\endcsname{+0.04}
\expandafter\def\csname n@AttoPlainBVsSelectedCAHigh\endcsname{+0.27}
\expandafter\def\csname n@AttoPlainBVsSelectedCBLow\endcsname{+0.03}
\expandafter\def\csname n@AttoPlainBVsSelectedCBHigh\endcsname{+0.27}
\expandafter\def\csname n@AttoPlainBVsSelectedCS\endcsname{+0.29}
\expandafter\def\csname n@AttoPlainBVsSelectedCM\endcsname{+0.24}
\expandafter\def\csname n@AttoPlainBVsSelectedCL\endcsname{+0.18}
\expandafter\def\csname n@AttoPlainBVsSelectedCLAbs\endcsname{0.18}
\expandafter\def\csname n@AttoPlainCAP\endcsname{26.75}
\expandafter\def\csname n@AttoPlainCAPS\endcsname{11.38}
\expandafter\def\csname n@AttoPlainCAPM\endcsname{29.94}
\expandafter\def\csname n@AttoPlainCAPL\endcsname{40.16}
\expandafter\def\csname n@AttoPlainCVsNative\endcsname{+2.97}
\expandafter\def\csname n@AttoPlainCVsNativeAbs\endcsname{2.97}
\expandafter\def\csname n@AttoPlainCVsNativeALow\endcsname{+2.76}
\expandafter\def\csname n@AttoPlainCVsNativeAHigh\endcsname{+3.28}
\expandafter\def\csname n@AttoPlainCVsNativeBLow\endcsname{+2.73}
\expandafter\def\csname n@AttoPlainCVsNativeBHigh\endcsname{+3.24}
\expandafter\def\csname n@AttoPlainCVsNativeS\endcsname{+3.94}
\expandafter\def\csname n@AttoPlainCVsNativeM\endcsname{+4.01}
\expandafter\def\csname n@AttoPlainCVsNativeL\endcsname{+0.64}
\expandafter\def\csname n@AttoPlainCVsNativeLAbs\endcsname{0.64}
\expandafter\def\csname n@AttoPlainCVsMemoryA\endcsname{+0.46}
\expandafter\def\csname n@AttoPlainCVsMemoryAAbs\endcsname{0.46}
\expandafter\def\csname n@AttoPlainCVsMemoryAALow\endcsname{+0.32}
\expandafter\def\csname n@AttoPlainCVsMemoryAAHigh\endcsname{+0.59}
\expandafter\def\csname n@AttoPlainCVsMemoryABLow\endcsname{+0.35}
\expandafter\def\csname n@AttoPlainCVsMemoryABHigh\endcsname{+0.58}
\expandafter\def\csname n@AttoPlainCVsMemoryAS\endcsname{+0.60}
\expandafter\def\csname n@AttoPlainCVsMemoryAM\endcsname{+0.56}
\expandafter\def\csname n@AttoPlainCVsMemoryAL\endcsname{+0.19}
\expandafter\def\csname n@AttoPlainCVsMemoryALAbs\endcsname{0.19}
\expandafter\def\csname n@AttoPlainCVsMemoryB\endcsname{+0.40}
\expandafter\def\csname n@AttoPlainCVsMemoryBAbs\endcsname{0.40}
\expandafter\def\csname n@AttoPlainCVsMemoryBALow\endcsname{+0.23}
\expandafter\def\csname n@AttoPlainCVsMemoryBAHigh\endcsname{+0.57}
\expandafter\def\csname n@AttoPlainCVsMemoryBBLow\endcsname{+0.25}
\expandafter\def\csname n@AttoPlainCVsMemoryBBHigh\endcsname{+0.55}
\expandafter\def\csname n@AttoPlainCVsMemoryBS\endcsname{+0.53}
\expandafter\def\csname n@AttoPlainCVsMemoryBM\endcsname{+0.59}
\expandafter\def\csname n@AttoPlainCVsMemoryBL\endcsname{+0.18}
\expandafter\def\csname n@AttoPlainCVsMemoryBLAbs\endcsname{0.18}
\expandafter\def\csname n@AttoPlainCVsMemoryC\endcsname{+0.46}
\expandafter\def\csname n@AttoPlainCVsMemoryCAbs\endcsname{0.46}
\expandafter\def\csname n@AttoPlainCVsMemoryCALow\endcsname{+0.32}
\expandafter\def\csname n@AttoPlainCVsMemoryCAHigh\endcsname{+0.60}
\expandafter\def\csname n@AttoPlainCVsMemoryCBLow\endcsname{+0.32}
\expandafter\def\csname n@AttoPlainCVsMemoryCBHigh\endcsname{+0.59}
\expandafter\def\csname n@AttoPlainCVsMemoryCS\endcsname{+0.45}
\expandafter\def\csname n@AttoPlainCVsMemoryCM\endcsname{+0.61}
\expandafter\def\csname n@AttoPlainCVsMemoryCL\endcsname{+0.35}
\expandafter\def\csname n@AttoPlainCVsMemoryCLAbs\endcsname{0.35}
\expandafter\def\csname n@AttoPlainCVsSelectedA\endcsname{+0.14}
\expandafter\def\csname n@AttoPlainCVsSelectedAAbs\endcsname{0.14}
\expandafter\def\csname n@AttoPlainCVsSelectedAALow\endcsname{+0.03}
\expandafter\def\csname n@AttoPlainCVsSelectedAAHigh\endcsname{+0.24}
\expandafter\def\csname n@AttoPlainCVsSelectedABLow\endcsname{+0.03}
\expandafter\def\csname n@AttoPlainCVsSelectedABHigh\endcsname{+0.23}
\expandafter\def\csname n@AttoPlainCVsSelectedAS\endcsname{+0.20}
\expandafter\def\csname n@AttoPlainCVsSelectedAM\endcsname{+0.26}
\expandafter\def\csname n@AttoPlainCVsSelectedAL\endcsname{+0.12}
\expandafter\def\csname n@AttoPlainCVsSelectedALAbs\endcsname{0.12}
\expandafter\def\csname n@AttoPlainCVsSelectedB\endcsname{+0.13}
\expandafter\def\csname n@AttoPlainCVsSelectedBAbs\endcsname{0.13}
\expandafter\def\csname n@AttoPlainCVsSelectedBALow\endcsname{+0.01}
\expandafter\def\csname n@AttoPlainCVsSelectedBAHigh\endcsname{+0.25}
\expandafter\def\csname n@AttoPlainCVsSelectedBBLow\endcsname{\nm 0.00}
\expandafter\def\csname n@AttoPlainCVsSelectedBBHigh\endcsname{+0.23}
\expandafter\def\csname n@AttoPlainCVsSelectedBS\endcsname{+0.16}
\expandafter\def\csname n@AttoPlainCVsSelectedBM\endcsname{+0.22}
\expandafter\def\csname n@AttoPlainCVsSelectedBL\endcsname{+0.05}
\expandafter\def\csname n@AttoPlainCVsSelectedBLAbs\endcsname{0.05}
\expandafter\def\csname n@AttoPlainCVsSelectedC\endcsname{+0.13}
\expandafter\def\csname n@AttoPlainCVsSelectedCAbs\endcsname{0.13}
\expandafter\def\csname n@AttoPlainCVsSelectedCALow\endcsname{+0.00}
\expandafter\def\csname n@AttoPlainCVsSelectedCAHigh\endcsname{+0.23}
\expandafter\def\csname n@AttoPlainCVsSelectedCBLow\endcsname{\nm 0.00}
\expandafter\def\csname n@AttoPlainCVsSelectedCBHigh\endcsname{+0.22}
\expandafter\def\csname n@AttoPlainCVsSelectedCS\endcsname{+0.16}
\expandafter\def\csname n@AttoPlainCVsSelectedCM\endcsname{+0.20}
\expandafter\def\csname n@AttoPlainCVsSelectedCL\endcsname{+0.10}
\expandafter\def\csname n@AttoPlainCVsSelectedCLAbs\endcsname{0.10}
\expandafter\def\csname n@SOfficialAP\endcsname{50.86}
\expandafter\def\csname n@SOfficialAPS\endcsname{31.38}
\expandafter\def\csname n@SOfficialAPM\endcsname{55.29}
\expandafter\def\csname n@SOfficialAPL\endcsname{70.31}
\expandafter\def\csname n@SOfficialSize\endcsname{640}
\expandafter\def\csname n@STransferBatch\endcsname{32}
\expandafter\def\csname n@STransferSteps\endcsname{6k}
\expandafter\def\csname n@SMemoryAP\endcsname{51.79}
\expandafter\def\csname n@SMemoryAPS\endcsname{33.83}
\expandafter\def\csname n@SMemoryAPM\endcsname{56.27}
\expandafter\def\csname n@SMemoryAPL\endcsname{70.18}
\expandafter\def\csname n@SPlainAP\endcsname{52.03}
\expandafter\def\csname n@SPlainAPS\endcsname{34.22}
\expandafter\def\csname n@SPlainAPM\endcsname{56.47}
\expandafter\def\csname n@SPlainAPL\endcsname{70.20}
\expandafter\def\csname n@SMemoryBAP\endcsname{51.82}
\expandafter\def\csname n@SMemoryBAPS\endcsname{33.87}
\expandafter\def\csname n@SMemoryBAPM\endcsname{56.24}
\expandafter\def\csname n@SMemoryBAPL\endcsname{70.20}
\expandafter\def\csname n@SPlainBAP\endcsname{52.08}
\expandafter\def\csname n@SPlainBAPS\endcsname{34.12}
\expandafter\def\csname n@SPlainBAPM\endcsname{56.54}
\expandafter\def\csname n@SPlainBAPL\endcsname{70.29}
\expandafter\def\csname n@SMemorySeedGap\endcsname{0.04}
\expandafter\def\csname n@SPlainSeedGap\endcsname{0.05}
\expandafter\def\csname n@SMemoryVsNative\endcsname{+0.93}
\expandafter\def\csname n@SMemoryVsNativeAbs\endcsname{0.93}
\expandafter\def\csname n@SMemoryVsNativeALow\endcsname{+0.73}
\expandafter\def\csname n@SMemoryVsNativeAHigh\endcsname{+1.11}
\expandafter\def\csname n@SMemoryVsNativeBLow\endcsname{+0.70}
\expandafter\def\csname n@SMemoryVsNativeBHigh\endcsname{+1.09}
\expandafter\def\csname n@SMemoryVsNativeS\endcsname{+2.45}
\expandafter\def\csname n@SMemoryVsNativeM\endcsname{+0.98}
\expandafter\def\csname n@SMemoryVsNativeL\endcsname{\nm 0.13}
\expandafter\def\csname n@SMemoryVsNativeLAbs\endcsname{0.13}
\expandafter\def\csname n@SPlainVsNative\endcsname{+1.17}
\expandafter\def\csname n@SPlainVsNativeAbs\endcsname{1.17}
\expandafter\def\csname n@SPlainVsNativeALow\endcsname{+0.95}
\expandafter\def\csname n@SPlainVsNativeAHigh\endcsname{+1.38}
\expandafter\def\csname n@SPlainVsNativeBLow\endcsname{+0.94}
\expandafter\def\csname n@SPlainVsNativeBHigh\endcsname{+1.36}
\expandafter\def\csname n@SPlainVsNativeS\endcsname{+2.84}
\expandafter\def\csname n@SPlainVsNativeM\endcsname{+1.18}
\expandafter\def\csname n@SPlainVsNativeL\endcsname{\nm 0.11}
\expandafter\def\csname n@SPlainVsNativeLAbs\endcsname{0.11}
\expandafter\def\csname n@SPlainVsMemory\endcsname{+0.25}
\expandafter\def\csname n@SPlainVsMemoryAbs\endcsname{0.25}
\expandafter\def\csname n@SPlainVsMemoryALow\endcsname{+0.16}
\expandafter\def\csname n@SPlainVsMemoryAHigh\endcsname{+0.35}
\expandafter\def\csname n@SPlainVsMemoryBLow\endcsname{+0.17}
\expandafter\def\csname n@SPlainVsMemoryBHigh\endcsname{+0.35}
\expandafter\def\csname n@SPlainVsMemoryS\endcsname{+0.39}
\expandafter\def\csname n@SPlainVsMemoryM\endcsname{+0.21}
\expandafter\def\csname n@SPlainVsMemoryL\endcsname{+0.01}
\expandafter\def\csname n@SPlainVsMemoryLAbs\endcsname{0.01}
\expandafter\def\csname n@SMemoryBVsNative\endcsname{+0.96}
\expandafter\def\csname n@SMemoryBVsNativeAbs\endcsname{0.96}
\expandafter\def\csname n@SMemoryBVsNativeALow\endcsname{+0.77}
\expandafter\def\csname n@SMemoryBVsNativeAHigh\endcsname{+1.18}
\expandafter\def\csname n@SMemoryBVsNativeBLow\endcsname{+0.74}
\expandafter\def\csname n@SMemoryBVsNativeBHigh\endcsname{+1.14}
\expandafter\def\csname n@SMemoryBVsNativeS\endcsname{+2.49}
\expandafter\def\csname n@SMemoryBVsNativeM\endcsname{+0.95}
\expandafter\def\csname n@SMemoryBVsNativeL\endcsname{\nm 0.11}
\expandafter\def\csname n@SMemoryBVsNativeLAbs\endcsname{0.11}
\expandafter\def\csname n@SPlainBVsNative\endcsname{+1.22}
\expandafter\def\csname n@SPlainBVsNativeAbs\endcsname{1.22}
\expandafter\def\csname n@SPlainBVsNativeALow\endcsname{+1.03}
\expandafter\def\csname n@SPlainBVsNativeAHigh\endcsname{+1.43}
\expandafter\def\csname n@SPlainBVsNativeBLow\endcsname{+0.99}
\expandafter\def\csname n@SPlainBVsNativeBHigh\endcsname{+1.41}
\expandafter\def\csname n@SPlainBVsNativeS\endcsname{+2.74}
\expandafter\def\csname n@SPlainBVsNativeM\endcsname{+1.24}
\expandafter\def\csname n@SPlainBVsNativeL\endcsname{\nm 0.02}
\expandafter\def\csname n@SPlainBVsNativeLAbs\endcsname{0.02}
\expandafter\def\csname n@SPlainBVsMemory\endcsname{+0.26}
\expandafter\def\csname n@SPlainBVsMemoryAbs\endcsname{0.26}
\expandafter\def\csname n@SPlainBVsMemoryALow\endcsname{+0.18}
\expandafter\def\csname n@SPlainBVsMemoryAHigh\endcsname{+0.35}
\expandafter\def\csname n@SPlainBVsMemoryBLow\endcsname{+0.18}
\expandafter\def\csname n@SPlainBVsMemoryBHigh\endcsname{+0.34}
\expandafter\def\csname n@SPlainBVsMemoryS\endcsname{+0.25}
\expandafter\def\csname n@SPlainBVsMemoryM\endcsname{+0.30}
\expandafter\def\csname n@SPlainBVsMemoryL\endcsname{+0.09}
\expandafter\def\csname n@SPlainBVsMemoryLAbs\endcsname{0.09}
\expandafter\def\csname n@BudgetKk0\endcsname{0}
\expandafter\def\csname n@BudgetFramesk0Plain\endcsname{4.00}
\expandafter\def\csname n@BudgetDecoderk0Plain\endcsname{3}
\expandafter\def\csname n@BudgetBackbonek0Plain\endcsname{2}
\expandafter\def\csname n@BudgetFramesk0Sel\endcsname{4.00}
\expandafter\def\csname n@BudgetDecoderk0Sel\endcsname{3}
\expandafter\def\csname n@BudgetBackbonek0Sel\endcsname{2}
\expandafter\def\csname n@Budgetk0PlainAP\endcsname{34.03}
\expandafter\def\csname n@Budgetk0PlainAPS\endcsname{18.14}
\expandafter\def\csname n@Budgetk0PlainAPM\endcsname{37.19}
\expandafter\def\csname n@Budgetk0PlainAPL\endcsname{48.85}
\expandafter\def\csname n@Budgetk0PlainVsNative\endcsname{+3.04}
\expandafter\def\csname n@Budgetk0PlainVsNativeAbs\endcsname{3.04}
\expandafter\def\csname n@Budgetk0PlainVsNativeALow\endcsname{+2.71}
\expandafter\def\csname n@Budgetk0PlainVsNativeAHigh\endcsname{+3.34}
\expandafter\def\csname n@Budgetk0PlainVsNativeBLow\endcsname{+2.70}
\expandafter\def\csname n@Budgetk0PlainVsNativeBHigh\endcsname{+3.33}
\expandafter\def\csname n@Budgetk0PlainVsNativeS\endcsname{+5.07}
\expandafter\def\csname n@Budgetk0PlainVsNativeM\endcsname{+3.22}
\expandafter\def\csname n@Budgetk0PlainVsNativeL\endcsname{+0.29}
\expandafter\def\csname n@Budgetk0SelAP\endcsname{33.94}
\expandafter\def\csname n@Budgetk0SelAPS\endcsname{18.24}
\expandafter\def\csname n@Budgetk0SelAPM\endcsname{36.89}
\expandafter\def\csname n@Budgetk0SelAPL\endcsname{48.61}
\expandafter\def\csname n@Budgetk0SelVsNative\endcsname{+2.95}
\expandafter\def\csname n@Budgetk0SelVsNativeAbs\endcsname{2.95}
\expandafter\def\csname n@Budgetk0SelVsNativeALow\endcsname{+2.64}
\expandafter\def\csname n@Budgetk0SelVsNativeAHigh\endcsname{+3.22}
\expandafter\def\csname n@Budgetk0SelVsNativeBLow\endcsname{+2.58}
\expandafter\def\csname n@Budgetk0SelVsNativeBHigh\endcsname{+3.19}
\expandafter\def\csname n@Budgetk0SelVsNativeS\endcsname{+5.17}
\expandafter\def\csname n@Budgetk0SelVsNativeM\endcsname{+2.92}
\expandafter\def\csname n@Budgetk0SelVsNativeL\endcsname{+0.05}
\expandafter\def\csname n@Budgetk0SelVsPlain\endcsname{\nm 0.09}
\expandafter\def\csname n@Budgetk0SelVsPlainAbs\endcsname{0.09}
\expandafter\def\csname n@Budgetk0SelVsPlainALow\endcsname{\nm 0.24}
\expandafter\def\csname n@Budgetk0SelVsPlainAHigh\endcsname{+0.03}
\expandafter\def\csname n@Budgetk0SelVsPlainBLow\endcsname{\nm 0.21}
\expandafter\def\csname n@Budgetk0SelVsPlainBHigh\endcsname{+0.00}
\expandafter\def\csname n@Budgetk0SelVsPlainS\endcsname{+0.10}
\expandafter\def\csname n@Budgetk0SelVsPlainM\endcsname{\nm 0.30}
\expandafter\def\csname n@Budgetk0SelVsPlainL\endcsname{\nm 0.24}
\expandafter\def\csname n@BudgetKk4\endcsname{4}
\expandafter\def\csname n@BudgetFramesk4Plain\endcsname{7.75}
\expandafter\def\csname n@BudgetDecoderk4Plain\endcsname{3}
\expandafter\def\csname n@BudgetBackbonek4Plain\endcsname{2}
\expandafter\def\csname n@BudgetFramesk4Sel\endcsname{7.74}
\expandafter\def\csname n@BudgetDecoderk4Sel\endcsname{3}
\expandafter\def\csname n@BudgetBackbonek4Sel\endcsname{2}
\expandafter\def\csname n@Budgetk4PlainAP\endcsname{34.25}
\expandafter\def\csname n@Budgetk4PlainAPS\endcsname{18.57}
\expandafter\def\csname n@Budgetk4PlainAPM\endcsname{37.67}
\expandafter\def\csname n@Budgetk4PlainAPL\endcsname{48.98}
\expandafter\def\csname n@Budgetk4PlainVsNative\endcsname{+3.26}
\expandafter\def\csname n@Budgetk4PlainVsNativeAbs\endcsname{3.26}
\expandafter\def\csname n@Budgetk4PlainVsNativeALow\endcsname{+2.96}
\expandafter\def\csname n@Budgetk4PlainVsNativeAHigh\endcsname{+3.54}
\expandafter\def\csname n@Budgetk4PlainVsNativeBLow\endcsname{+2.95}
\expandafter\def\csname n@Budgetk4PlainVsNativeBHigh\endcsname{+3.54}
\expandafter\def\csname n@Budgetk4PlainVsNativeS\endcsname{+5.51}
\expandafter\def\csname n@Budgetk4PlainVsNativeM\endcsname{+3.69}
\expandafter\def\csname n@Budgetk4PlainVsNativeL\endcsname{+0.42}
\expandafter\def\csname n@Budgetk4SelAP\endcsname{34.07}
\expandafter\def\csname n@Budgetk4SelAPS\endcsname{18.53}
\expandafter\def\csname n@Budgetk4SelAPM\endcsname{37.28}
\expandafter\def\csname n@Budgetk4SelAPL\endcsname{48.70}
\expandafter\def\csname n@Budgetk4SelVsNative\endcsname{+3.08}
\expandafter\def\csname n@Budgetk4SelVsNativeAbs\endcsname{3.08}
\expandafter\def\csname n@Budgetk4SelVsNativeALow\endcsname{+2.82}
\expandafter\def\csname n@Budgetk4SelVsNativeAHigh\endcsname{+3.34}
\expandafter\def\csname n@Budgetk4SelVsNativeBLow\endcsname{+2.79}
\expandafter\def\csname n@Budgetk4SelVsNativeBHigh\endcsname{+3.35}
\expandafter\def\csname n@Budgetk4SelVsNativeS\endcsname{+5.46}
\expandafter\def\csname n@Budgetk4SelVsNativeM\endcsname{+3.31}
\expandafter\def\csname n@Budgetk4SelVsNativeL\endcsname{+0.13}
\expandafter\def\csname n@Budgetk4SelVsPlain\endcsname{\nm 0.18}
\expandafter\def\csname n@Budgetk4SelVsPlainAbs\endcsname{0.18}
\expandafter\def\csname n@Budgetk4SelVsPlainALow\endcsname{\nm 0.33}
\expandafter\def\csname n@Budgetk4SelVsPlainAHigh\endcsname{\nm 0.02}
\expandafter\def\csname n@Budgetk4SelVsPlainBLow\endcsname{\nm 0.29}
\expandafter\def\csname n@Budgetk4SelVsPlainBHigh\endcsname{\nm 0.01}
\expandafter\def\csname n@Budgetk4SelVsPlainS\endcsname{\nm 0.04}
\expandafter\def\csname n@Budgetk4SelVsPlainM\endcsname{\nm 0.39}
\expandafter\def\csname n@Budgetk4SelVsPlainL\endcsname{\nm 0.28}
\expandafter\def\csname n@BudgetKk8\endcsname{8}
\expandafter\def\csname n@BudgetFramesk8Plain\endcsname{11.07}
\expandafter\def\csname n@BudgetDecoderk8Plain\endcsname{3}
\expandafter\def\csname n@BudgetBackbonek8Plain\endcsname{2}
\expandafter\def\csname n@BudgetFramesk8Sel\endcsname{11.04}
\expandafter\def\csname n@BudgetDecoderk8Sel\endcsname{3}
\expandafter\def\csname n@BudgetBackbonek8Sel\endcsname{2}
\expandafter\def\csname n@Budgetk8PlainAP\endcsname{34.22}
\expandafter\def\csname n@Budgetk8PlainAPS\endcsname{18.83}
\expandafter\def\csname n@Budgetk8PlainAPM\endcsname{37.62}
\expandafter\def\csname n@Budgetk8PlainAPL\endcsname{48.87}
\expandafter\def\csname n@Budgetk8PlainVsNative\endcsname{+3.23}
\expandafter\def\csname n@Budgetk8PlainVsNativeAbs\endcsname{3.23}
\expandafter\def\csname n@Budgetk8PlainVsNativeALow\endcsname{+2.92}
\expandafter\def\csname n@Budgetk8PlainVsNativeAHigh\endcsname{+3.54}
\expandafter\def\csname n@Budgetk8PlainVsNativeBLow\endcsname{+2.92}
\expandafter\def\csname n@Budgetk8PlainVsNativeBHigh\endcsname{+3.53}
\expandafter\def\csname n@Budgetk8PlainVsNativeS\endcsname{+5.77}
\expandafter\def\csname n@Budgetk8PlainVsNativeM\endcsname{+3.65}
\expandafter\def\csname n@Budgetk8PlainVsNativeL\endcsname{+0.31}
\expandafter\def\csname n@Budgetk8SelAP\endcsname{34.13}
\expandafter\def\csname n@Budgetk8SelAPS\endcsname{18.70}
\expandafter\def\csname n@Budgetk8SelAPM\endcsname{37.39}
\expandafter\def\csname n@Budgetk8SelAPL\endcsname{49.02}
\expandafter\def\csname n@Budgetk8SelVsNative\endcsname{+3.14}
\expandafter\def\csname n@Budgetk8SelVsNativeAbs\endcsname{3.14}
\expandafter\def\csname n@Budgetk8SelVsNativeALow\endcsname{+2.88}
\expandafter\def\csname n@Budgetk8SelVsNativeAHigh\endcsname{+3.41}
\expandafter\def\csname n@Budgetk8SelVsNativeBLow\endcsname{+2.83}
\expandafter\def\csname n@Budgetk8SelVsNativeBHigh\endcsname{+3.42}
\expandafter\def\csname n@Budgetk8SelVsNativeS\endcsname{+5.64}
\expandafter\def\csname n@Budgetk8SelVsNativeM\endcsname{+3.42}
\expandafter\def\csname n@Budgetk8SelVsNativeL\endcsname{+0.45}
\expandafter\def\csname n@Budgetk8SelVsPlain\endcsname{\nm 0.09}
\expandafter\def\csname n@Budgetk8SelVsPlainAbs\endcsname{0.09}
\expandafter\def\csname n@Budgetk8SelVsPlainALow\endcsname{\nm 0.24}
\expandafter\def\csname n@Budgetk8SelVsPlainAHigh\endcsname{+0.06}
\expandafter\def\csname n@Budgetk8SelVsPlainBLow\endcsname{\nm 0.27}
\expandafter\def\csname n@Budgetk8SelVsPlainBHigh\endcsname{+0.05}
\expandafter\def\csname n@Budgetk8SelVsPlainS\endcsname{\nm 0.13}
\expandafter\def\csname n@Budgetk8SelVsPlainM\endcsname{\nm 0.23}
\expandafter\def\csname n@Budgetk8SelVsPlainL\endcsname{+0.14}
\expandafter\def\csname n@OverridePassOffAP\endcsname{33.85}
\expandafter\def\csname n@OverridePassOffAPS\endcsname{18.82}
\expandafter\def\csname n@OverridePassOffAPM\endcsname{37.13}
\expandafter\def\csname n@OverridePassOffAPL\endcsname{48.66}
\expandafter\def\csname n@OverridePassOffVsNative\endcsname{+2.86}
\expandafter\def\csname n@OverridePassOffVsNativeAbs\endcsname{2.86}
\expandafter\def\csname n@OverridePassOffVsNativeALow\endcsname{+2.61}
\expandafter\def\csname n@OverridePassOffVsNativeAHigh\endcsname{+3.14}
\expandafter\def\csname n@OverridePassOffVsNativeBLow\endcsname{+2.58}
\expandafter\def\csname n@OverridePassOffVsNativeBHigh\endcsname{+3.12}
\expandafter\def\csname n@OverridePassOffVsNativeS\endcsname{+5.75}
\expandafter\def\csname n@OverridePassOffVsNativeM\endcsname{+3.16}
\expandafter\def\csname n@OverridePassOffVsNativeL\endcsname{+0.10}
\expandafter\def\csname n@OverridePassOffVsNativeLAbs\endcsname{0.10}
\expandafter\def\csname n@OverridePassOffVsMemory\endcsname{\nm 0.04}
\expandafter\def\csname n@OverridePassOffVsMemoryAbs\endcsname{0.04}
\expandafter\def\csname n@OverridePassOffVsMemoryALow\endcsname{\nm 0.16}
\expandafter\def\csname n@OverridePassOffVsMemoryAHigh\endcsname{+0.06}
\expandafter\def\csname n@OverridePassOffVsMemoryBLow\endcsname{\nm 0.12}
\expandafter\def\csname n@OverridePassOffVsMemoryBHigh\endcsname{+0.08}
\expandafter\def\csname n@OverridePassOffVsMemoryS\endcsname{+0.04}
\expandafter\def\csname n@OverridePassOffVsMemoryM\endcsname{\nm 0.10}
\expandafter\def\csname n@OverridePassOffVsMemoryL\endcsname{+0.04}
\expandafter\def\csname n@OverridePassOffVsMemoryLAbs\endcsname{0.04}
\expandafter\def\csname n@OverridePassOffVsPlainOwn\endcsname{\nm 0.37}
\expandafter\def\csname n@OverridePassOffVsPlainOwnAbs\endcsname{0.37}
\expandafter\def\csname n@OverridePassOffVsPlainOwnALow\endcsname{\nm 0.52}
\expandafter\def\csname n@OverridePassOffVsPlainOwnAHigh\endcsname{\nm 0.19}
\expandafter\def\csname n@OverridePassOffVsPlainOwnBLow\endcsname{\nm 0.51}
\expandafter\def\csname n@OverridePassOffVsPlainOwnBHigh\endcsname{\nm 0.20}
\expandafter\def\csname n@OverridePassOffVsPlainOwnS\endcsname{\nm 0.02}
\expandafter\def\csname n@OverridePassOffVsPlainOwnM\endcsname{\nm 0.49}
\expandafter\def\csname n@OverridePassOffVsPlainOwnL\endcsname{\nm 0.21}
\expandafter\def\csname n@OverridePassOffVsPlainOwnLAbs\endcsname{0.21}
\expandafter\def\csname n@OverridePassOffVsSelOwn\endcsname{\nm 0.28}
\expandafter\def\csname n@OverridePassOffVsSelOwnAbs\endcsname{0.28}
\expandafter\def\csname n@OverridePassOffVsSelOwnALow\endcsname{\nm 0.44}
\expandafter\def\csname n@OverridePassOffVsSelOwnAHigh\endcsname{\nm 0.12}
\expandafter\def\csname n@OverridePassOffVsSelOwnBLow\endcsname{\nm 0.44}
\expandafter\def\csname n@OverridePassOffVsSelOwnBHigh\endcsname{\nm 0.11}
\expandafter\def\csname n@OverridePassOffVsSelOwnS\endcsname{+0.11}
\expandafter\def\csname n@OverridePassOffVsSelOwnM\endcsname{\nm 0.26}
\expandafter\def\csname n@OverridePassOffVsSelOwnL\endcsname{\nm 0.36}
\expandafter\def\csname n@OverridePassOffVsSelOwnLAbs\endcsname{0.36}
\expandafter\def\csname n@OverridePlainSelAP\endcsname{34.07}
\expandafter\def\csname n@OverridePlainSelAPS\endcsname{18.69}
\expandafter\def\csname n@OverridePlainSelAPM\endcsname{37.24}
\expandafter\def\csname n@OverridePlainSelAPL\endcsname{48.88}
\expandafter\def\csname n@OverridePlainSelVsNative\endcsname{+3.08}
\expandafter\def\csname n@OverridePlainSelVsNativeAbs\endcsname{3.08}
\expandafter\def\csname n@OverridePlainSelVsNativeALow\endcsname{+2.79}
\expandafter\def\csname n@OverridePlainSelVsNativeAHigh\endcsname{+3.35}
\expandafter\def\csname n@OverridePlainSelVsNativeBLow\endcsname{+2.79}
\expandafter\def\csname n@OverridePlainSelVsNativeBHigh\endcsname{+3.35}
\expandafter\def\csname n@OverridePlainSelVsNativeS\endcsname{+5.62}
\expandafter\def\csname n@OverridePlainSelVsNativeM\endcsname{+3.27}
\expandafter\def\csname n@OverridePlainSelVsNativeL\endcsname{+0.31}
\expandafter\def\csname n@OverridePlainSelVsNativeLAbs\endcsname{0.31}
\expandafter\def\csname n@OverridePlainSelVsMemory\endcsname{+0.18}
\expandafter\def\csname n@OverridePlainSelVsMemoryAbs\endcsname{0.18}
\expandafter\def\csname n@OverridePlainSelVsMemoryALow\endcsname{\nm 0.00}
\expandafter\def\csname n@OverridePlainSelVsMemoryAHigh\endcsname{+0.32}
\expandafter\def\csname n@OverridePlainSelVsMemoryBLow\endcsname{\nm 0.03}
\expandafter\def\csname n@OverridePlainSelVsMemoryBHigh\endcsname{+0.35}
\expandafter\def\csname n@OverridePlainSelVsMemoryS\endcsname{\nm 0.08}
\expandafter\def\csname n@OverridePlainSelVsMemoryM\endcsname{+0.02}
\expandafter\def\csname n@OverridePlainSelVsMemoryL\endcsname{+0.26}
\expandafter\def\csname n@OverridePlainSelVsMemoryLAbs\endcsname{0.26}
\expandafter\def\csname n@OverridePlainSelVsPlainOwn\endcsname{\nm 0.15}
\expandafter\def\csname n@OverridePlainSelVsPlainOwnAbs\endcsname{0.15}
\expandafter\def\csname n@OverridePlainSelVsPlainOwnALow\endcsname{\nm 0.30}
\expandafter\def\csname n@OverridePlainSelVsPlainOwnAHigh\endcsname{\nm 0.00}
\expandafter\def\csname n@OverridePlainSelVsPlainOwnBLow\endcsname{\nm 0.33}
\expandafter\def\csname n@OverridePlainSelVsPlainOwnBHigh\endcsname{\nm 0.01}
\expandafter\def\csname n@OverridePlainSelVsPlainOwnS\endcsname{\nm 0.14}
\expandafter\def\csname n@OverridePlainSelVsPlainOwnM\endcsname{\nm 0.38}
\expandafter\def\csname n@OverridePlainSelVsPlainOwnL\endcsname{+0.00}
\expandafter\def\csname n@OverridePlainSelVsPlainOwnLAbs\endcsname{0.00}
\expandafter\def\csname n@OverridePlainSelVsSelOwn\endcsname{\nm 0.06}
\expandafter\def\csname n@OverridePlainSelVsSelOwnAbs\endcsname{0.06}
\expandafter\def\csname n@OverridePlainSelVsSelOwnALow\endcsname{\nm 0.16}
\expandafter\def\csname n@OverridePlainSelVsSelOwnAHigh\endcsname{+0.02}
\expandafter\def\csname n@OverridePlainSelVsSelOwnBLow\endcsname{\nm 0.16}
\expandafter\def\csname n@OverridePlainSelVsSelOwnBHigh\endcsname{+0.02}
\expandafter\def\csname n@OverridePlainSelVsSelOwnS\endcsname{\nm 0.02}
\expandafter\def\csname n@OverridePlainSelVsSelOwnM\endcsname{\nm 0.15}
\expandafter\def\csname n@OverridePlainSelVsSelOwnL\endcsname{\nm 0.14}
\expandafter\def\csname n@OverridePlainSelVsSelOwnLAbs\endcsname{0.14}
\expandafter\def\csname n@OverrideSelPlainAP\endcsname{34.19}
\expandafter\def\csname n@OverrideSelPlainAPS\endcsname{18.58}
\expandafter\def\csname n@OverrideSelPlainAPM\endcsname{37.57}
\expandafter\def\csname n@OverrideSelPlainAPL\endcsname{48.95}
\expandafter\def\csname n@OverrideSelPlainVsNative\endcsname{+3.20}
\expandafter\def\csname n@OverrideSelPlainVsNativeAbs\endcsname{3.20}
\expandafter\def\csname n@OverrideSelPlainVsNativeALow\endcsname{+2.93}
\expandafter\def\csname n@OverrideSelPlainVsNativeAHigh\endcsname{+3.47}
\expandafter\def\csname n@OverrideSelPlainVsNativeBLow\endcsname{+2.88}
\expandafter\def\csname n@OverrideSelPlainVsNativeBHigh\endcsname{+3.46}
\expandafter\def\csname n@OverrideSelPlainVsNativeS\endcsname{+5.51}
\expandafter\def\csname n@OverrideSelPlainVsNativeM\endcsname{+3.60}
\expandafter\def\csname n@OverrideSelPlainVsNativeL\endcsname{+0.38}
\expandafter\def\csname n@OverrideSelPlainVsNativeLAbs\endcsname{0.38}
\expandafter\def\csname n@OverrideSelPlainVsMemory\endcsname{+0.30}
\expandafter\def\csname n@OverrideSelPlainVsMemoryAbs\endcsname{0.30}
\expandafter\def\csname n@OverrideSelPlainVsMemoryALow\endcsname{+0.14}
\expandafter\def\csname n@OverrideSelPlainVsMemoryAHigh\endcsname{+0.44}
\expandafter\def\csname n@OverrideSelPlainVsMemoryBLow\endcsname{+0.19}
\expandafter\def\csname n@OverrideSelPlainVsMemoryBHigh\endcsname{+0.43}
\expandafter\def\csname n@OverrideSelPlainVsMemoryS\endcsname{\nm 0.19}
\expandafter\def\csname n@OverrideSelPlainVsMemoryM\endcsname{+0.34}
\expandafter\def\csname n@OverrideSelPlainVsMemoryL\endcsname{+0.33}
\expandafter\def\csname n@OverrideSelPlainVsMemoryLAbs\endcsname{0.33}
\expandafter\def\csname n@OverrideSelPlainVsPlainOwn\endcsname{\nm 0.03}
\expandafter\def\csname n@OverrideSelPlainVsPlainOwnAbs\endcsname{0.03}
\expandafter\def\csname n@OverrideSelPlainVsPlainOwnALow\endcsname{\nm 0.13}
\expandafter\def\csname n@OverrideSelPlainVsPlainOwnAHigh\endcsname{+0.09}
\expandafter\def\csname n@OverrideSelPlainVsPlainOwnBLow\endcsname{\nm 0.12}
\expandafter\def\csname n@OverrideSelPlainVsPlainOwnBHigh\endcsname{+0.04}
\expandafter\def\csname n@OverrideSelPlainVsPlainOwnS\endcsname{\nm 0.25}
\expandafter\def\csname n@OverrideSelPlainVsPlainOwnM\endcsname{\nm 0.06}
\expandafter\def\csname n@OverrideSelPlainVsPlainOwnL\endcsname{+0.07}
\expandafter\def\csname n@OverrideSelPlainVsPlainOwnLAbs\endcsname{0.07}
\expandafter\def\csname n@OverrideSelPlainVsSelOwn\endcsname{+0.06}
\expandafter\def\csname n@OverrideSelPlainVsSelOwnAbs\endcsname{0.06}
\expandafter\def\csname n@OverrideSelPlainVsSelOwnALow\endcsname{\nm 0.09}
\expandafter\def\csname n@OverrideSelPlainVsSelOwnAHigh\endcsname{+0.19}
\expandafter\def\csname n@OverrideSelPlainVsSelOwnBLow\endcsname{\nm 0.08}
\expandafter\def\csname n@OverrideSelPlainVsSelOwnBHigh\endcsname{+0.21}
\expandafter\def\csname n@OverrideSelPlainVsSelOwnS\endcsname{\nm 0.12}
\expandafter\def\csname n@OverrideSelPlainVsSelOwnM\endcsname{+0.18}
\expandafter\def\csname n@OverrideSelPlainVsSelOwnL\endcsname{\nm 0.07}
\expandafter\def\csname n@OverrideSelPlainVsSelOwnLAbs\endcsname{0.07}
\expandafter\def\csname n@SwapPlainSelVsOwnAbs\endcsname{0.15}
\expandafter\def\csname n@SwapSelPlainVsOwn\endcsname{+0.06}
\expandafter\def\csname n@SwapPlainSelVsOwn\endcsname{\nm 0.15}
\expandafter\def\csname n@TrainImages\endcsname{118\,287}
\expandafter\def\csname n@CropMin\endcsname{160}
\expandafter\def\csname n@CropFactor\endcsname{2}
\expandafter\def\csname n@Quadrants\endcsname{4}
\expandafter\def\csname n@RatioMin\endcsname{0.5}
\expandafter\def\csname n@RatioMax\endcsname{2}
\expandafter\def\csname n@LogitBound\endcsname{2}
\expandafter\def\csname n@CosineFloor\endcsname{0.1}
\expandafter\def\csname n@CompositeHypotheses\endcsname{8}
\expandafter\def\csname n@CompositeMedium\endcsname{4}
\expandafter\def\csname n@CompositeLarge\endcsname{4}
\expandafter\def\csname n@WeightDecay\endcsname{1.0\!\times\!10^{-4}}
\expandafter\def\csname n@MinTrainBox\endcsname{10}
\expandafter\def\csname n@AdamBetaA\endcsname{0.9}
\expandafter\def\csname n@AdamBetaB\endcsname{0.999}
\expandafter\def\csname n@NativeLossWeight\endcsname{1}
\expandafter\def\csname n@VerifiedImages\endcsname{8}
\expandafter\def\csname n@TrainSeedB\endcsname{20261009}
\expandafter\def\csname n@ShortSteps\endcsname{6k}
\expandafter\def\csname n@SmallBatch\endcsname{32}
\expandafter\def\csname n@SelfShortGain\endcsname{+0.22}
\expandafter\def\csname n@SelfShortGainALow\endcsname{+0.08}
\expandafter\def\csname n@SelfShortGainAHigh\endcsname{+0.35}
\expandafter\def\csname n@SelfShortGainBLow\endcsname{+0.09}
\expandafter\def\csname n@SelfShortGainBHigh\endcsname{+0.33}
\expandafter\def\csname n@SelfShortRepGain\endcsname{+0.30}
\expandafter\def\csname n@SelfShortRepGainALow\endcsname{+0.14}
\expandafter\def\csname n@SelfShortRepGainAHigh\endcsname{+0.39}
\expandafter\def\csname n@SelfShortRepGainBLow\endcsname{+0.16}
\expandafter\def\csname n@SelfShortRepGainBHigh\endcsname{+0.40}
\expandafter\def\csname n@SelfLongGain\endcsname{+0.22}
\expandafter\def\csname n@SelfLongGainALow\endcsname{\nm 0.00}
\expandafter\def\csname n@SelfLongGainAHigh\endcsname{+0.38}
\expandafter\def\csname n@SelfLongGainBLow\endcsname{\nm 0.01}
\expandafter\def\csname n@SelfLongGainBHigh\endcsname{+0.38}
\expandafter\def\csname n@SelfLongRepGain\endcsname{+0.23}
\expandafter\def\csname n@SelfLongRepGainALow\endcsname{+0.03}
\expandafter\def\csname n@SelfLongRepGainAHigh\endcsname{+0.38}
\expandafter\def\csname n@SelfLongRepGainBLow\endcsname{+0.02}
\expandafter\def\csname n@SelfLongRepGainBHigh\endcsname{+0.39}
\expandafter\def\csname n@SelfHeadlineGain\endcsname{+0.24}
\expandafter\def\csname n@SelfHeadlineGainALow\endcsname{+0.08}
\expandafter\def\csname n@SelfHeadlineGainAHigh\endcsname{+0.38}
\expandafter\def\csname n@SelfHeadlineGainBLow\endcsname{+0.08}
\expandafter\def\csname n@SelfHeadlineGainBHigh\endcsname{+0.41}
\expandafter\def\csname n@SelfHeadlineCross\endcsname{+0.24}
\expandafter\def\csname n@SelfHeadlineCrossALow\endcsname{\nm 0.00}
\expandafter\def\csname n@SelfHeadlineCrossAHigh\endcsname{+0.38}
\expandafter\def\csname n@SelfHeadlineCrossBLow\endcsname{\nm 0.04}
\expandafter\def\csname n@SelfHeadlineCrossBHigh\endcsname{+0.40}
\expandafter\def\csname n@SharedSchedule\endcsname{+0.16}
\expandafter\def\csname n@SharedScheduleALow\endcsname{+0.06}
\expandafter\def\csname n@SharedScheduleAHigh\endcsname{+0.34}
\expandafter\def\csname n@SharedScheduleBLow\endcsname{+0.08}
\expandafter\def\csname n@SharedScheduleBHigh\endcsname{+0.29}
\expandafter\def\csname n@SharedScheduleRep\endcsname{+0.13}
\expandafter\def\csname n@SharedScheduleRepALow\endcsname{+0.03}
\expandafter\def\csname n@SharedScheduleRepAHigh\endcsname{+0.25}
\expandafter\def\csname n@SharedScheduleRepBLow\endcsname{+0.02}
\expandafter\def\csname n@SharedScheduleRepBHigh\endcsname{+0.23}
\expandafter\def\csname n@SharedBatch\endcsname{+0.22}
\expandafter\def\csname n@SharedBatchALow\endcsname{+0.10}
\expandafter\def\csname n@SharedBatchAHigh\endcsname{+0.36}
\expandafter\def\csname n@SharedBatchBLow\endcsname{+0.06}
\expandafter\def\csname n@SharedBatchBHigh\endcsname{+0.34}
\expandafter\def\csname n@SharedBatchRep\endcsname{+0.23}
\expandafter\def\csname n@SharedBatchRepALow\endcsname{+0.12}
\expandafter\def\csname n@SharedBatchRepAHigh\endcsname{+0.42}
\expandafter\def\csname n@SharedBatchRepBLow\endcsname{+0.11}
\expandafter\def\csname n@SharedBatchRepBHigh\endcsname{+0.39}
\expandafter\def\csname n@BatchOnly\endcsname{+0.06}
\expandafter\def\csname n@BatchOnlyALow\endcsname{\nm 0.05}
\expandafter\def\csname n@BatchOnlyAHigh\endcsname{+0.14}
\expandafter\def\csname n@BatchOnlyBLow\endcsname{\nm 0.12}
\expandafter\def\csname n@BatchOnlyBHigh\endcsname{+0.14}
\expandafter\def\csname n@SelfBatchOnly\endcsname{+0.08}
\expandafter\def\csname n@SelfBatchOnlyALow\endcsname{\nm 0.01}
\expandafter\def\csname n@SelfBatchOnlyAHigh\endcsname{+0.19}
\expandafter\def\csname n@SelfBatchOnlyBLow\endcsname{\nm 0.02}
\expandafter\def\csname n@SelfBatchOnlyBHigh\endcsname{+0.18}
\expandafter\def\csname n@SelfPixel\endcsname{+0.04}
\expandafter\def\csname n@SelfPixelALow\endcsname{\nm 0.17}
\expandafter\def\csname n@SelfPixelAHigh\endcsname{+0.24}
\expandafter\def\csname n@SelfPixelBLow\endcsname{\nm 0.22}
\expandafter\def\csname n@SelfPixelBHigh\endcsname{+0.31}
\expandafter\def\csname n@SharedPixel\endcsname{\nm 0.04}
\expandafter\def\csname n@SharedPixelALow\endcsname{\nm 0.23}
\expandafter\def\csname n@SharedPixelAHigh\endcsname{+0.15}
\expandafter\def\csname n@SharedPixelBLow\endcsname{\nm 0.22}
\expandafter\def\csname n@SharedPixelBHigh\endcsname{+0.19}
\expandafter\def\csname n@SelfNative\endcsname{+3.14}
\expandafter\def\csname n@SelfNativeALow\endcsname{+2.88}
\expandafter\def\csname n@SelfNativeAHigh\endcsname{+3.41}
\expandafter\def\csname n@SelfNativeBLow\endcsname{+2.83}
\expandafter\def\csname n@SelfNativeBHigh\endcsname{+3.42}
\expandafter\def\csname n@SelfK\endcsname{+1.29}
\expandafter\def\csname n@SelfKALow\endcsname{+1.00}
\expandafter\def\csname n@SelfKAHigh\endcsname{+1.55}
\expandafter\def\csname n@SelfKBLow\endcsname{+1.01}
\expandafter\def\csname n@SelfKBHigh\endcsname{+1.58}
\expandafter\def\csname n@HiresThreeVsShared\endcsname{\nm 0.52}
\expandafter\def\csname n@HiresThreeVsSharedALow\endcsname{\nm 0.73}
\expandafter\def\csname n@HiresThreeVsSharedAHigh\endcsname{\nm 0.31}
\expandafter\def\csname n@HiresThreeVsSharedBLow\endcsname{\nm 0.70}
\expandafter\def\csname n@HiresThreeVsSharedBHigh\endcsname{\nm 0.31}
\expandafter\def\csname n@HiresThreeBVsShared\endcsname{\nm 0.40}
\expandafter\def\csname n@HiresThreeBVsSharedALow\endcsname{\nm 0.59}
\expandafter\def\csname n@HiresThreeBVsSharedAHigh\endcsname{\nm 0.14}
\expandafter\def\csname n@HiresThreeBVsSharedBLow\endcsname{\nm 0.61}
\expandafter\def\csname n@HiresThreeBVsSharedBHigh\endcsname{\nm 0.11}
\expandafter\def\csname n@Ladder0AP\endcsname{30.99}
\expandafter\def\csname n@Ladder0AP_small\endcsname{13.07}
\expandafter\def\csname n@Ladder0Delta\endcsname{+0.00}
\expandafter\def\csname n@Ladder1AP\endcsname{33.70}
\expandafter\def\csname n@Ladder1AP_small\endcsname{18.41}
\expandafter\def\csname n@Ladder1Delta\endcsname{+2.71}
\expandafter\def\csname n@Ladder2AP\endcsname{30.85}
\expandafter\def\csname n@Ladder2AP_small\endcsname{12.92}
\expandafter\def\csname n@Ladder2Delta\endcsname{\nm 0.14}
\expandafter\def\csname n@Ladder3AP\endcsname{30.89}
\expandafter\def\csname n@Ladder3AP_small\endcsname{12.96}
\expandafter\def\csname n@Ladder3Delta\endcsname{\nm 0.10}
\expandafter\def\csname n@Ladder4AP\endcsname{30.85}
\expandafter\def\csname n@Ladder4AP_small\endcsname{12.96}
\expandafter\def\csname n@Ladder4Delta\endcsname{\nm 0.14}
\expandafter\def\csname n@Ladder5AP\endcsname{33.67}
\expandafter\def\csname n@Ladder5AP_small\endcsname{18.39}
\expandafter\def\csname n@Ladder5Delta\endcsname{+2.68}
\expandafter\def\csname n@Ladder6AP\endcsname{33.61}
\expandafter\def\csname n@Ladder6AP_small\endcsname{18.41}
\expandafter\def\csname n@Ladder6Delta\endcsname{+2.62}
\expandafter\def\csname n@Ladder7AP\endcsname{33.15}
\expandafter\def\csname n@Ladder7AP_small\endcsname{18.14}
\expandafter\def\csname n@Ladder7Delta\endcsname{+2.16}
\expandafter\def\csname n@Ladder8AP\endcsname{33.27}
\expandafter\def\csname n@Ladder8AP_small\endcsname{18.36}
\expandafter\def\csname n@Ladder8Delta\endcsname{+2.28}
\expandafter\def\csname n@HiresThreeCAP\endcsname{33.19}
\expandafter\def\csname n@HiresThreeCAPS\endcsname{18.26}
\expandafter\def\csname n@Schedule0Steps\endcsname{6k}
\expandafter\def\csname n@Schedule0Batch\endcsname{32}
\expandafter\def\csname n@Schedule0A\endcsname{33.67}
\expandafter\def\csname n@Schedule0B\endcsname{33.61}
\expandafter\def\csname n@Schedule1Steps\endcsname{12k}
\expandafter\def\csname n@Schedule1Batch\endcsname{32}
\expandafter\def\csname n@Schedule1A\endcsname{33.83}
\expandafter\def\csname n@Schedule1B\endcsname{33.80}
\expandafter\def\csname n@Schedule2Steps\endcsname{12k}
\expandafter\def\csname n@Schedule2Batch\endcsname{64}
\expandafter\def\csname n@Schedule2A\endcsname{33.89}
\expandafter\def\csname n@Schedule2B\endcsname{33.90}
\expandafter\def\csname n@Schedule3Steps\endcsname{6k}
\expandafter\def\csname n@Schedule3Batch\endcsname{32}
\expandafter\def\csname n@Schedule3A\endcsname{33.88}
\expandafter\def\csname n@Schedule3B\endcsname{33.91}
\expandafter\def\csname n@Schedule4Steps\endcsname{12k}
\expandafter\def\csname n@Schedule4Batch\endcsname{32}
\expandafter\def\csname n@Schedule4A\endcsname{34.06}
\expandafter\def\csname n@Schedule4B\endcsname{34.03}
\expandafter\def\csname n@Schedule5Steps\endcsname{12k}
\expandafter\def\csname n@Schedule5Batch\endcsname{64}
\expandafter\def\csname n@Schedule5A\endcsname{34.13}
\expandafter\def\csname n@SelfShortSeedCGain\endcsname{+0.24}
\expandafter\def\csname n@SelfShortSeedCGainALow\endcsname{+0.07}
\expandafter\def\csname n@SelfShortSeedCGainAHigh\endcsname{+0.38}
\expandafter\def\csname n@SelfShortSeedCGainBLow\endcsname{+0.02}
\expandafter\def\csname n@SelfShortSeedCGainBHigh\endcsname{+0.37}
\expandafter\def\csname n@SharedShortSeedCAP\endcsname{33.67}
\expandafter\def\csname n@SelfShortSeedCAP\endcsname{33.91}
\expandafter\def\csname n@TrainSeedC\endcsname{20261010}
\expandafter\def\csname n@SelfLongSeedCGain\endcsname{+0.22}
\expandafter\def\csname n@SelfLongSeedCGainALow\endcsname{+0.01}
\expandafter\def\csname n@SelfLongSeedCGainAHigh\endcsname{+0.37}
\expandafter\def\csname n@SelfLongSeedCGainBLow\endcsname{+0.03}
\expandafter\def\csname n@SelfLongSeedCGainBHigh\endcsname{+0.40}
\expandafter\def\csname n@SharedLongSeedCAP\endcsname{33.87}
\expandafter\def\csname n@SelfLongSeedCAP\endcsname{34.10}
\expandafter\def\csname n@SelfShortSeedDGain\endcsname{+0.28}
\expandafter\def\csname n@SelfShortSeedDGainALow\endcsname{+0.07}
\expandafter\def\csname n@SelfShortSeedDGainAHigh\endcsname{+0.43}
\expandafter\def\csname n@SelfShortSeedDGainBLow\endcsname{+0.05}
\expandafter\def\csname n@SelfShortSeedDGainBHigh\endcsname{+0.44}
\expandafter\def\csname n@SharedShortSeedDAP\endcsname{33.70}
\expandafter\def\csname n@SelfShortSeedDAP\endcsname{33.97}
\expandafter\def\csname n@SharedShortSeedEAP\endcsname{33.73}
\expandafter\def\csname n@TrainSeedD\endcsname{20261011}
\expandafter\def\csname n@TrainSeedE\endcsname{20261012}
\expandafter\def\csname n@SelfShortSeedEGain\endcsname{+0.21}
\expandafter\def\csname n@SelfShortSeedEGainALow\endcsname{\nm 0.00}
\expandafter\def\csname n@SelfShortSeedEGainAHigh\endcsname{+0.38}
\expandafter\def\csname n@SelfShortSeedEGainBLow\endcsname{+0.02}
\expandafter\def\csname n@SelfShortSeedEGainBHigh\endcsname{+0.40}
\expandafter\def\csname n@SelfShortSeedEAP\endcsname{33.94}
\expandafter\def\csname n@SharedSeedCAP\endcsname{33.89}
\expandafter\def\csname n@SharedSeedCVsSelf\endcsname{\nm 0.24}
\expandafter\def\csname n@SharedSeedCVsSelfAbs\endcsname{0.24}
\expandafter\def\csname n@SharedSeedCVsSelfALow\endcsname{\nm 0.38}
\expandafter\def\csname n@SharedSeedCVsSelfAHigh\endcsname{\nm 0.05}
\expandafter\def\csname n@SharedSeedCVsSelfBLow\endcsname{\nm 0.39}
\expandafter\def\csname n@SharedSeedCVsSelfBHigh\endcsname{\nm 0.01}
\expandafter\def\csname n@SelfHeadlineGainAbs\endcsname{0.24}
\expandafter\def\csname n@SelfHeadlineCrossAbs\endcsname{0.24}
\expandafter\def\csname n@HeadlineMemorySpread\endcsname{0.05}
\expandafter\def\csname n@SharedHeadSumAP\endcsname{135.53}
\expandafter\def\csname n@SharedHeadMeanAP\endcsname{33.88}
\expandafter\def\csname n@PlainOwnHeadMeanVsSharedHeadMean\endcsname{+0.35}
\expandafter\def\csname n@SelfHeadlineSeedCGain\endcsname{+0.19}
\expandafter\def\csname n@SelfHeadlineSeedCGainALow\endcsname{\nm 0.04}
\expandafter\def\csname n@SelfHeadlineSeedCGainAHigh\endcsname{+0.32}
\expandafter\def\csname n@SelfHeadlineSeedCGainBLow\endcsname{\nm 0.07}
\expandafter\def\csname n@SelfHeadlineSeedCGainBHigh\endcsname{+0.34}
\expandafter\def\csname n@SelfHeadlineSeedCVsSharedA\endcsname{+0.19}
\expandafter\def\csname n@SelfHeadlineSeedCVsSharedAALow\endcsname{+0.04}
\expandafter\def\csname n@SelfHeadlineSeedCVsSharedAAHigh\endcsname{+0.33}
\expandafter\def\csname n@SelfHeadlineSeedCVsSharedABLow\endcsname{+0.01}
\expandafter\def\csname n@SelfHeadlineSeedCVsSharedABHigh\endcsname{+0.36}
\expandafter\def\csname n@SelfHeadlineSeedCVsSelf\endcsname{\nm 0.05}
\expandafter\def\csname n@SelfHeadlineSeedCVsSelfALow\endcsname{\nm 0.15}
\expandafter\def\csname n@SelfHeadlineSeedCVsSelfAHigh\endcsname{+0.04}
\expandafter\def\csname n@SelfHeadlineSeedCVsSelfBLow\endcsname{\nm 0.14}
\expandafter\def\csname n@SelfHeadlineSeedCVsSelfBHigh\endcsname{+0.02}
\expandafter\def\csname n@SelfHeadlineSeedCVsSelfAbs\endcsname{0.05}
\expandafter\def\csname n@SelfHeadlineSeedCAP\endcsname{34.09}
\expandafter\def\csname n@ContinuationStep\endcsname{10k}
\expandafter\def\csname n@SelfHeadlineRepGain\endcsname{+0.26}
\expandafter\def\csname n@SelfHeadlineRepGainALow\endcsname{+0.00}
\expandafter\def\csname n@SelfHeadlineRepGainAHigh\endcsname{+0.40}
\expandafter\def\csname n@SelfHeadlineRepGainBLow\endcsname{\nm 0.00}
\expandafter\def\csname n@SelfHeadlineRepGainBHigh\endcsname{+0.41}
\expandafter\def\csname n@SelfHeadlineRepVsSharedA\endcsname{+0.26}
\expandafter\def\csname n@SelfHeadlineRepVsSharedAALow\endcsname{+0.09}
\expandafter\def\csname n@SelfHeadlineRepVsSharedAAHigh\endcsname{+0.41}
\expandafter\def\csname n@SelfHeadlineRepVsSharedABLow\endcsname{+0.09}
\expandafter\def\csname n@SelfHeadlineRepVsSharedABHigh\endcsname{+0.42}
\expandafter\def\csname n@SelfHeadlineRepVsSelf\endcsname{+0.02}
\expandafter\def\csname n@SelfHeadlineRepVsSelfALow\endcsname{\nm 0.04}
\expandafter\def\csname n@SelfHeadlineRepVsSelfAHigh\endcsname{+0.09}
\expandafter\def\csname n@SelfHeadlineRepVsSelfBLow\endcsname{\nm 0.04}
\expandafter\def\csname n@SelfHeadlineRepVsSelfBHigh\endcsname{+0.09}
\expandafter\def\csname n@SelfHeadlineRepVsSharedC\endcsname{+0.26}
\expandafter\def\csname n@SelfHeadlineRepVsSharedCALow\endcsname{+0.07}
\expandafter\def\csname n@SelfHeadlineRepVsSharedCAHigh\endcsname{+0.41}
\expandafter\def\csname n@SelfHeadlineRepVsSharedCBLow\endcsname{+0.04}
\expandafter\def\csname n@SelfHeadlineRepVsSharedCBHigh\endcsname{+0.41}
\expandafter\def\csname n@SelfHeadlineRepVsSeedC\endcsname{+0.07}
\expandafter\def\csname n@SelfHeadlineRepVsSeedCALow\endcsname{+0.00}
\expandafter\def\csname n@SelfHeadlineRepVsSeedCAHigh\endcsname{+0.17}
\expandafter\def\csname n@SelfHeadlineRepVsSeedCBLow\endcsname{\nm 0.02}
\expandafter\def\csname n@SelfHeadlineRepVsSeedCBHigh\endcsname{+0.16}
\expandafter\def\csname n@SelfHeadlineRepVsSelfAbs\endcsname{0.02}
\expandafter\def\csname n@SelfHeadlineRepVsSeedCAbs\endcsname{0.07}
\expandafter\def\csname n@SelfHeadlineRepAP\endcsname{34.15}
\expandafter\def\csname n@OraclebaselineAP\endcsname{33.83}
\expandafter\def\csname n@Oraclegt_selectionAP\endcsname{33.86}
\expandafter\def\csname n@Oraclegt_selectionDelta\endcsname{+0.03}
\expandafter\def\csname n@Oraclegt_selectiondelta_AP_small\endcsname{+0.03}
\expandafter\def\csname n@Oraclegt_selectiondelta_AP_medium\endcsname{+0.03}
\expandafter\def\csname n@Oraclegt_selectiondelta_AP_large\endcsname{+0.02}
\expandafter\def\csname n@Oracleteacher_scoresAP\endcsname{29.30}
\expandafter\def\csname n@Oracleteacher_scoresDelta\endcsname{\nm 4.54}
\expandafter\def\csname n@Oracleteacher_scoresdelta_AP_small\endcsname{\nm 3.73}
\expandafter\def\csname n@Oracleteacher_scoresdelta_AP_medium\endcsname{\nm 4.90}
\expandafter\def\csname n@Oracleteacher_scoresdelta_AP_large\endcsname{\nm 5.39}
\expandafter\def\csname n@Oracleteacher_boxesAP\endcsname{37.56}
\expandafter\def\csname n@Oracleteacher_boxesDelta\endcsname{+3.72}
\expandafter\def\csname n@Oracleteacher_boxesdelta_AP_small\endcsname{+4.18}
\expandafter\def\csname n@Oracleteacher_boxesdelta_AP_medium\endcsname{+4.09}
\expandafter\def\csname n@Oracleteacher_boxesdelta_AP_large\endcsname{+3.04}
\expandafter\def\csname n@Oracleteacher_bothAP\endcsname{33.61}
\expandafter\def\csname n@Oracleteacher_bothDelta\endcsname{\nm 0.22}
\expandafter\def\csname n@Oracleteacher_bothdelta_AP_small\endcsname{+0.57}
\expandafter\def\csname n@Oracleteacher_bothdelta_AP_medium\endcsname{+0.15}
\expandafter\def\csname n@Oracleteacher_bothdelta_AP_large\endcsname{\nm 0.69}
\expandafter\def\csname n@Oracledestination_r3AP\endcsname{38.69}
\expandafter\def\csname n@Oracledestination_r3Delta\endcsname{+4.85}
\expandafter\def\csname n@Oracledestination_r3delta_AP_small\endcsname{+4.33}
\expandafter\def\csname n@Oracledestination_r3delta_AP_medium\endcsname{+5.41}
\expandafter\def\csname n@Oracledestination_r3delta_AP_large\endcsname{+4.33}
\expandafter\def\csname n@Oracledestination_teacher_matchedAP\endcsname{43.89}
\expandafter\def\csname n@Oracledestination_teacher_matchedDelta\endcsname{+10.06}
\expandafter\def\csname n@Oracledestination_teacher_matcheddelta_AP_small\endcsname{+11.00}
\expandafter\def\csname n@Oracledestination_teacher_matcheddelta_AP_medium\endcsname{+10.83}
\expandafter\def\csname n@Oracledestination_teacher_matcheddelta_AP_large\endcsname{+9.25}
\expandafter\def\csname n@Oraclegt_all_queryAP\endcsname{45.00}
\expandafter\def\csname n@Oraclegt_all_queryDelta\endcsname{+11.16}
\expandafter\def\csname n@Oraclegt_all_querydelta_AP_small\endcsname{+13.06}
\expandafter\def\csname n@Oraclegt_all_querydelta_AP_medium\endcsname{+12.00}
\expandafter\def\csname n@Oraclegt_all_querydelta_AP_large\endcsname{+10.20}
\expandafter\def\csname n@Fixedbaseline6kAP\endcsname{33.67}
\expandafter\def\csname n@Fixedbaseline12kAP\endcsname{33.83}
\expandafter\def\csname n@Fixedhires_n150_t0p056kAP\endcsname{21.81}
\expandafter\def\csname n@Fixedhires_n150_t0p056kdelta_AP\endcsname{\nm 11.86}
\expandafter\def\csname n@Fixedhires_n150_t0p0512kAP\endcsname{21.87}
\expandafter\def\csname n@Fixedhires_n150_t0p0512kdelta_AP\endcsname{\nm 11.96}
\expandafter\def\csname n@Fixednative_n150_t0p056kAP\endcsname{33.43}
\expandafter\def\csname n@Fixednative_n150_t0p056kdelta_AP\endcsname{\nm 0.24}
\expandafter\def\csname n@Fixednative_n150_t0p0512kAP\endcsname{33.63}
\expandafter\def\csname n@Fixednative_n150_t0p0512kdelta_AP\endcsname{\nm 0.21}
\expandafter\def\csname n@Fixedunion_n150_t0p056kAP\endcsname{32.91}
\expandafter\def\csname n@Fixedunion_n150_t0p056kdelta_AP\endcsname{\nm 0.76}
\expandafter\def\csname n@Fixedunion_n150_t0p0512kAP\endcsname{33.07}
\expandafter\def\csname n@Fixedunion_n150_t0p0512kdelta_AP\endcsname{\nm 0.76}
\expandafter\def\csname n@Fixedself_cascade_n150_t0p056kAP\endcsname{33.88}
\expandafter\def\csname n@Fixedself_cascade_n150_t0p056kdelta_AP\endcsname{+0.21}
\expandafter\def\csname n@Fixedself_cascade_n150_t0p0512kAP\endcsname{33.98}
\expandafter\def\csname n@Fixedself_cascade_n150_t0p0512kdelta_AP\endcsname{+0.15}
\expandafter\def\csname n@Fixedself_cascade_refresh_n150_t0p056kAP\endcsname{8.88}
\expandafter\def\csname n@Fixedself_cascade_refresh_n150_t0p056kdelta_AP\endcsname{\nm 24.79}
\expandafter\def\csname n@Fixedself_cascade_refresh_n150_t0p0512kAP\endcsname{9.05}
\expandafter\def\csname n@Fixedself_cascade_refresh_n150_t0p0512kdelta_AP\endcsname{\nm 24.79}
\expandafter\def\csname n@NegativeF6_H150Delta\endcsname{\nm 5.15}
\expandafter\def\csname n@NegativeF6_H15020261009Low\endcsname{\nm 5.56}
\expandafter\def\csname n@NegativeF6_H15020261009High\endcsname{\nm 4.70}
\expandafter\def\csname n@NegativeF6_H15020261010Low\endcsname{\nm 5.63}
\expandafter\def\csname n@NegativeF6_H15020261010High\endcsname{\nm 4.74}
\expandafter\def\csname n@NegativeF7bDelta\endcsname{\nm 18.46}
\expandafter\def\csname n@NegativeF7b20261009Low\endcsname{\nm 19.16}
\expandafter\def\csname n@NegativeF7b20261009High\endcsname{\nm 17.85}
\expandafter\def\csname n@NegativeF7b20261010Low\endcsname{\nm 19.08}
\expandafter\def\csname n@NegativeF7b20261010High\endcsname{\nm 17.81}
\expandafter\def\csname n@NegativeW112Delta\endcsname{\nm 0.13}
\expandafter\def\csname n@NegativeW11220261009Low\endcsname{\nm 0.25}
\expandafter\def\csname n@NegativeW11220261009High\endcsname{+0.05}
\expandafter\def\csname n@NegativeW11220261010Low\endcsname{\nm 0.28}
\expandafter\def\csname n@NegativeW11220261010High\endcsname{+0.00}
\expandafter\def\csname n@NegativeW115_armDelta\endcsname{\nm 0.06}
\expandafter\def\csname n@NegativeW115_arm20261009Low\endcsname{\nm 0.10}
\expandafter\def\csname n@NegativeW115_arm20261009High\endcsname{\nm 0.01}
\expandafter\def\csname n@NegativeW115_arm20261010Low\endcsname{\nm 0.11}
\expandafter\def\csname n@NegativeW115_arm20261010High\endcsname{\nm 0.01}
\expandafter\def\csname n@NegativeW111Delta\endcsname{\nm 0.11}
\expandafter\def\csname n@NegativeW11120261009Low\endcsname{\nm 0.24}
\expandafter\def\csname n@NegativeW11120261009High\endcsname{\nm 0.00}
\expandafter\def\csname n@NegativeW11120261010Low\endcsname{\nm 0.30}
\expandafter\def\csname n@NegativeW11120261010High\endcsname{+0.03}
\expandafter\def\csname n@NegativeW110Delta\endcsname{+0.02}
\expandafter\def\csname n@NegativeW11020261009Low\endcsname{\nm 0.08}
\expandafter\def\csname n@NegativeW11020261009High\endcsname{+0.14}
\expandafter\def\csname n@NegativeW11020261010Low\endcsname{\nm 0.08}
\expandafter\def\csname n@NegativeW11020261010High\endcsname{+0.14}
\expandafter\def\csname n@NegativeW105Delta\endcsname{+0.10}
\expandafter\def\csname n@NegativeW10520261009Low\endcsname{\nm 0.02}
\expandafter\def\csname n@NegativeW10520261009High\endcsname{+0.27}
\expandafter\def\csname n@NegativeW10520261010Low\endcsname{\nm 0.04}
\expandafter\def\csname n@NegativeW10520261010High\endcsname{+0.24}
\expandafter\def\csname n@NegativeW107Delta\endcsname{\nm 1.89}
\expandafter\def\csname n@NegativeW10720261009Low\endcsname{\nm 2.15}
\expandafter\def\csname n@NegativeW10720261009High\endcsname{\nm 1.63}
\expandafter\def\csname n@NegativeW10720261010Low\endcsname{\nm 2.14}
\expandafter\def\csname n@NegativeW10720261010High\endcsname{\nm 1.66}
\expandafter\def\csname n@NegativeW95Delta\endcsname{\nm 0.25}
\expandafter\def\csname n@NegativeW9520261009Low\endcsname{\nm 0.34}
\expandafter\def\csname n@NegativeW9520261009High\endcsname{\nm 0.13}
\expandafter\def\csname n@NegativeW9520261010Low\endcsname{\nm 0.37}
\expandafter\def\csname n@NegativeW9520261010High\endcsname{\nm 0.13}
\expandafter\def\csname n@Precision0trainer_cudnn_TF32_on\endcsname{30.99}
\expandafter\def\csname n@Precision0export_both_TF32_off\endcsname{30.99}
\expandafter\def\csname n@Precision0Delta\endcsname{+0.00}
\expandafter\def\csname n@Precision1trainer_cudnn_TF32_on\endcsname{33.66}
\expandafter\def\csname n@Precision1export_both_TF32_off\endcsname{33.67}
\expandafter\def\csname n@Precision1Delta\endcsname{+0.01}
\expandafter\def\csname n@Precision2trainer_cudnn_TF32_on\endcsname{33.91}
\expandafter\def\csname n@Precision2export_both_TF32_off\endcsname{33.89}
\expandafter\def\csname n@Precision2Delta\endcsname{\nm 0.02}
\expandafter\def\csname n@Precision3trainer_cudnn_TF32_on\endcsname{33.90}
\expandafter\def\csname n@Precision3export_both_TF32_off\endcsname{33.90}
\expandafter\def\csname n@Precision3Delta\endcsname{\nm 0.00}
\expandafter\def\csname n@Precision4trainer_cudnn_TF32_on\endcsname{34.03}
\expandafter\def\csname n@Precision4export_both_TF32_off\endcsname{34.06}
\expandafter\def\csname n@Precision4Delta\endcsname{+0.03}
\expandafter\def\csname n@Precision5trainer_cudnn_TF32_on\endcsname{34.05}
\expandafter\def\csname n@Precision5export_both_TF32_off\endcsname{34.03}
\expandafter\def\csname n@Precision5Delta\endcsname{\nm 0.02}
\expandafter\def\csname n@Precision6trainer_cudnn_TF32_on\endcsname{34.14}
\expandafter\def\csname n@Precision6export_both_TF32_off\endcsname{34.13}
\expandafter\def\csname n@Precision6Delta\endcsname{\nm 0.01}
\expandafter\def\csname n@FullPair0Delta\endcsname{\nm 0.04}
\expandafter\def\csname n@FullPair020261009Low\endcsname{\nm 0.23}
\expandafter\def\csname n@FullPair020261009High\endcsname{+0.15}
\expandafter\def\csname n@FullPair020261010Low\endcsname{\nm 0.22}
\expandafter\def\csname n@FullPair020261010High\endcsname{+0.19}
\expandafter\def\csname n@FullPair1Delta\endcsname{+0.19}
\expandafter\def\csname n@FullPair120261009Low\endcsname{+0.06}
\expandafter\def\csname n@FullPair120261009High\endcsname{+0.38}
\expandafter\def\csname n@FullPair120261010Low\endcsname{\nm 0.00}
\expandafter\def\csname n@FullPair120261010High\endcsname{+0.37}
\expandafter\def\csname n@FullPair2Delta\endcsname{+0.22}
\expandafter\def\csname n@FullPair220261009Low\endcsname{\nm 0.00}
\expandafter\def\csname n@FullPair220261009High\endcsname{+0.38}
\expandafter\def\csname n@FullPair220261010Low\endcsname{\nm 0.01}
\expandafter\def\csname n@FullPair220261010High\endcsname{+0.38}
\expandafter\def\csname n@FullPair3Delta\endcsname{+0.26}
\expandafter\def\csname n@FullPair320261009Low\endcsname{+0.07}
\expandafter\def\csname n@FullPair320261009High\endcsname{+0.37}
\expandafter\def\csname n@FullPair320261010Low\endcsname{+0.07}
\expandafter\def\csname n@FullPair320261010High\endcsname{+0.39}
\expandafter\def\csname n@FullPair4Delta\endcsname{+0.19}
\expandafter\def\csname n@FullPair420261009Low\endcsname{\nm 0.04}
\expandafter\def\csname n@FullPair420261009High\endcsname{+0.39}
\expandafter\def\csname n@FullPair420261010Low\endcsname{\nm 0.04}
\expandafter\def\csname n@FullPair420261010High\endcsname{+0.38}
\expandafter\def\csname n@FullPair5Delta\endcsname{+0.23}
\expandafter\def\csname n@FullPair520261009Low\endcsname{+0.03}
\expandafter\def\csname n@FullPair520261009High\endcsname{+0.38}
\expandafter\def\csname n@FullPair520261010Low\endcsname{+0.02}
\expandafter\def\csname n@FullPair520261010High\endcsname{+0.39}
\expandafter\def\csname n@FullPair6Delta\endcsname{+0.24}
\expandafter\def\csname n@FullPair620261009Low\endcsname{+0.08}
\expandafter\def\csname n@FullPair620261009High\endcsname{+0.38}
\expandafter\def\csname n@FullPair620261010Low\endcsname{+0.08}
\expandafter\def\csname n@FullPair620261010High\endcsname{+0.41}
\expandafter\def\csname n@FullPair7Delta\endcsname{+0.24}
\expandafter\def\csname n@FullPair720261009Low\endcsname{\nm 0.00}
\expandafter\def\csname n@FullPair720261009High\endcsname{+0.38}
\expandafter\def\csname n@FullPair720261010Low\endcsname{\nm 0.04}
\expandafter\def\csname n@FullPair720261010High\endcsname{+0.40}
\expandafter\def\csname n@FullPair8Delta\endcsname{+3.14}
\expandafter\def\csname n@FullPair820261009Low\endcsname{+2.88}
\expandafter\def\csname n@FullPair820261009High\endcsname{+3.41}
\expandafter\def\csname n@FullPair820261010Low\endcsname{+2.83}
\expandafter\def\csname n@FullPair820261010High\endcsname{+3.42}
\expandafter\def\csname n@FullPair9Delta\endcsname{+1.29}
\expandafter\def\csname n@FullPair920261009Low\endcsname{+1.00}
\expandafter\def\csname n@FullPair920261009High\endcsname{+1.55}
\expandafter\def\csname n@FullPair920261010Low\endcsname{+1.01}
\expandafter\def\csname n@FullPair920261010High\endcsname{+1.58}
\expandafter\def\csname n@FullPair10Delta\endcsname{+0.43}
\expandafter\def\csname n@FullPair1020261009Low\endcsname{+0.22}
\expandafter\def\csname n@FullPair1020261009High\endcsname{+0.65}
\expandafter\def\csname n@FullPair1020261010Low\endcsname{+0.17}
\expandafter\def\csname n@FullPair1020261010High\endcsname{+0.68}
\expandafter\def\csname n@FullPair11Delta\endcsname{+0.04}
\expandafter\def\csname n@FullPair1120261009Low\endcsname{\nm 0.17}
\expandafter\def\csname n@FullPair1120261009High\endcsname{+0.24}
\expandafter\def\csname n@FullPair1120261010Low\endcsname{\nm 0.22}
\expandafter\def\csname n@FullPair1120261010High\endcsname{+0.31}
\expandafter\def\csname n@Control0AP\endcsname{30.85}
\expandafter\def\csname n@Control0AP_small\endcsname{12.92}
\expandafter\def\csname n@Control0AP_medium\endcsname{33.87}
\expandafter\def\csname n@Control0AP_large\endcsname{48.08}
\expandafter\def\csname n@Control1AP\endcsname{30.89}
\expandafter\def\csname n@Control1AP_small\endcsname{12.96}
\expandafter\def\csname n@Control1AP_medium\endcsname{33.87}
\expandafter\def\csname n@Control1AP_large\endcsname{48.05}
\expandafter\def\csname n@Control2AP\endcsname{30.84}
\expandafter\def\csname n@Control2AP_small\endcsname{12.92}
\expandafter\def\csname n@Control2AP_medium\endcsname{33.84}
\expandafter\def\csname n@Control2AP_large\endcsname{48.05}
\expandafter\def\csname n@Control3AP\endcsname{30.85}
\expandafter\def\csname n@Control3AP_small\endcsname{12.96}
\expandafter\def\csname n@Control3AP_medium\endcsname{33.85}
\expandafter\def\csname n@Control3AP_large\endcsname{48.02}
\expandafter\def\csname n@Control4AP\endcsname{30.87}
\expandafter\def\csname n@Control4AP_small\endcsname{12.93}
\expandafter\def\csname n@Control4AP_medium\endcsname{33.85}
\expandafter\def\csname n@Control4AP_large\endcsname{48.02}
\expandafter\def\csname n@Control5AP\endcsname{30.87}
\expandafter\def\csname n@Control5AP_small\endcsname{12.94}
\expandafter\def\csname n@Control5AP_medium\endcsname{33.86}
\expandafter\def\csname n@Control5AP_large\endcsname{48.06}
\expandafter\def\csname n@Control6AP\endcsname{30.90}
\expandafter\def\csname n@Control6AP_small\endcsname{13.02}
\expandafter\def\csname n@Control6AP_medium\endcsname{33.79}
\expandafter\def\csname n@Control6AP_large\endcsname{48.05}
\expandafter\def\csname n@Control7AP\endcsname{30.93}
\expandafter\def\csname n@Control7AP_small\endcsname{12.95}
\expandafter\def\csname n@Control7AP_medium\endcsname{33.84}
\expandafter\def\csname n@Control7AP_large\endcsname{48.21}
\expandafter\def\csname n@AreaPassesThree\endcsname{10}
\expandafter\def\csname n@AreaPassesTwo\endcsname{5}
\expandafter\def\csname n@HiresThreeVsSharedAbs\endcsname{0.52}
\expandafter\def\csname n@HiresThreeVsSharedS\endcsname{\nm 0.25}
\expandafter\def\csname n@HiresThreeVsSharedM\endcsname{\nm 0.65}
\expandafter\def\csname n@HiresThreeVsSharedL\endcsname{\nm 0.67}
\expandafter\def\csname n@HiresThreeBVsSharedAbs\endcsname{0.40}
\expandafter\def\csname n@HiresThreeBVsSharedS\endcsname{\nm 0.02}
\expandafter\def\csname n@HiresThreeBVsSharedM\endcsname{\nm 0.56}
\expandafter\def\csname n@HiresThreeBVsSharedL\endcsname{\nm 0.19}
\expandafter\def\csname n@HiresThreeCVsSharedA\endcsname{\nm 0.48}
\expandafter\def\csname n@HiresThreeCVsSharedAAbs\endcsname{0.48}
\expandafter\def\csname n@HiresThreeCVsSharedAALow\endcsname{\nm 0.72}
\expandafter\def\csname n@HiresThreeCVsSharedAAHigh\endcsname{\nm 0.25}
\expandafter\def\csname n@HiresThreeCVsSharedABLow\endcsname{\nm 0.68}
\expandafter\def\csname n@HiresThreeCVsSharedABHigh\endcsname{\nm 0.23}
\expandafter\def\csname n@HiresThreeCVsSharedAS\endcsname{\nm 0.13}
\expandafter\def\csname n@HiresThreeCVsSharedAM\endcsname{\nm 0.55}
\expandafter\def\csname n@HiresThreeCVsSharedAL\endcsname{\nm 0.67}
\expandafter\def\csname n@HiresThreeCVsSharedALAbs\endcsname{0.67}
\expandafter\def\csname n@HiresThreeCVsSharedB\endcsname{\nm 0.43}
\expandafter\def\csname n@HiresThreeCVsSharedBAbs\endcsname{0.43}
\expandafter\def\csname n@HiresThreeCVsSharedBALow\endcsname{\nm 0.65}
\expandafter\def\csname n@HiresThreeCVsSharedBAHigh\endcsname{\nm 0.22}
\expandafter\def\csname n@HiresThreeCVsSharedBBLow\endcsname{\nm 0.66}
\expandafter\def\csname n@HiresThreeCVsSharedBBHigh\endcsname{\nm 0.19}
\expandafter\def\csname n@HiresThreeCVsSharedBS\endcsname{\nm 0.15}
\expandafter\def\csname n@HiresThreeCVsSharedBM\endcsname{\nm 0.50}
\expandafter\def\csname n@HiresThreeCVsSharedBL\endcsname{\nm 0.55}
\expandafter\def\csname n@HiresThreeCVsSharedBLAbs\endcsname{0.55}
\expandafter\def\csname n@HiresThreeCVsSelf\endcsname{\nm 0.70}
\expandafter\def\csname n@HiresThreeCVsSelfAbs\endcsname{0.70}
\expandafter\def\csname n@HiresThreeCVsSelfALow\endcsname{\nm 0.91}
\expandafter\def\csname n@HiresThreeCVsSelfAHigh\endcsname{\nm 0.47}
\expandafter\def\csname n@HiresThreeCVsSelfBLow\endcsname{\nm 0.93}
\expandafter\def\csname n@HiresThreeCVsSelfBHigh\endcsname{\nm 0.38}
\expandafter\def\csname n@HiresThreeCVsSelfS\endcsname{\nm 0.20}
\expandafter\def\csname n@HiresThreeCVsSelfM\endcsname{\nm 0.79}
\expandafter\def\csname n@HiresThreeCVsSelfL\endcsname{\nm 0.44}
\expandafter\def\csname n@HiresThreeCVsSelfLAbs\endcsname{0.44}
\expandafter\def\csname n@HiresThreeCVsPlain\endcsname{\nm 0.85}
\expandafter\def\csname n@HiresThreeCVsPlainAbs\endcsname{0.85}
\expandafter\def\csname n@HiresThreeCVsPlainALow\endcsname{\nm 1.06}
\expandafter\def\csname n@HiresThreeCVsPlainAHigh\endcsname{\nm 0.65}
\expandafter\def\csname n@HiresThreeCVsPlainBLow\endcsname{\nm 1.07}
\expandafter\def\csname n@HiresThreeCVsPlainBHigh\endcsname{\nm 0.58}
\expandafter\def\csname n@HiresThreeCVsPlainS\endcsname{\nm 0.36}
\expandafter\def\csname n@HiresThreeCVsPlainM\endcsname{\nm 1.03}
\expandafter\def\csname n@HiresThreeCVsPlainL\endcsname{\nm 0.37}
\expandafter\def\csname n@HiresThreeCVsPlainLAbs\endcsname{0.37}
\expandafter\def\csname n@HiresThreeCVsNative\endcsname{+2.20}
\expandafter\def\csname n@HiresThreeCVsNativeAbs\endcsname{2.20}
\expandafter\def\csname n@HiresThreeCVsNativeALow\endcsname{+1.97}
\expandafter\def\csname n@HiresThreeCVsNativeAHigh\endcsname{+2.43}
\expandafter\def\csname n@HiresThreeCVsNativeBLow\endcsname{+1.95}
\expandafter\def\csname n@HiresThreeCVsNativeBHigh\endcsname{+2.44}
\expandafter\def\csname n@HiresThreeCVsNativeS\endcsname{+5.19}
\expandafter\def\csname n@HiresThreeCVsNativeM\endcsname{+2.31}
\expandafter\def\csname n@HiresThreeCVsNativeL\endcsname{\nm 0.42}
\expandafter\def\csname n@HiresThreeCVsNativeLAbs\endcsname{0.42}
\expandafter\def\csname n@LazyWindowPx\endcsname{256}
\expandafter\def\csname n@LazyAreaCap\endcsname{2}
\expandafter\def\csname n@LazySizeFrac\endcsname{0.15}
\expandafter\def\csname n@LazyTwoExtraArea\endcsname{0.76}
\expandafter\def\csname n@LazyTwoAP\endcsname{32.42}
\expandafter\def\csname n@LazyTwoAPS\endcsname{16.09}
\expandafter\def\csname n@LazyTwoAPM\endcsname{35.45}
\expandafter\def\csname n@LazyTwoAPL\endcsname{48.51}
\expandafter\def\csname n@LazyTwoK\endcsname{2}
\expandafter\def\csname n@LazyTwoMaxWindows\endcsname{2}
\expandafter\def\csname n@LazyTwoWindows\endcsname{2.00}
\expandafter\def\csname n@LazyTwoFrames\endcsname{3.00}
\expandafter\def\csname n@LazyTwoArea\endcsname{1.76}
\expandafter\def\csname n@LazyTwoDecoder\endcsname{2}
\expandafter\def\csname n@LazyTwoParams\endcsname{1\,025\,852}
\expandafter\def\csname n@LazyFourAP\endcsname{33.04}
\expandafter\def\csname n@LazyFourAPS\endcsname{17.16}
\expandafter\def\csname n@LazyFourAPM\endcsname{36.01}
\expandafter\def\csname n@LazyFourAPL\endcsname{48.43}
\expandafter\def\csname n@LazyFourK\endcsname{4}
\expandafter\def\csname n@LazyFourMaxWindows\endcsname{4}
\expandafter\def\csname n@LazyFourWindows\endcsname{4.00}
\expandafter\def\csname n@LazyFourFrames\endcsname{5.00}
\expandafter\def\csname n@LazyFourArea\endcsname{2.51}
\expandafter\def\csname n@LazyFourDecoder\endcsname{2}
\expandafter\def\csname n@LazyFourParams\endcsname{1\,025\,852}
\expandafter\def\csname n@LazyEightAP\endcsname{33.16}
\expandafter\def\csname n@LazyEightAPS\endcsname{17.26}
\expandafter\def\csname n@LazyEightAPM\endcsname{36.17}
\expandafter\def\csname n@LazyEightAPL\endcsname{48.33}
\expandafter\def\csname n@LazyEightK\endcsname{8}
\expandafter\def\csname n@LazyEightMaxWindows\endcsname{5}
\expandafter\def\csname n@LazyEightWindows\endcsname{4.99}
\expandafter\def\csname n@LazyEightFrames\endcsname{5.99}
\expandafter\def\csname n@LazyEightArea\endcsname{2.89}
\expandafter\def\csname n@LazyEightDecoder\endcsname{2}
\expandafter\def\csname n@LazyEightParams\endcsname{1\,025\,852}
\expandafter\def\csname n@LazyWindowArea\endcsname{0.38}
\expandafter\def\csname n@LazyRefWindows\endcsname{0.00}
\expandafter\def\csname n@LazyRefFrames\endcsname{2.00}
\expandafter\def\csname n@LazyRefArea\endcsname{5.00}
\expandafter\def\csname n@LazyRefDecoder\endcsname{3}
\expandafter\def\csname n@UnitOne\endcsname{1}
\expandafter\def\csname n@UnitZero\endcsname{0}
\expandafter\def\csname n@LazyFourBAP\endcsname{33.00}
\expandafter\def\csname n@LazyFourBAPS\endcsname{17.16}
\expandafter\def\csname n@LazyFourBAPM\endcsname{36.01}
\expandafter\def\csname n@LazyFourBAPL\endcsname{48.41}
\expandafter\def\csname n@LazyFourBK\endcsname{4}
\expandafter\def\csname n@LazyFourBWindows\endcsname{4.00}
\expandafter\def\csname n@LazyFourBFrames\endcsname{5.00}
\expandafter\def\csname n@LazyFourBArea\endcsname{2.51}
\expandafter\def\csname n@LazyFourBDecoder\endcsname{2}
\expandafter\def\csname n@LazyFourSeedGap\endcsname{0.05}
\expandafter\def\csname n@LazyEightBAP\endcsname{33.17}
\expandafter\def\csname n@LazyEightBAPS\endcsname{17.32}
\expandafter\def\csname n@LazyEightBAPM\endcsname{36.13}
\expandafter\def\csname n@LazyEightBAPL\endcsname{48.44}
\expandafter\def\csname n@LazyEightBK\endcsname{8}
\expandafter\def\csname n@LazyEightBWindows\endcsname{4.99}
\expandafter\def\csname n@LazyEightBFrames\endcsname{5.99}
\expandafter\def\csname n@LazyEightBArea\endcsname{2.89}
\expandafter\def\csname n@LazyEightBDecoder\endcsname{2}
\expandafter\def\csname n@LazyEightSeedGap\endcsname{0.00}
\expandafter\def\csname n@LazyFourHeadAP\endcsname{33.19}
\expandafter\def\csname n@LazyFourHeadAPS\endcsname{17.42}
\expandafter\def\csname n@LazyFourHeadAPM\endcsname{36.24}
\expandafter\def\csname n@LazyFourHeadAPL\endcsname{48.43}
\expandafter\def\csname n@LazyFourHeadK\endcsname{4}
\expandafter\def\csname n@LazyFourHeadMaxWindows\endcsname{4}
\expandafter\def\csname n@LazyFourHeadWindows\endcsname{4.00}
\expandafter\def\csname n@LazyFourHeadFrames\endcsname{5.00}
\expandafter\def\csname n@LazyFourHeadArea\endcsname{2.51}
\expandafter\def\csname n@LazyFourHeadDecoder\endcsname{2}
\expandafter\def\csname n@LazyFourHeadParams\endcsname{1\,025\,852}
\expandafter\def\csname n@LazyFourHeadLift\endcsname{+0.15}
\expandafter\def\csname n@LazyFourHeadWindowsGap\endcsname{0.00}
\expandafter\def\csname n@LazyEightHeadAP\endcsname{33.35}
\expandafter\def\csname n@LazyEightHeadAPS\endcsname{17.57}
\expandafter\def\csname n@LazyEightHeadAPM\endcsname{36.36}
\expandafter\def\csname n@LazyEightHeadAPL\endcsname{48.48}
\expandafter\def\csname n@LazyEightHeadK\endcsname{8}
\expandafter\def\csname n@LazyEightHeadMaxWindows\endcsname{5}
\expandafter\def\csname n@LazyEightHeadWindows\endcsname{5.00}
\expandafter\def\csname n@LazyEightHeadFrames\endcsname{6.00}
\expandafter\def\csname n@LazyEightHeadArea\endcsname{2.89}
\expandafter\def\csname n@LazyEightHeadDecoder\endcsname{2}
\expandafter\def\csname n@LazyEightHeadParams\endcsname{1\,025\,852}
\expandafter\def\csname n@LazyEightHeadLift\endcsname{+0.19}
\expandafter\def\csname n@LazyEightHeadWindowsGap\endcsname{0.00}
\expandafter\def\csname n@LazyRefHeadWindows\endcsname{0.00}
\expandafter\def\csname n@LazyRefHeadFrames\endcsname{2.00}
\expandafter\def\csname n@LazyRefHeadArea\endcsname{5.00}
\expandafter\def\csname n@LazyRefHeadDecoder\endcsname{3}
\expandafter\def\csname n@LazyTwoVsNative\endcsname{+1.43}
\expandafter\def\csname n@LazyTwoVsNativeAbs\endcsname{1.43}
\expandafter\def\csname n@LazyTwoVsNativeALow\endcsname{+1.25}
\expandafter\def\csname n@LazyTwoVsNativeAHigh\endcsname{+1.65}
\expandafter\def\csname n@LazyTwoVsNativeBLow\endcsname{+1.20}
\expandafter\def\csname n@LazyTwoVsNativeBHigh\endcsname{+1.63}
\expandafter\def\csname n@LazyTwoVsNativeS\endcsname{+3.02}
\expandafter\def\csname n@LazyTwoVsNativeM\endcsname{+1.48}
\expandafter\def\csname n@LazyTwoVsNativeL\endcsname{\nm 0.05}
\expandafter\def\csname n@LazyTwoVsNativeLAbs\endcsname{0.05}
\expandafter\def\csname n@LazyTwoVsShared\endcsname{\nm 1.25}
\expandafter\def\csname n@LazyTwoVsSharedAbs\endcsname{1.25}
\expandafter\def\csname n@LazyTwoVsSharedALow\endcsname{\nm 1.45}
\expandafter\def\csname n@LazyTwoVsSharedAHigh\endcsname{\nm 0.99}
\expandafter\def\csname n@LazyTwoVsSharedBLow\endcsname{\nm 1.49}
\expandafter\def\csname n@LazyTwoVsSharedBHigh\endcsname{\nm 0.97}
\expandafter\def\csname n@LazyTwoVsSharedS\endcsname{\nm 2.30}
\expandafter\def\csname n@LazyTwoVsSharedM\endcsname{\nm 1.38}
\expandafter\def\csname n@LazyTwoVsSharedL\endcsname{\nm 0.31}
\expandafter\def\csname n@LazyTwoVsSharedLAbs\endcsname{0.31}
\expandafter\def\csname n@LazyTwoVsSelf\endcsname{\nm 1.47}
\expandafter\def\csname n@LazyTwoVsSelfAbs\endcsname{1.47}
\expandafter\def\csname n@LazyTwoVsSelfALow\endcsname{\nm 1.68}
\expandafter\def\csname n@LazyTwoVsSelfAHigh\endcsname{\nm 1.24}
\expandafter\def\csname n@LazyTwoVsSelfBLow\endcsname{\nm 1.72}
\expandafter\def\csname n@LazyTwoVsSelfBHigh\endcsname{\nm 1.13}
\expandafter\def\csname n@LazyTwoVsSelfS\endcsname{\nm 2.37}
\expandafter\def\csname n@LazyTwoVsSelfM\endcsname{\nm 1.62}
\expandafter\def\csname n@LazyTwoVsSelfL\endcsname{\nm 0.07}
\expandafter\def\csname n@LazyTwoVsSelfLAbs\endcsname{0.07}
\expandafter\def\csname n@LazyTwoVsPlain\endcsname{\nm 1.62}
\expandafter\def\csname n@LazyTwoVsPlainAbs\endcsname{1.62}
\expandafter\def\csname n@LazyTwoVsPlainALow\endcsname{\nm 1.81}
\expandafter\def\csname n@LazyTwoVsPlainAHigh\endcsname{\nm 1.41}
\expandafter\def\csname n@LazyTwoVsPlainBLow\endcsname{\nm 1.84}
\expandafter\def\csname n@LazyTwoVsPlainBHigh\endcsname{\nm 1.31}
\expandafter\def\csname n@LazyTwoVsPlainS\endcsname{\nm 2.54}
\expandafter\def\csname n@LazyTwoVsPlainM\endcsname{\nm 1.86}
\expandafter\def\csname n@LazyTwoVsPlainL\endcsname{\nm 0.01}
\expandafter\def\csname n@LazyTwoVsPlainLAbs\endcsname{0.01}
\expandafter\def\csname n@LazyFourVsNative\endcsname{+2.05}
\expandafter\def\csname n@LazyFourVsNativeAbs\endcsname{2.05}
\expandafter\def\csname n@LazyFourVsNativeALow\endcsname{+1.78}
\expandafter\def\csname n@LazyFourVsNativeAHigh\endcsname{+2.30}
\expandafter\def\csname n@LazyFourVsNativeBLow\endcsname{+1.78}
\expandafter\def\csname n@LazyFourVsNativeBHigh\endcsname{+2.32}
\expandafter\def\csname n@LazyFourVsNativeS\endcsname{+4.10}
\expandafter\def\csname n@LazyFourVsNativeM\endcsname{+2.03}
\expandafter\def\csname n@LazyFourVsNativeL\endcsname{\nm 0.13}
\expandafter\def\csname n@LazyFourVsNativeLAbs\endcsname{0.13}
\expandafter\def\csname n@LazyFourVsShared\endcsname{\nm 0.62}
\expandafter\def\csname n@LazyFourVsSharedAbs\endcsname{0.62}
\expandafter\def\csname n@LazyFourVsSharedALow\endcsname{\nm 0.85}
\expandafter\def\csname n@LazyFourVsSharedAHigh\endcsname{\nm 0.43}
\expandafter\def\csname n@LazyFourVsSharedBLow\endcsname{\nm 0.86}
\expandafter\def\csname n@LazyFourVsSharedBHigh\endcsname{\nm 0.47}
\expandafter\def\csname n@LazyFourVsSharedS\endcsname{\nm 1.22}
\expandafter\def\csname n@LazyFourVsSharedM\endcsname{\nm 0.82}
\expandafter\def\csname n@LazyFourVsSharedL\endcsname{\nm 0.38}
\expandafter\def\csname n@LazyFourVsSharedLAbs\endcsname{0.38}
\expandafter\def\csname n@LazyFourVsSelf\endcsname{\nm 0.84}
\expandafter\def\csname n@LazyFourVsSelfAbs\endcsname{0.84}
\expandafter\def\csname n@LazyFourVsSelfALow\endcsname{\nm 1.03}
\expandafter\def\csname n@LazyFourVsSelfAHigh\endcsname{\nm 0.67}
\expandafter\def\csname n@LazyFourVsSelfBLow\endcsname{\nm 1.06}
\expandafter\def\csname n@LazyFourVsSelfBHigh\endcsname{\nm 0.61}
\expandafter\def\csname n@LazyFourVsSelfS\endcsname{\nm 1.30}
\expandafter\def\csname n@LazyFourVsSelfM\endcsname{\nm 1.07}
\expandafter\def\csname n@LazyFourVsSelfL\endcsname{\nm 0.15}
\expandafter\def\csname n@LazyFourVsSelfLAbs\endcsname{0.15}
\expandafter\def\csname n@LazyFourVsPlain\endcsname{\nm 0.99}
\expandafter\def\csname n@LazyFourVsPlainAbs\endcsname{0.99}
\expandafter\def\csname n@LazyFourVsPlainALow\endcsname{\nm 1.17}
\expandafter\def\csname n@LazyFourVsPlainAHigh\endcsname{\nm 0.81}
\expandafter\def\csname n@LazyFourVsPlainBLow\endcsname{\nm 1.20}
\expandafter\def\csname n@LazyFourVsPlainBHigh\endcsname{\nm 0.85}
\expandafter\def\csname n@LazyFourVsPlainS\endcsname{\nm 1.46}
\expandafter\def\csname n@LazyFourVsPlainM\endcsname{\nm 1.30}
\expandafter\def\csname n@LazyFourVsPlainL\endcsname{\nm 0.09}
\expandafter\def\csname n@LazyFourVsPlainLAbs\endcsname{0.09}
\expandafter\def\csname n@LazyEightVsNative\endcsname{+2.17}
\expandafter\def\csname n@LazyEightVsNativeAbs\endcsname{2.17}
\expandafter\def\csname n@LazyEightVsNativeALow\endcsname{+1.85}
\expandafter\def\csname n@LazyEightVsNativeAHigh\endcsname{+2.42}
\expandafter\def\csname n@LazyEightVsNativeBLow\endcsname{+1.89}
\expandafter\def\csname n@LazyEightVsNativeBHigh\endcsname{+2.44}
\expandafter\def\csname n@LazyEightVsNativeS\endcsname{+4.19}
\expandafter\def\csname n@LazyEightVsNativeM\endcsname{+2.20}
\expandafter\def\csname n@LazyEightVsNativeL\endcsname{\nm 0.23}
\expandafter\def\csname n@LazyEightVsNativeLAbs\endcsname{0.23}
\expandafter\def\csname n@LazyEightVsShared\endcsname{\nm 0.50}
\expandafter\def\csname n@LazyEightVsSharedAbs\endcsname{0.50}
\expandafter\def\csname n@LazyEightVsSharedALow\endcsname{\nm 0.77}
\expandafter\def\csname n@LazyEightVsSharedAHigh\endcsname{\nm 0.31}
\expandafter\def\csname n@LazyEightVsSharedBLow\endcsname{\nm 0.73}
\expandafter\def\csname n@LazyEightVsSharedBHigh\endcsname{\nm 0.33}
\expandafter\def\csname n@LazyEightVsSharedS\endcsname{\nm 1.13}
\expandafter\def\csname n@LazyEightVsSharedM\endcsname{\nm 0.65}
\expandafter\def\csname n@LazyEightVsSharedL\endcsname{\nm 0.48}
\expandafter\def\csname n@LazyEightVsSharedLAbs\endcsname{0.48}
\expandafter\def\csname n@LazyEightVsSelf\endcsname{\nm 0.72}
\expandafter\def\csname n@LazyEightVsSelfAbs\endcsname{0.72}
\expandafter\def\csname n@LazyEightVsSelfALow\endcsname{\nm 0.94}
\expandafter\def\csname n@LazyEightVsSelfAHigh\endcsname{\nm 0.51}
\expandafter\def\csname n@LazyEightVsSelfBLow\endcsname{\nm 0.94}
\expandafter\def\csname n@LazyEightVsSelfBHigh\endcsname{\nm 0.53}
\expandafter\def\csname n@LazyEightVsSelfS\endcsname{\nm 1.20}
\expandafter\def\csname n@LazyEightVsSelfM\endcsname{\nm 0.90}
\expandafter\def\csname n@LazyEightVsSelfL\endcsname{\nm 0.25}
\expandafter\def\csname n@LazyEightVsSelfLAbs\endcsname{0.25}
\expandafter\def\csname n@LazyEightVsPlain\endcsname{\nm 0.87}
\expandafter\def\csname n@LazyEightVsPlainAbs\endcsname{0.87}
\expandafter\def\csname n@LazyEightVsPlainALow\endcsname{\nm 1.05}
\expandafter\def\csname n@LazyEightVsPlainAHigh\endcsname{\nm 0.69}
\expandafter\def\csname n@LazyEightVsPlainBLow\endcsname{\nm 1.07}
\expandafter\def\csname n@LazyEightVsPlainBHigh\endcsname{\nm 0.70}
\expandafter\def\csname n@LazyEightVsPlainS\endcsname{\nm 1.37}
\expandafter\def\csname n@LazyEightVsPlainM\endcsname{\nm 1.13}
\expandafter\def\csname n@LazyEightVsPlainL\endcsname{\nm 0.18}
\expandafter\def\csname n@LazyEightVsPlainLAbs\endcsname{0.18}
\expandafter\def\csname n@LazyFourBVsNative\endcsname{+2.01}
\expandafter\def\csname n@LazyFourBVsNativeAbs\endcsname{2.01}
\expandafter\def\csname n@LazyFourBVsNativeALow\endcsname{+1.74}
\expandafter\def\csname n@LazyFourBVsNativeAHigh\endcsname{+2.25}
\expandafter\def\csname n@LazyFourBVsNativeBLow\endcsname{+1.74}
\expandafter\def\csname n@LazyFourBVsNativeBHigh\endcsname{+2.27}
\expandafter\def\csname n@LazyFourBVsNativeS\endcsname{+4.09}
\expandafter\def\csname n@LazyFourBVsNativeM\endcsname{+2.04}
\expandafter\def\csname n@LazyFourBVsNativeL\endcsname{\nm 0.15}
\expandafter\def\csname n@LazyFourBVsNativeLAbs\endcsname{0.15}
\expandafter\def\csname n@LazyFourBVsShared\endcsname{\nm 0.67}
\expandafter\def\csname n@LazyFourBVsSharedAbs\endcsname{0.67}
\expandafter\def\csname n@LazyFourBVsSharedALow\endcsname{\nm 0.87}
\expandafter\def\csname n@LazyFourBVsSharedAHigh\endcsname{\nm 0.47}
\expandafter\def\csname n@LazyFourBVsSharedBLow\endcsname{\nm 0.88}
\expandafter\def\csname n@LazyFourBVsSharedBHigh\endcsname{\nm 0.48}
\expandafter\def\csname n@LazyFourBVsSharedS\endcsname{\nm 1.23}
\expandafter\def\csname n@LazyFourBVsSharedM\endcsname{\nm 0.81}
\expandafter\def\csname n@LazyFourBVsSharedL\endcsname{\nm 0.41}
\expandafter\def\csname n@LazyFourBVsSharedLAbs\endcsname{0.41}
\expandafter\def\csname n@LazyFourBVsPlain\endcsname{\nm 1.04}
\expandafter\def\csname n@LazyFourBVsPlainAbs\endcsname{1.04}
\expandafter\def\csname n@LazyFourBVsPlainALow\endcsname{\nm 1.22}
\expandafter\def\csname n@LazyFourBVsPlainAHigh\endcsname{\nm 0.86}
\expandafter\def\csname n@LazyFourBVsPlainBLow\endcsname{\nm 1.23}
\expandafter\def\csname n@LazyFourBVsPlainBHigh\endcsname{\nm 0.87}
\expandafter\def\csname n@LazyFourBVsPlainS\endcsname{\nm 1.47}
\expandafter\def\csname n@LazyFourBVsPlainM\endcsname{\nm 1.29}
\expandafter\def\csname n@LazyFourBVsPlainL\endcsname{\nm 0.11}
\expandafter\def\csname n@LazyFourBVsPlainLAbs\endcsname{0.11}
\expandafter\def\csname n@LazyFourBVsPlainB\endcsname{\nm 1.03}
\expandafter\def\csname n@LazyFourBVsPlainBAbs\endcsname{1.03}
\expandafter\def\csname n@LazyFourBVsPlainBALow\endcsname{\nm 1.21}
\expandafter\def\csname n@LazyFourBVsPlainBAHigh\endcsname{\nm 0.85}
\expandafter\def\csname n@LazyFourBVsPlainBBLow\endcsname{\nm 1.24}
\expandafter\def\csname n@LazyFourBVsPlainBBHigh\endcsname{\nm 0.88}
\expandafter\def\csname n@LazyFourBVsPlainBS\endcsname{\nm 1.38}
\expandafter\def\csname n@LazyFourBVsPlainBM\endcsname{\nm 1.37}
\expandafter\def\csname n@LazyFourBVsPlainBL\endcsname{\nm 0.47}
\expandafter\def\csname n@LazyFourBVsPlainBLAbs\endcsname{0.47}
\expandafter\def\csname n@LazyEightBVsNative\endcsname{+2.18}
\expandafter\def\csname n@LazyEightBVsNativeAbs\endcsname{2.18}
\expandafter\def\csname n@LazyEightBVsNativeALow\endcsname{+1.90}
\expandafter\def\csname n@LazyEightBVsNativeAHigh\endcsname{+2.45}
\expandafter\def\csname n@LazyEightBVsNativeBLow\endcsname{+1.90}
\expandafter\def\csname n@LazyEightBVsNativeBHigh\endcsname{+2.47}
\expandafter\def\csname n@LazyEightBVsNativeS\endcsname{+4.25}
\expandafter\def\csname n@LazyEightBVsNativeM\endcsname{+2.15}
\expandafter\def\csname n@LazyEightBVsNativeL\endcsname{\nm 0.12}
\expandafter\def\csname n@LazyEightBVsNativeLAbs\endcsname{0.12}
\expandafter\def\csname n@LazyEightBVsShared\endcsname{\nm 0.50}
\expandafter\def\csname n@LazyEightBVsSharedAbs\endcsname{0.50}
\expandafter\def\csname n@LazyEightBVsSharedALow\endcsname{\nm 0.71}
\expandafter\def\csname n@LazyEightBVsSharedAHigh\endcsname{\nm 0.28}
\expandafter\def\csname n@LazyEightBVsSharedBLow\endcsname{\nm 0.75}
\expandafter\def\csname n@LazyEightBVsSharedBHigh\endcsname{\nm 0.33}
\expandafter\def\csname n@LazyEightBVsSharedS\endcsname{\nm 1.07}
\expandafter\def\csname n@LazyEightBVsSharedM\endcsname{\nm 0.70}
\expandafter\def\csname n@LazyEightBVsSharedL\endcsname{\nm 0.37}
\expandafter\def\csname n@LazyEightBVsSharedLAbs\endcsname{0.37}
\expandafter\def\csname n@LazyEightBVsPlain\endcsname{\nm 0.87}
\expandafter\def\csname n@LazyEightBVsPlainAbs\endcsname{0.87}
\expandafter\def\csname n@LazyEightBVsPlainALow\endcsname{\nm 1.05}
\expandafter\def\csname n@LazyEightBVsPlainAHigh\endcsname{\nm 0.69}
\expandafter\def\csname n@LazyEightBVsPlainBLow\endcsname{\nm 1.08}
\expandafter\def\csname n@LazyEightBVsPlainBHigh\endcsname{\nm 0.71}
\expandafter\def\csname n@LazyEightBVsPlainS\endcsname{\nm 1.31}
\expandafter\def\csname n@LazyEightBVsPlainM\endcsname{\nm 1.18}
\expandafter\def\csname n@LazyEightBVsPlainL\endcsname{\nm 0.07}
\expandafter\def\csname n@LazyEightBVsPlainLAbs\endcsname{0.07}
\expandafter\def\csname n@LazyEightBVsPlainB\endcsname{\nm 0.86}
\expandafter\def\csname n@LazyEightBVsPlainBAbs\endcsname{0.86}
\expandafter\def\csname n@LazyEightBVsPlainBALow\endcsname{\nm 1.06}
\expandafter\def\csname n@LazyEightBVsPlainBAHigh\endcsname{\nm 0.68}
\expandafter\def\csname n@LazyEightBVsPlainBBLow\endcsname{\nm 1.11}
\expandafter\def\csname n@LazyEightBVsPlainBBHigh\endcsname{\nm 0.71}
\expandafter\def\csname n@LazyEightBVsPlainBS\endcsname{\nm 1.22}
\expandafter\def\csname n@LazyEightBVsPlainBM\endcsname{\nm 1.25}
\expandafter\def\csname n@LazyEightBVsPlainBL\endcsname{\nm 0.44}
\expandafter\def\csname n@LazyEightBVsPlainBLAbs\endcsname{0.44}
\expandafter\def\csname n@LazyEightVsTwo\endcsname{+0.75}
\expandafter\def\csname n@LazyEightVsTwoAbs\endcsname{0.75}
\expandafter\def\csname n@LazyEightVsTwoALow\endcsname{+0.53}
\expandafter\def\csname n@LazyEightVsTwoAHigh\endcsname{+0.90}
\expandafter\def\csname n@LazyEightVsTwoBLow\endcsname{+0.51}
\expandafter\def\csname n@LazyEightVsTwoBHigh\endcsname{+0.90}
\expandafter\def\csname n@LazyEightVsTwoS\endcsname{+1.17}
\expandafter\def\csname n@LazyEightVsTwoM\endcsname{+0.73}
\expandafter\def\csname n@LazyEightVsTwoL\endcsname{\nm 0.18}
\expandafter\def\csname n@LazyEightVsTwoLAbs\endcsname{0.18}
\expandafter\def\csname n@LazyEightVsFour\endcsname{+0.12}
\expandafter\def\csname n@LazyEightVsFourAbs\endcsname{0.12}
\expandafter\def\csname n@LazyEightVsFourALow\endcsname{+0.04}
\expandafter\def\csname n@LazyEightVsFourAHigh\endcsname{+0.19}
\expandafter\def\csname n@LazyEightVsFourBLow\endcsname{+0.05}
\expandafter\def\csname n@LazyEightVsFourBHigh\endcsname{+0.19}
\expandafter\def\csname n@LazyEightVsFourS\endcsname{+0.10}
\expandafter\def\csname n@LazyEightVsFourM\endcsname{+0.17}
\expandafter\def\csname n@LazyEightVsFourL\endcsname{\nm 0.10}
\expandafter\def\csname n@LazyEightVsFourLAbs\endcsname{0.10}
\expandafter\def\csname n@LazyEightBVsFourB\endcsname{+0.17}
\expandafter\def\csname n@LazyEightBVsFourBAbs\endcsname{0.17}
\expandafter\def\csname n@LazyEightBVsFourBALow\endcsname{+0.08}
\expandafter\def\csname n@LazyEightBVsFourBAHigh\endcsname{+0.27}
\expandafter\def\csname n@LazyEightBVsFourBBLow\endcsname{+0.06}
\expandafter\def\csname n@LazyEightBVsFourBBHigh\endcsname{+0.26}
\expandafter\def\csname n@LazyEightBVsFourBS\endcsname{+0.16}
\expandafter\def\csname n@LazyEightBVsFourBM\endcsname{+0.11}
\expandafter\def\csname n@LazyEightBVsFourBL\endcsname{+0.04}
\expandafter\def\csname n@LazyEightBVsFourBLAbs\endcsname{0.04}
\expandafter\def\csname n@LazyFourHeadVsNative\endcsname{+2.21}
\expandafter\def\csname n@LazyFourHeadVsNativeAbs\endcsname{2.21}
\expandafter\def\csname n@LazyFourHeadVsNativeALow\endcsname{+1.91}
\expandafter\def\csname n@LazyFourHeadVsNativeAHigh\endcsname{+2.44}
\expandafter\def\csname n@LazyFourHeadVsNativeBLow\endcsname{+1.88}
\expandafter\def\csname n@LazyFourHeadVsNativeBHigh\endcsname{+2.46}
\expandafter\def\csname n@LazyFourHeadVsNativeS\endcsname{+4.35}
\expandafter\def\csname n@LazyFourHeadVsNativeM\endcsname{+2.27}
\expandafter\def\csname n@LazyFourHeadVsNativeL\endcsname{\nm 0.13}
\expandafter\def\csname n@LazyFourHeadVsNativeLAbs\endcsname{0.13}
\expandafter\def\csname n@LazyFourHeadVsShared\endcsname{\nm 0.70}
\expandafter\def\csname n@LazyFourHeadVsSharedAbs\endcsname{0.70}
\expandafter\def\csname n@LazyFourHeadVsSharedALow\endcsname{\nm 0.90}
\expandafter\def\csname n@LazyFourHeadVsSharedAHigh\endcsname{\nm 0.54}
\expandafter\def\csname n@LazyFourHeadVsSharedBLow\endcsname{\nm 0.90}
\expandafter\def\csname n@LazyFourHeadVsSharedBHigh\endcsname{\nm 0.50}
\expandafter\def\csname n@LazyFourHeadVsSharedS\endcsname{\nm 1.35}
\expandafter\def\csname n@LazyFourHeadVsSharedM\endcsname{\nm 0.98}
\expandafter\def\csname n@LazyFourHeadVsSharedL\endcsname{\nm 0.18}
\expandafter\def\csname n@LazyFourHeadVsSharedLAbs\endcsname{0.18}
\expandafter\def\csname n@LazyFourHeadVsSelf\endcsname{\nm 0.94}
\expandafter\def\csname n@LazyFourHeadVsSelfAbs\endcsname{0.94}
\expandafter\def\csname n@LazyFourHeadVsSelfALow\endcsname{\nm 1.17}
\expandafter\def\csname n@LazyFourHeadVsSelfAHigh\endcsname{\nm 0.70}
\expandafter\def\csname n@LazyFourHeadVsSelfBLow\endcsname{\nm 1.20}
\expandafter\def\csname n@LazyFourHeadVsSelfBHigh\endcsname{\nm 0.63}
\expandafter\def\csname n@LazyFourHeadVsSelfS\endcsname{\nm 1.28}
\expandafter\def\csname n@LazyFourHeadVsSelfM\endcsname{\nm 1.15}
\expandafter\def\csname n@LazyFourHeadVsSelfL\endcsname{\nm 0.58}
\expandafter\def\csname n@LazyFourHeadVsSelfLAbs\endcsname{0.58}
\expandafter\def\csname n@LazyFourHeadVsPlain\endcsname{\nm 1.03}
\expandafter\def\csname n@LazyFourHeadVsPlainAbs\endcsname{1.03}
\expandafter\def\csname n@LazyFourHeadVsPlainALow\endcsname{\nm 1.23}
\expandafter\def\csname n@LazyFourHeadVsPlainAHigh\endcsname{\nm 0.82}
\expandafter\def\csname n@LazyFourHeadVsPlainBLow\endcsname{\nm 1.30}
\expandafter\def\csname n@LazyFourHeadVsPlainBHigh\endcsname{\nm 0.81}
\expandafter\def\csname n@LazyFourHeadVsPlainS\endcsname{\nm 1.41}
\expandafter\def\csname n@LazyFourHeadVsPlainM\endcsname{\nm 1.38}
\expandafter\def\csname n@LazyFourHeadVsPlainL\endcsname{\nm 0.44}
\expandafter\def\csname n@LazyFourHeadVsPlainLAbs\endcsname{0.44}
\expandafter\def\csname n@LazyEightHeadVsNative\endcsname{+2.36}
\expandafter\def\csname n@LazyEightHeadVsNativeAbs\endcsname{2.36}
\expandafter\def\csname n@LazyEightHeadVsNativeALow\endcsname{+2.04}
\expandafter\def\csname n@LazyEightHeadVsNativeAHigh\endcsname{+2.60}
\expandafter\def\csname n@LazyEightHeadVsNativeBLow\endcsname{+2.03}
\expandafter\def\csname n@LazyEightHeadVsNativeBHigh\endcsname{+2.60}
\expandafter\def\csname n@LazyEightHeadVsNativeS\endcsname{+4.50}
\expandafter\def\csname n@LazyEightHeadVsNativeM\endcsname{+2.39}
\expandafter\def\csname n@LazyEightHeadVsNativeL\endcsname{\nm 0.08}
\expandafter\def\csname n@LazyEightHeadVsNativeLAbs\endcsname{0.08}
\expandafter\def\csname n@LazyEightHeadVsShared\endcsname{\nm 0.54}
\expandafter\def\csname n@LazyEightHeadVsSharedAbs\endcsname{0.54}
\expandafter\def\csname n@LazyEightHeadVsSharedALow\endcsname{\nm 0.75}
\expandafter\def\csname n@LazyEightHeadVsSharedAHigh\endcsname{\nm 0.38}
\expandafter\def\csname n@LazyEightHeadVsSharedBLow\endcsname{\nm 0.74}
\expandafter\def\csname n@LazyEightHeadVsSharedBHigh\endcsname{\nm 0.35}
\expandafter\def\csname n@LazyEightHeadVsSharedS\endcsname{\nm 1.20}
\expandafter\def\csname n@LazyEightHeadVsSharedM\endcsname{\nm 0.87}
\expandafter\def\csname n@LazyEightHeadVsSharedL\endcsname{\nm 0.13}
\expandafter\def\csname n@LazyEightHeadVsSharedLAbs\endcsname{0.13}
\expandafter\def\csname n@LazyEightHeadVsSelf\endcsname{\nm 0.78}
\expandafter\def\csname n@LazyEightHeadVsSelfAbs\endcsname{0.78}
\expandafter\def\csname n@LazyEightHeadVsSelfALow\endcsname{\nm 1.01}
\expandafter\def\csname n@LazyEightHeadVsSelfAHigh\endcsname{\nm 0.54}
\expandafter\def\csname n@LazyEightHeadVsSelfBLow\endcsname{\nm 1.05}
\expandafter\def\csname n@LazyEightHeadVsSelfBHigh\endcsname{\nm 0.55}
\expandafter\def\csname n@LazyEightHeadVsSelfS\endcsname{\nm 1.14}
\expandafter\def\csname n@LazyEightHeadVsSelfM\endcsname{\nm 1.03}
\expandafter\def\csname n@LazyEightHeadVsSelfL\endcsname{\nm 0.54}
\expandafter\def\csname n@LazyEightHeadVsSelfLAbs\endcsname{0.54}
\expandafter\def\csname n@LazyEightHeadVsPlain\endcsname{\nm 0.87}
\expandafter\def\csname n@LazyEightHeadVsPlainAbs\endcsname{0.87}
\expandafter\def\csname n@LazyEightHeadVsPlainALow\endcsname{\nm 1.06}
\expandafter\def\csname n@LazyEightHeadVsPlainAHigh\endcsname{\nm 0.70}
\expandafter\def\csname n@LazyEightHeadVsPlainBLow\endcsname{\nm 1.11}
\expandafter\def\csname n@LazyEightHeadVsPlainBHigh\endcsname{\nm 0.69}
\expandafter\def\csname n@LazyEightHeadVsPlainS\endcsname{\nm 1.26}
\expandafter\def\csname n@LazyEightHeadVsPlainM\endcsname{\nm 1.26}
\expandafter\def\csname n@LazyEightHeadVsPlainL\endcsname{\nm 0.39}
\expandafter\def\csname n@LazyEightHeadVsPlainLAbs\endcsname{0.39}
\expandafter\def\csname n@LazyEightHeadVsFourHead\endcsname{+0.16}
\expandafter\def\csname n@LazyEightHeadVsFourHeadAbs\endcsname{0.16}
\expandafter\def\csname n@LazyEightHeadVsFourHeadALow\endcsname{+0.05}
\expandafter\def\csname n@LazyEightHeadVsFourHeadAHigh\endcsname{+0.24}
\expandafter\def\csname n@LazyEightHeadVsFourHeadBLow\endcsname{+0.03}
\expandafter\def\csname n@LazyEightHeadVsFourHeadBHigh\endcsname{+0.23}
\expandafter\def\csname n@LazyEightHeadVsFourHeadS\endcsname{+0.15}
\expandafter\def\csname n@LazyEightHeadVsFourHeadM\endcsname{+0.12}
\expandafter\def\csname n@LazyEightHeadVsFourHeadL\endcsname{+0.05}
\expandafter\def\csname n@LazyEightHeadVsFourHeadLAbs\endcsname{0.05}
\expandafter\def\csname n@LazyFourHeadAreaPct\endcsname{50}
\expandafter\def\csname n@LazyFourHeadGainPct\endcsname{68}
\expandafter\def\csname n@LazyEightHeadAreaPct\endcsname{58}
\expandafter\def\csname n@LazyEightHeadGainPct\endcsname{73}
\expandafter\def\csname n@LazyFourAreaPct\endcsname{50}
\expandafter\def\csname n@LazyFourGainPct\endcsname{67}
\expandafter\def\csname n@LazyFourGainMemPct\endcsname{77}
\expandafter\def\csname n@LazyEightAreaPct\endcsname{58}
\expandafter\def\csname n@LazyEightGainPct\endcsname{71}
\expandafter\def\csname n@LazyEightGainMemPct\endcsname{81}
\expandafter\def\csname n@PixelHeadAPS\endcsname{18.23}
\expandafter\def\csname n@PixelHeadAPM\endcsname{35.93}
\expandafter\def\csname n@PixelHeadAPL\endcsname{48.26}
\expandafter\def\csname n@PixelHeadParams\endcsname{1\,025\,852}
\expandafter\def\csname n@PixelHeadK\endcsname{8}
\expandafter\def\csname n@PixelHeadCrops\endcsname{7.07}
\expandafter\def\csname n@PixelHeadBackbone\endcsname{8.07}
\expandafter\def\csname n@PixelHeadDecoder\endcsname{2}
\expandafter\def\csname n@SharedHeadLift\endcsname{+0.22}
\expandafter\def\csname n@PixelHeadVsNative\endcsname{+2.13}
\expandafter\def\csname n@PixelHeadVsNativeAbs\endcsname{2.13}
\expandafter\def\csname n@PixelHeadVsNativeALow\endcsname{+1.92}
\expandafter\def\csname n@PixelHeadVsNativeAHigh\endcsname{+2.37}
\expandafter\def\csname n@PixelHeadVsNativeBLow\endcsname{+1.87}
\expandafter\def\csname n@PixelHeadVsNativeBHigh\endcsname{+2.39}
\expandafter\def\csname n@PixelHeadVsNativeS\endcsname{+5.16}
\expandafter\def\csname n@PixelHeadVsNativeM\endcsname{+1.96}
\expandafter\def\csname n@PixelHeadVsNativeL\endcsname{\nm 0.30}
\expandafter\def\csname n@PixelHeadVsNativeLAbs\endcsname{0.30}
\expandafter\def\csname n@PixelHeadVsShared\endcsname{\nm 0.77}
\expandafter\def\csname n@PixelHeadVsSharedAbs\endcsname{0.77}
\expandafter\def\csname n@PixelHeadVsSharedALow\endcsname{\nm 0.98}
\expandafter\def\csname n@PixelHeadVsSharedAHigh\endcsname{\nm 0.59}
\expandafter\def\csname n@PixelHeadVsSharedBLow\endcsname{\nm 0.99}
\expandafter\def\csname n@PixelHeadVsSharedBHigh\endcsname{\nm 0.54}
\expandafter\def\csname n@PixelHeadVsSharedS\endcsname{\nm 0.54}
\expandafter\def\csname n@PixelHeadVsSharedM\endcsname{\nm 1.29}
\expandafter\def\csname n@PixelHeadVsSharedL\endcsname{\nm 0.35}
\expandafter\def\csname n@PixelHeadVsSharedLAbs\endcsname{0.35}
\expandafter\def\csname n@PixelHeadVsPlain\endcsname{\nm 1.10}
\expandafter\def\csname n@PixelHeadVsPlainAbs\endcsname{1.10}
\expandafter\def\csname n@PixelHeadVsPlainALow\endcsname{\nm 1.35}
\expandafter\def\csname n@PixelHeadVsPlainAHigh\endcsname{\nm 0.85}
\expandafter\def\csname n@PixelHeadVsPlainBLow\endcsname{\nm 1.36}
\expandafter\def\csname n@PixelHeadVsPlainBHigh\endcsname{\nm 0.84}
\expandafter\def\csname n@PixelHeadVsPlainS\endcsname{\nm 0.60}
\expandafter\def\csname n@PixelHeadVsPlainM\endcsname{\nm 1.69}
\expandafter\def\csname n@PixelHeadVsPlainL\endcsname{\nm 0.61}
\expandafter\def\csname n@PixelHeadVsPlainLAbs\endcsname{0.61}
\expandafter\def\csname n@PixelHeadVsPixelShort\endcsname{+0.28}
\expandafter\def\csname n@PixelHeadVsPixelShortAbs\endcsname{0.28}
\expandafter\def\csname n@PixelHeadVsPixelShortALow\endcsname{+0.18}
\expandafter\def\csname n@PixelHeadVsPixelShortAHigh\endcsname{+0.37}
\expandafter\def\csname n@PixelHeadVsPixelShortBLow\endcsname{+0.16}
\expandafter\def\csname n@PixelHeadVsPixelShortBHigh\endcsname{+0.39}
\expandafter\def\csname n@PixelHeadVsPixelShortS\endcsname{+0.60}
\expandafter\def\csname n@PixelHeadVsPixelShortM\endcsname{+0.30}
\expandafter\def\csname n@PixelHeadVsPixelShortL\endcsname{+0.25}
\expandafter\def\csname n@PixelHeadVsPixelShortLAbs\endcsname{0.25}
\expandafter\def\csname n@PixelHeadVsSharedSAbs\endcsname{0.54}
\expandafter\def\csname n@PixelHeadVsSharedMAbs\endcsname{1.29}
\expandafter\def\csname n@ScreenQueries\endcsname{100}
\expandafter\def\csname n@ScreenBackboneLrMult\endcsname{0.1}
\expandafter\def\csname n@ScreenLayersTwoLayers\endcsname{2}
\expandafter\def\csname n@ScreenLayersTwoRepeats\endcsname{2}
\expandafter\def\csname n@ScreenLayersOneLayers\endcsname{1}
\expandafter\def\csname n@ScreenLayersOneRepeats\endcsname{3}
\expandafter\def\csname n@SharedShortVsPlainOwn\endcsname{\nm 0.37}
\expandafter\def\csname n@ScreenDecEncAP\endcsname{34.04}
\expandafter\def\csname n@ScreenDecEncAPS\endcsname{18.99}
\expandafter\def\csname n@ScreenDecEncAPM\endcsname{37.43}
\expandafter\def\csname n@ScreenDecEncAPL\endcsname{48.31}
\expandafter\def\csname n@ScreenDecEncVsPlain\endcsname{+0.01}
\expandafter\def\csname n@ScreenDecEncVsPlainAbs\endcsname{0.01}
\expandafter\def\csname n@ScreenDecEncVsPlainALow\endcsname{\nm 0.09}
\expandafter\def\csname n@ScreenDecEncVsPlainAHigh\endcsname{+0.09}
\expandafter\def\csname n@ScreenDecEncVsPlainBLow\endcsname{\nm 0.09}
\expandafter\def\csname n@ScreenDecEncVsPlainBHigh\endcsname{+0.11}
\expandafter\def\csname n@ScreenDecEncVsMemory\endcsname{+0.37}
\expandafter\def\csname n@ScreenDecEncVsMemoryAbs\endcsname{0.37}
\expandafter\def\csname n@ScreenDecEncVsMemoryALow\endcsname{+0.17}
\expandafter\def\csname n@ScreenDecEncVsMemoryAHigh\endcsname{+0.55}
\expandafter\def\csname n@ScreenDecEncVsMemoryBLow\endcsname{+0.18}
\expandafter\def\csname n@ScreenDecEncVsMemoryBHigh\endcsname{+0.56}
\expandafter\def\csname n@ScreenDecEncVsNative\endcsname{+3.05}
\expandafter\def\csname n@ScreenDecEncVsNativeAbs\endcsname{3.05}
\expandafter\def\csname n@ScreenDecEncVsNativeAHigh\endcsname{+3.38}
\expandafter\def\csname n@ScreenDecEncVsNativeALow\endcsname{+2.74}
\expandafter\def\csname n@ScreenDecEncVsNativeBHigh\endcsname{+3.37}
\expandafter\def\csname n@ScreenDecEncVsNativeBLow\endcsname{+2.74}
\expandafter\def\csname n@ScreenFullAP\endcsname{34.10}
\expandafter\def\csname n@ScreenFullAPS\endcsname{18.74}
\expandafter\def\csname n@ScreenFullAPM\endcsname{37.53}
\expandafter\def\csname n@ScreenFullAPL\endcsname{48.12}
\expandafter\def\csname n@ScreenFullVsPlain\endcsname{+0.06}
\expandafter\def\csname n@ScreenFullVsPlainAbs\endcsname{0.06}
\expandafter\def\csname n@ScreenFullVsPlainALow\endcsname{\nm 0.04}
\expandafter\def\csname n@ScreenFullVsPlainAHigh\endcsname{+0.18}
\expandafter\def\csname n@ScreenFullVsPlainBLow\endcsname{\nm 0.05}
\expandafter\def\csname n@ScreenFullVsPlainBHigh\endcsname{+0.16}
\expandafter\def\csname n@ScreenFullVsMemory\endcsname{+0.43}
\expandafter\def\csname n@ScreenFullVsMemoryAbs\endcsname{0.43}
\expandafter\def\csname n@ScreenFullVsMemoryALow\endcsname{+0.24}
\expandafter\def\csname n@ScreenFullVsMemoryAHigh\endcsname{+0.60}
\expandafter\def\csname n@ScreenFullVsMemoryBLow\endcsname{+0.22}
\expandafter\def\csname n@ScreenFullVsMemoryBHigh\endcsname{+0.58}
\expandafter\def\csname n@ScreenFullVsNative\endcsname{+3.11}
\expandafter\def\csname n@ScreenFullVsNativeAbs\endcsname{3.11}
\expandafter\def\csname n@ScreenFullVsNativeAHigh\endcsname{+3.39}
\expandafter\def\csname n@ScreenFullVsNativeALow\endcsname{+2.79}
\expandafter\def\csname n@ScreenFullVsNativeBHigh\endcsname{+3.39}
\expandafter\def\csname n@ScreenFullVsNativeBLow\endcsname{+2.79}
\expandafter\def\csname n@ScreenDecEncMemoryAP\endcsname{33.59}
\expandafter\def\csname n@ScreenDecEncMemoryAPS\endcsname{18.26}
\expandafter\def\csname n@ScreenDecEncMemoryAPM\endcsname{36.88}
\expandafter\def\csname n@ScreenDecEncMemoryAPL\endcsname{48.18}
\expandafter\def\csname n@ScreenDecEncMemoryVsPlain\endcsname{\nm 0.45}
\expandafter\def\csname n@ScreenDecEncMemoryVsPlainAbs\endcsname{0.45}
\expandafter\def\csname n@ScreenDecEncMemoryVsPlainALow\endcsname{\nm 0.54}
\expandafter\def\csname n@ScreenDecEncMemoryVsPlainAHigh\endcsname{\nm 0.33}
\expandafter\def\csname n@ScreenDecEncMemoryVsPlainBLow\endcsname{\nm 0.56}
\expandafter\def\csname n@ScreenDecEncMemoryVsPlainBHigh\endcsname{\nm 0.34}
\expandafter\def\csname n@ScreenDecEncMemoryVsMemory\endcsname{\nm 0.08}
\expandafter\def\csname n@ScreenDecEncMemoryVsMemoryAbs\endcsname{0.08}
\expandafter\def\csname n@ScreenDecEncMemoryVsMemoryALow\endcsname{\nm 0.18}
\expandafter\def\csname n@ScreenDecEncMemoryVsMemoryAHigh\endcsname{+0.04}
\expandafter\def\csname n@ScreenDecEncMemoryVsMemoryBLow\endcsname{\nm 0.22}
\expandafter\def\csname n@ScreenDecEncMemoryVsMemoryBHigh\endcsname{+0.04}
\expandafter\def\csname n@ScreenDecEncMemoryVsNative\endcsname{+2.60}
\expandafter\def\csname n@ScreenDecEncMemoryVsNativeAbs\endcsname{2.60}
\expandafter\def\csname n@ScreenDecEncMemoryVsNativeAHigh\endcsname{+2.87}
\expandafter\def\csname n@ScreenDecEncMemoryVsNativeALow\endcsname{+2.30}
\expandafter\def\csname n@ScreenDecEncMemoryVsNativeBHigh\endcsname{+2.88}
\expandafter\def\csname n@ScreenDecEncMemoryVsNativeBLow\endcsname{+2.30}
\expandafter\def\csname n@ScreenQueriesAP\endcsname{33.72}
\expandafter\def\csname n@ScreenQueriesAPS\endcsname{18.23}
\expandafter\def\csname n@ScreenQueriesAPM\endcsname{37.04}
\expandafter\def\csname n@ScreenQueriesAPL\endcsname{48.15}
\expandafter\def\csname n@ScreenQueriesVsPlain\endcsname{\nm 0.32}
\expandafter\def\csname n@ScreenQueriesVsPlainAbs\endcsname{0.32}
\expandafter\def\csname n@ScreenQueriesVsPlainALow\endcsname{\nm 0.44}
\expandafter\def\csname n@ScreenQueriesVsPlainAHigh\endcsname{\nm 0.21}
\expandafter\def\csname n@ScreenQueriesVsPlainBLow\endcsname{\nm 0.45}
\expandafter\def\csname n@ScreenQueriesVsPlainBHigh\endcsname{\nm 0.21}
\expandafter\def\csname n@ScreenQueriesVsMemory\endcsname{+0.05}
\expandafter\def\csname n@ScreenQueriesVsMemoryAbs\endcsname{0.05}
\expandafter\def\csname n@ScreenQueriesVsMemoryALow\endcsname{\nm 0.15}
\expandafter\def\csname n@ScreenQueriesVsMemoryAHigh\endcsname{+0.23}
\expandafter\def\csname n@ScreenQueriesVsMemoryBLow\endcsname{\nm 0.16}
\expandafter\def\csname n@ScreenQueriesVsMemoryBHigh\endcsname{+0.22}
\expandafter\def\csname n@ScreenQueriesVsNative\endcsname{+2.73}
\expandafter\def\csname n@ScreenQueriesVsNativeAbs\endcsname{2.73}
\expandafter\def\csname n@ScreenQueriesVsNativeAHigh\endcsname{+3.05}
\expandafter\def\csname n@ScreenQueriesVsNativeALow\endcsname{+2.43}
\expandafter\def\csname n@ScreenQueriesVsNativeBHigh\endcsname{+3.02}
\expandafter\def\csname n@ScreenQueriesVsNativeBLow\endcsname{+2.45}
\expandafter\def\csname n@ScreenLayersTwoAP\endcsname{33.03}
\expandafter\def\csname n@ScreenLayersTwoAPS\endcsname{17.66}
\expandafter\def\csname n@ScreenLayersTwoAPM\endcsname{36.22}
\expandafter\def\csname n@ScreenLayersTwoAPL\endcsname{47.58}
\expandafter\def\csname n@ScreenLayersTwoVsPlain\endcsname{\nm 1.00}
\expandafter\def\csname n@ScreenLayersTwoVsPlainAbs\endcsname{1.00}
\expandafter\def\csname n@ScreenLayersTwoVsPlainALow\endcsname{\nm 1.18}
\expandafter\def\csname n@ScreenLayersTwoVsPlainAHigh\endcsname{\nm 0.77}
\expandafter\def\csname n@ScreenLayersTwoVsPlainBLow\endcsname{\nm 1.16}
\expandafter\def\csname n@ScreenLayersTwoVsPlainBHigh\endcsname{\nm 0.75}
\expandafter\def\csname n@ScreenLayersTwoVsMemory\endcsname{\nm 0.64}
\expandafter\def\csname n@ScreenLayersTwoVsMemoryAbs\endcsname{0.64}
\expandafter\def\csname n@ScreenLayersTwoVsMemoryALow\endcsname{\nm 0.80}
\expandafter\def\csname n@ScreenLayersTwoVsMemoryAHigh\endcsname{\nm 0.38}
\expandafter\def\csname n@ScreenLayersTwoVsMemoryBLow\endcsname{\nm 0.79}
\expandafter\def\csname n@ScreenLayersTwoVsMemoryBHigh\endcsname{\nm 0.34}
\expandafter\def\csname n@ScreenLayersTwoVsNative\endcsname{+2.04}
\expandafter\def\csname n@ScreenLayersTwoVsNativeAbs\endcsname{2.04}
\expandafter\def\csname n@ScreenLayersTwoVsNativeAHigh\endcsname{+2.43}
\expandafter\def\csname n@ScreenLayersTwoVsNativeALow\endcsname{+1.75}
\expandafter\def\csname n@ScreenLayersTwoVsNativeBHigh\endcsname{+2.43}
\expandafter\def\csname n@ScreenLayersTwoVsNativeBLow\endcsname{+1.78}
\expandafter\def\csname n@ScreenLayersOneAP\endcsname{30.28}
\expandafter\def\csname n@ScreenLayersOneAPS\endcsname{16.13}
\expandafter\def\csname n@ScreenLayersOneAPM\endcsname{33.14}
\expandafter\def\csname n@ScreenLayersOneAPL\endcsname{43.88}
\expandafter\def\csname n@ScreenLayersOneVsPlain\endcsname{\nm 3.76}
\expandafter\def\csname n@ScreenLayersOneVsPlainAbs\endcsname{3.76}
\expandafter\def\csname n@ScreenLayersOneVsPlainALow\endcsname{\nm 4.07}
\expandafter\def\csname n@ScreenLayersOneVsPlainAHigh\endcsname{\nm 3.47}
\expandafter\def\csname n@ScreenLayersOneVsPlainBLow\endcsname{\nm 4.04}
\expandafter\def\csname n@ScreenLayersOneVsPlainBHigh\endcsname{\nm 3.51}
\expandafter\def\csname n@ScreenLayersOneVsMemory\endcsname{\nm 3.39}
\expandafter\def\csname n@ScreenLayersOneVsMemoryAbs\endcsname{3.39}
\expandafter\def\csname n@ScreenLayersOneVsMemoryALow\endcsname{\nm 3.71}
\expandafter\def\csname n@ScreenLayersOneVsMemoryAHigh\endcsname{\nm 3.06}
\expandafter\def\csname n@ScreenLayersOneVsMemoryBLow\endcsname{\nm 3.70}
\expandafter\def\csname n@ScreenLayersOneVsMemoryBHigh\endcsname{\nm 3.10}
\expandafter\def\csname n@ScreenLayersOneVsNative\endcsname{\nm 0.71}
\expandafter\def\csname n@ScreenLayersOneVsNativeAbs\endcsname{0.71}
\expandafter\def\csname n@ScreenLayersOneVsNativeAHigh\endcsname{\nm 0.37}
\expandafter\def\csname n@ScreenLayersOneVsNativeALow\endcsname{\nm 1.03}
\expandafter\def\csname n@ScreenLayersOneVsNativeBHigh\endcsname{\nm 0.37}
\expandafter\def\csname n@ScreenLayersOneVsNativeBLow\endcsname{\nm 1.03}
\expandafter\def\csname n@ScreenHiresThreeAP\endcsname{33.69}
\expandafter\def\csname n@ScreenHiresThreeAPS\endcsname{18.70}
\expandafter\def\csname n@ScreenHiresThreeAPM\endcsname{36.95}
\expandafter\def\csname n@ScreenHiresThreeAPL\endcsname{48.56}
\expandafter\def\csname n@ScreenHiresThreeVsPlain\endcsname{\nm 0.35}
\expandafter\def\csname n@ScreenHiresThreeVsPlainAbs\endcsname{0.35}
\expandafter\def\csname n@ScreenHiresThreeVsPlainALow\endcsname{\nm 0.51}
\expandafter\def\csname n@ScreenHiresThreeVsPlainAHigh\endcsname{\nm 0.19}
\expandafter\def\csname n@ScreenHiresThreeVsPlainBLow\endcsname{\nm 0.49}
\expandafter\def\csname n@ScreenHiresThreeVsPlainBHigh\endcsname{\nm 0.12}
\expandafter\def\csname n@ScreenHiresThreeVsMemory\endcsname{+0.02}
\expandafter\def\csname n@ScreenHiresThreeVsMemoryAbs\endcsname{0.02}
\expandafter\def\csname n@ScreenHiresThreeVsMemoryALow\endcsname{\nm 0.22}
\expandafter\def\csname n@ScreenHiresThreeVsMemoryAHigh\endcsname{+0.23}
\expandafter\def\csname n@ScreenHiresThreeVsMemoryBLow\endcsname{\nm 0.17}
\expandafter\def\csname n@ScreenHiresThreeVsMemoryBHigh\endcsname{+0.24}
\expandafter\def\csname n@ScreenHiresThreeVsNative\endcsname{+2.70}
\expandafter\def\csname n@ScreenHiresThreeVsNativeAbs\endcsname{2.70}
\expandafter\def\csname n@ScreenHiresThreeVsNativeAHigh\endcsname{+2.96}
\expandafter\def\csname n@ScreenHiresThreeVsNativeALow\endcsname{+2.41}
\expandafter\def\csname n@ScreenHiresThreeVsNativeBHigh\endcsname{+3.00}
\expandafter\def\csname n@ScreenHiresThreeVsNativeBLow\endcsname{+2.41}
\expandafter\def\csname n@SharedShortRepVsPlainOwnB\endcsname{\nm 0.41}
\expandafter\def\csname n@ScreenDecEncBAP\endcsname{34.02}
\expandafter\def\csname n@ScreenDecEncBAPS\endcsname{19.07}
\expandafter\def\csname n@ScreenDecEncBAPM\endcsname{37.36}
\expandafter\def\csname n@ScreenDecEncBAPL\endcsname{48.35}
\expandafter\def\csname n@ScreenDecEncBVsPlain\endcsname{\nm 0.01}
\expandafter\def\csname n@ScreenDecEncBVsPlainAbs\endcsname{0.01}
\expandafter\def\csname n@ScreenDecEncBVsPlainALow\endcsname{\nm 0.11}
\expandafter\def\csname n@ScreenDecEncBVsPlainAHigh\endcsname{+0.07}
\expandafter\def\csname n@ScreenDecEncBVsPlainBLow\endcsname{\nm 0.13}
\expandafter\def\csname n@ScreenDecEncBVsPlainBHigh\endcsname{+0.08}
\expandafter\def\csname n@ScreenDecEncBVsMemory\endcsname{+0.41}
\expandafter\def\csname n@ScreenDecEncBVsMemoryAbs\endcsname{0.41}
\expandafter\def\csname n@ScreenDecEncBVsMemoryALow\endcsname{+0.24}
\expandafter\def\csname n@ScreenDecEncBVsMemoryAHigh\endcsname{+0.58}
\expandafter\def\csname n@ScreenDecEncBVsMemoryBLow\endcsname{+0.20}
\expandafter\def\csname n@ScreenDecEncBVsMemoryBHigh\endcsname{+0.55}
\expandafter\def\csname n@ScreenDecEncBVsNative\endcsname{+3.03}
\expandafter\def\csname n@ScreenFullBAP\endcsname{34.09}
\expandafter\def\csname n@ScreenFullBAPS\endcsname{18.71}
\expandafter\def\csname n@ScreenFullBAPM\endcsname{37.53}
\expandafter\def\csname n@ScreenFullBAPL\endcsname{48.40}
\expandafter\def\csname n@ScreenFullBVsPlain\endcsname{+0.07}
\expandafter\def\csname n@ScreenFullBVsPlainAbs\endcsname{0.07}
\expandafter\def\csname n@ScreenFullBVsPlainALow\endcsname{\nm 0.04}
\expandafter\def\csname n@ScreenFullBVsPlainAHigh\endcsname{+0.16}
\expandafter\def\csname n@ScreenFullBVsPlainBLow\endcsname{\nm 0.07}
\expandafter\def\csname n@ScreenFullBVsPlainBHigh\endcsname{+0.15}
\expandafter\def\csname n@ScreenFullBVsMemory\endcsname{+0.48}
\expandafter\def\csname n@ScreenFullBVsMemoryAbs\endcsname{0.48}
\expandafter\def\csname n@ScreenFullBVsMemoryALow\endcsname{+0.30}
\expandafter\def\csname n@ScreenFullBVsMemoryAHigh\endcsname{+0.65}
\expandafter\def\csname n@ScreenFullBVsMemoryBLow\endcsname{+0.29}
\expandafter\def\csname n@ScreenFullBVsMemoryBHigh\endcsname{+0.62}
\expandafter\def\csname n@ScreenFullBVsNative\endcsname{+3.10}
\expandafter\def\csname n@ScreenDecEncMemoryBAP\endcsname{33.53}
\expandafter\def\csname n@ScreenDecEncMemoryBAPS\endcsname{18.34}
\expandafter\def\csname n@ScreenDecEncMemoryBAPM\endcsname{36.87}
\expandafter\def\csname n@ScreenDecEncMemoryBAPL\endcsname{48.04}
\expandafter\def\csname n@ScreenDecEncMemoryBVsPlain\endcsname{\nm 0.50}
\expandafter\def\csname n@ScreenDecEncMemoryBVsPlainAbs\endcsname{0.50}
\expandafter\def\csname n@ScreenDecEncMemoryBVsPlainALow\endcsname{\nm 0.61}
\expandafter\def\csname n@ScreenDecEncMemoryBVsPlainAHigh\endcsname{\nm 0.37}
\expandafter\def\csname n@ScreenDecEncMemoryBVsPlainBLow\endcsname{\nm 0.63}
\expandafter\def\csname n@ScreenDecEncMemoryBVsPlainBHigh\endcsname{\nm 0.37}
\expandafter\def\csname n@ScreenDecEncMemoryBVsMemory\endcsname{\nm 0.09}
\expandafter\def\csname n@ScreenDecEncMemoryBVsMemoryAbs\endcsname{0.09}
\expandafter\def\csname n@ScreenDecEncMemoryBVsMemoryALow\endcsname{\nm 0.20}
\expandafter\def\csname n@ScreenDecEncMemoryBVsMemoryAHigh\endcsname{+0.03}
\expandafter\def\csname n@ScreenDecEncMemoryBVsMemoryBLow\endcsname{\nm 0.23}
\expandafter\def\csname n@ScreenDecEncMemoryBVsMemoryBHigh\endcsname{+0.05}
\expandafter\def\csname n@ScreenDecEncMemoryBVsNative\endcsname{+2.54}
\expandafter\def\csname n@ScreenFullBVsDecEncB\endcsname{+0.07}
\expandafter\def\csname n@ScreenDecEncVsDecEncMemory\endcsname{+0.45}
\expandafter\def\csname n@ScreenDecEncVsDecEncMemoryALow\endcsname{+0.29}
\expandafter\def\csname n@ScreenDecEncVsDecEncMemoryBLow\endcsname{+0.34}
\expandafter\def\csname n@MaxFrames\endcsname{12}
\expandafter\def\csname n@SelfSinglePassAP\endcsname{33.75}
\expandafter\def\csname n@SelfSinglePassLargeAP\endcsname{33.87}
\expandafter\def\csname n@PassSmallReplayDeltaA\endcsname{+0.30}
\expandafter\def\csname n@PassSmallReplayLoA\endcsname{+0.13}
\expandafter\def\csname n@PassSmallReplayHiA\endcsname{+0.42}
\expandafter\def\csname n@PassSmallReplayLeft\endcsname{33.75}
\expandafter\def\csname n@PassSmallReplayRight\endcsname{34.06}
\expandafter\def\csname n@PassSmallReplayAP50\endcsname{+0.69}
\expandafter\def\csname n@PassSmallReplayAP75\endcsname{\nm 0.14}
\expandafter\def\csname n@PassSmallReplayDeltaB\endcsname{+0.30}
\expandafter\def\csname n@PassSmallReplayLoB\endcsname{+0.10}
\expandafter\def\csname n@PassSmallReplayHiB\endcsname{+0.47}
\expandafter\def\csname n@PassSmallFirstPassDeltaA\endcsname{\nm 0.08}
\expandafter\def\csname n@PassSmallFirstPassLoA\endcsname{\nm 0.23}
\expandafter\def\csname n@PassSmallFirstPassHiA\endcsname{+0.04}
\expandafter\def\csname n@PassSmallFirstPassLeft\endcsname{33.83}
\expandafter\def\csname n@PassSmallFirstPassRight\endcsname{33.75}
\expandafter\def\csname n@PassSmallFirstPassDeltaB\endcsname{\nm 0.08}
\expandafter\def\csname n@PassSmallFirstPassLoB\endcsname{\nm 0.25}
\expandafter\def\csname n@PassSmallFirstPassHiB\endcsname{+0.03}
\expandafter\def\csname n@PassLargeReplayDeltaA\endcsname{+0.27}
\expandafter\def\csname n@PassLargeReplayLoA\endcsname{+0.10}
\expandafter\def\csname n@PassLargeReplayHiA\endcsname{+0.38}
\expandafter\def\csname n@PassLargeReplayLeft\endcsname{33.87}
\expandafter\def\csname n@PassLargeReplayRight\endcsname{34.13}
\expandafter\def\csname n@PassLargeReplayAP50\endcsname{+0.72}
\expandafter\def\csname n@PassLargeReplayAP75\endcsname{\nm 0.11}
\expandafter\def\csname n@PassLargeReplayDeltaB\endcsname{+0.27}
\expandafter\def\csname n@PassLargeReplayLoB\endcsname{+0.11}
\expandafter\def\csname n@PassLargeReplayHiB\endcsname{+0.41}
\expandafter\def\csname n@PassLargeFirstPassDeltaA\endcsname{\nm 0.02}
\expandafter\def\csname n@PassLargeFirstPassLoA\endcsname{\nm 0.11}
\expandafter\def\csname n@PassLargeFirstPassHiA\endcsname{+0.06}
\expandafter\def\csname n@PassLargeFirstPassLeft\endcsname{33.89}
\expandafter\def\csname n@PassLargeFirstPassRight\endcsname{33.87}
\expandafter\def\csname n@PassLargeFirstPassDeltaB\endcsname{\nm 0.02}
\expandafter\def\csname n@PassLargeFirstPassLoB\endcsname{\nm 0.10}
\expandafter\def\csname n@PassLargeFirstPassHiB\endcsname{+0.07}
\expandafter\def\csname n@ReplayTrainingGainRatio\endcsname{2.1}
\expandafter\def\csname n@PassSmallReplayAP_small\endcsname{\nm 0.01}
\expandafter\def\csname n@PassLargeReplayAP_small\endcsname{+0.33}
\expandafter\def\csname n@PassSmallReplayAP_medium\endcsname{+0.20}
\expandafter\def\csname n@PassLargeReplayAP_medium\endcsname{+0.16}
\expandafter\def\csname n@PassSmallReplayAP_large\endcsname{+0.34}
\expandafter\def\csname n@PassLargeReplayAP_large\endcsname{+0.39}
\expandafter\def\csname n@PassSmallReplayLoss\endcsname{0.30}
\expandafter\def\csname n@PassLargeReplayLoss\endcsname{0.27}
\expandafter\def\csname n@PassPlainOffAP\endcsname{33.85}
\expandafter\def\csname n@PassPlainReplayDelta\endcsname{+0.37}
\expandafter\def\csname n@PassPlainFirstPassDelta\endcsname{\nm 0.04}
\expandafter\def\csname n@PassPlainReplayLoss\endcsname{0.37}
\expandafter\def\csname n@MotivationMemory0\endcsname{+0.00}
\expandafter\def\csname n@MotivationMemory1\endcsname{\nm 0.14}
\expandafter\def\csname n@MotivationMemory2\endcsname{\nm 0.10}
\expandafter\def\csname n@MotivationMemory3\endcsname{\nm 0.14}
\expandafter\def\csname n@MotivationMemory4\endcsname{+2.68}
\expandafter\def\csname n@MotivationMemory5\endcsname{+2.71}
\expandafter\def\csname n@MotivationReference0\endcsname{+0.03}
\expandafter\def\csname n@MotivationReference1\endcsname{\nm 4.54}
\expandafter\def\csname n@MotivationReference2\endcsname{+3.72}
\expandafter\def\csname n@MotivationReference3\endcsname{+4.85}
\expandafter\def\csname n@MotivationReference4\endcsname{+10.06}
\expandafter\def\csname n@MotivationReference5\endcsname{+11.16}
\expandafter\def\csname n@PlotBucketNativeAP_small\endcsname{+0.00}
\expandafter\def\csname n@PlotBucketNativeAP_medium\endcsname{+0.00}
\expandafter\def\csname n@PlotBucketNativeAP_large\endcsname{+0.00}
\expandafter\def\csname n@PlotBucketKAP_small\endcsname{+4.56}
\expandafter\def\csname n@PlotBucketKAP_medium\endcsname{+1.66}
\expandafter\def\csname n@PlotBucketKAP_large\endcsname{\nm 0.55}
\expandafter\def\csname n@PlotBucketSharedAP_small\endcsname{+5.71}
\expandafter\def\csname n@PlotBucketSharedAP_medium\endcsname{+3.25}
\expandafter\def\csname n@PlotBucketSharedAP_large\endcsname{+0.05}
\expandafter\def\csname n@PlotBucketPlainAP_small\endcsname{+5.77}
\expandafter\def\csname n@PlotBucketPlainAP_medium\endcsname{+3.65}
\expandafter\def\csname n@PlotBucketPlainAP_large\endcsname{+0.31}
\expandafter\def\csname n@MechanismImages\endcsname{5\,000}
\expandafter\def\csname n@DisplayThreshold\endcsname{0.3}
\expandafter\def\csname n@HighDisplayThreshold\endcsname{0.5}
\expandafter\def\csname n@MatchIoU\endcsname{0.7}
\expandafter\def\csname n@PredictedSmallArea\endcsname{1\,024}
\expandafter\def\csname n@PredictedLargeArea\endcsname{9\,216}
\expandafter\def\csname n@HighlightMotionPercent\endcsname{20}
\expandafter\def\csname n@MatchedMotionMedianPx\endcsname{1.2}
\expandafter\def\csname n@MatchedMotionMedianHighPx\endcsname{0.5}
\expandafter\def\csname n@MatchedPairsAll\endcsname{1\,153\,482}
\expandafter\def\csname n@MatchedPairsHigh\endcsname{49\,318}
\expandafter\def\csname n@FrameImages\endcsname{200}
\expandafter\def\csname n@FramesMean\endcsname{11.2}
\expandafter\def\csname n@FramesMedian\endcsname{12}
\expandafter\def\csname n@FramesMin\endcsname{4}
\expandafter\def\csname n@FramesMax\endcsname{12}
\expandafter\def\csname n@CoverageFrames\endcsname{4}
\expandafter\def\csname n@MaxHypothesisFrames\endcsname{8}
\expandafter\def\csname n@MeanFrameAreaPercent\endcsname{24.4}
\expandafter\def\csname n@CountNativesmall03\endcsname{0.83}
\expandafter\def\csname n@CountNativesmall05\endcsname{0.15}
\expandafter\def\csname n@CountNativemedium03\endcsname{3.48}
\expandafter\def\csname n@CountNativemedium05\endcsname{1.17}
\expandafter\def\csname n@CountNativelarge03\endcsname{3.75}
\expandafter\def\csname n@CountNativelarge05\endcsname{1.96}
\expandafter\def\csname n@CountMemorysmall03\endcsname{1.25}
\expandafter\def\csname n@CountMemorysmall05\endcsname{0.29}
\expandafter\def\csname n@CountMemorymedium03\endcsname{3.80}
\expandafter\def\csname n@CountMemorymedium05\endcsname{1.39}
\expandafter\def\csname n@CountMemorylarge03\endcsname{3.74}
\expandafter\def\csname n@CountMemorylarge05\endcsname{1.98}
\expandafter\def\csname n@CountSinglesmall03\endcsname{1.19}
\expandafter\def\csname n@CountSinglesmall05\endcsname{0.28}
\expandafter\def\csname n@CountSinglemedium03\endcsname{3.76}
\expandafter\def\csname n@CountSinglemedium05\endcsname{1.39}
\expandafter\def\csname n@CountSinglelarge03\endcsname{3.74}
\expandafter\def\csname n@CountSinglelarge05\endcsname{1.98}
\expandafter\def\csname n@CountDoublesmall03\endcsname{1.37}
\expandafter\def\csname n@CountDoublesmall05\endcsname{0.31}
\expandafter\def\csname n@CountDoublemedium03\endcsname{3.95}
\expandafter\def\csname n@CountDoublemedium05\endcsname{1.43}
\expandafter\def\csname n@CountDoublelarge03\endcsname{3.78}
\expandafter\def\csname n@CountDoublelarge05\endcsname{1.99}
\expandafter\def\csname n@Churnsmallnew_unmatched\endcsname{118}
\expandafter\def\csname n@Churnsmalllost_unmatched\endcsname{83}
\expandafter\def\csname n@Churnsmallappeared_above_threshold\endcsname{1\,360}
\expandafter\def\csname n@Churnsmalldisappeared_below_threshold\endcsname{568}
\expandafter\def\csname n@Churnmediumnew_unmatched\endcsname{260}
\expandafter\def\csname n@Churnmediumlost_unmatched\endcsname{333}
\expandafter\def\csname n@Churnmediumappeared_above_threshold\endcsname{3\,161}
\expandafter\def\csname n@Churnmediumdisappeared_below_threshold\endcsname{2\,140}
\expandafter\def\csname n@Churnlargenew_unmatched\endcsname{108}
\expandafter\def\csname n@Churnlargelost_unmatched\endcsname{344}
\expandafter\def\csname n@Churnlargeappeared_above_threshold\endcsname{2\,600}
\expandafter\def\csname n@Churnlargedisappeared_below_threshold\endcsname{2\,358}
\expandafter\def\csname n@ExampleCount\endcsname{8}
\expandafter\def\csname n@ExampleCandidates\endcsname{35}
\expandafter\def\csname n@ExampleCandidatesAtThree\endcsname{5}
\expandafter\def\csname n@Example9590ID\endcsname{9590}
\expandafter\def\csname n@Example9590Native\endcsname{29}
\expandafter\def\csname n@Example9590Before\endcsname{33}
\expandafter\def\csname n@Example9590Final\endcsname{37}
\expandafter\def\csname n@Example9590New\endcsname{4}
\expandafter\def\csname n@Example9590Lost\endcsname{0}
\expandafter\def\csname n@Example9590Moved\endcsname{0}
\expandafter\def\csname n@Example9590Stable\endcsname{33}
\expandafter\def\csname n@Example9590Promoted\endcsname{3}
\expandafter\def\csname n@Example9590Demoted\endcsname{3}
\expandafter\def\csname n@Example507037ID\endcsname{507037}
\expandafter\def\csname n@Example507037Native\endcsname{26}
\expandafter\def\csname n@Example507037Before\endcsname{29}
\expandafter\def\csname n@Example507037Final\endcsname{37}
\expandafter\def\csname n@Example507037New\endcsname{4}
\expandafter\def\csname n@Example507037Lost\endcsname{0}
\expandafter\def\csname n@Example507037Moved\endcsname{0}
\expandafter\def\csname n@Example507037Stable\endcsname{33}
\expandafter\def\csname n@Example507037Promoted\endcsname{5}
\expandafter\def\csname n@Example507037Demoted\endcsname{1}
\expandafter\def\csname n@Example290248ID\endcsname{290248}
\expandafter\def\csname n@Example290248Native\endcsname{24}
\expandafter\def\csname n@Example290248Before\endcsname{26}
\expandafter\def\csname n@Example290248Final\endcsname{31}
\expandafter\def\csname n@Example290248New\endcsname{3}
\expandafter\def\csname n@Example290248Lost\endcsname{0}
\expandafter\def\csname n@Example290248Moved\endcsname{0}
\expandafter\def\csname n@Example290248Stable\endcsname{28}
\expandafter\def\csname n@Example290248Promoted\endcsname{2}
\expandafter\def\csname n@Example290248Demoted\endcsname{0}
\expandafter\def\csname n@Example441553ID\endcsname{441553}
\expandafter\def\csname n@Example441553Native\endcsname{17}
\expandafter\def\csname n@Example441553Before\endcsname{15}
\expandafter\def\csname n@Example441553Final\endcsname{19}
\expandafter\def\csname n@Example441553New\endcsname{3}
\expandafter\def\csname n@Example441553Lost\endcsname{0}
\expandafter\def\csname n@Example441553Moved\endcsname{0}
\expandafter\def\csname n@Example441553Stable\endcsname{16}
\expandafter\def\csname n@Example441553Promoted\endcsname{3}
\expandafter\def\csname n@Example441553Demoted\endcsname{2}
\expandafter\def\csname n@Example513567ID\endcsname{513567}
\expandafter\def\csname n@Example513567Native\endcsname{21}
\expandafter\def\csname n@Example513567Before\endcsname{20}
\expandafter\def\csname n@Example513567Final\endcsname{21}
\expandafter\def\csname n@Example513567New\endcsname{3}
\expandafter\def\csname n@Example513567Lost\endcsname{0}
\expandafter\def\csname n@Example513567Moved\endcsname{0}
\expandafter\def\csname n@Example513567Stable\endcsname{18}
\expandafter\def\csname n@Example513567Promoted\endcsname{5}
\expandafter\def\csname n@Example513567Demoted\endcsname{7}
\expandafter\def\csname n@Example518770ID\endcsname{518770}
\expandafter\def\csname n@Example518770Native\endcsname{16}
\expandafter\def\csname n@Example518770Before\endcsname{20}
\expandafter\def\csname n@Example518770Final\endcsname{22}
\expandafter\def\csname n@Example518770New\endcsname{2}
\expandafter\def\csname n@Example518770Lost\endcsname{0}
\expandafter\def\csname n@Example518770Moved\endcsname{0}
\expandafter\def\csname n@Example518770Stable\endcsname{20}
\expandafter\def\csname n@Example518770Promoted\endcsname{4}
\expandafter\def\csname n@Example518770Demoted\endcsname{4}
\expandafter\def\csname n@Example93154ID\endcsname{93154}
\expandafter\def\csname n@Example93154Native\endcsname{11}
\expandafter\def\csname n@Example93154Before\endcsname{14}
\expandafter\def\csname n@Example93154Final\endcsname{15}
\expandafter\def\csname n@Example93154New\endcsname{2}
\expandafter\def\csname n@Example93154Lost\endcsname{0}
\expandafter\def\csname n@Example93154Moved\endcsname{0}
\expandafter\def\csname n@Example93154Stable\endcsname{13}
\expandafter\def\csname n@Example93154Promoted\endcsname{1}
\expandafter\def\csname n@Example93154Demoted\endcsname{2}
\expandafter\def\csname n@Example384949ID\endcsname{384949}
\expandafter\def\csname n@Example384949Native\endcsname{4}
\expandafter\def\csname n@Example384949Before\endcsname{4}
\expandafter\def\csname n@Example384949Final\endcsname{7}
\expandafter\def\csname n@Example384949New\endcsname{2}
\expandafter\def\csname n@Example384949Lost\endcsname{0}
\expandafter\def\csname n@Example384949Moved\endcsname{0}
\expandafter\def\csname n@Example384949Stable\endcsname{5}
\expandafter\def\csname n@Example384949Promoted\endcsname{1}
\expandafter\def\csname n@Example384949Demoted\endcsname{0}

\input{sec/tables_generated}
\expandafter\def\csname xm@fig:analysis\endcsname{2}
\expandafter\def\csname xm@fig:teaser\endcsname{1}
\expandafter\def\csname xm@sec:analysis\endcsname{3}
\expandafter\def\csname xm@sec:cost\endcsname{6}
\expandafter\def\csname xm@sec:experiments\endcsname{5}
\expandafter\def\csname xm@sec:inference\endcsname{5.2}
\expandafter\def\csname xm@sec:mechanism\endcsname{5.3}
\expandafter\def\csname xm@sec:method\endcsname{4}
\expandafter\def\csname xm@sec:screens\endcsname{5.4}
\expandafter\def\csname xm@sec:tiny\endcsname{5.5}
\expandafter\def\csname xm@tab:cost\endcsname{4}
\expandafter\def\csname xm@tab:main\endcsname{1}
\expandafter\def\csname xm@tab:tiny\endcsname{3}
\expandafter\def\csname xm@tab:weightspasses\endcsname{2}
\expandafter\def\csname xs@fig:buckets\endcsname{S4}
\expandafter\def\csname xs@fig:detaila\endcsname{S1}
\expandafter\def\csname xs@fig:detailb\endcsname{S2}
\expandafter\def\csname xs@fig:frontier\endcsname{S5}
\expandafter\def\csname xs@fig:relook\endcsname{S3}
\expandafter\def\csname xs@tab:fixedself\endcsname{S32}
\expandafter\def\csname xs@tab:fullpairs\endcsname{S6}
\expandafter\def\csname xs@tab:lazy\endcsname{S14}
\expandafter\def\csname xs@tab:mainfull\endcsname{S4}
\expandafter\def\csname xs@tab:memscale\endcsname{S12}
\expandafter\def\csname xs@tab:negatives\endcsname{S36}
\expandafter\def\csname xs@tab:oracle\endcsname{S31}
\expandafter\def\csname xs@tab:plainpairs\endcsname{S20}
\expandafter\def\csname xs@tab:schedule\endcsname{S5}
\expandafter\def\csname xs@tab:screens\endcsname{S35}
\expandafter\def\csname xs@tab:tinybuckets\endcsname{S30}
\expandafter\def\csname xs@tab:tinyval\endcsname{S29}

\definecolor{linkblue}{rgb}{0.21,0.49,0.74}
\usepackage[pagebackref,breaklinks,colorlinks,allcolors=linkblue]{hyperref}
\usepackage{orcidlink}
\title{Look Twice: Extending the Reach of Compact Detection Transformers}
\author{Bashar Elnashef\,\orcidlink{0000-0003-3084-4485} \qquad Yoav Shalev\,\orcidlink{0000-0001-5207-6646} \qquad Lior Wolf\,\orcidlink{0000-0001-5578-8892}\\
School of Computer Science, Tel Aviv University, Tel Aviv, Israel\\
{\tt\small basharnashef@campus.technion.ac.il, yoavshalev@mail.tau.ac.il, wolf@cs.tau.ac.il}}
\begin{document}
\maketitle
\begin{abstract}
Compact detection transformers run where computation is scarce, and the accuracy they give up is usually read as the price of their size. We examine a different limit, the reach of a query: a query can sample only the memory its encoder produced, at that memory's resolution, around a reference box that may sit beside the object rather than on it. On a compact detector whose backbone and encoder stay frozen, so that capacity is held fixed while access to evidence changes, training the decoder to read its native memory more carefully recovers nothing and enlarging the whole input trades large objects for small ones; but one additional encoding of the image at higher resolution, read through windows the detector's own first pass selects, recovers much of the deficit, and placing the query references on better boxes recovers more still. These findings lead to \method. The frozen backbone and encoder encode the image once more into a shared high-resolution memory; a parameter-tied, visibility-masked extension of deformable attention lets every decoder layer read that memory through a small bank of frames chosen from the detector's own uncertain predictions; and the same decoder then runs a second time with each query anchored on its own first-pass box, with no new parameters. On COCO the method raises the accuracy of a compact detector in every object-size range, most of all on small objects. The gain of the second pass exists at inference, since removing the pass from the trained weights removes the gain; the plainest form of the pass is also its strongest; and the improvements replicate across training seeds and recipes and transfer to other model sizes. Given to a tiny-object detector, the shared memory raises accuracy in every size bucket of VisDrone-DET. The price is computation rather than parameters.
\end{abstract}

\section{Introduction}
\label{sec:intro}
\begin{figure*}[t]
\centering
\includegraphics[width=0.68\textwidth]{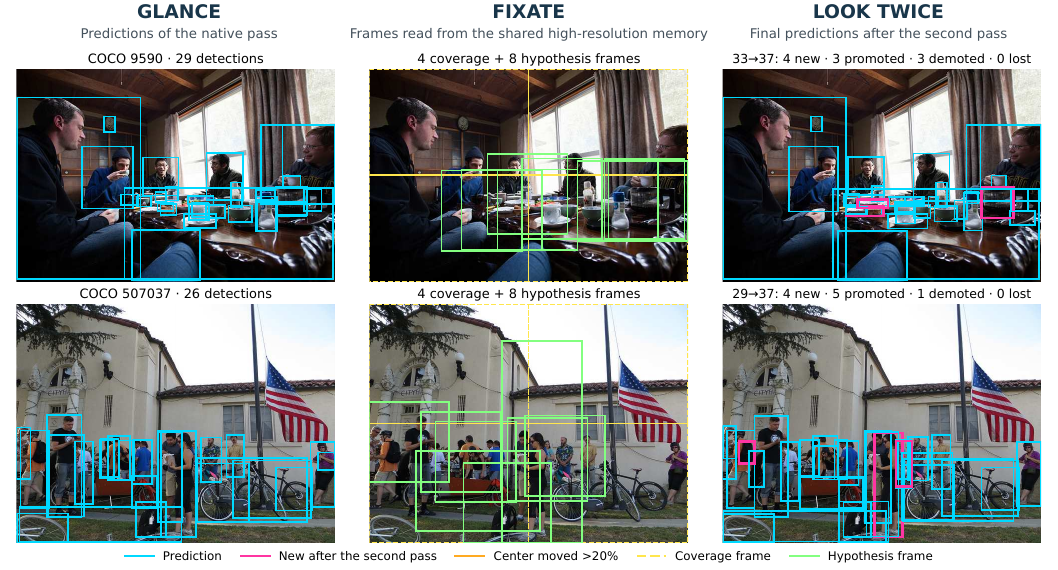}
\caption{\textbf{Glance, fixate, look twice.} Two COCO val2017 images, one \num{ParamsM}-parameter detector (headline checkpoint, seed A). \emph{Left}, the glance: the native \num{NativeSize}-pixel pass and its predictions. \emph{Middle}, the fixations: the frames that pass selected, \num{Quadrants} coverage tiles (dashed) and up to \num{Hypotheses} hypothesis frames around uncertain detections (solid), all read from one shared \num{HiresSize}-pixel memory. \emph{Right}, looking twice: the predictions after the same decoder runs again from its own first-pass boxes. The label counts before$\rightarrow$after against the same weights with the second pass disabled: new boxes (magenta) have no same-class match (IoU $>\num{MatchIoU}$) there, promoted and demoted are matched boxes that crossed the score threshold, after $=$ before $+$ new $+$ promoted $-$ demoted $-$ lost; scores $>\num{DisplayThreshold}$. No ground truth is drawn; the images follow a declared prediction-only rule (Sec.~\ref{sec:mechanism}), and a highlighted box is a new prediction, not a verified object.}
\label{fig:teaser}
\end{figure*}
Compact detection transformers exist for the places where nothing larger fits~\cite{rtdetr,dfine,deimv2}. Their accuracy trails that of their larger siblings, and the deficit is usually attributed to capacity: fewer channels, fewer layers, a smaller backbone. This paper examines a second limit, one that the parameter count does not describe.

We call it the \emph{reach} of a query. In a detection transformer each query refines a reference box by sampling a few dozen features around it~\cite{deformable}. What it can sample is fixed by two things: the memory the encoder produced, whose resolution bounds the detail that exists anywhere in the model, and the reference, which decides where in that memory the samples land. A compact detector encodes a small input, so a small object spans a few cells of its memory, and a reference that sits beside an object reads mostly background. Neither limit is a matter of weights. We hypothesize that part of the accuracy a compact detector gives up is lost to reach, and that the detector could extend its own reach with its own weights.

Section~\ref{sec:analysis} tests this hypothesis with controlled experiments on one compact detector, DEIMv2-Femto~\cite{deimv2}, whose backbone and encoder stay frozen so that capacity cannot change. Training the decoder to read its native memory more carefully recovers nothing, and enlarging the whole input trades large objects for small ones. One additional encoding of the same image at twice the native resolution, read through a handful of windows that the first pass selects, recovers a large part of the deficit. With such a model then fixed, moving the query references onto better boxes changes what the decoder extracts more than any other intervention we tried: the model's own first-pass boxes already help, and privileged boxes help several times more. The decoder can use what it is given; what it lacks is reach.

\method is the design these findings dictate (Fig.~\ref{fig:architecture}). It \emph{looks closer}: the frozen backbone and encoder encode the image once more at twice the native resolution into one shared memory, and a parameter-tied, visibility-masked extension of deformable attention lets every decoder layer read that memory through a small bank of frames, coverage tiles plus hypothesis frames around the first pass's own uncertain detections, under one softmax with the native samples. This fusion is the only new module and adds a few percent to the weights. It then \emph{looks again}: the detached boxes of the first fused decode become the references of the same queries, the query contents are reset, and the same decoder runs once more over the same memories. The second pass has no parameters of its own. The decoder and the fusion module are fine-tuned on COCO train2017 with a detection loss on every decode, without a teacher.

On COCO val2017 the method raises the accuracy of DEIMv2-Femto in every object-size range and most of all on small objects (Sec.~\ref{sec:experiments}). Three properties separate it from a training trick. The second pass is an inference-time computation: exporting the same trained weights with the pass disabled removes its gain. Its plainest form, every query continuing from its own box, is at least as accurate as a selected, bounded re-anchoring rule at every recipe we trained, so the mechanism is the second pass itself and not a selection heuristic. And the gains replicate across training seeds and recipes and transfer to the Atto, Pico and S sizes of the same family. Given to a tiny-object detector, Dome-DETR-S~\cite{domedetr}, the shared memory raises every size bucket of VisDrone-DET~\cite{visdrone}, at a cost stated beside the gain (Sec.~\ref{sec:tiny}). The cost is computation rather than parameters: two encodings and three decoder calls per image (Sec.~\ref{sec:cost}).

Our contributions are (1)~an analysis of reach: controls that hold the weights of a compact detector fixed while its access to evidence changes, separating the resolution of the memory from the placement of the references; (2)~a shared high-resolution memory that serves every frame through aligned pooling and a tied, visibility-masked joint attention, matching our designs that encode every frame separately at a fraction of their compute; (3)~a parameter-free second pass from the detector's own boxes, whose gain exists at inference and whose simplest form is its best; and (4)~controlled evidence: matched training seeds, paired bootstrap intervals, inference-time ablations, uniform-resolution, memory-scale and window-budget controls, and transfer across sizes and to a tiny-object detector.

\section{Related work}
\label{sec:related}
\paragraph{Queries and references in detection transformers.}
DETR poses detection as set prediction over learned queries~\cite{detr}. Deformable DETR gives each query a spatial reference and samples sparse features around it~\cite{deformable}, the operator we extend across frames; DAB-DETR and DINO update box references from layer to layer~\cite{dab,dino}; Conditional DETR separates spatial from content attention and Anchor DETR ties queries to points~\cite{conditional,anchor}; DN-DETR and DEIM change the training~\cite{dn,deim}. Efficient DETR, Sparse DETR, Lite DETR and the real-time family change initialization, encoding or architecture~\cite{efficientdetr,sparsedetr,lite,rtdetr,rtdetrv2,lw,dfine,deimv2}, as the YOLO and EfficientDet lines do for dense detectors~\cite{yolo,yolov3,yolov4,yolov7,yolov9,yolox,yolov10,efficientdet}. MI-DETR, DETRNN and FR-DETR change the decoder stack from inside~\cite{midetr,detrnn,frdetr}. All decide what a query computes, not what it can reach.

\paragraph{Scale, resolution and where to look.}
Feature pyramids, SNIP and SNIPER change which scales are encoded or trained on~\cite{fpn,snip,sniper}. Dynamic Zoom-in, AutoFocus, ClusDet, DMNet, AdaZoom, the Cascaded Zoom-in Detector and Zoom-in-Net pick regions after a coarse pass, re-encode them at higher resolution and merge the detections~\cite{zoom,autofocus,clusdet,dmnet,adazoom,czdet,zoominnet}; SAHI slices and merges at inference~\cite{sahi}; Dynamic Resolution Network chooses one input resolution per image~\cite{drnet}; QueryDet computes fine features only where coarse queries point~\cite{querydet}. Recurrent attention and Saccader learn glimpse sequences~\cite{ram,saccader}, Glance-and-Focus follows a global look with local ones~\cite{gfnet}, Learning to Zoom and FOVEA warp the input sampling~\cite{learningzoom,fovea}, and UCOD-DPL re-encodes crops around its first segmentation~\cite{ucoddpl}. Learned test-time augmentation and weighted boxes fusion combine predictions from several views~\cite{gps,wbf}. \method differs in what it re-encodes and merges: the whole image is encoded once more, every frame is pooled from that one memory, and nothing is merged, since the frames are fused inside the decoder and the detector emits one set of boxes.

\paragraph{Retrieving features and refining with predicted geometry.}
RoIAlign, deformable convolution and multi-frame deformable attention sample features at aligned or learned positions~\cite{maskrcnn,dcn,stnet}, and zero-initialized gated attention adds a path without disturbing a pretrained model~\cite{flamingo}. IMFA retrieves multi-scale features at intermediate predictions~\cite{imfa}, and UHR-DETR pairs a global branch with selected high-resolution patches~\cite{uhr}. Refining boxes with a reused head predates DETR~\cite{fasterrcnn}; Cascade R-CNN and Sparse R-CNN refine in stages with specialized heads or propagated proposal features~\cite{cascadercnn,sparsercnn}; Cascade-DETR constrains attention by the predicted box and DDQ selects distinct queries~\cite{cascade,ddq}; REGO feeds each stage with glimpse features and the previous attention outputs~\cite{rego}; Do-DETR adds denoising to recurrent glimpses~\cite{dodetr}; RefineBox adds a weight-shared box refiner~\cite{refinebox}; DiffusionDet and DiffuDETR evaluate a head or a whole decoder repeatedly over cached features with diffusion-updated boxes~\cite{diffusiondet,diffudetr}. Each ingredient of \method has a precedent, and we claim none alone; the claim is the composition and its evidence: one additional whole-image high-resolution memory, a frame-aware tied attention, and a full-decoder second pass from the model's own boxes with native query contents, shown under matched controls to add accuracy that lives at inference.

\section{The reach of a query}
\label{sec:analysis}
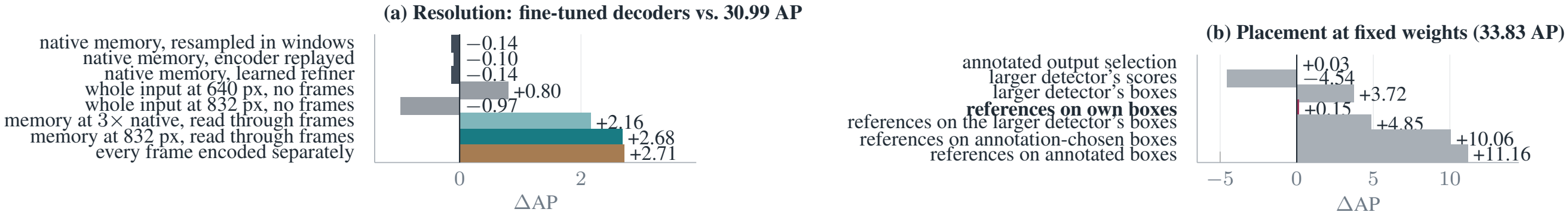
\begin{figure*}[t]
\centering
\resizebox{\textwidth}{!}{\begin{tikzpicture}
\begin{axis}[xbar,bar shift=0pt,bar width=7pt,width=6.0cm,height=3.3400000000000003cm,
  xmin=-1.4,xmax=3.9,ymin=0.4,ymax=8.6,
  ytick={8,7,6,5,4,3,2,1},yticklabels={{native memory, resampled in windows},{native memory, encoder replayed},{native memory, learned refiner},{whole input at \num{Uniform640Size} px, no frames},{whole input at \num{HiresSize} px, no frames},{memory at $3\times$ native, read through frames},{memory at \num{HiresSize} px, read through frames},{every frame encoded separately}},
  ytick style={draw=none},y tick label style={font=\footnotesize,text=cInk},
  x tick label style={font=\footnotesize,text=cMute},xlabel={$\Delta$AP},xlabel style={font=\footnotesize,text=cMute,yshift=3pt},
  axis x line*=bottom,axis y line*=left,axis line style={cMute!60,line width=.4pt},
  xmajorgrids,grid style={cMute!18,line width=.3pt},
  title={(a) Resolution: fine-tuned decoders vs.\ \num{NativeAP} AP},title style={font=\footnotesize\bfseries,text=cInk,anchor=west,at={(0,1)},yshift=2pt},
  clip=false]
\addplot[fill=cNative,draw=none] coordinates {(-0.136056347711126,8)};
\node[font=\footnotesize,text=cInk,anchor=west,inner sep=2pt] at (axis cs:0,8) {\nm 0.14};
\addplot[fill=cNative,draw=none] coordinates {(-0.100556917086742,7)};
\node[font=\footnotesize,text=cInk,anchor=west,inner sep=2pt] at (axis cs:0,7) {\nm 0.10};
\addplot[fill=cNative,draw=none] coordinates {(-0.135798564605654,6)};
\node[font=\footnotesize,text=cInk,anchor=west,inner sep=2pt] at (axis cs:0,6) {\nm 0.14};
\addplot[fill=cNative!55,draw=none] coordinates {(0.798899907964902,5)};
\node[font=\footnotesize,text=cInk,anchor=west,inner sep=2pt] at (axis cs:0.798899907964902,5) {+0.80};
\addplot[fill=cNative!55,draw=none] coordinates {(-0.97329278129531,4)};
\node[font=\footnotesize,text=cInk,anchor=west,inner sep=2pt] at (axis cs:0,4) {\nm 0.97};
\addplot[fill=cMemory!55,draw=none] coordinates {(2.159689264328168,3)};
\node[font=\footnotesize,text=cInk,anchor=west,inner sep=2pt] at (axis cs:2.159689264328168,3) {+2.16};
\addplot[fill=cMemory,draw=none] coordinates {(2.679329996702728,2)};
\node[font=\footnotesize,text=cInk,anchor=west,inner sep=2pt] at (axis cs:2.679329996702728,2) {+2.68};
\addplot[fill=cPixel,draw=none] coordinates {(2.714473319386328,1)};
\node[font=\footnotesize,text=cInk,anchor=west,inner sep=2pt] at (axis cs:2.714473319386328,1) {+2.71};
\draw[cInk,line width=.5pt] (axis cs:0,0.4) -- (axis cs:0,8.6);
\end{axis}
\begin{scope}[xshift=11.3cm]
\begin{axis}[xbar,bar shift=0pt,bar width=7pt,width=6.0cm,height=3.0600000000000005cm,
  xmin=-6.5,xmax=14.5,ymin=0.4,ymax=7.6,
  ytick={7,6,5,4,3,2,1},yticklabels={{annotated output selection},{larger detector's scores},{larger detector's boxes},{\textbf{references on own boxes}},{references on the larger detector's boxes},{references on annotation-chosen boxes},{references on annotated boxes}},
  ytick style={draw=none},y tick label style={font=\footnotesize,text=cInk},
  x tick label style={font=\footnotesize,text=cMute},xlabel={$\Delta$AP},xlabel style={font=\footnotesize,text=cMute,yshift=3pt},
  axis x line*=bottom,axis y line*=left,axis line style={cMute!60,line width=.4pt},
  xmajorgrids,grid style={cMute!18,line width=.3pt},
  title={(b) Placement at fixed weights (\num{OraclebaselineAP} AP)},title style={font=\footnotesize\bfseries,text=cInk,anchor=west,at={(0,1)},yshift=2pt},
  clip=false]
\addplot[fill=cMute!60,draw=none] coordinates {(0.02608126209480588,7)};
\node[font=\footnotesize,text=cInk,anchor=west,inner sep=2pt] at (axis cs:0.02608126209480588,7) {+0.03};
\addplot[fill=cMute!60,draw=none] coordinates {(-4.535154278233861,6)};
\node[font=\footnotesize,text=cInk,anchor=west,inner sep=2pt] at (axis cs:0,6) {\nm 4.54};
\addplot[fill=cMute!60,draw=none] coordinates {(3.7247971704243525,5)};
\node[font=\footnotesize,text=cInk,anchor=west,inner sep=2pt] at (axis cs:3.7247971704243525,5) {+3.72};
\addplot[fill=cLook,draw=none] coordinates {(0.14515824423577328,4)};
\node[font=\footnotesize,text=cInk,anchor=west,inner sep=2pt] at (axis cs:0.14515824423577328,4) {+0.15};
\addplot[fill=cMute!60,draw=none] coordinates {(4.854813635947465,3)};
\node[font=\footnotesize,text=cInk,anchor=west,inner sep=2pt] at (axis cs:4.854813635947465,3) {+4.85};
\addplot[fill=cMute!60,draw=none] coordinates {(10.055504156510473,2)};
\node[font=\footnotesize,text=cInk,anchor=west,inner sep=2pt] at (axis cs:10.055504156510473,2) {+10.06};
\addplot[fill=cMute!60,draw=none] coordinates {(11.161414030937472,1)};
\node[font=\footnotesize,text=cInk,anchor=west,inner sep=2pt] at (axis cs:11.161414030937472,1) {+11.16};
\draw[cInk,line width=.5pt] (axis cs:0,0.4) -- (axis cs:0,7.6);
\end{axis}
\end{scope}
\end{tikzpicture}}
\caption{\textbf{Measuring reach.} (a)~\emph{Resolution.} Decoders fine-tuned separately on the same frozen backbone and encoder (\num{ShortSteps} updates) against the official detector at \num{NativeAP} AP. (b)~\emph{Placement.} Interventions on a frozen memory-only detector at \num{OraclebaselineAP} AP: moving the \num{Queries} query references onto better boxes outweighs every other change. Grey bars use privileged geometry (a larger detector's predictions or annotated boxes); the one coloured bar is the geometry the detector supplies itself, and it seeds the second pass.}
\label{fig:analysis}
\end{figure*}
A query can only detect what it can sample. If a compact detector loses accuracy to reach, then changing what its queries can reach should change its accuracy, and reading what they already reach more carefully should not. We test both predictions on DEIMv2-Femto with its backbone and encoder frozen: trained variants share one recipe (\num{ShortSteps} updates at batch \num{SmallBatch}, Sec.~\ref{sec:training}), fixed-weight probes change only what the decoder receives, and scores are COCO val2017 AP under the protocol of Sec.~\ref{sec:experiments}.

\paragraph{Reading the native memory more carefully recovers nothing.}
We trained the decoder to resample the native memory inside windows predicted by its first pass, to replay the encoder on windows of the backbone features, and to pass windowed native features through a learned refiner. Relative to the official detector at \num{NativeAP} AP, the three change AP by \num{Ladder2Delta}, \num{Ladder3Delta} and \num{Ladder4Delta} (point differences), as do controls that add sampling density or native capacity (supplement). Whatever these decoders lack is not in the native memory.

\paragraph{Enlarging the whole input is not the answer.}
With the identical decoder recipe and no other change, decoding a uniformly resized \num{Uniform640Size}-pixel input gains \num{Uniform640VsNative} AP over the official detector (intervals above zero) and an \num{HiresSize}-pixel input loses \num{Uniform832VsNativeAbs} (intervals below zero): small-object AP rises while large-object AP falls by \num{Uniform640VsNativeLAbs} and \num{Uniform832VsNativeLAbs}, as objects leave the scale at which the frozen features were trained. The pattern repeats on two further seeds, at the longer recipes, and on the Atto and Pico sizes (supplement). Detail has to be added to the native pass, not substituted for it.

\paragraph{One more encoding, read through frames, recovers most of the deficit.}
We therefore keep the native pass intact and add one encoding of the original image at \num{HiresSize} pixels by the same frozen backbone and encoder, read only inside frames that the first pass selects (Sec.~\ref{sec:method}). The same decoder recipe then gains \num{Ladder5Delta} AP (\num{Ladder6Delta} on a second seed), within the bootstrap interval of our strongest design that encodes every frame as a separate image (\num{Ladder1Delta}; paired difference spanning zero, Table~\xs{tab:fullpairs} of the supplement) at a fraction of its encoder compute.

\paragraph{Where the references sit matters more than anything else.}
The second half of reach is placement. We fix the weights of a memory-only detector trained as above for \num{Steps} updates (\num{OraclebaselineAP} AP, Table~\xs{tab:schedule} of the supplement) and change only the geometry its decoder receives, with privileged inputs the method never sees: the predictions of a larger detector of the same family, and annotated boxes. Replacing the predicted scores by the larger detector's changes AP by \num{Oracleteacher_scoresDelta} and replacing the predicted boxes adds \num{Oracleteacher_boxesDelta}. Moving the \num{Queries} query references toward the larger detector's boxes before decoding, contents untouched, adds \num{Oracledestination_r3Delta}; choosing those destinations with annotations adds \num{Oracledestination_teacher_matchedDelta}; placing the references on annotated boxes adds \num{Oraclegt_all_queryDelta} (Table~\xs{tab:oracle} of the supplement). The probes are not additive, but their order is clear: a better place to look is worth more to this decoder than better scores or boxes, and a frozen decoder turns geometry into detections when the geometry is supplied.

\paragraph{The detector can supply geometry itself.}
The only geometry a deployed detector has is its own. With the same fixed weights, re-anchoring the references on the model's own first-pass boxes and decoding once more gains \num{Fixedself_cascade_n150_t0p0512kdelta_AP} AP at this recipe and \num{Fixedself_cascade_n150_t0p056kdelta_AP} at the shorter one (point differences, Table~\xs{tab:fixedself} of the supplement); references taken from encoder features lose accuracy. The gain is small but comes from no new input, and it poses the hypothesis the rest of the paper tests: a decoder trained to expect its own second pass can make that pass worth far more.

\section{\method}
\label{sec:method}
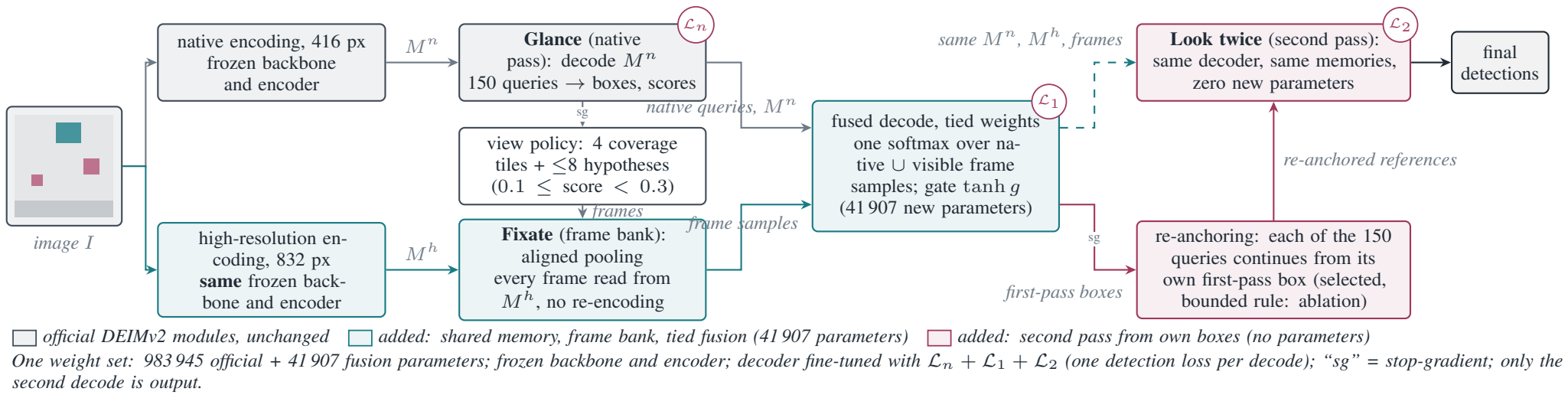
\begin{figure*}[t]
\centering
\resizebox{0.78\textwidth}{!}{\begin{tikzpicture}[x=1cm,y=1cm,font=\scriptsize,
  box/.style={blk=#1,text width=2.75cm,minimum height=1.0cm}]
\node[blk,minimum width=1.5cm,minimum height=1.55cm] (img) at (0.6,1.4) {};
\begin{scope}
\clip ($(img.south west)+(0.12,0.12)$) rectangle ($(img.north east)-(0.12,0.12)$);
\fill[cNative!14] ($(img.south west)+(0.12,0.12)$) rectangle ($(img.north east)-(0.12,0.12)$);
\fill[cNative!30] ($(img.south west)+(0.12,0.12)$) rectangle ($(img.east)+(-0.12,-0.45)$);
\fill[cLook!70] ($(img.center)+(-0.42,-0.25)$) rectangle ++(0.14,0.14);
\fill[cLook!70] ($(img.center)+(0.25,-0.1)$) rectangle ++(0.2,0.2);
\fill[cMemory!80] ($(img.center)+(-0.1,0.3)$) rectangle ++(0.32,0.26);
\end{scope}
\node[tag,anchor=north] at (img.south) {image $I$};
\node[box=cNative] (encN) at (3.3,2.75) {native encoding, \num{NativeSize} px\\frozen backbone\\and encoder};
\node[box=cMemory] (encH) at (3.3,0.05) {high-resolution encoding, \num{HiresSize} px\\\textbf{same} frozen backbone and encoder};
\node[box=cNative,text width=3.0cm] (glance) at (7.35,2.75) {\textbf{Glance} (native pass): decode $M^{n}$\\\num{Queries} queries $\rightarrow$ boxes, scores};
\node[box=cNative,text width=3.0cm,fill=white] (policy) at (7.35,1.4) {view policy: \num{Quadrants} coverage tiles + $\le$\num{Hypotheses} hypotheses\\($\num{TriggerLow}\le\text{score}<\num{TriggerHigh}$)};
\node[box=cMemory,text width=3.0cm] (bank) at (7.35,0.05) {\textbf{Fixate} (frame bank): aligned pooling\\every frame read from $M^{h}$, no re-encoding};
\node[box=cMemory,text width=3.0cm,minimum height=1.7cm] (fused) at (11.95,1.4) {fused decode, tied weights\\one softmax over native $\cup$ visible frame samples; gate $\tanh g$\\(\num{AddedParams} new parameters)};
\node[box=cLook,text width=3.35cm] (anchor) at (16.35,0.05) {re-anchoring: each of the \num{Queries} queries continues from its own first-pass box (selected, bounded rule: ablation)};
\node[box=cLook,text width=3.35cm] (second) at (16.35,2.75) {\textbf{Look twice} (second pass):\\same decoder, same memories,\\zero new parameters};
\node[blk,draw=cInk,fill=cInk!6,text width=1.05cm,minimum height=0.8cm] (out) at (19.3,2.75) {final detections};
\draw[flow] (img.east) -- ++(0.3,0) |- (encN.west);
\draw[flow=cMemory] (img.east) -- ++(0.3,0) |- (encH.west);
\draw[flow] (encN.east) -- node[tag,above,pos=.5] {$M^{n}$} (glance.west);
\draw[flow=cMemory] (encH.east) -- node[tag,above,pos=.5] {$M^{h}$} (bank.west);
\draw[flow] (glance.south) -- node[sgnode,pos=.5] {sg} (policy.north);
\draw[flow] (policy.south) -- node[tag,right,pos=.5] {frames} (bank.north);
\draw[flow] (glance.east) -- ++(0.45,0) |- ($(fused.west)+(0,0.5)$);
\node[tag,anchor=south east] at ($(fused.west)+(-0.05,0.52)$) {native queries, $M^{n}$};
\draw[flow=cMemory] (bank.east) -- ++(0.45,0) |- ($(fused.west)+(0,-0.5)$);
\node[tag,anchor=north east] at ($(fused.west)+(-0.05,-0.52)$) {frame samples};
\draw[flow=cLook] ($(fused.east)+(0,-0.5)$) -- ++(0.45,0) |- (anchor.west);
\node[sgnode] at ($(fused.east)+(0.45,-0.95)$) {sg};
\node[tag,anchor=north east] at ($(anchor.west)+(-0.05,-0.07)$) {first-pass boxes};
\draw[flow=cLook] (anchor.north) -- node[tag,right,pos=.5] {re-anchored references} (second.south);
\draw[flow=cMemory,dashed] ($(fused.east)+(0,0.5)$) -- ++(0.45,0) |- (second.west);
\node[tag,anchor=south east] at ($(second.west)+(-0.05,0.05)$) {same $M^{n}$, $M^{h}$, frames};
\draw[flow=cInk] (second.east) -- (out.west);
\node[lossnode] at ($(glance.north east)+(-0.14,-0.02)$) {$\mathcal{L}_{n}$};
\node[lossnode] at ($(fused.north east)+(-0.14,-0.02)$) {$\mathcal{L}_{1}$};
\node[lossnode] at ($(second.north east)+(-0.14,-0.02)$) {$\mathcal{L}_{2}$};
\node[tag,anchor=north west,text=cInk,text width=20.2cm] at (-0.2,-0.6) {\tikz[baseline=-0.5ex]\fill[cNative!8,draw=cNative,line width=.5pt] (0,-0.1) rectangle (0.3,0.1); official DEIMv2 modules, unchanged\quad \tikz[baseline=-0.5ex]\fill[cMemory!8,draw=cMemory,line width=.5pt] (0,-0.1) rectangle (0.3,0.1); added: shared memory, frame bank, tied fusion (\num{AddedParams} parameters)\quad \tikz[baseline=-0.5ex]\fill[cLook!8,draw=cLook,line width=.5pt] (0,-0.1) rectangle (0.3,0.1); added: second pass from own boxes (no parameters)\\[1pt]One weight set: \num{NativeParams} official + \num{AddedParams} fusion parameters; frozen backbone and encoder; decoder fine-tuned with $\mathcal{L}_{n}+\mathcal{L}_{1}+\mathcal{L}_{2}$ (one detection loss per decode); ``sg'' = stop-gradient; only the second decode is output.};
\end{tikzpicture}}
\caption{\textbf{\method with one weight set.} The frozen backbone and encoder encode the image twice: at the native \num{NativeSize} pixels for the first pass and at \num{HiresSize} pixels into a shared memory $M^{h}$. The native predictions select frames; every frame is pooled from $M^{h}$, never re-encoded. A fused decode reads native and frame samples through one tied, visibility-masked deformable attention, the only new parameters. The detector's own first-pass boxes then re-anchor the \num{Queries} query references and the same decoder runs once more over the same memories: the second pass, with no parameters of its own. Block-level detail in Figs.~\xs{fig:detaila} and~\xs{fig:detailb} of the supplement.}
\label{fig:architecture}
\end{figure*}
\method turns the findings of Sec.~\ref{sec:analysis} into one detector with one weight set (Fig.~\ref{fig:architecture}). Let $B$, $E$ and $D$ be the backbone, encoder and decoder of the official model and $R_s$ its square resize to $s$ pixels. $B$ and $E$ stay frozen; $D$ is fine-tuned and shared by every decode; one small fusion module is the only addition. Inference has three steps: a native pass that decides where to look (\emph{glance}), a fused pass that reads the shared high-resolution memory inside the chosen frames (\emph{fixate}), and a second fused pass anchored on the boxes of the first (\emph{look twice}).

\subsection{The native pass decides where to look}
The cheapest estimate of where detail is needed is the detector's own first answer. The native pass is the official computation, $M^{n}=E(B(R_{\num{NativeSize}}(I)))$ followed by a decode of the \num{Queries} selected queries; at initialization it is the official detector. Its output selects the frames through a fixed, parameter-free policy: \num{Quadrants} coverage tiles that partition the image, plus up to \num{Hypotheses} hypothesis frames centred on predictions whose maximum class score falls in $[\num{TriggerLow},\num{TriggerHigh})$, taken in score order. A hypothesis frame is a rectangle of \num{CropFactor}$\times$ the predicted box, at least \num{CropMin} pixels on a side, clipped to the image (supplement). The band is a fixed heuristic, not an uncertainty estimate; on the first \num{FrameImages} val2017 images the policy yields \num{FramesMean} frames per image, each covering \num{MeanFrameAreaPercent}\% of it.

\subsection{Looking closer: one memory for every frame}
A frame should cost a lookup, not an encoder pass, and every frame should read the same memory: the same frozen backbone and encoder process the original image once more at \num{HiresSize} pixels, $M^{h}=E(B(R_{\num{HiresSize}}(I)))$, and a frame $f=(o_f,s_f)$, with origin $o_f$ and size $s_f$ in normalized coordinates, is \emph{read} from $M^{h}$ by aligned RoI pooling, every pyramid level resampled onto a native-sized grid with one bilinear sample per output token, so frame outputs keep the native grid shapes.

The decoder reads native and frame samples with one attention. For a query with content $q$ and reference box $(c,w)$, the native deformable attention~\cite{deformable} predicts sampling offsets and logits over $M^{n}$ as in the official model. A foveal head, tied across frames so that the number of frames never changes the parameter count, predicts offsets and logits for sampling points inside each frame. A global point $p$ maps into frame $f$ as
\begin{equation}
 u_f(p)=(p-o_f)\oslash s_f ,
\end{equation}
and the sample is \emph{visible} only if the frame exists for this image and $u_f(p)\in[0,1]^2$. Invisible logits are masked to $-\infty$, and the native and visible frame logits are normalized under a single softmax: evidence competes on equal terms wherever a frame exists, and the attention reverts to the native one wherever none does. With $A_n(q)$ the native output and $A_j(q)$ the joint output, each layer returns
\begin{equation}
 A(q)=A_n(q)+\tanh(g)\,\bigl(A_j(q)-A_n(q)\bigr),
 \label{eq:fusion}
\end{equation}
with a scalar gate $g$ initialized at zero, so the fused decoder equals the official decoder at initialization and opens the frames during training. The fusion module (the foveal heads and the gates) adds \num{AddedParams} parameters, \num{ParameterIncrease}\% of the detector.

\subsection{Looking again: a second pass from the model's own boxes}
The best geometry a deployed detector can obtain without privileged input is its own first answer, and Sec.~\ref{sec:analysis} showed that even a frozen decoder profits from it. The second pass applies that finding with no new parameters (Fig.~\xs{fig:relook} of the supplement): the detached boxes of the first fused decode become the references of the same \num{Queries} queries, each continuing from its own box; the query contents are reset to their native-selected values; and the same decoder runs once more over the same two memories and the same pooled frames. Nothing is re-encoded, re-planned, merged or carried over: no hidden state crosses between the passes, denoising queries and auxiliary heads are untouched, and the second pass's output is the detector's. The pass is a pure test-time computation of the trained weights, which Sec.~\ref{sec:inference} switches off to measure what it contributes.

Our original design used a \emph{selected} rule instead, transporting references within bounds toward thresholded, suppressed first-pass boxes assigned by IoU (supplement). The plain rule is never less accurate wherever both were trained, every Femto recipe and Atto (Sec.~\ref{sec:inference}), so the plain rule is the method and the selected rule an ablation.

\subsection{Training}
\label{sec:training}
We start from the official pretrained weights and fine-tune the decoder and the fusion module on COCO train2017 with the backbone and encoder frozen. Every decode is supervised with the full official detection criterion, $\mathcal{L}=\mathcal{L}_{n}+\mathcal{L}_{1}+\mathcal{L}_{2}$ for the native pass, the first fused pass and the second pass. Frame selection and re-anchoring are detached, so each decode receives its own gradient; the memory-only ablation drops $\mathcal{L}_{2}$ and the second pass. The headline recipe uses batch \num{Batch} for \num{Steps} updates; the other recipes differ only in batch size and update count (supplement).

\section{Experiments}
\label{sec:experiments}
\paragraph{Protocol.}
We fine-tune on the \num{TrainImages} images of COCO train2017~\cite{coco} and report standard bounding-box AP on the \num{ValImages} images of COCO val2017 with the standard evaluator, the official native-size preprocessing and postprocessing, both TF32 flags off, and fixed final EMA weights without checkpoint selection, as RT-DETR, D-FINE and DEIMv2 do~\cite{rtdetr,dfine,deimv2}. \method keeps the official \num{NativeSize}-pixel native path, adds the \num{HiresSize}-pixel encoding, and is scored on the official top-\num{TopDetections} output. Every paired comparison reports \num{Confidence}\% intervals from \num{BootstrapReplicates} paired image-bootstrap resamples on two resample seeds; they measure the image-sampling uncertainty of fixed prediction pairs (uncorrected for multiplicity), not training variance, which independent seeds address. COCO val2017 also guided the exploratory design decisions, so every comparison is exploratory rather than a confirmation on an untouched split.

\subsection{Main result}
\MainResultsTable
Table~\ref{tab:main} gives the main result. \method raises DEIMv2-Femto from \num{NativeAP} to \num{PlainOwnHeadMeanAP} AP on average over four training seeds (\num{PlainOwnHeadAP} to \num{PlainOwnHeadDAP}; \num{PlainOwnHeadMeanVsNativeAP}, every seed's intervals above zero on both resample seeds) with \num{ParameterIncrease}\% more parameters and no teacher. The gain lands where the reach analysis predicts it: for seed A, small-object AP rises from \num{NativeAP_small} to \num{PlainOwnHeadAP_small} (\num{PlainOwnHeadVsNativeS}, a \num{PlainSmallRelativeGain}\% relative increase), medium-object AP by \num{PlainOwnHeadVsNativeM} and large-object AP by \num{PlainOwnHeadVsNativeL} (Fig.~\xs{fig:buckets} of the supplement). The shared memory accounts for most of it (\num{SharedHeadMeanAP} AP over its four seeds); the second pass adds \num{PlainOwnHeadMeanVsSharedHeadMean}.

Pixel crops are our earlier designs with the same fusion module and every crop encoded separately (all of them in Table~\xs{tab:mainfull} of the supplement). Trained at the headline recipe itself, the independent-crop design reaches \num{PixelHeadAP} AP, \num{PixelHeadVsSharedAbs} below the shared memory alone and \num{PixelHeadVsPlainAbs} below \method, every interval below zero, with the loss concentrated on medium objects; the recipe lifts that design by \num{PixelHeadVsPixelShort}, about as much as the memory (\num{SharedHeadLift}), so the gap is not a schedule effect. The composite crop policy, trained at half the headline exposure, shows no resolved difference to the selected-rule checkpoint (\num{SelfVsPixelCompositeAP}, intervals spanning zero; seed B reaches \num{PixelCompositeRepAP} AP). At an equal recipe the shared memory is therefore both cheaper, one encoding in place of up to \num{Hypotheses} crops, and more accurate. \method is \num{PlainOwnHeadVsSelfHead} AP above the selected-rule checkpoint by point value.

\subsection{The second pass is an inference-time gain}
\label{sec:inference}
\WeightsPassesTable
A second decode could help by changing what the weights learn or by computing something at inference; exporting the same trained weights with the second pass off and on separates the two (Table~\ref{tab:weightspasses}). Disabling the pass costs the method \num{PassPlainReplayLoss} AP, both intervals above zero, with \num{PlainPassGainS}/\num{PlainPassGainM}/\num{PlainPassGainL} of it in small/medium/large objects; the selected-rule weights lose \num{PassSmallReplayLoss} and \num{PassLargeReplayLoss} at batch \num{SmallBatch} and \num{Batch} (supplement). The single-pass output of the trained weights differs from the separately trained memory-only model of the same recipe and seed by \num{PassPlainFirstPassDelta} AP for the method and by \num{PassSmallFirstPassDeltaA} and \num{PassLargeFirstPassDeltaA} for the selected rule, every interval spanning zero. Joint training improved no first pass; it made the second pass worth taking.

Does the gain survive retraining? Table~\xs{tab:plainpairs} of the supplement lists eleven matched pairs, \method minus its memory-only counterpart at identical recipe and seed: four seeds at the \num{ShortSteps}-update recipe, three at \num{Steps} updates and four at the headline recipe. The differences range from \num{PlainOwnEVsSharedShortSeedE} to \num{PlainOwnLongBVsSharedLongRep} AP, and every one of the twenty-two intervals lies above zero. The four headline trainings lie within \num{PlainOwnHeadSpread} AP of each other (every paired interval between them spanning zero).

\paragraph{Refining a selected subset of the queries does not beat refining all of them.}
Our first design selected and transported the references (Sec.~\ref{sec:method}); the plain rule, trained as its control, turned out to be the better method. At \num{PlainOwnSteps} updates and batch \num{PlainOwnBatch}, five plain seeds against five selected seeds give thirteen seed pairings from \num{PlainOwnEVsSelfShortSeedD} to \num{PlainOwnVsSelfShort} AP in the plain rule's favour, four with both intervals above zero and none below (scores in the supplement). At \num{Steps} updates three plain seeds are \num{PlainOwnLongCVsSelfLongSeedC} to \num{PlainOwnLongBVsSelfLongRep} AP above the selected seeds in five pairings (seven of ten intervals above zero); at the headline recipe the four plain seeds are \num{PlainOwnHeadVsSelfHeadRep} to \num{PlainOwnHeadCVsSelfHeadSeedC} AP above the three selected seeds in ten pairings (seed D against the selected seed A only), four of the twenty intervals above zero, sixteen spanning it and none below. Swapping the rules at inference on the same weights tells the same story: selected-trained weights decoded with the plain rule gain \num{SwapSelPlainVsOwn} AP (intervals spanning zero), and plain-trained weights decoded with the selected rule lose \num{SwapPlainSelVsOwnAbs} (intervals below zero). The selection machinery carries none of the gain, costs \num{LatSelectedMinusPlainB1} ms more at batch one (Sec.~\ref{sec:cost}), and has three hyperparameters the plain rule lacks; its own matched pairs are in the supplement.

\paragraph{Transfer across model sizes.}
On DEIMv2-Atto under the headline recipe (memory at twice its \num{AttoOfficialSize}-pixel input), three seeds per configuration, the shared memory alone gains \num{AttoMemoryVsNative}/\num{AttoMemoryBVsNative}/\num{AttoMemoryCVsNative} AP over the official Atto, the selected second pass \num{AttoSelfVsNative}/\num{AttoSelfBVsNative}/\num{AttoSelfCVsNative} and the plain second pass \num{AttoPlainVsNative}/\num{AttoPlainBVsNative}/\num{AttoPlainCVsNative}, every interval above zero; the order found at Femto repeats, the plain pass \num{AttoPlainCVsMemoryB} to \num{AttoPlainVsMemoryC} AP above the memory in nine seed pairings (every interval above zero) and \num{AttoPlainCVsSelectedB} to \num{AttoPlainVsSelectedA} above the selected rule (sixteen of eighteen intervals above zero, none below). On DEIMv2-Pico (memory at twice \num{PicoOfficialSize} pixels), three seeds per configuration, the memory alone gains \num{PicoHeadMemoryVsNative}/\num{PicoHeadMemoryBVsNative}/\num{PicoHeadMemoryCVsNative} AP over the official Pico and the plain second pass \num{PicoHeadPlainVsNative}/\num{PicoHeadPlainBVsNative}/\num{PicoHeadPlainCVsNative}, adding \num{PicoHeadPlainVsMemory}/\num{PicoHeadPlainBVsMemory}/\num{PicoHeadPlainCVsMemory} over the memory of the same seed; every interval against the official Pico lies above zero, and the pass's own increment has both intervals above zero at seed A and one of the two at seeds B and C (two further recipes agree; supplement). On DEIMv2-S, the largest size we trained (\num{SOfficialSize}-pixel input), two trainings at the \num{STransferSteps}-update recipe gain \num{SMemoryVsNative}/\num{SMemoryBVsNative} AP with the memory alone and \num{SPlainVsNative}/\num{SPlainBVsNative} with the plain second pass (\num{SPlainVsMemory}/\num{SPlainBVsMemory} over the memory of the same seed), every interval above zero; the memory's gain is smallest at this size, which starts from the largest input. An interim coverage test on \num{RfDatasets} of \num{RfPreregistered} pre-registered RF20-VL datasets~\cite{rfdetr,roboflow100vl}, one seed each, shows the same ordering of the three configurations in the mean (supplement).

\subsection{What the second pass changes}
\label{sec:mechanism}
Over all \num{MechanismImages} val2017 images, without annotations (supplement), the second pass of the headline weights creates \num{Churnsmallnew_unmatched} small boxes above score \num{DisplayThreshold} with no same-class match (IoU $>\num{MatchIoU}$) in the single-pass output and loses \num{Churnsmalllost_unmatched}, lifts \num{Churnsmallappeared_above_threshold} matched small boxes across that score and drops \num{Churnsmalldisappeared_below_threshold}, and moves matched boxes by a median of \num{MatchedMotionMedianPx} pixels. The pass mostly promotes and demotes borderline detections and rarely relocates a box; Fig.~\ref{fig:teaser} shows the two images that change most under a declared rule.

\subsection{Where the gain lives}
\label{sec:screens}
\TinyTable  %
\CostTable
Table~\xs{tab:screens} of the supplement changes one design decision at a time at the \num{ShortSteps}-update recipe. Unfreezing the encoder with the decoder changes the plain pass by \num{ScreenDecEncVsPlain} AP and unfreezing the whole network at a tenth of the learning rate by \num{ScreenFullVsPlain}, both intervals spanning zero, and the memory-only model with the encoder unfrozen is \num{ScreenDecEncMemoryVsMemory} from the frozen one (spanning zero); a second seed repeats all three (\num{ScreenDecEncBVsPlain}, \num{ScreenFullBVsPlain}, \num{ScreenDecEncMemoryBVsMemory}, every interval spanning zero). The frozen features do not limit the gain. The decoder does: with \num{ScreenQueries} queries in place of \num{Queries} the plain pass loses \num{ScreenQueriesVsPlainAbs} AP (intervals below zero), \num{ScreenLayersTwoLayers} decoder layers applied \num{ScreenLayersTwoRepeats} times lose \num{ScreenLayersTwoVsPlainAbs}, and \num{ScreenLayersOneLayers} layer applied \num{ScreenLayersOneRepeats} times loses \num{ScreenLayersOneVsPlainAbs} and falls below the official detector, so the second pass is no substitute for depth. The gain is a decoder-side effect on frozen features, and it needs the whole decoder.

\paragraph{What did not help.}
Table~\xs{tab:negatives} of the supplement keeps every intervention that failed, with its matched comparator: selecting the queries from the high-resolution memory instead of the native one changes AP by \num{NegativeF6_H150Delta}, and refreshing the query contents at the re-anchored references destroys the second pass (\num{NegativeF7bDelta} AP relative to \method), so the native contents must be kept and the reference move alone carries the gain; query distillation from a larger model, localization self-distillation, size-balanced query selection, trainable feature paths and a learned view allocator do not improve on their comparators.

\subsection{A tiny-object detector}
\label{sec:tiny}
The reach limit should bind hardest where objects are smallest. We therefore gave the shared memory, read through the same frames, to Dome-DETR-S~\cite{domedetr}, a tiny-object detector of the D-FINE lineage~\cite{dfine}, fine-tuned on VisDrone-DET 2019~\cite{visdrone,visdronedet2019} with its backbone and encoder frozen and scored with the authors' evaluator on test-dev (Table~\ref{tab:tiny}). Against a matched control trained with the identical recipe, which lands within \num{DomeNativeAVsReleasedAbs} and \num{DomeNativeBVsReleasedAbs} AP of the released weights, the memory adds \num{DomeMemoryAVsControl} and \num{DomeMemoryBVsControl} AP on two training seeds (\num{DomeMemoryAVsReleased} and \num{DomeMemoryBVsReleased} over the released weights), every interval above zero. The gain is largest on the two smallest size buckets (AI-TOD-style~\cite{aitod}, Table~\ref{tab:tiny}): \num{DomeMemoryAVsControlVt}/\num{DomeMemoryBVsControlVt} AP on very tiny objects, \num{DomeMemoryAVsControlT}/\num{DomeMemoryBVsControlT} on tiny, \num{DomeMemoryAVsControlSm}/\num{DomeMemoryBVsControlSm} on small and \num{DomeMemoryAVsControlMd}/\num{DomeMemoryBVsControlMd} on medium ones, every interval above zero at both seeds. The gain is bought with computation: with the memory, Dome-DETR-S runs \num{DomeMemoryGmac} GMACs per image against \num{DomeNativeGmac} for the control, \num{DomeCostRatio}$\times$ a native forward and \num{DomeVsLargeRatio}$\times$ the \num{DomeLargeGmac} GMACs of Dome-DETR-L, and the gains above stand next to that cost, not at an L-class budget. On test-dev the full method, the memory with the plain second pass, adds \num{DomeTdPlainAVsMemory} and \num{DomeTdPlainBVsMemory} AP over the memory of the same seed, both resample intervals above zero on each seed, which is \num{DomeTdPassShareA}\% and \num{DomeTdPassShareB}\% of the memory's own gain for \num{DomePassExtraPct}\% more compute; it stands \num{DomeTdPlainAVsControl} and \num{DomeTdPlainBVsControl} AP above the matched control and \num{DomeTdPlainAVsReleased} and \num{DomeTdPlainBVsReleased} above the released weights, every bucket interval above zero against both (Table~\xs{tab:tinybuckets} of the supplement). By bucket, the pass is confirmed on small objects on both seeds and on medium ones on seed A, while its very tiny and tiny intervals span zero. The memory is the main effect and the pass a small, consistent addition; the val split agrees on both gains (Table~\xs{tab:tinyval} of the supplement).

\section{What it costs}
\label{sec:cost}
\method spends computation, not parameters: \num{Params} weights against \num{NativeParams}, but \num{EncoderPasses} encodings and \num{DecoderPasses} decoder calls per image. In one session on one idle GPU (Table~\ref{tab:cost}), batch-one latency rises from \num{LatFemtoB1} ms for the official Femto to \num{LatMemoryB1} ms for the memory-only model, \num{LatPlainB1} ms for the plain second pass and \num{LatSelectedB1} ms for the selected rule; batched time per image rises from \num{LatFemtoB32} to \num{LatMemoryB32}, \num{LatPlainB32} and \num{LatSelectedB32} ms. The second pass is one more decoder call over memories that are already encoded: the plain rule adds \num{LatPlainMinusMemoryB1} ms at batch one and \num{LatPlainMinusMemoryB32} ms per image at batch \num{TimingBatch}, for a batched cost of \num{LatPlainB32Ratio}$\times$ the official detector. The official Pico and S run at \num{LatPicoB1} and \num{LatLargeB1} ms at batch one with higher AP and dominate \method on the latency--accuracy frontier (Fig.~\xs{fig:frontier} of the supplement): \method is a fixed-weight trade of compute for accuracy, complementary to backbone scaling, not a new real-time frontier.

Three controls locate the cost where it pays. The independent pixel-crop design encodes every crop separately, \num{BbCrops} backbone passes per image against \num{BbMemory} for the shared memory; the plain pass needs \num{GflCropsSavedPct}\% fewer partial GFLOPs, runs \num{LatPlainMinusCropsB1} ms slower at batch one and \num{LatCropsMinusPlainB32} ms per image faster at batch \num{TimingBatch}, and at an equal recipe is \num{PixelHeadVsPlainAbs} AP more accurate than the crops; the memory alone is \num{PixelHeadVsSharedAbs} AP more accurate than the crops and \num{LatCropsMinusMemoryB1} ms faster at batch one (Tables~\ref{tab:main} and~\ref{tab:cost}). A larger memory does not substitute for the second pass: at three times the native resolution it costs \num{AreaPassesThree} native-area units of encoder input against \num{AreaPassesTwo}, scores below the \num{HiresSize}-pixel memory on three trainings, and lies \num{HiresThreeCVsPlainAbs} AP below the plain second pass over that memory, every interval below zero (Table~\xs{tab:memscale} of the supplement); with the pass added to it, it stays \num{ScreenHiresThreeVsPlainAbs} below (Table~\xs{tab:screens} of the supplement). Nor does a smaller memory substitute for the whole one: encoding only up to \num{LazyFourK} windows of \num{LazyWindowPx} pixels around the first pass's own small boxes halves the encoded area and keeps \num{LazyFourGainPct}\% of the plain second pass's gain, but no window budget reaches the full memory on two training seeds or at the headline recipe, where four and eight windows reach \num{LazyFourHeadAP} and \num{LazyEightHeadAP} AP, every interval below the memory and the method (supplement); and windows save less time than area, \num{GflLazyFourSavedPct}\% of the partial GFLOPs but only \num{LatLazyFourSavedB1Pct}\% of the batch-one latency and \num{LatLazyFourSavedB32Pct}\% of the batched time, because each is a separate small backbone call. The memory earns its area, and the second pass earns its call.

\section{Limitations and conclusion}
\label{sec:conclusion}
\paragraph{Limitations.}
The full recipe is demonstrated on DEIMv2-Femto; the memory and the plain pass transfer to Atto, Pico and S, the last with two seeds at a short recipe and the smallest gain, so the reach limit shrinks as the input grows. A coverage test on \num{RfDatasets} of \num{RfPreregistered} pre-registered RF20-VL datasets is incomplete (supplement). Every comparison is exploratory on COCO val2017 rather than confirmed on an untouched split. A side test of the Femto on VisDrone-DET at its native raster sits at that benchmark's noise floor, where the second pass is seed-unstable (supplement); the tiny-object detector of Sec.~\ref{sec:tiny} gains in every bucket there, at \num{DomeCostRatio}$\times$ its native forward.

\paragraph{Conclusion.}
A compact detection transformer loses accuracy not only because it is small but because its queries cannot reach the evidence they need: the memory is too coarse and the references sit in the wrong place. \method lets the detector extend its own reach, with one more encoding into a shared high-resolution memory read through self-selected frames and one more decode from its own first answer, with nearly the same weights. The gains hold across sizes, seeds and recipes and carry to a tiny-object detector, the second pass earns its keep at inference, and its simplest form is its best. What a detector can reach is a design variable, and a cheap one to change.

{
    \small
    \bibliographystyle{ieeenat_fullname}
    \bibliography{main}
}

\clearpage
\onecolumn
\setcounter{section}{0}
\setcounter{table}{0}
\setcounter{figure}{0}
\setcounter{equation}{0}
\renewcommand{\thesection}{\Alph{section}}
\renewcommand{\thetable}{S\arabic{table}}
\renewcommand{\thefigure}{S\arabic{figure}}
\renewcommand{\theequation}{S\arabic{equation}}
\makeatletter
\@namedef{theHsection}{supp.\arabic{section}}
\@namedef{theHtable}{supp.\arabic{table}}
\@namedef{theHfigure}{supp.\arabic{figure}}
\@namedef{theHequation}{supp.\arabic{equation}}
\makeatother
\setcounter{topnumber}{4}
\setcounter{totalnumber}{6}
\renewcommand{\topfraction}{0.92}
\renewcommand{\textfraction}{0.05}
\renewcommand{\floatpagefraction}{0.75}
\let\plainsection\section
\renewcommand{\section}{\FloatBarrier\plainsection}
\let\plainsubsection\subsection
\renewcommand{\subsection}{\FloatBarrier\plainsubsection}
\makeatletter\global\@topnum\z@\makeatother
\begin{center}
    {\Large\bfseries\thetitle\par}
    \vspace{0.5em}
    {\large Supplementary Material\par}
    \vspace{1em}
\end{center}
\section{Implementation details}
\label{sec:supp}
This supplement specifies the computation, the training and the comparison settings, and it holds the evidence behind every claim of the main text (Table~\ref{tab:claimmap}). Every number in the paper, every table and every plot source is generated from one sealed registry of exported scores, paired bootstrap summaries and timing manifests; a checker re-verifies every source hash and value and regenerates every artifact byte for byte without model inference and without reading any annotation file. Three names recur. The \emph{plain rule} is the method's second pass: every query continues from its own first-pass box. The \emph{selected rule} is the ablation that selects, assigns and transports references within bounds (Sec.~\ref{sec:suppselected}). \emph{Memory only} is the same training without the second pass. Seeds A to E name training seeds, and resample seeds 1 and 2 the two bootstrap draws (Sec.~\ref{sec:suppseeds}). 
\begin{table}[htp]
\centering\scriptsize\setlength{\tabcolsep}{3pt}
\caption{\textbf{Where each claim of the paper is supported.} The main-text location, the claim, and the tables, figures and sections of this supplement that carry its evidence.}
\label{tab:claimmap}
\begin{tabular}{p{1.3cm}p{5.0cm}p{7.9cm}}
\toprule
Main paper & Claim & Evidence \\
\midrule
Sec.~\xm{sec:analysis} & Reading the native memory more carefully recovers nothing & Tables~\ref{tab:source} and~\ref{tab:controls}; Fig.~\xm{fig:analysis}a of the main paper; Sec.~\ref{sec:suppsource} \\
Sec.~\xm{sec:analysis} & Enlarging the whole input trades large objects for small ones & Tables~\ref{tab:uniform} and~\ref{tab:uniformpairs}; Sec.~\ref{sec:suppuniform} \\
Sec.~\xm{sec:analysis} & One more encoding, read through frames, recovers most of the deficit & Tables~\ref{tab:schedule} and~\ref{tab:fullpairs}; Sec.~\ref{sec:suppseeds} \\
Sec.~\xm{sec:analysis} & Placement matters most, and the detector can supply geometry itself & Tables~\ref{tab:oracle} and~\ref{tab:fixedself}; Sec.~\ref{sec:supporacle} \\
Sec.~\xm{sec:method} & Architecture, frame geometry, the selected rule, training, evaluation & Figs.~\ref{fig:detaila}, \ref{fig:detailb} and~\ref{fig:relook}; Tables~\ref{tab:budget} and~\ref{tab:precision}; Secs.~\ref{sec:suppdetail} to~\ref{sec:suppeval} \\
Sec.~\xm{sec:experiments} & Main result on four seeds; pixel crops at an equal recipe & Tables~\ref{tab:mainfull} and~\ref{tab:pixelhead}; Fig.~\ref{fig:buckets} \\
Sec.~\xm{sec:inference} & The second pass is an inference-time gain & Tables~\ref{tab:passpairs} and~\ref{tab:overrides}; Sec.~\ref{sec:supppass} \\
Sec.~\xm{sec:inference} & The gain survives retraining & Tables~\ref{tab:plainpairs} and~\ref{tab:selfpairs} \\
Sec.~\xm{sec:inference} & Refining all queries beats refining a selected subset & Tables~\ref{tab:plainown} to~\ref{tab:plainownpairslong} and~\ref{tab:overrides}; Sec.~\ref{sec:suppplain} \\
Sec.~\xm{sec:inference} & Transfer to Atto, Pico and S; side tests outside COCO & Tables~\ref{tab:atto} to~\ref{tab:spairs}, \ref{tab:visdrone} and~\ref{tab:rf20}; Sec.~\ref{sec:supppico} \\
Sec.~\xm{sec:mechanism} & What the second pass changes & Table~\ref{tab:mechanism}; Figs.~\ref{fig:examplesa} and~\ref{fig:examplesb}; Sec.~\ref{sec:predictionviews} \\
Sec.~\xm{sec:screens} & Where the gain lives, and what did not help & Tables~\ref{tab:screens} and~\ref{tab:negatives}; Secs.~\ref{sec:suppscreens} and~\ref{sec:suppnegatives} \\
Sec.~\xm{sec:tiny} & A tiny-object detector & Tables~\ref{tab:tinyval} and~\ref{tab:tinybuckets} \\
Sec.~\xm{sec:cost} & What it costs; a larger, a separately encoded and a smaller memory & Tables~\ref{tab:costfull} to~\ref{tab:costmaxq}, \ref{tab:memscale}, \ref{tab:lazy} and~\ref{tab:lazypairs}; Fig.~\ref{fig:frontier}; Secs.~\ref{sec:suppeconomy} and~\ref{sec:suppcost} \\
\bottomrule
\end{tabular}
\end{table}

\subsection{The architecture block by block}
\label{sec:suppdetail}
\begin{figure*}[p]
\centering
\resizebox{\textwidth}{!}{\begin{tikzpicture}[x=1cm,y=1cm,font=\scriptsize,
  panel/.style={draw=cMute!35,fill=cMute!4,rounded corners=4pt,line width=.4pt},
  ptitle/.style={font=\small\bfseries,text=cInk,anchor=north west},
  sub/.style={font=\scriptsize\itshape,text=cMute,anchor=north west},
  frz/.style={blk=cNative,densely dashed,text width=#1},
  ftn/.style={blk=cNative,text width=#1},
  new/.style={blk=cMemory,text width=#1},
  look/.style={blk=cLook,text width=#1},
  op/.style={draw=cInk!60,fill=white,rounded corners=1.5pt,line width=.5pt,align=center,font=\scriptsize,inner sep=2.5pt,text=cInk,text width=#1},
  op/.default=1.9cm,
  tens/.style={font=\tiny,text=cInk,align=center},
  note/.style={font=\tiny,text=cMute,align=left},
  srcline/.style={font=\tiny,text=cMute,anchor=south west},
  lossnode/.style={draw=cLook,fill=white,circle,inner sep=1pt,font=\tiny,line width=.5pt,text=cLook},
  sgnode/.style={font=\tiny,text=cMute,fill=white,inner sep=1pt},
  pics/memgrid/.style n args={2}{code={\draw[cNative!70,fill=cNative!10,line width=.4pt] (0,0) rectangle (#1,#1);
    \foreach \i in {1,...,\numexpr#2-1\relax}{\draw[cNative!35,line width=.15pt] (\i*#1/#2,0) -- (\i*#1/#2,#1); \draw[cNative!35,line width=.15pt] (0,\i*#1/#2) -- (#1,\i*#1/#2);}}},
  pics/hgrid/.style n args={2}{code={\draw[cMemory!80,fill=cMemory!10,line width=.4pt] (0,0) rectangle (#1,#1);
    \foreach \i in {1,...,\numexpr#2-1\relax}{\draw[cMemory!35,line width=.15pt] (\i*#1/#2,0) -- (\i*#1/#2,#1); \draw[cMemory!35,line width=.15pt] (0,\i*#1/#2) -- (#1,\i*#1/#2);}}},
]
\path[panel] (0,19.4) rectangle (20,25.2);
\node[ptitle] at (0.15,25.12) {(a) Two encodings with one frozen backbone and encoder};
\node[sub] at (0.15,24.68) {the official DEIMv2-Femto feature path, run twice per image with the same weights};
\node[blk,minimum width=1.5cm,minimum height=1.5cm] (img) at (1.2,22.1) {};
\begin{scope}\clip ($(img.south west)+(0.1,0.1)$) rectangle ($(img.north east)-(0.1,0.1)$);
\fill[cNative!14] ($(img.south west)+(0.1,0.1)$) rectangle ($(img.north east)-(0.1,0.1)$);
\fill[cNative!30] ($(img.south west)+(0.1,0.1)$) rectangle ($(img.east)+(-0.1,-0.45)$);
\fill[cLook!70] ($(img.center)+(-0.42,-0.25)$) rectangle ++(0.14,0.14);\fill[cLook!70] ($(img.center)+(0.25,-0.1)$) rectangle ++(0.2,0.2);\fill[cMemory!80] ($(img.center)+(-0.1,0.3)$) rectangle ++(0.32,0.26);\end{scope}
\node[tag,anchor=north] at (img.south) {image $I$};
\node[op=1.25cm] (rsN) at (3.45,23.25) {resize\\\num{NativeSize}$\times$\num{NativeSize}};
\node[op=1.25cm] (rsH) at (3.45,20.95) {resize\\\num{HiresSize}$\times$\num{HiresSize}};
\draw[flow] (img.east) -- ++(0.3,0) |- (rsN.west);
\draw[flow=cMemory] (img.east) -- ++(0.3,0) |- (rsH.west);
\node[frz=2.9cm] (bb) at (6.35,22.1) {\textbf{HGNetv2-Femto backbone}\\[1pt]stem (strided convolutions)\\stage 1\\stage 2, $/2$\\stage 3, $/2$, light blocks\\[1pt]\textit{out: one \num{BackboneOutChannels}-channel map at stride \num{StrideA}}\\[1pt]{\tiny\num{BackboneParams} parameters, frozen}};
\draw[flow] (rsN.east) -- (bb.west |- rsN);
\draw[flow=cMemory] (rsH.east) -- (bb.west |- rsH);
\node[frz=3.1cm] (enc) at (10.2,22.1) {\textbf{LiteEncoder}\\[1pt]$1\!\times\!1$ projection to \num{HiddenDim} channels\\average-pool $/2$ + global-pool fusion\\FPN block (upsample, add)\\PAN block (downsample, add)\\[1pt]\textit{out: two levels, strides \num{StrideA} and \num{StrideB}}\\[1pt]{\tiny\num{EncoderParams} parameters, frozen}};
\draw[flow] (bb.east |- rsN) -- (enc.west |- rsN);
\draw[flow=cMemory] (bb.east |- rsH) -- (enc.west |- rsH);
\node[tag,anchor=north west,text=cInk,align=left] at (12.3,24.55) {native memory $M^{n}$\\two levels of \num{HiddenDim}-d tokens};
\pic at (12.45,22.55) {memgrid={1.3}{26}};
\node[tens,anchor=north] at (13.1,22.5) {\num{NativeLevelA}$\times$\num{NativeLevelA}};
\pic at (14.1,23.2) {memgrid={0.65}{13}};
\node[tens,anchor=north] at (14.43,23.15) {\num{NativeLevelB}$\times$\num{NativeLevelB}};
\draw[flow] (enc.east |- rsN) -- (12.4,23.25);
\node[tag,anchor=north west,text=cInk,align=left] at (15.7,24.55) {high-resolution memory $M^{h}$\\same levels, $2\times$ finer};
\pic at (15.7,20.1) {hgrid={2.6}{52}};
\node[tens,anchor=north] at (17.0,20.05) {\num{HiresLevelA}$\times$\num{HiresLevelA}};
\pic at (18.5,21.4) {hgrid={1.3}{26}};
\node[tens,anchor=north] at (19.15,21.35) {\num{HiresLevelB}$\times$\num{HiresLevelB}};
\draw[flow=cMemory] (enc.east |- rsH) -- ++(0.35,0) |- (15.65,21.4);
\node[note,anchor=north west,text width=2.9cm] at (12.35,21.75) {$M^{n}$ feeds the native pass (b) and every fused decode (d). $M^{h}$ is never decoded directly; it is read through frames (c). No new encoder exists.};
\path[panel] (0,12.3) rectangle (9.6,18.9);
\node[ptitle] at (0.15,18.82) {(b) Glance, the native pass: the official decoder on $M^{n}$};
\node[sub] at (0.15,18.38) {fine-tuned; the same decoder serves all three decodes};
\node[ftn=3.0cm] (qs) at (1.95,16.85) {\textbf{query selection}\\score head on all $M^{n}$ tokens $\to$ top-\num{Queries}\\content $e_i\!\in\!\mathbb{R}^{\num{HiddenDim}}$, anchor box $b_i$\\reference logits $z_i=\mathrm{logit}(b_i)$};
\node[note,anchor=north west,text width=3.1cm] at (0.3,15.5) {training adds \num{DenoisingQueries} denoising queries behind their own attention mask; they are never destinations};
\node[note,anchor=north west,text width=3.1cm] at (0.3,14.6) {each layer's refined boxes are the next layer's references; the last layer's boxes and scores are the native output};
\node[ftn=4.6cm,minimum height=4.55cm,fill=white] (L3) at (6.85,15.5) {};
\node[ftn=4.6cm,minimum height=4.55cm,fill=white] (L2) at (6.75,15.6) {};
\node[ftn=4.6cm,minimum height=4.55cm] (L1) at (6.65,15.7) {};
\node[font=\scriptsize\bfseries,anchor=north west,text=cInk] at ($(L1.north west)+(0.12,-0.06)$) {decoder layer $\times$\num{DecoderLayers}};
\node[op=4.0cm] (sa) at (6.65,17.3) {self-attention over the \num{Queries} queries (\num{Heads} heads)};
\node[op=4.0cm] (ca) at (6.65,16.3) {deformable cross-attention on $M^{n}$: per head \num{PointsA}+\num{PointsB} points around $b_i$ on the two levels};
\node[op=4.0cm] (ffn) at (6.65,15.3) {FFN $\num{HiddenDim}\!\to\!\num{FFNDim}\!\to\!\num{HiddenDim}$};
\node[op=4.0cm] (hd) at (6.65,14.35) {box head (FDR, $\mathrm{reg}_{\max}=\num{RegMax}$) refines $b_i$; class head (\num{NumClasses} classes)};
\draw[flow] (sa.south) -- (ca.north);\draw[flow] (ca.south) -- (ffn.north);\draw[flow] (ffn.south) -- (hd.north);
\draw[flow] (qs.east) -- ++(0.4,0) |- (sa.west);
\node[look=3.0cm,fill=white,draw=cNative] (gout) at (1.95,12.8) {native output: \num{Queries} boxes $\hat b_i$, scores $\hat s_i$};
\draw[flow] (hd.south) |- (gout.east);
\node[lossnode] at ($(gout.north east)+(-0.12,-0.02)$) {$\mathcal{L}_{n}$};
\node[note,anchor=north west,text width=2.5cm] at (6.95,13.25) {decoder: \num{DecoderParams} parameters, fine-tuned, including the \num{AddedParams} new ones of panel (d)};
\path[panel] (9.9,12.3) rectangle (20,18.9);
\node[ptitle] at (10.05,18.82) {(c) Fixate, the frames: view policy and frame bank};
\node[sub] at (10.05,18.38) {parameter-free; built once per image and shared by both fused decodes};
\node[op=3.3cm] (band) at (11.95,16.85) {\textbf{hypothesis frames}: native boxes with $\num{TriggerLow}\le\hat s_i<\num{TriggerHigh}$, ranked by score, deduplicated, at most \num{Hypotheses}; each \num{CropFactor}$\times$ the box, $\ge\num{CropMin}$ px per side, clipped to the image};
\node[op=3.3cm] (tiles) at (11.95,15.0) {\textbf{coverage tiles}: the \num{Quadrants} quadrants};
\node[blk,minimum width=2.4cm,minimum height=1.8cm] (thumb) at (15.0,16.3) {};
\begin{scope}\clip ($(thumb.south west)+(0.08,0.08)$) rectangle ($(thumb.north east)-(0.08,0.08)$);
\fill[cNative!12] ($(thumb.south west)+(0.08,0.08)$) rectangle ($(thumb.north east)-(0.08,0.08)$);
\draw[cFrame,densely dashed,line width=.5pt] (thumb.center) -- (thumb.north) (thumb.center) -- (thumb.south) (thumb.center) -- (thumb.west) (thumb.center) -- (thumb.east);
\draw[cHypo,line width=.6pt] ($(thumb.center)+(-0.85,-0.5)$) rectangle ++(0.6,0.55);\draw[cHypo,line width=.6pt] ($(thumb.center)+(0.05,-0.25)$) rectangle ++(0.65,0.6);\draw[cHypo,line width=.6pt] ($(thumb.center)+(0.4,-0.65)$) rectangle ++(0.55,0.5);\end{scope}
\node[tens,anchor=north,text=cMute,text width=2.3cm] at (thumb.south) {frames $f=(o_f,s_f)$\\$K\le\num{MaxFrames}$ per image};
\draw[flow] (band.east) -- (thumb.west |- band);\draw[flow] (tiles.east) -- (thumb.west |- tiles);
\node[new=3.2cm] (bank) at (18.2,16.3) {\textbf{frame bank}\\for every frame $f$ and level $\ell$: RoI-align $M^{h}_{\ell}$ inside $f$ onto the native grid ($\num{NativeLevelA}^2$, $\num{NativeLevelB}^2$ tokens), one bilinear sample per token\\[1pt]present mask $m_f$ for missing frames};
\draw[flow=cMemory] (thumb.east) -- (bank.west);
\draw[flow=cMemory] (18.2,19.4) -- node[tag,right,pos=.35] {$M^{h}$} (bank.north);
\node[note,anchor=north west,text width=5.6cm] at (13.75,14.25) {every frame memory has the shapes of a native memory, so the decoder reads it with the same sampling arithmetic; a frame costs one pooling, not an encoder pass};
\pic at (10.25,12.55) {hgrid={0.9}{26}};\pic at (11.2,12.75) {hgrid={0.45}{13}};
\pic at (12.0,12.55) {hgrid={0.9}{26}};\pic at (12.95,12.75) {hgrid={0.45}{13}};
\node[tens,anchor=west] at (13.55,13.0) {$\cdots$ $K$ frame memories};
\draw[flow=cMemory] (bank.south) |- (16.1,13.0);
\end{tikzpicture}}
\caption{\textbf{\method block by block, part 1: encodings, native pass, frames.} (a)~The official DEIMv2-Femto feature path (HGNetv2-Femto backbone and LiteEncoder, both frozen) runs twice on the same image, at \num{NativeSize} and \num{HiresSize} pixels, with one weight set; each run yields a two-level memory of \num{HiddenDim}-dimensional tokens at strides \num{StrideA} and \num{StrideB}. (b)~The official decoder decodes $M^{n}$: query selection picks the \num{Queries} best tokens as contents and anchor boxes, and \num{DecoderLayers} layers of self-attention, deformable cross-attention with \num{PointsA}+\num{PointsB} sampling points per head and level, a feed-forward block, and box and class heads refine them; this decoder is fine-tuned and shared by all three decodes. (c)~The parameter-free view policy turns the native output into at most \num{MaxFrames} frames, and the frame bank pools every level of $M^{h}$ inside every frame onto the native grid once per image. Grid sizes are architecture constants of the official model; dashed blocks are frozen.}
\label{fig:detaila}
\end{figure*}
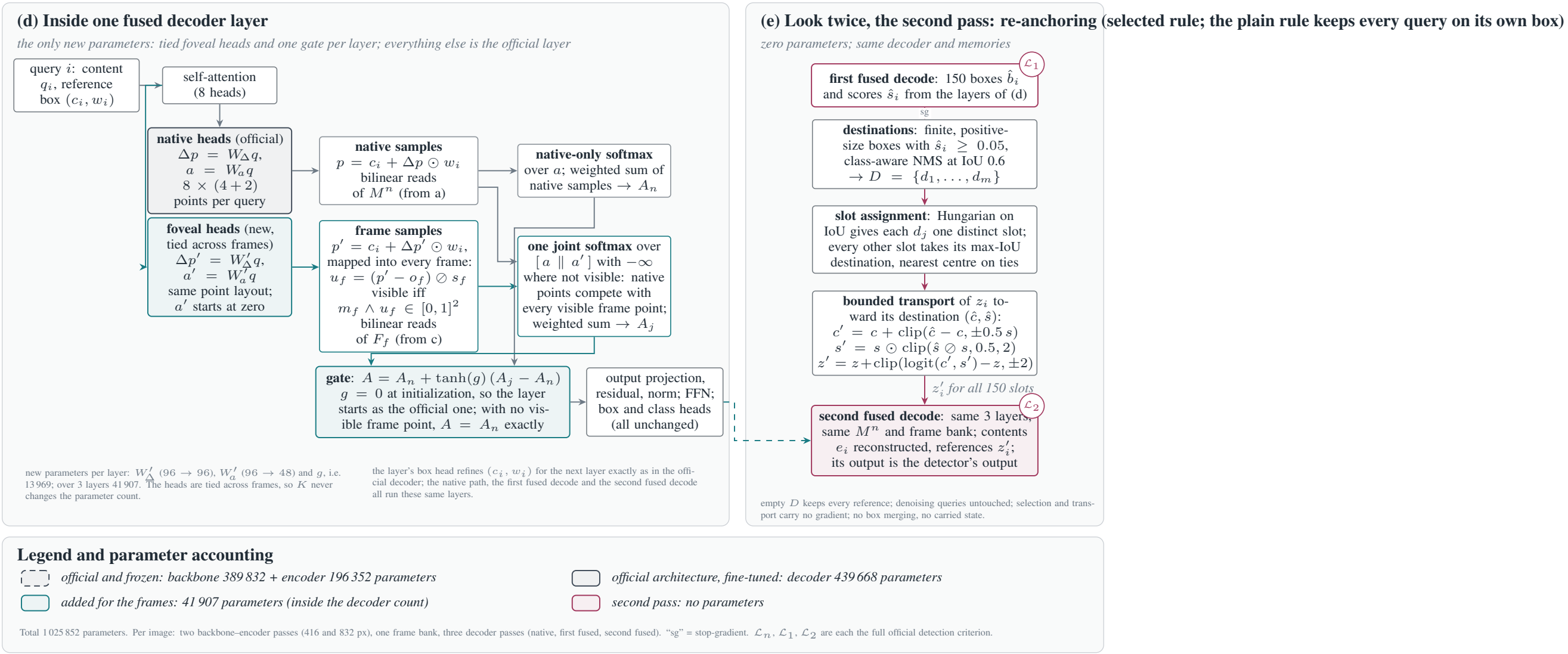
\begin{figure*}[p]
\centering
\resizebox{\textwidth}{!}{\begin{tikzpicture}[x=1cm,y=1cm,font=\scriptsize,
  panel/.style={draw=cMute!35,fill=cMute!4,rounded corners=4pt,line width=.4pt},
  ptitle/.style={font=\small\bfseries,text=cInk,anchor=north west},
  sub/.style={font=\scriptsize\itshape,text=cMute,anchor=north west},
  frz/.style={blk=cNative,densely dashed,text width=#1},
  ftn/.style={blk=cNative,text width=#1},
  new/.style={blk=cMemory,text width=#1},
  look/.style={blk=cLook,text width=#1},
  op/.style={draw=cInk!60,fill=white,rounded corners=1.5pt,line width=.5pt,align=center,font=\scriptsize,inner sep=2.5pt,text=cInk,text width=#1},
  op/.default=1.9cm,
  tens/.style={font=\tiny,text=cInk,align=center},
  note/.style={font=\tiny,text=cMute,align=left},
  srcline/.style={font=\tiny,text=cMute,anchor=south west},
  lossnode/.style={draw=cLook,fill=white,circle,inner sep=1pt,font=\tiny,line width=.5pt,text=cLook},
  sgnode/.style={font=\tiny,text=cMute,fill=white,inner sep=1pt},
  pics/memgrid/.style n args={2}{code={\draw[cNative!70,fill=cNative!10,line width=.4pt] (0,0) rectangle (#1,#1);
    \foreach \i in {1,...,\numexpr#2-1\relax}{\draw[cNative!35,line width=.15pt] (\i*#1/#2,0) -- (\i*#1/#2,#1); \draw[cNative!35,line width=.15pt] (0,\i*#1/#2) -- (#1,\i*#1/#2);}}},
  pics/hgrid/.style n args={2}{code={\draw[cMemory!80,fill=cMemory!10,line width=.4pt] (0,0) rectangle (#1,#1);
    \foreach \i in {1,...,\numexpr#2-1\relax}{\draw[cMemory!35,line width=.15pt] (\i*#1/#2,0) -- (\i*#1/#2,#1); \draw[cMemory!35,line width=.15pt] (0,\i*#1/#2) -- (#1,\i*#1/#2);}}},
]
\path[panel] (0,2.3) rectangle (13.2,11.8);
\node[ptitle] at (0.15,11.72) {(d) Inside one fused decoder layer};
\node[sub] at (0.15,11.28) {the only new parameters: tied foveal heads and one gate per layer; everything else is the official layer};
\node[op=2.1cm] (inq) at (1.35,10.3) {query $i$: content $q_i$, reference box $(c_i,w_i)$};
\node[op=1.9cm] (dsa) at (3.95,10.3) {self-attention (\num{Heads} heads)};
\draw[flow] (inq.east) -- (dsa.west);
\node[ftn=2.4cm] (nh) at (3.95,8.75) {\textbf{native heads} (official)\\$\Delta p=W_{\!\Delta}q$, $a=W_{\!a}q$\\$\num{Heads}\times(\num{PointsA}\!+\!\num{PointsB})$ points per query};
\node[new=2.4cm] (fh) at (3.95,7.0) {\textbf{foveal heads} (new, tied across frames)\\$\Delta p'=W'_{\!\Delta}q$, $a'=W'_{\!a}q$\\same point layout; $a'$ starts at zero};
\draw[flow] (dsa.south) -- (nh.north);
\draw[flow=cMemory] (dsa.west) -- ++(-0.3,0) |- (fh.west);
\node[op=2.7cm,draw=cNative!60] (ns) at (7.2,8.75) {\textbf{native samples}\\$p=c_i+\Delta p\odot w_i$\\bilinear reads of $M^{n}$ (from a)};
\node[op=2.7cm,draw=cMemory] (fs) at (7.2,6.65) {\textbf{frame samples}\\$p'=c_i+\Delta p'\odot w_i$, mapped into every frame: $u_f=(p'-o_f)\oslash s_f$\\visible iff $m_f\wedge u_f\in[0,1]^2$\\bilinear reads of $F_f$ (from c)};
\draw[flow] (nh.east) -- (ns.west);\draw[flow=cMemory] (fh.east) -- (fs.west |- fh);
\node[op=2.6cm,draw=cNative!60] (nat) at (10.75,8.75) {\textbf{native-only softmax} over $a$; weighted sum of native samples $\to A_n$};
\node[op=2.6cm,draw=cMemory] (sm) at (10.75,6.65) {\textbf{one joint softmax} over $[\,a\;\|\;a'\,]$ with $-\infty$ where not visible: native points compete with every visible frame point; weighted sum $\to A_j$};
\draw[flow] (ns.east) -- (nat.west);
\draw[flow=cMemory] (fs.east) -- (sm.west);
\draw[flow] ($(ns.east)+(0,-0.3)$) -- ++(0.35,0) |- ($(sm.west)+(0,0.45)$);
\node[look=4.4cm,draw=cMemory,fill=cMemory!8] (gate) at (8.0,4.55) {\textbf{gate}: $A=A_n+\tanh(g)\,(A_j-A_n)$\\$g=0$ at initialization, so the layer starts as the official one; with no visible frame point, $A=A_n$ exactly};
\draw[flow] (nat.south) -- ++(0,-0.55) -| ($(gate.north)+(1.3,0)$);
\draw[flow=cMemory] (sm.south) -- ++(0,-0.3) -| ($(gate.north)+(-1.3,0)$);
\node[op=2.3cm] (rest) at (11.85,4.55) {output projection, residual, norm; FFN; box and class heads (all unchanged)};
\draw[flow] (gate.east) -- (rest.west);
\node[note,anchor=north west,text width=5.9cm] at (0.3,3.5) {new parameters per layer: $W'_{\!\Delta}$ ($\num{HiddenDim}\!\to\!\num{FovealOffsetOut}$), $W'_{\!a}$ ($\num{HiddenDim}\!\to\!\num{FovealLogitOut}$) and $g$, i.e.\ \num{AddedParamsPerLayer}; over \num{DecoderLayers} layers \num{AddedParams}. The heads are tied across frames, so $K$ never changes the parameter count.};
\node[note,anchor=north west,text width=5.9cm] at (6.6,3.5) {the layer's box head refines $(c_i,w_i)$ for the next layer exactly as in the official decoder; the native path, the first fused decode and the second fused decode all run these same layers.};
\path[panel] (13.5,2.3) rectangle (20,11.8);
\node[ptitle] at (13.65,11.72) {(e) Look twice, the second pass: re-anchoring (selected rule; the plain rule keeps every query on its own box)};
\node[sub] at (13.65,11.28) {zero parameters; same decoder and memories};
\node[look=3.9cm,fill=white] (fp) at (16.75,10.3) {\textbf{first fused decode}: \num{Queries} boxes $\hat b_i$ and scores $\hat s_i$ from the layers of (d)};
\node[lossnode] at ($(fp.north east)+(-0.12,-0.02)$) {$\mathcal{L}_{1}$};
\node[op=3.9cm] (sel) at (16.75,9.05) {\textbf{destinations}: finite, positive-size boxes with $\hat s_i\ge\num{SelfThreshold}$, class-aware NMS at IoU \num{SelfNMS} $\to$ $D=\{d_1,\dots,d_m\}$};
\draw[flow=cLook] (fp.south) -- node[sgnode,pos=.5] {sg} (sel.north);
\node[op=3.9cm] (asg) at (16.75,7.5) {\textbf{slot assignment}: Hungarian on IoU gives each $d_j$ one distinct slot; every other slot takes its max-IoU destination, nearest centre on ties};
\draw[flow=cLook] (sel.south) -- (asg.north);
\node[op=3.9cm] (tr) at (16.75,5.8) {\textbf{bounded transport} of $z_i$ toward its destination $(\hat c,\hat s)$:\\$c'=c+\clip(\hat c-c,\pm\num{RatioMin}\,s)$\\$s'=s\odot\clip(\hat s\oslash s,\num{RatioMin},\num{RatioMax})$\\$z'=z+\clip(\mathrm{logit}(c',s')-z,\pm\num{LogitBound})$};
\draw[flow=cLook] (asg.south) -- (tr.north);
\node[look=3.9cm] (sd) at (16.75,3.85) {\textbf{second fused decode}: same \num{DecoderLayers} layers, same $M^{n}$ and frame bank; contents $e_i$ reconstructed, references $z'_i$; its output is the detector's output};
\draw[flow=cLook] (tr.south) -- node[tag,right,pos=.45] {$z'_i$ for all \num{Queries} slots} (sd.north);
\node[lossnode] at ($(sd.north east)+(-0.12,-0.02)$) {$\mathcal{L}_{2}$};
\node[note,anchor=north west,text width=6.1cm] at (13.65,2.9) {empty $D$ keeps every reference; denoising queries untouched; selection and transport carry no gradient; no box merging, no carried state.};
\draw[flow=cMemory,dashed] (rest.east) -- ++(0.2,0) |- (sd.west);
\path[panel] (0,0.0) rectangle (20,2.1);
\node[ptitle] at (0.15,2.02) {Legend and parameter accounting};
\node[blk,densely dashed,minimum width=0.5cm,minimum height=0.28cm] at (0.6,1.35) {};\node[tag,anchor=west,text=cInk] at (0.95,1.35) {official and frozen: backbone \num{BackboneParams} + encoder \num{EncoderParams} parameters};
\node[blk,minimum width=0.5cm,minimum height=0.28cm] at (10.6,1.35) {};\node[tag,anchor=west,text=cInk] at (10.95,1.35) {official architecture, fine-tuned: decoder \num{DecoderParams} parameters};
\node[blk=cMemory,minimum width=0.5cm,minimum height=0.28cm] at (0.6,0.9) {};\node[tag,anchor=west,text=cInk] at (0.95,0.9) {added for the frames: \num{AddedParams} parameters (inside the decoder count)};
\node[blk=cLook,minimum width=0.5cm,minimum height=0.28cm] at (10.6,0.9) {};\node[tag,anchor=west,text=cInk] at (10.95,0.9) {second pass: no parameters};
\node[note,anchor=north west,text width=19.6cm] at (0.2,0.55) {Total \num{Params} parameters. Per image: two backbone--encoder passes (\num{NativeSize} and \num{HiresSize} px), one frame bank, three decoder passes (native, first fused, second fused). ``sg'' = stop-gradient. $\mathcal{L}_{n}$, $\mathcal{L}_{1}$, $\mathcal{L}_{2}$ are each the full official detection criterion.};
\end{tikzpicture}}
\caption{\textbf{\method block by block, part 2: the fused layer and the second pass.} (d)~Inside one fused decoder layer the official native heads and the new tied foveal heads each predict sampling offsets and logits from the query; native points read $M^{n}$, foveal points are mapped into every frame and read the frame bank where visible; one softmax normalizes native and visible frame logits together, and a zero-initialized gate interpolates between the native-only and the joint result, so the layer starts as the official layer. Everything after the attention is unchanged. (e)~Re-anchoring, drawn here in the selected variant, chooses destinations from the first fused decode's own boxes, assigns them to query slots and transports every reference within bounds; the plain rule of the method keeps every query on its own box (Sec.~\xm{sec:inference} of the main paper). The same layers then run once more over the same memories, and only this second decode is output. The legend gives the parameter accounting.}
\label{fig:detailb}
\end{figure*}
Figures~\ref{fig:detaila} and~\ref{fig:detailb} draw every block of \method and how the blocks connect: the two encodings and their memories, the native decoder with its query selection, the view policy and the frame bank, the inside of one fused decoder layer with both sampling heads, the frame mapping, the visibility mask, the joint softmax and the gate, and the re-anchoring that feeds the second pass. Architecture constants (hidden size, levels, strides, points, layers, queries, denoising queries, head output sizes) and the per-component parameter counts are read from the resolved configuration recorded in the sealed export manifest.

\subsection{Image and frame geometry}
\label{sec:suppgeometry}
The native and the high-resolution tensors are resized independently from the same original RGB image with the official bilinear square resize; there is no letterbox, and the high-resolution tensor is not an upsample of the native one. Training applies the same horizontal flip to both.

The frame bank holds \num{Quadrants} integer quadrants that partition the image, followed by up to \num{Hypotheses} hypothesis rectangles. For an image of width $W$ and height $H$ and a predicted box of width $w$ and height $h$, a hypothesis frame has extents
\begin{align}
 w_c &= \min(W,\max(\num{CropMin},\num{CropFactor}\,w)),\\
 h_c &= \min(H,\max(\num{CropMin},\num{CropFactor}\,h)),
\end{align}
centred on the prediction, shifted inside the image and rounded outward to integer boundaries. Hypotheses are ranked by maximum sigmoid score within $[\num{TriggerLow},\num{TriggerHigh})$ with stable query-index ties; invalid boxes and exact duplicate rectangles are dropped. Coverage tiles are a separate component, so the frame count can exceed the hypothesis cap. On the first \num{FrameImages} canonical val2017 images the policy selects \num{FramesMean} frames per image (median \num{FramesMedian}, range \num{FramesMin}--\num{FramesMax}), each covering \num{MeanFrameAreaPercent}\% of the image.
\HypothesisBudgetTable
The hypothesis cap is an inference-time setting of the same weights (Table~\ref{tab:budget}). Exported with 0, 4 or 8 hypothesis frames, the plain-rule headline checkpoint scores \num{Budgetk0PlainAP}, \num{Budgetk4PlainAP} and \num{Budgetk8PlainAP} AP and the selected checkpoint \num{Budgetk0SelAP}, \num{Budgetk4SelAP} and \num{Budgetk8SelAP}; every budget is at least \num{Budgetk0SelVsNative} AP above the official detector with both intervals above zero, and the plain rule is above the selected rule at every budget (\num{Budgetk0SelVsPlainAbs}, \num{Budgetk4SelVsPlainAbs} and \num{Budgetk8SelVsPlainAbs} AP; both intervals exclude zero at four frames and include it at zero and eight). The encodings and the \num{BudgetDecoderk8Plain} decoder calls are identical across budgets; the cap changes only the number of memory windows read, from \num{BudgetFramesk0Plain} to \num{BudgetFramesk8Plain} per image, so the budget is nearly flat in accuracy and, by construction, in encoder and decoder cost; in the timing session of Table~\ref{tab:costfull} the plain-rule weights run at \num{LatPlainKzeroB1}, \num{LatPlainKfourB1} and \num{LatPlainB1} ms at batch one with 0, 4 and 8 hypothesis frames.

For a memory level of size $W_\ell\times H_\ell$ and a frame grid $W_f\times H_f$, aligned pooling reads the memory at
\begin{equation}
 \Bigl(\bigl[o_x+\tfrac{j+1/2}{W_f}s_x\bigr]W_\ell-\tfrac12,\;
       \bigl[o_y+\tfrac{i+1/2}{H_f}s_y\bigr]H_\ell-\tfrac12\Bigr),
\end{equation}
one bilinear sample per output token, so frame outputs keep the native grid shapes. Missing frames are padded and masked, and the attention masks out-of-frame sampling points. The pooled cache is local to the forward call and shared by all frames and both fused decodes.

The pixel-crop designs of Table~\xm{tab:main} of the main paper and Table~\ref{tab:mainfull} use the same fusion module but encode every crop as a separate image: the independent design encodes up to \num{Hypotheses} hypothesis crops; the coverage-plus-hypothesis design encodes \num{Quadrants} tiles and up to \num{Hypotheses} hypothesis crops; the composite design encodes \num{Quadrants} tiles with up to \num{CompositeHypotheses} hypothesis, \num{CompositeMedium} medium-targeted and \num{CompositeLarge} large-targeted crops, ranked without the uncertainty band and deduplicated. The independent and coverage-plus-hypothesis designs were trained for \num{KTrainSteps} updates at batch \num{KTrainBatch} (the independent design with \num{KTrainCrops} crops per image during training and up to \num{Hypotheses} at inference), the composite design for \num{PixelCompositeTrainSteps} updates at batch \num{PixelCompositeTrainBatch}; the headline recipe uses \num{Steps} updates at batch \num{Batch}. The composite comparison therefore differs in view policy as well as in batch size, and the two shorter-schedule comparisons in image exposure.

\begin{figure}[htp]
\centering
\begin{tikzpicture}[x=1cm,y=1cm,font=\scriptsize]
\begin{scope}[shift={(0,0)}]
\draw[step=0.3,cNative!25,line width=.3pt] (0,0) grid (2.4,2.4);
\draw[cNative!60,line width=.5pt] (0,0) rectangle (2.4,2.4);
\fill[cLook!75] (1.2,0.9) rectangle (1.5,1.2);           %
\draw[cNative,dashed,line width=.7pt] (0.55,0.45) rectangle (1.55,1.45); %
\foreach \p in {(0.7,0.6),(1.0,0.75),(1.35,0.6),(0.8,1.05),(1.25,1.25),(0.65,1.3),(1.45,0.95)} \fill[cNative] \p circle (1.2pt);
\node[tag,anchor=south west,text=cInk] at (0,2.45) {(a) glance: native pass over $M^{n}$};
\node[tag,anchor=north west,text width=2.5cm] at (0,-0.08) {coarse cells; most samples read background};
\end{scope}
\begin{scope}[shift={(3.5,0)}]
\draw[step=0.15,cMemory!25,line width=.3pt] (0,0) grid (2.4,2.4);
\draw[cMemory,line width=.6pt] (0,0) rectangle (2.4,2.4);
\fill[cLook!75] (1.2,0.9) rectangle (1.5,1.2);           %
\draw[cNative!55,dashed,line width=.6pt] (0.55,0.45) rectangle (1.55,1.45); %
\draw[cLook!35,fill=cLook!8,line width=.4pt] (0.55,0.45) rectangle (1.55,1.45); %
\draw[cLook!40,dash pattern=on 1pt off 1pt,line width=.5pt] (0.3,0.2) rectangle (1.8,1.7);   %
\draw[cLook,line width=.8pt] (1.1,0.82) rectangle (1.6,1.28);   %
\draw[flow=cLook] (1.05,0.95) -- (1.3,1.03);
\foreach \p in {(1.22,0.92),(1.42,0.96),(1.3,1.12),(1.47,1.17),(1.18,1.2),(1.55,1.05),(1.35,0.86)} \fill[cLook] \p circle (1.2pt);
\node[tag,anchor=south west,text=cInk] at (0,2.45) {(b) look twice: second pass in a frame of $M^{h}$};
\node[tag,anchor=north west,text width=2.5cm] at (0,-0.08) {fine cells; references re-anchored on own boxes};
\end{scope}
\begin{scope}[shift={(7.0,-0.35)}]
\draw[cNative,dashed,line width=.7pt] (0,2.3) rectangle (0.3,2.5); \node[tag,anchor=west] at (0.35,2.4) {original reference};
\draw[cLook,line width=.8pt] (0,1.85) rectangle (0.3,2.05); \node[tag,anchor=west] at (0.35,1.95) {re-anchored reference};
\draw[cLook!40,dash pattern=on 1pt off 1pt,line width=.5pt] (0,1.2) rectangle (0.3,1.4); \node[tag,anchor=west,text width=2.3cm] at (0.35,1.3) {bound (selected rule only)};
\fill[cNative] (0.15,0.55) circle (1.2pt); \node[tag,anchor=west] at (0.35,0.55) {native sampling points};
\fill[cLook] (0.15,0.2) circle (1.2pt); \node[tag,anchor=west] at (0.35,0.2) {frame sampling points};
\fill[cLook!75] (0,-0.25) rectangle (0.3,-0.05); \node[tag,anchor=west] at (0.35,-0.15) {object};
\end{scope}
\end{tikzpicture}
\caption{\textbf{What the second pass changes.} Left: in the native memory a small object occupies about one cell, and a query anchored beside it samples mostly background. Right: in a frame of the \num{HiresSize}-pixel memory the object spans several cells, and the second pass moves the reference onto the detector's own first-pass box, so the same query's samples land on the object. A schematic, not measured data.}
\label{fig:relook}
\end{figure}
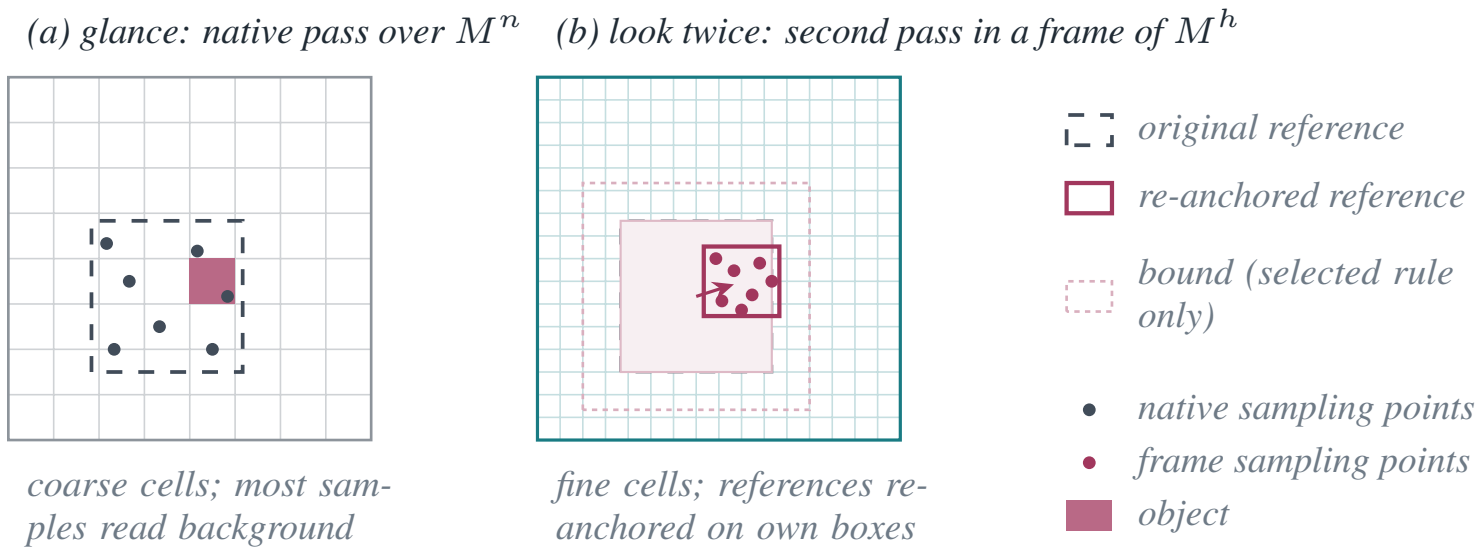
\subsection{The selected re-anchoring rule}
\label{sec:suppselected}
This rule was trained first at every recipe and is the ablation of Sec.~\xm{sec:inference} of the main paper; the plain rule of the method sets every ordinary reference to its own first-pass box with no selection, assignment or bound (Sec.~\ref{sec:suppplain}).
Let $z_i$ be an original reference logit with centre and size $(c_i,s_i)=\sigma(z_i)$, and $(\hat c_i,\hat s_i)$ its assigned destination. The transported reference is
\begin{align}
 c'_i &= c_i+\clip(\hat c_i-c_i,-\alpha s_i,\alpha s_i),\\
 s'_i &= s_i\odot\clip(\hat s_i\oslash\max(s_i,\epsilon_s),\alpha,\beta),\\
 z'_i &= z_i+\clip\!\left(\operatorname{logit}(\tilde b_i)-z_i,-\rho,\rho\right),
\end{align}
with $\alpha=\num{RatioMin}$, $\beta=\num{RatioMax}$, $\rho=\num{LogitBound}$, $\epsilon_s$ a numerical guard, and $\tilde b_i$ the box $(c'_i,s'_i)$ clamped to an interior interval for a finite inverse sigmoid. All bounds are relative to the original reference and never accumulate.

Destinations are the finite, positive-size first-pass boxes with maximum sigmoid score at least \num{SelfThreshold}, ranked with stable ties and pruned by class-aware non-maximum suppression at IoU \num{SelfNMS} (CPU, rank scores for deterministic ties). A double-precision Hungarian assignment first gives each destination a distinct slot by maximum IoU; the remaining slots take the destination of maximum IoU, then the nearest centre, then the supplied order. All \num{Queries} ordinary slots keep their contents and count; an empty destination list gives identity references. Selection and transport are detached. The second fused decode reconstructs the native query inputs and changes only the ordinary reference suffix; it neither carries the first decode's hidden states nor regathers content at the moved references, and the denoising prefixes and encoder auxiliaries are untouched. Several slots may share a destination, including a wrong one.

\subsection{Fine-tuning}
\label{sec:supptraining}
Every \method and memory-only training starts from the official pretrained weights. The backbone, the encoder and their normalization statistics are frozen; the decoder and the fusion module (\num{TrainableParams} trainable parameters) are optimized with AdamW~\cite{adamw} at base learning rate $\num{LR}$, weight decay $\num{WeightDecay}$, moments $(\num{AdamBetaA},\num{AdamBetaB})$, a \num{LRMult}-fold multiplier on the foveal heads and gates, linear warm-up over \num{Warmup} updates into a cosine schedule with floor \num{CosineFloor}, gradient clipping at \num{Clip}, and EMA decay \num{EMA}. The executed augmentation is horizontal flip, resize and minimum-size sanitation at \num{MinTrainBox} pixels. The headline recipe runs \num{Steps} updates at batch \num{Batch}; the shorter recipe runs \num{ShortSteps} updates at batch \num{SmallBatch}; training seeds A and B are \num{TrainSeedA} and \num{TrainSeedB}. A detached inference-style native call chooses the frames during training, and a separate native call carries the full denoising and auxiliary criterion. Each supervised decode has task-loss weight \num{NativeLossWeight} with independent denoising draws, and the sum is not normalized. The final predictions are the second fused decode.

\subsection{Evaluation and precision}
\label{sec:suppeval}
All reported scores use final EMA weights, float32, both TF32 flags off, and the complete canonical val2017 image list; standard size definitions and evaluator limits are unchanged. Table~\ref{tab:precision} reconciles these exports with trainer-side scores computed with cuDNN TF32 enabled; those paths also differ in batch shape and postprocessing, so the differences are not a precision-only effect. Every claim in the paper uses the export column.
\PrecisionTable

\section{Controls and comparisons}
\label{sec:suppcomparisons}
This section holds the tables behind Secs.~\xm{sec:analysis}, \xm{sec:experiments} and~\xm{sec:cost} of the main paper, each placed with the text that reads it. Every paired difference is reported with its two resample intervals, and every training is listed with its seed and schedule.

\subsection{Every Femto configuration, seeds and schedules}
\label{sec:suppseeds}
\MainResultsFullTable
\ScheduleTable
\FullPairsTable
\SelfPairsTable
Table~\ref{tab:mainfull} lists every Femto configuration of the paper, including the rows that Table~\xm{tab:main} of the main paper omits, and Table~\ref{tab:schedule} every training seed and schedule. A larger batch at a fixed update count increases image exposure, so the combined recipe is not an equal-exposure batch-size study; the isolated seed-A batch contrast at fixed updates is \num{BatchOnly} AP for the memory-only model and \num{SelfBatchOnly} for the selected rule, intervals spanning zero in both cases.

Table~\ref{tab:fullpairs} reports the long-schedule cross-seed and headline pairs, and Table~\ref{tab:selfpairs} the eleven matched pairs of the selected rule against the memory: the differences range from \num{SelfHeadlineSeedCGain} to \num{SelfShortRepGain} AP, every point difference is positive, both intervals lie above zero in seven pairs and the remaining four include zero on at least one resample seed; headline seeds A and B of that rule differ by \num{SelfHeadlineRepVsSelfAbs} AP and the continued seed C from them by \num{SelfHeadlineSeedCVsSelfAbs} and \num{SelfHeadlineRepVsSeedCAbs}, every interval spanning zero except one of the four for seed C.

Resample seeds 1 and 2 are \num{BootstrapSeedA} and \num{BootstrapSeedB}, each with \num{BootstrapReplicates} paired image resamples of the same stored predictions; they are repeated Monte Carlo estimates, not independent datasets, and are not corrected for multiplicity. Training seeds A to E are \num{TrainSeedA}, \num{TrainSeedB}, \num{TrainSeedC}, \num{TrainSeedD} and \num{TrainSeedE}; seed E exists only at the \num{ShortSteps}-update recipe and seed D there and at the headline recipe, and the headline recipe has four memory-only seeds (within \num{HeadlineMemorySpread} AP of each other), four plain-rule seeds (Sec.~\ref{sec:suppplain}) and three selected-rule seeds, the selected seed C continued. A lower bound displayed as negative zero is below zero before rounding.

Two trainings did not run uninterrupted. The seed-C headline selected-rule training ran on a time-limited host and was cut by that limit shortly after step \num{ContinuationStep} of \num{Steps}; its hash-verified step-\num{ContinuationStep} checkpoint was resumed with the identical command on another machine, restoring model, EMA, optimizer, step, random state and data order, and completed the remaining updates. A CPU audit of this resume mechanism reproduced uninterrupted trainings bit for bit; exact equivalence across GPU hosts is not established, so Table~\ref{tab:selfpairs} marks the pair as continued and it is reported separately from the uninterrupted seed-A and seed-B trainings; its matched memory-only partner trained without interruption. The seed-E selected-rule training reached its fixed \num{ShortSteps}-update endpoint; an unrelated process then appeared on its GPU during the final in-process evaluation and ended the job, so the fixed final EMA weights of that endpoint were exported on another machine, and their scores and pairs are reported like every other row.

\paragraph{Reading the native memory more carefully.}
\label{sec:suppsource}
\SourceTable
\ControlTable
Tables~\ref{tab:source} and~\ref{tab:controls} list the memory-source and native-memory controls behind Fig.~\xm{fig:analysis}a of the main paper: decoders trained with the identical recipe to resample the native memory inside windows predicted by the first pass, to replay the encoder on windows of the backbone features, to pass windowed native features through a learned refiner, and to sample the native memory more densely or with more native capacity. Relative to the official detector none of them recovers the deficit; Sec.~\xm{sec:analysis} of the main paper quotes the three memory-source variants and the tables list the rest. They compare the tested configurations and do not exhaust single-encoding architectures.

\subsection{Uniform-resolution control}
\label{sec:suppuniform}
\UniformControlTable
\UniformPairsTable
The matched control for the resolution finding feeds the same frozen backbone and encoder one uniformly resized input of \num{Uniform640Size} or \num{HiresSize} pixels, with no frames, no fusion module and no second pass, and fine-tunes the decoder with the identical recipe as the matched shared-memory and selected-rule trainings (same optimizer, learning-rate groups, warm-up, EMA decay and seed; fixed final EMA export, TF32 off, standard evaluator on the full image list). Table~\ref{tab:uniform} lists the scores and Table~\ref{tab:uniformpairs} the paired differences at every recipe of the paper: batch \num{SmallBatch} with \num{ShortSteps} updates on three training seeds, batch \num{SmallBatch} with \num{Steps} updates, and the headline recipe (batch \num{Batch}, \num{Steps} updates) on three training seeds.

Against the matched shared-memory and selected-rule trainings every interval is negative, by \num{Uniform640BVsSharedAbs} to \num{Uniform832BVsSelfAbs} AP. Against the official detector, \num{Uniform640Size} pixels gain \num{Uniform640CVsNative} to \num{Uniform640HVsNative} AP with intervals above zero, and \num{HiresSize} pixels lose \num{Uniform832HBVsNativeAbs} to \num{Uniform832BVsNativeAbs} (at the headline recipe five of the six intervals include zero). The size buckets explain the shape: small-object AP rises by \num{Uniform640VsNativeS} to \num{Uniform832CVsNativeS}, while large-object AP falls by \num{Uniform640HVsNativeLAbs} to \num{Uniform832BVsNativeLAbs}, consistent with the frozen features leaving the scale the backbone was trained at; the foveal design keeps the native pass intact and adds high-resolution evidence only inside the selected frames.

The same holds at the other model sizes under the respective transfer recipes: DEIMv2-Atto decoded at \num{AttoUniformSize} pixels (batch \num{AttoControlBatch}, \num{AttoControlSteps} updates) loses \num{AttoUniformVsNativeAbs}, \num{AttoUniformBVsNativeAbs} and \num{AttoUniformCVsNativeAbs} AP against the official Atto on three training seeds, and DEIMv2-Pico decoded at \num{PicoUniformSize} pixels (batch \num{PicoControlBatch}, \num{PicoControlSteps} updates) loses \num{PicoUniformVsNativeAbs} and \num{PicoUniformBVsNativeAbs} against the official Pico, every interval negative, with large-object AP falling by \num{AttoUniformVsNativeLAbs} and \num{PicoUniformVsNativeLAbs} on the first seeds while small-object AP rises. Uniform enlargement of frozen features trades large objects for small ones and loses overall at every size and recipe tested.

\emph{Pairing details.} At the \num{ShortSteps}-update recipe the seed-C controls are paired against the seed-A trainings; the seed-C trainings themselves score \num{SharedShortSeedCAP} and \num{SelfShortSeedCAP} AP, their differences to the seed-A and seed-B trainings of the same kind have intervals spanning zero, and their own matched pair is in Table~\ref{tab:selfpairs}. At the headline recipe the seed-B controls are paired against the seed-B shared memory, the seed-C controls against the seed-A shared memory, and both against the headline selected rule.

\subsection{A larger, a separately encoded and a smaller memory}
\label{sec:suppeconomy}
\MemoryScaleTable
\PixelHeadPairsTable
\LazyMemoryTable
\LazyMemoryPairsTable
Three controls bracket the memory of the method: a memory at three times the native resolution, the same frames encoded separately from pixels, and a memory encoded only in windows around the first pass's own small boxes. None of them matches one whole-image encoding at twice the native resolution read through frames, and Sec.~\xm{sec:cost} of the main paper states what each costs.

\paragraph{Memory scale.} Table~\ref{tab:memscale} isolates the resolution of the memory at the \num{ShortSteps}-update recipe. A memory encoded at three times the native resolution, \num{AreaPassesThree} native-area units of backbone and encoder compute per image against \num{AreaPassesTwo} for the \num{HiresSize}-pixel memory, scores \num{HiresThreeBVsSharedAbs} to \num{HiresThreeVsSharedAbs} AP below the \num{HiresSize}-pixel memory in four pairings over three trainings (seeds A and B, and seed A trained again at a later software revision with the identical command), every interval below zero; the repeated training is \num{HiresThreeCVsSelfAbs} AP below the selected and \num{HiresThreeCVsPlainAbs} below the plain second pass over the \num{HiresSize}-pixel memory, both intervals below zero in each case. The frames of Sec.~\xm{sec:method} of the main paper are unchanged; only the memory they read is larger.

\paragraph{Pixel crops at the headline recipe.} Table~\ref{tab:pixelhead} trains the independent-crop design of Table~\xm{tab:main} of the main paper, the native pass plus up to \num{PixelHeadK} crops at the native raster, each encoded separately by the shared backbone and encoder, at the headline recipe (batch \num{PixelHeadBatch}, \num{PixelHeadSteps} updates, seed A) and exports it at \num{PixelHeadBackbone} backbone passes per image. It scores \num{PixelHeadAP} AP (small \num{PixelHeadAP_small}, medium \num{PixelHeadAP_medium}, large \num{PixelHeadAP_large}): \num{PixelHeadVsNativeAP} above the official detector and \num{PixelHeadVsPixelShort} above its own \num{KTrainSteps}-update training, but \num{PixelHeadVsSharedAbs} below the \num{HiresSize}-pixel memory alone and \num{PixelHeadVsPlainAbs} below \method, every interval on that side. Against the memory the loss is \num{PixelHeadVsSharedSAbs} AP on small, \num{PixelHeadVsSharedMAbs} on medium and \num{PixelHeadVsSharedLAbs} on large objects. The recipe lifts the crop design by about as much as it lifts the memory (\num{SharedHeadLift}), so the gap is a property of the designs and not of the schedule; the cost of the crop design is its row in Table~\xm{tab:cost} of the main paper.

\paragraph{Lazy memory.} Tables~\ref{tab:lazy} and~\ref{tab:lazypairs} test the opposite economy at the same recipe and seed: rather than one \num{HiresSize}-pixel encoding read through frames, a lazy memory encodes up to \num{LazyTwoK}, \num{LazyFourK} or \num{LazyEightK} windows of \num{LazyWindowPx} pixels on the \num{HiresSize}-pixel raster around the native first pass's own small boxes (\num{LazyWindowArea} native-image units each, at most \num{LazyAreaCap} extra units per image, so the eight-window budget encodes \num{LazyEightMaxWindows}) and replays the decoder once with the plain rule. At \num{LazyTwoArea}, \num{LazyFourArea} and \num{LazyEightArea} units against \num{AreaPassesTwo}, the three budgets score \num{LazyTwoAP}, \num{LazyFourAP} and \num{LazyEightAP} AP: \num{LazyTwoVsNative} to \num{LazyEightVsNative} above the official detector with every interval above zero, but \num{LazyEightVsSharedAbs} to \num{LazyTwoVsSharedAbs} below the \num{HiresSize}-pixel memory alone and \num{LazyEightVsPlainAbs} to \num{LazyTwoVsPlainAbs} below the plain second pass over it, every interval below zero. The four-window budget keeps \num{LazyFourGainPct}\% of that second pass's gain over the official detector (\num{LazyFourGainMemPct}\% of the memory-only gain) at \num{LazyFourAreaPct}\% of its encoded area, and eight windows add \num{LazyEightVsFour} AP over four (both intervals above zero) at \num{LazyEightAreaPct}\%.

A second training seed repeats the curve: \num{LazyFourBAP} and \num{LazyEightBAP} AP at four and eight windows (within \num{LazyFourSeedGap} and \num{LazyEightSeedGap} AP of seed A), \num{LazyFourBVsNative} and \num{LazyEightBVsNative} above the official detector, \num{LazyFourBVsSharedAbs} and \num{LazyEightBVsSharedAbs} below the \num{HiresSize}-pixel memory and \num{LazyFourBVsPlainBAbs} and \num{LazyEightBVsPlainBAbs} below the plain second pass of the same seed, with eight windows \num{LazyEightBVsFourB} above four; every interval has the sign of its seed-A counterpart.

At the headline recipe (batch \num{Batch}, \num{Steps} updates, seed A) the curve is the same, lifted: four and eight windows reach \num{LazyFourHeadAP} and \num{LazyEightHeadAP} AP (\num{LazyFourHeadLift} and \num{LazyEightHeadLift} above their \num{ShortSteps}-update counterparts), \num{LazyFourHeadVsNative} and \num{LazyEightHeadVsNative} above the official detector, \num{LazyFourHeadVsSharedAbs} and \num{LazyEightHeadVsSharedAbs} below the \num{HiresSize}-pixel memory, \num{LazyFourHeadVsSelfAbs} and \num{LazyEightHeadVsSelfAbs} below the selected rule and \num{LazyFourHeadVsPlainAbs} and \num{LazyEightHeadVsPlainAbs} below \method, with eight windows \num{LazyEightHeadVsFourHead} above four; every interval has the expected sign, and these trainings keep \num{LazyFourHeadGainPct}\% and \num{LazyEightHeadGainPct}\% of the method's gain at \num{LazyFourHeadAreaPct}\% and \num{LazyEightHeadAreaPct}\% of its encoded area. Windows encoded from pixels at one scale therefore do not substitute for the whole memory at either recipe; larger window budgets are untested. The lazy rows of Table~\xm{tab:cost} of the main paper and Table~\ref{tab:costfull} were timed on the \num{ShortSteps}-update checkpoints, which encode \num{LazyFourWindows} and \num{LazyEightWindows} windows per image against \num{LazyFourHeadWindows} and \num{LazyEightHeadWindows} for the headline trainings whose AP they show.

\subsection{Pre-registered criteria that were not met}
\label{sec:suppcriteria}
Before the selected-rule trainings were run, two statistical criteria were declared for a family-level claim about that rule. The first required the long-schedule second-pass training to exceed its matched memory-only counterpart with both resample intervals above zero for both training seeds; the seed-A pair has lower bounds \num{SelfLongGainALow} and \num{SelfLongGainBLow}, so the criterion was missed by less than one hundredth of an AP point. A replicate criterion declared for the second headline-recipe selected-rule seed required both resample intervals above zero against its matched memory-only training; the lower bounds are \num{SelfHeadlineRepGainALow} and \num{SelfHeadlineRepGainBLow}, so it was met on one resample seed and missed on the other by less than one hundredth of an AP point. The second criterion required the headline matched comparison to gain at least \num{SizeFloor} AP in every object size with no size below $-$\num{SizeDropFloor}; the observed size differences are \num{SelfVsSharedAP_small}, \num{SelfVsSharedAP_medium} and \num{SelfVsSharedAP_large} AP, so the floor was not reached in any size although none fell below the lower bound. The paper therefore reports the intervals as measured and makes no family-level claim; these thresholds were internal confirmation criteria, and their failure limits the confirmation claim without changing the measured AP.

\subsection{Closest mechanisms}
\label{sec:suppmechanisms}
Table~\ref{tab:mechanisms} contrasts \method with the closest prior mechanisms on the axes that define the second pass, as verified in the respective papers; it is a qualitative comparison. The ordinary shared-weight refinement under the same memories, update count, batch and losses is the method's plain second pass (Sec.~\ref{sec:suppplain}). Counting convention: an encoding is a backbone--encoder run on pixels (sampling existing features is not one); a decoder pass is a full decoder stack, not a layer, head or candidate.
\begin{table*}[tp]
\centering\scriptsize\setlength{\tabcolsep}{3pt}
\caption{\textbf{Closest mechanisms.} What each method re-encodes and re-decodes, whether its references come from its own predictions, and what it adds; the last column states the distinction from the second pass of \method.}
\label{tab:mechanisms}
\begin{tabular}{p{2.0cm}p{2.8cm}p{2.8cm}p{2.2cm}p{2.3cm}p{3.9cm}}
\toprule
Method & Re-encoded & Re-decoded & References from own predictions & Extra encodings / decoder passes & Distinction from the second pass \\
\midrule
REGO~\cite{rego} & no pixels; enlarged RoIs from existing features & glimpse-decoder stages with previous attention outputs & yes, prior-stage boxes & 0 / glimpse stages, not full-stack reruns & carries previous hidden outputs instead of resetting native contents for a tied full-stack replay \\
IMFA~\cite{imfa} & no pixels; sampled multi-scale features, updated encoded memory & interleaved encoder and decoder layers & yes, confident intermediate boxes & 0 / interleaved layers & changes the encoded memory while progressing through layers; the second pass replays over fixed memories \\
UHR-DETR~\cite{uhr} & a light global branch plus selected high-resolution pixel patches & one global--local decoder & no, a learned gain map routes patches & $1+K$ encodings / 0 & encodes selected patches; the second pass pools frames from one extra whole-image memory \\
Deformable, DAB, DINO~\cite{deformable,dab,dino} & no pixels & successive layers update queries and boxes & yes, iterative box refinement & 0 / 0 (layers of one stack) & self-derived geometry predates the second pass; the distinction is full-stack replay with native contents over fixed two-memory fusion \\
Sparse R-CNN~\cite{sparsercnn} & no pixels; RoIAlign on shared features & six dynamic heads update boxes and proposal features & learned proposals, then own boxes & 0 / RoI-head stages & proposal features are carried through refinement; the second pass resets contents \\
Cascade R-CNN, iterative box refinement~\cite{cascadercnn,fasterrcnn} & no pixels; RoIs resampled at refined boxes & specialized heads, or one reused head & yes, prior-stage boxes & 0 / RoI-head stages & prediction-guided feature reuse with a reused head is older than DETR; the reset and memory composition need matched evidence \\
Cascade-DETR~\cite{cascade} & no pixels & attention constrained by previous boxes & yes, earlier-layer boxes & 0 / 0 & constrains attention within a stack rather than replaying it \\
RefineBox~\cite{refinebox} & existing features through a new refiner & weight-shared box refiners & yes, detector boxes & 0 / 0 original-stack passes & tied geometry refinement in a separate box module, not the detector's own decoder \\
DiffusionDet~\cite{diffusiondet} & encoder runs once & the entire six-stage head across sampling steps & noise, then own predictions with DDIM updates & 0 / $S-1$ head evaluations & reuses a tied head over cached features with diffusion proposals and merges step predictions \\
DiffuDETR~\cite{diffudetr} & backbone and encoder run once & repeated full DETR decoder evaluations & Gaussian references, then DDIM updates & 0 / $S-1$ decoder evaluations & the closest decoder-replay precedent; the second pass anchors each query on its own first-fused box without diffusion \\
MI-DETR, FR-DETR, DETRNN~\cite{midetr,frdetr,detrnn} & no pixels & inquiry branches, prediction-guided feature refinement, or recurrent ordering within layers & partly (top-$k$ boxes, orderings) & 0 / 0 & change the stack from inside rather than replaying it with reset contents \\
AutoFocus, Dynamic Zoom-in~\cite{autofocus,zoom} & selected higher-resolution pixel regions & a detector on the regions & heatmap or learned policy, not final boxes & variable chip encodings / detector runs & encode selected pixels and combine detections; frames reuse one whole-image memory \\
UCOD-DPL~\cite{ucoddpl} & enlarged crops around first foreground components & the same segmentation model on crops & yes, first predictions & crop encodings / one pass per crop & pixel re-encoding and mask composition, not fixed-memory box-decoder replay \\
Test-time views, SAHI~\cite{gps,sahi,wbf} & each view or slice separately & the same detector per view, then combination & not needed & $V-1$ / $V-1$ & combines independent predictions; the second pass redirects one decoder and emits its final set \\
\method & one additional whole-image encoding at $2\times$, read through frames & the tied decoder, twice, over the same memories & yes, every query's own first-fused box & 1 / 1 (0 parameters for the replay) & native contents reset, full-stack tied replay over fixed two-memory fusion, no merging; a selected, bounded transport rule did not add to it (five training seeds at one recipe, two at another, one at the headline recipe) \\
\bottomrule
\end{tabular}
\end{table*}

\subsection{The plain second pass}
\label{sec:suppplain}
\PlainOwnScoresTable
\PlainOwnPairsTable
\PlainOwnPairsLongTable
\PlainPairsTable
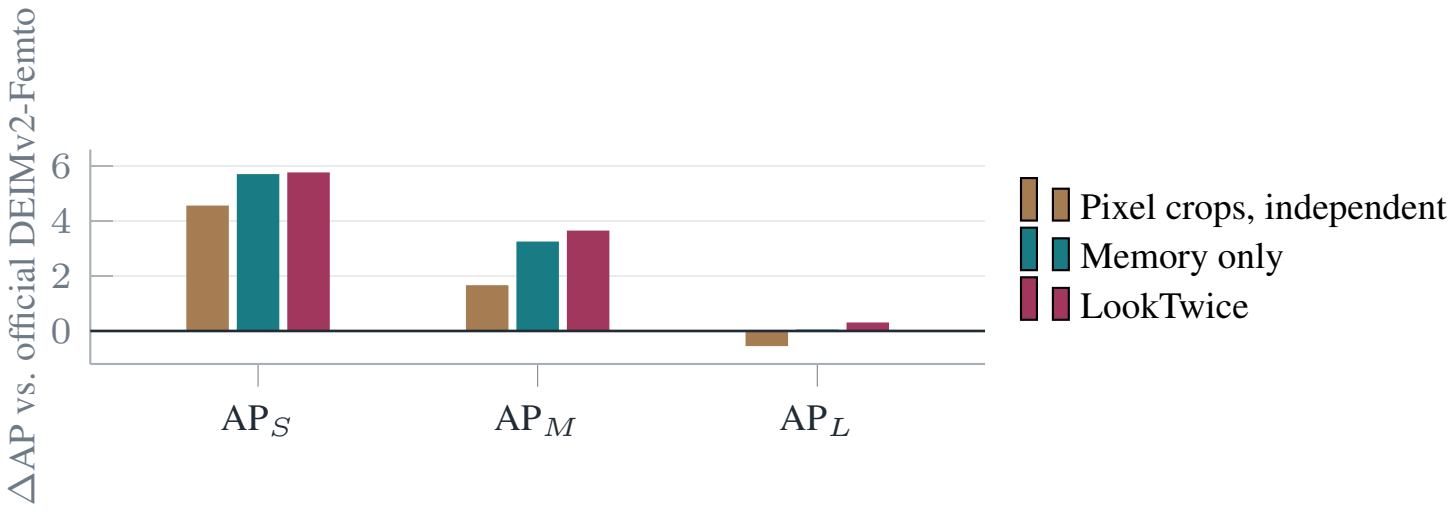
\begin{figure}[htp]
\centering
\begin{tikzpicture}
\begin{axis}[ybar,bar width=8pt,bar shift=0pt,width=7.5cm,height=3.0cm,
  ymin=-1.2,ymax=6.6,xmin=0.4,xmax=3.6,xtick={1,2,3},xticklabels={AP$_S$,AP$_M$,AP$_L$},
  x tick label style={font=\scriptsize,text=cInk},y tick label style={font=\scriptsize,text=cMute},
  ylabel={$\Delta$AP vs. official DEIMv2-Femto},ylabel style={font=\scriptsize,text=cMute,yshift=-4pt},
  axis x line*=bottom,axis y line*=left,axis line style={cMute!60,line width=.4pt},ymajorgrids,grid style={cMute!18,line width=.3pt},
  legend style={font=\scriptsize,draw=none,fill=none,at={(1.02,0.5)},anchor=west,row sep=-2pt},legend cell align=left,
  clip=false]
\addplot[fill=cPixel,draw=none,bar shift=-9.5pt] coordinates {(1,4.560978835981995) (2,1.66484841941603) (3,-0.550853761166004)};
\addlegendentry{Pixel crops, independent}
\addplot[fill=cMemory,draw=none,bar shift=0.0pt] coordinates {(1,5.706133436434792) (2,3.252763815898246) (3,0.05087006730999)};
\addlegendentry{Memory only}
\addplot[fill=cLook,draw=none,bar shift=9.5pt] coordinates {(1,5.766666137304915005846340209) (2,3.651465090496242813756983960) (3,0.3091896180931706636080332100)};
\addlegendentry{\method}
\draw[cInk,line width=.5pt] (axis cs:0.4,0) -- (axis cs:3.6,0);
\end{axis}
\end{tikzpicture}
\caption{\textbf{Where the gain lands.} AP gain over the official detector by object size. The shared memory produces the small-object gain; the size profile of the second pass alone is given in Sec.~\xm{sec:inference} of the main paper.}
\label{fig:buckets}
\end{figure}
The plain rule is the control the selected rule lacked, and it became the method: the same extra shared-weight fused pass over the same two memories, every ordinary query continuing from its own detached first-pass box, with no ranking, score threshold, suppression, slot reassignment or bounded transport, the query contents reset to native values as in the selected rule, and the three supervised criteria, batch, updates, seed and parameters unchanged. Table~\ref{tab:plainown} lists its scores on five training seeds next to the selected rule and the shared-memory model of the same recipe and seed, and Tables~\ref{tab:plainownpairs} and~\ref{tab:plainownpairslong} the paired differences.

\emph{Short recipe (batch \num{PlainOwnBatch}, \num{PlainOwnSteps} updates), five seeds.} The plain rule is \num{PlainOwnVsSelfShort}, \num{PlainOwnBVsSelfShortRep} and \num{PlainOwnCVsSelfShortSeedC} AP above the selected rule of the same seed (the first two with both resample intervals above zero, the third with both including zero); across seeds it is \num{PlainOwnBVsSelfShort}, \num{PlainOwnVsSelfShortRep}, \num{PlainOwnCVsSelfShort}, \num{PlainOwnCVsSelfShortRep}, \num{PlainOwnVsSelfShortSeedC} and \num{PlainOwnBVsSelfShortSeedC} above it (plain B against selected A and against selected C with both intervals above zero, the other four with at least one interval including zero); no pairing favours the selected rule and no interval lies below zero; and it is \num{PlainOwnVsSharedShort}, \num{PlainOwnBVsSharedShortRep} and \num{PlainOwnCVsSharedShort} above the shared memory. By size it adds \num{PlainOwnVsSelfShortS}/\num{PlainOwnVsSelfShortM}/\num{PlainOwnVsSelfShortL}, \num{PlainOwnBVsSelfShortRepS}/\num{PlainOwnBVsSelfShortRepM}/\num{PlainOwnBVsSelfShortRepL} and \num{PlainOwnCVsSelfShortS}/\num{PlainOwnCVsSelfShortM}/\num{PlainOwnCVsSelfShortL} AP over the selected rule (seed C against the seed-A selected rule). Seeds A to C are three training seeds at the batch-\num{PlainOwnBatch}, \num{PlainOwnSteps}-update recipe, every plain seed paired against every selected seed (the seed-C plain rule against the seed-A and seed-B shared memory). Seeds D and E (\num{PlainOwnDAP} and \num{PlainOwnEAP} AP) are \num{PlainOwnDVsSelfShortSeedD} and \num{PlainOwnEVsSelfShortSeedE} above the selected rule of the same seed and \num{PlainOwnDVsSelfShortSeedE} and \num{PlainOwnEVsSelfShortSeedD} across seeds (one of the eight intervals above zero, none below), \num{PlainOwnDVsSharedShortSeedD} and \num{PlainOwnEVsSharedShortSeedE} above the shared memory of the same seed with every interval above zero, and within \num{PlainOwnDVsPlainShortAbs} AP of the seed-A plain training (intervals spanning zero).

\emph{Longer recipe (batch \num{PlainOwnLongBatch}, \num{PlainOwnLongSteps} updates), three seeds.} At the \num{PlainOwnLongSteps}-update recipe (batch \num{PlainOwnLongBatch}) one plain training, seed A, reaches \num{PlainOwnLongAP} AP: \num{PlainOwnLongVsSelfLong} above the seed-A selected rule (first resample interval above zero, second including it), \num{PlainOwnLongVsSelfLongRep} above the seed-B selected rule (both above zero), \num{PlainOwnLongVsSharedLong} and \num{PlainOwnLongVsSharedLongRep} above the two shared-memory seeds, and \num{PlainOwnLongVsNative} above the official detector, every interval above zero; by size it adds \num{PlainOwnLongVsSelfLongS}/\num{PlainOwnLongVsSelfLongM}/\num{PlainOwnLongVsSelfLongL} over the seed-A selected rule. A second plain training, seed B, reaches \num{PlainOwnLongBAP} AP: \num{PlainOwnLongBVsSelfLong} and \num{PlainOwnLongBVsSelfLongRep} above the two selected seeds, \num{PlainOwnLongBVsSharedLong} and \num{PlainOwnLongBVsSharedLongRep} above the two shared-memory seeds, and \num{PlainOwnLongBVsNative} above the official detector, every interval above zero (no pair between plain seeds A and B was run). A third plain training, seed C, reaches \num{PlainOwnLongCAP} AP: \num{PlainOwnLongCVsSharedLongSeedC} above the seed-C shared memory and \num{PlainOwnLongCVsNative} above the official detector with every interval above zero, \num{PlainOwnLongCVsSelfLongSeedC} above the seed-C selected rule with intervals spanning zero, and within \num{PlainOwnLongCVsPlainLongBAbs} AP of the other two plain seeds (intervals spanning zero). All three point values also exceed the headline selected-rule checkpoint of Table~\xm{tab:main} of the main paper, which was trained at twice the batch; no paired interval exists for those comparisons.

\emph{Headline recipe (batch \num{PlainOwnHeadBatch}, \num{PlainOwnHeadSteps} updates), four seeds.} At the headline recipe itself (batch \num{PlainOwnHeadBatch}, \num{PlainOwnHeadSteps} updates) four plain trainings reach \num{PlainOwnHeadAP}, \num{PlainOwnHeadBAP}, \num{PlainOwnHeadCAP} and \num{PlainOwnHeadDAP} AP, within \num{PlainOwnHeadSpread} AP of each other (every paired interval between them spanning zero): seed A is \num{PlainOwnHeadVsSharedHead}, \num{PlainOwnHeadVsSharedHeadRep} and \num{PlainOwnHeadVsSharedHeadSeedC} above the three memory-only seeds, seed B \num{PlainOwnHeadBVsSharedHead}, \num{PlainOwnHeadBVsSharedHeadRep} and \num{PlainOwnHeadBVsSharedHeadSeedC}, seed C \num{PlainOwnHeadCVsSharedHead}, \num{PlainOwnHeadCVsSharedHeadRep} and \num{PlainOwnHeadCVsSharedHeadSeedC}, and the three are \num{PlainOwnHeadVsNative}, \num{PlainOwnHeadBVsNative} and \num{PlainOwnHeadCVsNative} above the official detector, every interval above zero. Seed D, trained with its own memory-only counterpart (\num{SharedSeedDAP} AP, \num{SharedSeedDVsNativeAP} over the official detector), is \num{PlainOwnHeadDVsSharedHeadSeedD} above that counterpart and \num{PlainOwnHeadDVsSharedHead} above memory seed A, both intervals above zero. Against the three selected seeds (the third the continuation) the ten pairings (seed D against the selected rule's seed A only) run from \num{PlainOwnHeadVsSelfHeadRep} to \num{PlainOwnHeadCVsSelfHeadSeedC}; the four intervals of seeds B and C against the continued seed lie above zero, the other sixteen span it, none lies below. By size seed A adds \num{PlainOwnHeadVsSelfHeadS}/\num{PlainOwnHeadVsSelfHeadM}/\num{PlainOwnHeadVsSelfHeadL} over the seed-A selected rule.

The method's inference-time off/on export and the rule swaps are in Table~\ref{tab:overrides}, its timing in Table~\xm{tab:cost} of the main paper. The selected rule's own matched pairs against the memory are in Table~\ref{tab:selfpairs}. Table~\ref{tab:plainpairs} collects the eleven matched pairs of the method against the memory quoted in Sec.~\xm{sec:inference} of the main paper, and Fig.~\ref{fig:buckets} its gain by object size.

\subsection{Transfer to DEIMv2-Atto, DEIMv2-Pico and DEIMv2-S}
\label{sec:supppico}
\AttoTransferTable
\AttoTransferPairsTable
\PicoTransferTable
\PicoTransferPairsTable
\STransferTable
\STransferPairsTable
The recipe is applied unchanged to three other sizes of the family, the two below Femto and the largest size we trained. At every size the memory alone gains over the official detector and the plain second pass adds to it.

\paragraph{Atto.} DEIMv2-Atto (official input \num{AttoOfficialSize} pixels, memory at twice that; frozen backbone and encoder; decoder and fusion module fine-tuned) is trained with the headline recipe itself, batch \num{AttoTransferBatch} for \num{AttoTransferSteps} updates (Tables~\ref{tab:atto} and~\ref{tab:attopairs}). The shared memory alone gains \num{AttoMemoryVsNative}, \num{AttoMemoryBVsNative} and \num{AttoMemoryCVsNative} AP over the official Atto on three training seeds, the selected second pass \num{AttoSelfVsNative}, \num{AttoSelfBVsNative} and \num{AttoSelfCVsNative} on the same three seeds, adding \num{AttoSelfVsMemory}, \num{AttoSelfBVsMemoryB} and \num{AttoSelfCVsMemoryC} over the memory-only training of the same seed; every interval lies above zero. The plain second pass, trained on the same three seeds, reaches \num{AttoPlainAP}, \num{AttoPlainBAP} and \num{AttoPlainCAP} AP: \num{AttoPlainVsNative}, \num{AttoPlainBVsNative} and \num{AttoPlainCVsNative} over the official Atto, \num{AttoPlainCVsMemoryB} to \num{AttoPlainVsMemoryC} over the three memory-only seeds in nine pairings, and \num{AttoPlainCVsSelectedB} to \num{AttoPlainVsSelectedA} over the three selected-rule seeds in nine pairings; every interval lies above zero except two of the eighteen against the selected rule, which include zero from below by less than a hundredth of an AP point. The plain rule is above the selected rule at Atto as it is at Femto. The gain sits in small and medium objects (\num{AttoMemoryBVsNativeS} and \num{AttoMemoryBVsNativeM} for the memory alone on seed B) with large-object AP moving by \num{AttoMemoryBVsNativeL}; the uniform \num{AttoUniformSize}-pixel control of Sec.~\ref{sec:suppuniform} loses \num{AttoUniformVsNativeAbs} to \num{AttoUniformBVsNativeAbs} at the same recipe.

\paragraph{Pico.} The Pico probe applies the recipe to DEIMv2-Pico (official input \num{PicoOfficialSize} pixels, memory at twice that; frozen backbone and encoder; decoder and fusion module fine-tuned) with batch \num{PicoTransferBatch} for \num{PicoTransferSteps} updates, a short schedule reported as a probe and never as the family recipe, on three training seeds with fixed final EMA exports, TF32 off. Table~\ref{tab:pico} lists the scores and Table~\ref{tab:picopairs} the paired differences against the official Pico and between the two trainings of each seed. The shared memory alone gains \num{PicoMemoryVsNative}, \num{PicoMemoryBVsNative} and \num{PicoMemoryCVsNative} AP, the selected second pass \num{PicoSelfVsNative}, \num{PicoSelfBVsNative} and \num{PicoSelfCVsNative}, and the second pass adds \num{PicoSelfVsMemory}, \num{PicoSelfBVsMemoryB} and \num{PicoSelfCVsMemoryC} over the memory-only probe of the same seed, every interval above zero; the gain again sits in small objects (\num{PicoMemoryVsNativeS}, \num{PicoMemoryBVsNativeS}, \num{PicoMemoryCVsNativeS}) while large-object AP moves by \num{PicoMemoryVsNativeL}, \num{PicoMemoryBVsNativeL} and \num{PicoMemoryCVsNativeL}. One training at the full \num{PicoFullSteps}-update schedule (batch \num{PicoFullBatch}, seed A) reaches \num{PicoFullMemoryAP} AP with the memory alone and \num{PicoFullSelfAP} with the selected second pass, \num{PicoFullMemoryVsNative} and \num{PicoFullSelfVsNative} over the official Pico with both resample intervals above zero; the increment of the second pass, \num{PicoFullSelfVsMemory}, has one interval above zero and one including zero (small objects \num{PicoFullSelfVsMemoryS}). The uniform \num{PicoUniformSize}-pixel control of Sec.~\ref{sec:suppuniform} loses \num{PicoUniformVsNativeAbs} and \num{PicoUniformBVsNativeAbs} at the probe recipe. At the probe and the \num{PicoFullSteps}-update schedules the Pico second pass is the selected rule.

At \num{PicoLongSteps} updates (batch \num{PicoLongBatch}) three seeds were trained with the memory alone and with the plain second pass: \num{PicoLongMemoryAP}, \num{PicoLongMemoryBAP} and \num{PicoLongMemoryCAP} AP against \num{PicoLongPlainAP}, \num{PicoLongPlainBAP} and \num{PicoLongPlainCAP}, the pass adding \num{PicoLongPlainVsMemory}, \num{PicoLongPlainBVsMemoryB} and \num{PicoLongPlainCVsMemoryC} over the memory of the same seed and \num{PicoLongPlainVsSelectedSix}, \num{PicoLongPlainBVsSelectedSix} and \num{PicoLongPlainCVsSelectedSix} over the selected rule trained for \num{PicoFullSteps} updates (a different recipe), every interval above zero.

At the headline recipe (batch \num{PicoHeadBatch}, \num{PicoHeadSteps} updates), the recipe quoted in the main text, three seeds were trained with each configuration: \num{PicoHeadMemoryAP}, \num{PicoHeadMemoryBAP} and \num{PicoHeadMemoryCAP} AP with the memory alone and \num{PicoHeadPlainAP}, \num{PicoHeadPlainBAP} and \num{PicoHeadPlainCAP} with the plain second pass, that is \num{PicoHeadMemoryVsNative}, \num{PicoHeadMemoryBVsNative} and \num{PicoHeadMemoryCVsNative} and \num{PicoHeadPlainVsNative}, \num{PicoHeadPlainBVsNative} and \num{PicoHeadPlainCVsNative} over the official Pico, every interval above zero; the pass adds \num{PicoHeadPlainVsMemory}, \num{PicoHeadPlainBVsMemory} and \num{PicoHeadPlainCVsMemory} over the memory of the same seed, with both resample intervals above zero at seed A and one of the two at seeds B and C. Against the \num{PicoFullSteps}-update trainings the headline memory seeds are \num{PicoHeadMemoryVsMemorySix}, \num{PicoHeadMemoryBVsMemorySix} and \num{PicoHeadMemoryCVsMemorySix} above the memory (intervals above zero) and level with the selected rule (\num{PicoHeadMemoryVsSelectedSix}, \num{PicoHeadMemoryBVsSelectedSix} and \num{PicoHeadMemoryCVsSelectedSix}; intervals spanning zero except one resample at seed C), while the headline plain seeds are \num{PicoHeadPlainVsSelectedSix}, \num{PicoHeadPlainBVsSelectedSix} and \num{PicoHeadPlainCVsSelectedSix} above that rule with every interval above zero.

\paragraph{S.} DEIMv2-S (official input \num{SOfficialSize} pixels, memory at twice that; frozen backbone and encoder; decoder and fusion module fine-tuned) is trained on two seeds at batch \num{STransferBatch} for \num{STransferSteps} updates, memory-only and with the plain second pass (Tables~\ref{tab:s} and~\ref{tab:spairs}). The memory alone gains \num{SMemoryVsNative} and \num{SMemoryBVsNative} AP over the official S and the plain pass \num{SPlainVsNative} and \num{SPlainBVsNative}, adding \num{SPlainVsMemory} and \num{SPlainBVsMemory} over the memory-only training of the same seed; every interval lies above zero, and the two seeds agree within \num{SMemorySeedGap} and \num{SPlainSeedGap} AP on the two configurations. The memory's gain is the smallest of the four sizes (seed A: small-object AP \num{SMemoryVsNativeS}, large-object AP \num{SMemoryVsNativeL}).

\paragraph{Side tests outside COCO.}
\VisDroneTable
\RfTwentyTable
To see what the recipe does on a very different distribution, we fine-tuned the Femto at its native \num{NativeSize}-pixel raster (memory at \num{HiresSize} pixels) on VisDrone-DET~\cite{visdrone} for \num{ShortSteps} updates on two training seeds and scored the benchmark's val and test-dev splits with its own evaluator (Table~\ref{tab:visdrone}). Every configuration scores single-digit AP: this detector at this raster sits at the floor of a benchmark whose objects are far smaller than its native cells. The memory raises test-dev AP from \num{VdNativeATest} to \num{VdMemoryATest} and from \num{VdNativeBTest} to \num{VdMemoryBTest} on the two seeds (every interval above zero), but the plain second pass adds \num{VdPlainAVsMemoryA} over the memory on one seed and loses \num{VdPlainBVsMemoryBAbs} on the other, on both splits and with intervals on the corresponding side of zero. The second pass is seed-unstable at the noise floor, and we report the test as a boundary of the evidence rather than as a result; a larger raster or a larger model would be the right starting point there.

A second test asks how the recipe behaves across many small, domain-specific datasets rather than on one. We pre-registered the \num{RfPreregistered} datasets of RF20-VL~\cite{rfdetr}, a twenty-dataset subset of Roboflow100-VL~\cite{roboflow100vl} used in the RF-DETR paper\textquotesingle{}s ablations, and fine-tuned the official Femto on each, on one training seed, in three configurations: the native pass, the shared memory read through frames, and the memory with the plain second pass. Each dataset is scored by the COCO evaluator on its own val and test splits, with \num{BootstrapReplicates}-replicate paired image bootstraps per split. Table~\ref{tab:rf20} is \emph{interim}: \num{RfDatasets} of the \num{RfPreregistered} datasets are complete, the remaining \num{RfRemaining} and a Pico set were not run before experiments were paused, and a final table would replace this one if they are. Over the \num{RfDatasets} datasets, mean test AP rises from \num{RfMeanTestNative} with the native pass to \num{RfMeanTestMemory} with the memory and \num{RfMeanTestPlain} with the second pass (val: \num{RfMeanValNative}, \num{RfMeanValMemory} and \num{RfMeanValPlain}). The memory is above the native pass with the interval above zero on \num{RfMemoryAbove} of the \num{RfDatasets} datasets; the second pass is above the memory by point value on \num{RfPlainPoint}, with the interval above zero on \num{RfPlainAbove} and below zero on \num{RfPlainBelow}. The test splits hold \num{RfMinTestImages} to \num{RfMaxTestImages} images and most intervals are wide; with one seed per dataset, the table reports coverage, not a benchmark claim.
\TinyValTable
\emph{Tiny-object detector, val split and per-bucket intervals.} Table~\ref{tab:tinyval} repeats the configurations of Table~\xm{tab:tiny} of the main paper on the VisDrone-DET val split; the \method exports were computed on CPU on both splits after the GPU hosts had been stood down (a CPU-against-GPU parity check puts the device effect below two thousandths of an AP point). On val the pass adds \num{DomeValPlainAVsMemory} and \num{DomeValPlainBVsMemory} AP over the memory of the same seed, both resample intervals above zero on both seeds; by bucket it is carried by tiny objects on seed A (\num{DomeValPlainAVsMemoryT}, intervals above zero) and by medium objects on seed B (\num{DomeValPlainBVsMemoryMd}, intervals above zero), while the very tiny intervals span zero on both seeds and the small ones on three of the four resamples. The bucket pattern thus differs from test-dev, where the small bucket is the confirmed one; the overall gain of the pass agrees between the splits. Against the matched control the full method is \num{DomeValPlainAVsControl} and \num{DomeValPlainBVsControl} AP ahead on val with every bucket interval above zero. Table~\ref{tab:tinybuckets} gives the test-dev differences per bucket against both baselines with the envelope of the two resample intervals.
\TinyBucketTable

\subsection{Placement probes with privileged geometry}
\label{sec:supporacle}
\OracleTable
\FixedSelfTable
Table~\ref{tab:oracle} lists every intervention of Fig.~\xm{fig:analysis}b of the main paper. ``Annotated'' denotes annotated boxes supplied only to the probe; ``larger detector'' denotes additional DEIMv2-X inference. The all-query intervention with annotated boxes modifies bounded references, not output boxes or classes; the output-selection probe uses annotations to choose which of the detector's own query/class candidates enter the output, keeping their predicted boxes and scores, and changes AP little because no score or box changes. Score and box substitutions pair the compact and the larger detector's slots through common annotation matches and a geometric collision rule, leaving unpaired slots unchanged. The larger-detector destinations use image-derived predictions; the annotation-selected destinations additionally use annotations to choose them. All reference rows retain the native query contents. These gains demonstrate what the frozen decoder can do with geometry it is given; they are not results of \method and do not partition an error budget. Table~\ref{tab:fixedself} lists the fixed-weight own-reference probes at both memory-only checkpoints with one common candidate cap and threshold; the replay rows add a decoder call, and the memory-only replay score is the measured probe.

\subsection{Disabling the second pass at inference}
\label{sec:supppass}
\PassAblationPairsTable
Table~\ref{tab:passpairs} retains all eight paired intervals behind the selected-rule rows of Table~\xm{tab:weightspasses} of the main paper; the plain-rule row is covered by Table~\ref{tab:overrides}. The single-pass exports preserve the checkpoint, the native pass, the shared memory and the first fused decode and disable only the second fused call; ``second pass off'' therefore still executes two decoder calls. Each batch setting compares the same training-seed-A checkpoint with itself. For the selected rule, the second pass raises AP$_{50}$ by \num{PassSmallReplayAP50}/\num{PassLargeReplayAP50} and changes AP$_{75}$ by \num{PassSmallReplayAP75}/\num{PassLargeReplayAP75} at batch \num{SmallBatch}/\num{Batch}; by size, the batch-\num{Batch} gain is \num{PassLargeReplayAP_small}/\num{PassLargeReplayAP_medium}/\num{PassLargeReplayAP_large} AP for small/medium/large objects. The first-pass contrasts use separately trained memory-only checkpoints with matched settings; their intervals span zero for both resample seeds, which supports the absence of a resolved first-pass gain without proving equivalence. The doubling ratio compares the batch-\num{SmallBatch} fixed-weight probe with the jointly trained batch-\num{SmallBatch} checkpoint; no batch-\num{Batch} fixed-weight replay was measured.
\InferenceOverridesTable
Table~\ref{tab:overrides} applies the same protocol to the plain-rule headline weights and swaps the two rules at inference. With the second pass disabled, the plain-rule weights score \num{OverridePassOffAP} AP, \num{OverridePassOffVsPlainOwnAbs} below the same weights with their pass (both intervals below zero) and \num{OverridePassOffVsMemory} from the memory-only model of the same seed (intervals spanning zero): as for the selected rule, joint training improved no first pass. The selected-trained weights decoded with the plain rule score \num{OverrideSelPlainAP} AP, \num{OverrideSelPlainVsSelOwn} above their own rule and \num{OverrideSelPlainVsPlainOwn} from the plain-trained weights with their pass, both with intervals spanning zero; the plain-trained weights decoded with the selected rule score \num{OverridePlainSelAP}, \num{OverridePlainSelVsPlainOwn} below their own pass (both intervals below zero) and \num{OverridePlainSelVsSelOwn} from the selected weights with their rule (spanning zero). The selection therefore costs accuracy on weights trained without it and adds none on weights trained with it.

\subsection{Design screens}
\label{sec:suppscreens}
\ScreensTable
Table~\ref{tab:screens} lists the screens of Sec.~\xm{sec:screens} of the main paper, one design decision changed at a time at the \num{ShortSteps}-update recipe against its matched comparator, with a second training seed for the three unfreezing screens. Three findings carry. Unfreezing the encoder with the decoder, or the whole network at a tenth of the learning rate, changes neither the plain pass nor the memory-only model beyond the resample intervals (\num{ScreenDecEncVsPlain}, \num{ScreenFullVsPlain} and \num{ScreenDecEncMemoryVsMemory} AP on seed A; \num{ScreenDecEncBVsPlain}, \num{ScreenFullBVsPlain} and \num{ScreenDecEncMemoryBVsMemory} on seed B). Fewer queries, or fewer decoder layers applied repeatedly, lose accuracy: \num{ScreenQueriesVsPlainAbs}, \num{ScreenLayersTwoVsPlainAbs} and \num{ScreenLayersOneVsPlainAbs} AP below the plain pass, every interval below zero. A memory at three times the native resolution read by the same pass is \num{ScreenHiresThreeVsPlainAbs} AP below the \num{HiresSize}-pixel memory with the pass and level with that memory alone.

\subsection{Unsuccessful interventions}
\label{sec:suppnegatives}
\NegativeTable
Table~\ref{tab:negatives} preserves the interventions that failed, with their matched comparators: query selection from the high-resolution memory, content refresh at the re-anchored references, ramped and constant auxiliary query distillation from a larger model (training only), localization self-distillation, size-balanced query selection, trainable feature paths, a feature learning-rate challenge, and a learned view allocator. Positive point differences with intervals spanning zero are not promoted. The localization continuation and the view allocator have different training or cost settings, as noted in the caption.

\subsection{Cost measurement}
\label{sec:suppcost}
Three timing sessions are reported. The primary session (Table~\xm{tab:cost} of the main paper and Table~\ref{tab:costfull}) ran on one idle NVIDIA RTX PRO 6000 Blackwell Server Edition GPU with no other compute process on the host, float32 with both TF32 flags off, benchmark mode off, \num{TimingSessionImages} canonical images, \num{TimingSessionWarmup} warm-up batches, \num{TimingSessionRepeats} repeat, \num{TimingSessionThreads} CPU threads, batch one and batch \num{TimingBatch}, every row verified bitwise against the export driver; it times every configuration of the paper, including the plain-rule headline checkpoint at three hypothesis budgets and the three lazy-memory budgets, and the checker verifies that each timed checkpoint is the sealed export of its row. An earlier session on another idle GPU of the same model (Table~\ref{tab:costearlier}) timed the configurations that existed at the time with the same protocol and \num{HpTimingImages} images, and a still earlier session (Table~\ref{tab:costmaxq}) ran on one RTX PRO 6000 Blackwell Max-Q GPU with other jobs on separate GPUs of the same host, its independent-crop row from an earlier run on that GPU. Absolute values are not comparable across sessions; within a session, ratios are. In all three, synchronized wall intervals include JPEG decoding from disk, resize and transfer, inference, frame extraction, CPU reference transport and postprocessing to CPU tensors; serialization, correctness checks and FLOP replay are excluded, with no loader overlap or warm-cache guarantee. Batched time per image is amortized serial throughput over full batches and the final partial batch. Partial analytic FLOPs use the actual encoded frames and each batch's maximum padded frame-memory slots; they include dense convolutions and linear layers, attention projections and matrix products, and the declared bilinear-sampling convention, and omit biases, normalization, activations and softmax, coordinate, gate, residual and regression-distribution arithmetic, sorting, and CPU pre- and postprocessing. In the Max-Q session's batch-\num{SmallBatch} second-pass checkpoint the batch-one stage means are \num{SecondDecoderMs} ms for the second fused decode, \num{SelfSelectionMs} ms for destination selection and \num{SelfTransportMs} ms for reference transport. Display rounding happens after exact values are read: AP to two decimals, latency to one, GFLOPs to two.
\CostTableFull
\CostTableEarlier
\CostTableMaxQ
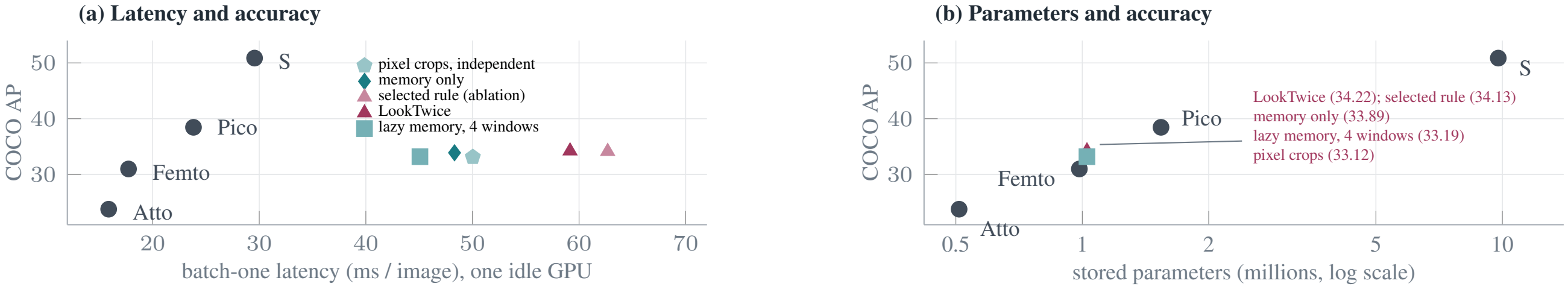
\begin{figure*}[htp]
\centering
\begin{tikzpicture}
\begin{axis}[width=8.6cm,height=3.6cm,xmin=12,xmax=72,xlabel={batch-one latency (ms / image), one idle GPU},title={(a) Latency and accuracy},
  legend style={font=\tiny,draw=none,fill=none,at={(0.60,0.98)},anchor=north,row sep=-4pt},legend cell align=left,
  y tick label style={font=\scriptsize,text=cMute},x tick label style={font=\scriptsize,text=cMute},ylabel={COCO AP},ylabel style={font=\scriptsize,text=cMute,yshift=-4pt},xlabel style={font=\scriptsize,text=cMute,yshift=3pt},axis x line*=bottom,axis y line*=left,axis line style={cMute!60,line width=.4pt},grid=major,grid style={cMute!18,line width=.3pt},title style={font=\scriptsize\bfseries,text=cInk,anchor=west,at={(0,1)},yshift=2pt},clip=false,ymin=21,ymax=54,]
\addplot[only marks,forget plot,mark=*,mark size=2.4pt,color=cNative,mark options={fill=cNative}] coordinates {(15.875818477012217,23.77919201316313)};
\node[font=\scriptsize,text=cNative,anchor=west] at ($(axis cs:15.875818477012217,23.77919201316313)+(4pt,-1pt)$) {Atto};
\addplot[only marks,forget plot,mark=*,mark size=2.4pt,color=cNative,mark options={fill=cNative}] coordinates {(17.739353001117706,30.989745912229182)};
\node[font=\scriptsize,text=cNative,anchor=west] at ($(axis cs:17.739353001117706,30.989745912229182)+(4pt,-1pt)$) {Femto};
\addplot[only marks,forget plot,mark=*,mark size=2.4pt,color=cNative,mark options={fill=cNative}] coordinates {(23.832778009586036,38.45495982144963)};
\node[font=\scriptsize,text=cNative,anchor=west] at ($(axis cs:23.832778009586036,38.45495982144963)+(4pt,0pt)$) {Pico};
\addplot[only marks,forget plot,mark=*,mark size=2.4pt,color=cNative,mark options={fill=cNative}] coordinates {(29.562887540087104,50.86099142939508)};
\node[font=\scriptsize,text=cNative,anchor=west] at ($(axis cs:29.562887540087104,50.86099142939508)+(4pt,-1pt)$) {S};
\addplot[only marks,mark=pentagon*,mark size=2.4pt,color=cMemory!45,mark options={fill=cMemory!45}] coordinates {(50.03237985353917,33.121964390039146)};
\addlegendentry{pixel crops, independent}
\addplot[only marks,mark=diamond*,mark size=2.4pt,color=cMemory,mark options={fill=cMemory}] coordinates {(48.31799123156816,33.8907814867832)};
\addlegendentry{memory only}
\addplot[only marks,mark=triangle*,mark size=2.4pt,color=cLook!60,mark options={fill=cLook!60}] coordinates {(62.68464417103678,34.13291590445503)};
\addlegendentry{selected rule (ablation)}
\addplot[only marks,mark=triangle*,mark size=2.4pt,color=cLook,mark options={fill=cLook}] coordinates {(59.15700209978968,34.220209789768695)};
\addlegendentry{\method}
\addplot[only marks,mark=square*,mark size=2.4pt,color=cMemory!60,mark options={fill=cMemory!60}] coordinates {(45.07456112746149,33.1948168630608)};
\addlegendentry{lazy memory, 4 windows}
\end{axis}
\begin{axis}[xshift=9.4cm,width=8.6cm,height=3.6cm,xmode=log,xmin=0.42,xmax=14,xtick={0.5,1,2,5,10},xticklabels={0.5,1,2,5,10},
  xlabel={stored parameters (millions, log scale)},title={(b) Parameters and accuracy},
  y tick label style={font=\scriptsize,text=cMute},x tick label style={font=\scriptsize,text=cMute},ylabel={COCO AP},ylabel style={font=\scriptsize,text=cMute,yshift=-4pt},xlabel style={font=\scriptsize,text=cMute,yshift=3pt},axis x line*=bottom,axis y line*=left,axis line style={cMute!60,line width=.4pt},grid=major,grid style={cMute!18,line width=.3pt},title style={font=\scriptsize\bfseries,text=cInk,anchor=west,at={(0,1)},yshift=2pt},clip=false,ymin=21,ymax=54,]
\addplot[only marks,mark=*,mark size=2.4pt,color=cNative,mark options={fill=cNative}] coordinates {(0.508985,23.77919201316313)};
\node[font=\scriptsize,text=cNative,anchor=west] at ($(axis cs:0.508985,23.77919201316313)+(3pt,-6pt)$) {Atto};
\addplot[only marks,mark=*,mark size=2.4pt,color=cNative,mark options={fill=cNative}] coordinates {(0.983945,30.989745912229182)};
\node[font=\scriptsize,text=cNative,anchor=east] at ($(axis cs:0.983945,30.989745912229182)+(-4pt,-3pt)$) {Femto};
\addplot[only marks,mark=*,mark size=2.4pt,color=cNative,mark options={fill=cNative}] coordinates {(1.539539,38.45495982144963)};
\node[font=\scriptsize,text=cNative,anchor=west] at ($(axis cs:1.539539,38.45495982144963)+(3pt,3pt)$) {Pico};
\addplot[only marks,mark=*,mark size=2.4pt,color=cNative,mark options={fill=cNative}] coordinates {(9.779838,50.86099142939508)};
\node[font=\scriptsize,text=cNative,anchor=west] at ($(axis cs:9.779838,50.86099142939508)+(3pt,-3pt)$) {S};
\addplot[only marks,mark=pentagon*,mark size=2.4pt,color=cMemory!45,mark options={fill=cMemory!45}] coordinates {(1.025852,33.121964390039146)};
\addplot[only marks,mark=diamond*,mark size=2.4pt,color=cMemory,mark options={fill=cMemory}] coordinates {(1.025852,33.8907814867832)};
\addplot[only marks,mark=triangle*,mark size=2.4pt,color=cLook!60,mark options={fill=cLook!60}] coordinates {(1.025852,34.13291590445503)};
\addplot[only marks,mark=triangle*,mark size=2.4pt,color=cLook,mark options={fill=cLook}] coordinates {(1.025852,34.220209789768695)};
\addplot[only marks,mark=square*,mark size=2.4pt,color=cMemory!60,mark options={fill=cMemory!60}] coordinates {(1.025852,33.1948168630608)};
\node[font=\tiny,text=cLook,anchor=north west,align=left] at (axis cs:2.4,47) {\method (\num{PlainOwnHeadAP}); selected rule (\num{SelfAP})\\memory only (\num{SharedAP})\\lazy memory, 4 windows (\num{LazyFourHeadAP})\\pixel crops (\num{PixelHeadAP})};
\draw[cMute,line width=.4pt] (axis cs:2.4,36) -- ($(axis cs:1.025852,34.220209789768695)+(4pt,2pt)$);
\end{axis}
\end{tikzpicture}
\caption{\textbf{Two views of the same cost.} (a)~Batch-one latency against AP in the session of Table~\xm{tab:cost} of the main paper. (b)~Stored parameters against AP; the four \num{ParamsM}-parameter points share one weight count. The official Pico and S remain more accurate per millisecond; the independent-crop design at the headline recipe is plotted, and the composite crop designs of Table~\ref{tab:mainfull}, not plotted, share its weight count.}
\label{fig:frontier}
\end{figure*}

\section{Prediction-only views}
\label{sec:predictionviews}
\subsection{Statistics over all images}
\MechanismTable
\begin{figure*}[p]
\centering
\includegraphics[width=\textwidth]{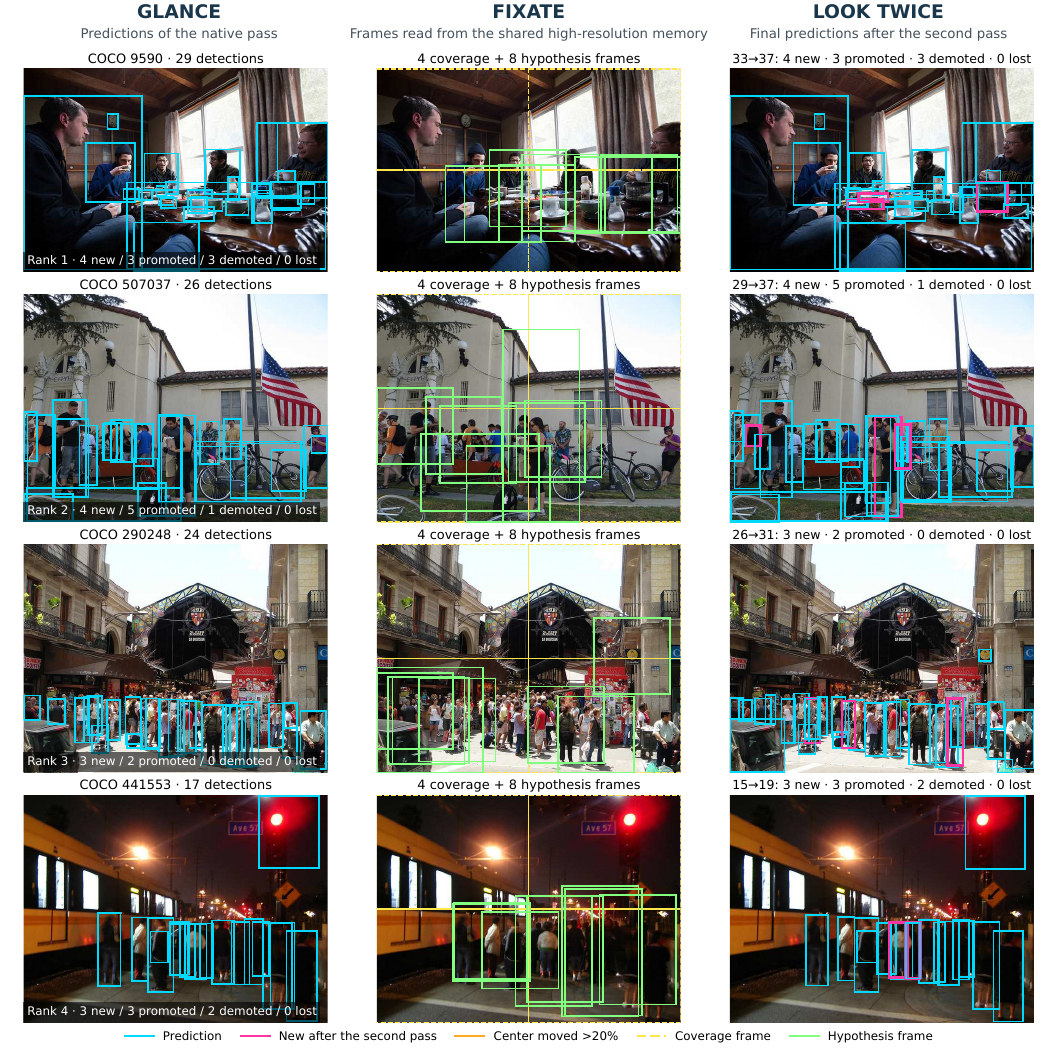}
\caption{\textbf{Second-pass examples, ranks 1--4.} Images selected by the prediction-only rule of Sec.~\ref{sec:supprule}; the first two rows are Fig.~\xm{fig:teaser} of the main paper. Panels show the native pass, the frames it chose (dashed: coverage; solid: hypothesis), and the final predictions after the second pass at score $>\num{DisplayThreshold}$; the label reads before$\rightarrow$after with the counts of new, promoted and demoted (matched boxes that crossed the threshold) and lost boxes. Magenta: no same-class match at IoU $>\num{MatchIoU}$ in the single-pass output of the same weights; orange: matched centre motion above \num{HighlightMotionPercent}\% of the prior box size; cyan: other predictions. No ground truth is drawn; a highlighted box is not a verified object. The first panel shows the native output of the \method weights, not the official pretrained model.}
\label{fig:examplesa}
\end{figure*}
\begin{figure*}[p]
\centering
\includegraphics[width=\textwidth]{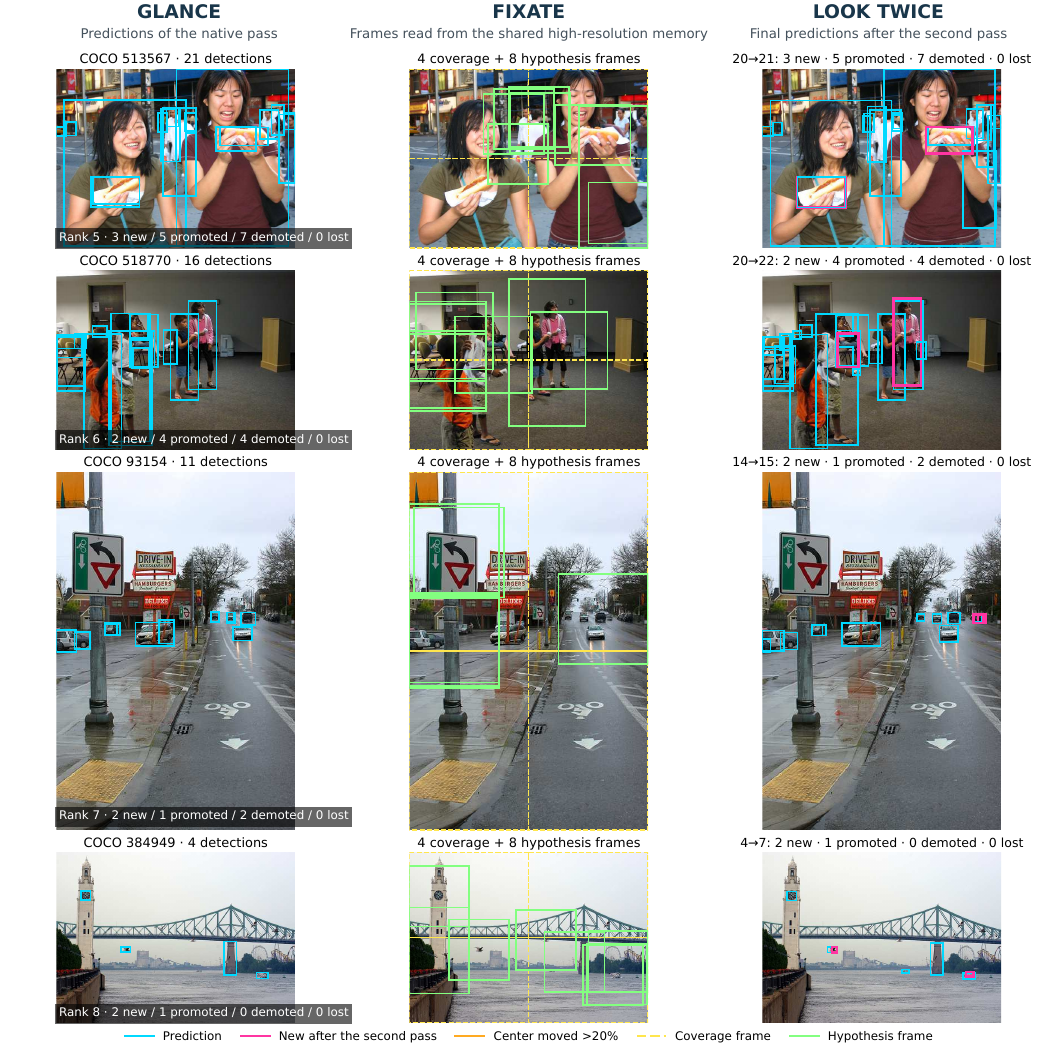}
\caption{\textbf{Second-pass examples, ranks 5--8.} Same conventions as Fig.~\ref{fig:examplesa}.}
\label{fig:examplesb}
\end{figure*}
Table~\ref{tab:mechanism} summarizes the prediction behaviour of the headline weights over all \num{MechanismImages} val2017 images with the second pass off and on, next to the separately trained memory-only model and the official detector. Size is the predicted original-pixel box area, small $<\num{PredictedSmallArea}$, medium $[\num{PredictedSmallArea},\num{PredictedLargeArea})$, large $\geq\num{PredictedLargeArea}$, not the ground-truth AP buckets. Matching is deterministic, one-to-one, same category, strict IoU $>\num{MatchIoU}$ over all top-\num{TopDetections} rows regardless of score, with eligible edges ordered by decreasing IoU, then row indices. New and lost mean geometric non-matching above score \num{DisplayThreshold}; appeared and disappeared also count matched threshold crossings, so these columns are not disjoint. Rows of non-positive extent stay in the raw population but cannot match; none exceeds the displayed thresholds. Only the two \method rows share weights. These statistics use the CUDA float32, TF32-off exports and no annotations; they describe behaviour and establish no precision, recall or correctness.

\subsection{Example selection rule}
\label{sec:supprule}
The examples of Fig.~\xm{fig:teaser} of the main paper and Figs.~\ref{fig:examplesa} and~\ref{fig:examplesb} are chosen by one declared rule over all \num{ValImages} images, without visual reselection: a final detection above score \num{DisplayThreshold} with no same-class match at IoU $>\num{MatchIoU}$ anywhere in the single-pass top-\num{TopDetections} output is \emph{new}; a single-pass detection above \num{DisplayThreshold} with no match in the final top-\num{TopDetections} output is \emph{lost}. Images with at least two new and zero lost detections are ranked by the number of new detections, then by the summed positive score gain of small final boxes, then by image id, and the first eight are shown. Only \num{ExampleCandidatesAtThree} images have three or more new and zero lost detections, so the threshold was set to two from these counts alone, before any image was viewed; \num{ExampleCandidates} images qualify. The ranking uses the CUDA exports; the displayed boxes and frames come from CPU float32 inference of the same checkpoint, and the new, lost and above-threshold counts agree between the two on every shown image (bitwise equivalence is not claimed). The rule maximizes visible change and the examples are not representative; a second pass can also demote boxes, and each label reports the matched boxes that crossed the threshold upward (``promoted'') or downward (``demoted'').

\end{document}